\documentclass[pdflatex,sn-mathphys-num]{sn-jnl}%

\usepackage{graphicx}%
\usepackage{multirow}%
\usepackage{amsmath,amssymb,amsfonts}%
\usepackage{amsthm}%
\usepackage{mathrsfs}%
\usepackage[title]{appendix}%
\usepackage{xcolor}%
\usepackage{textcomp}%
\usepackage{manyfoot}%
\usepackage{booktabs}%
\usepackage{algorithm}%
\usepackage{algorithmicx}%
\usepackage{algpseudocode}%
\usepackage{listings}%
\usepackage{xurl}
\newcommand{\modelname}[1]{%
    {\urlstyle{tt}\nolinkurl{#1}}%
}
\usepackage{comment}
\usepackage{tikz,graphicx}
\usetikzlibrary{arrows.meta,calc,shapes.geometric,backgrounds}

\usepackage{adjustbox}
\usepackage{pgfplots}
\usetikzlibrary{pgfplots.groupplots}
\usepgfplotslibrary{colorbrewer,fillbetween,polar}
\pgfplotsset{compat=1.18}
\usetikzlibrary{positioning, matrix, shapes.misc, arrows.meta, backgrounds, fit}
\usetikzlibrary{calc,shapes,decorations.pathreplacing,calligraphy}
\usetikzlibrary{decorations.pathmorphing}
\usepgfplotslibrary{groupplots}
\usepgfplotslibrary{statistics}
\usepackage{csquotes}
\usepackage{booktabs,longtable,array,pdflscape}
\usepackage{tabularx}
\usepackage[autolanguage]{numprint}
\usepackage{subcaption}
\usepackage{float}

\newcommand{\Autoref}[1]{%
  \begingroup
  \renewcommand{\sectionautorefname}{Section}%
  \renewcommand{\subsectionautorefname}{Subsection}%
  \renewcommand{\subsubsectionautorefname}{Subsubsection}%
  \autoref{#1}%
  \endgroup
}

\lstdefinestyle{prompt}{%
  basicstyle=\ttfamily\small,
  columns=fullflexible,
  keepspaces=true,
  breaklines=true,
  breakatwhitespace=true,
  breakindent=0pt,
  frame=single,
  framesep=4pt,
  xleftmargin=4pt,
  xrightmargin=4pt,
  aboveskip=8pt,
  belowskip=8pt,
  captionpos=t,
  escapechar=|,
  literate={ä}{{\"a}}1 {ö}{{\"o}}1 {ü}{{\"u}}1 {Ä}{{\"A}}1 {Ö}{{\"O}}1 {Ü}{{\"U}}1 {ß}{{\ss}}1,
}

\newsavebox{\promptsavebox}
\newenvironment{promptbox}[2]{%
  \par\medskip\noindent\begin{minipage}{\linewidth}%
  \captionof{lstlisting}{#1}\label{#2}%
  \par\noindent\begin{lrbox}{\promptsavebox}%
  \begin{minipage}{\dimexpr\linewidth-8pt-2\fboxrule\relax}%
  \ttfamily\small\raggedright\setlength{\parskip}{\baselineskip}\setlength{\parindent}{0pt}%
}{%
  \end{minipage}\end{lrbox}%
  {\setlength{\fboxsep}{4pt}\fbox{\usebox{\promptsavebox}}}%
  \end{minipage}\par\medskip
}
\newcommand{\promptslot}[1]{{\setlength{\fboxsep}{1pt}\colorbox{black!10}{\normalfont\itshape$\langle$#1$\rangle$}}}

\theoremstyle{thmstyleone}%

\theoremstyle{thmstyletwo}%

\theoremstyle{thmstylethree}%

\begin{document}

\title{Coh-Metrix for German: Development, Validation, and Cross-Linguistic Evaluation of a Multilevel Text Analysis Resource}

\author[1]{\fnm{Daniel} \sur{Baumartz}}\email{baumartz@em.uni-frankfurt.de}
\author[1]{\fnm{Maxim} \sur{Konca}}\email{konca@em.uni-frankfurt.de}
\author*[1]{\fnm{Alexander} \sur{Mehler}}\email{mehler@em.uni-frankfurt.de}
\author[1]{\fnm{Mevl\"{u}t} \sur{Bagci}}\email{bagci@em.uni-frankfurt.de}
\author[1]{\fnm{Felix} \sur{Voll}}%
\author[1]{\fnm{Quentin} \sur{Weinbrenner}}%

\affil[1]{%
    \orgdiv{Text Technology Lab},
    \orgname{Goethe University Frankfurt},
    \orgaddress{%
        \street{Robert-Mayer-Straße 10},
        \city{Frankfurt am Main},
        \postcode{60325},
        \country{Germany}}}

\abstract{Computational text analysis requires linguistic measurement instruments whose validity, interpretability, and cross-linguistic comparability can be systematically assessed. 
Coh-Metrix provides a theoretically grounded set of indices spanning multiple levels of textual organization, but its applicability across languages remains limited. 
In this paper, we present an open-source, extensible reimplementation of Coh-Metrix and its adaptation to German. 
We document differences in linguistic resources and operational definitions, assess fidelity to the original English implementation, evaluate predictive validity on multiple benchmarks, and investigate cross-linguistic comparability using parallel texts. 
While individual indices vary considerably in their fidelity and cross-linguistic correspondence, the resulting feature sets capture established differences in text difficulty and achieve predictive performance comparable to that of existing linguistic feature sets. 
To demonstrate the analytical utility of our implementation beyond readability assessment, we investigate linguistic differences between human-written, AI-generated, and hybrid human–AI texts across genres, generators, and languages. 
Our results reveal multidimensional, predominantly genre-dependent differences, rather than a uniform linguistic profile of AI-generated text. 
Finally, we apply the indices to parliamentary speeches delivered in the German Bundestag between 2017 and 2026. 
The proportion of speeches classified as AI-like by one of our detectors increases from at most 3.3\% through 2024 to 12\% in 2025 and 2026, with corresponding changes also observed within individual MPs. 
Moreover, the reported decline in linguistic complexity manifests itself primarily in shorter sentences rather than reduced lexical complexity. 
These findings demonstrate the analytical advantages of multidimensional linguistic measurement over aggregate readability and detection scores, while highlighting the limitations of transferring such measurements across languages, genres, and modes of text production.}

\keywords{Coh-Metrix, linguistic measurement, multilevel text analysis, cross-linguistic comparability, language resource validation, AI-generated text detection, hybrid human--AI texts, parliamentary discourse}

\maketitle

\section{Introduction}\label{sec:introduction}

The use of large language models (LLMs) and other forms of generative AI (GenAI) for writing tasks has risen in recent years, as studies across many domains show.
In scientific publishing, for example, 14\% of the PubMed abstracts of 2024 were processed with LLMs~\cite{Kobak:et:al:2025}, and 35\% of the arXiv abstracts in computer science show the style of LLM-generated text~\cite{Geng:Trotta:2024}.
A growing use has also been shown in the parliaments of the United Kingdom and Sweden, where, in the first months of 2026, over 15\% of the written statements and over 9\% of the motions contained at least one paragraph identified as AI-generated text (AIGT)~\cite{Suvanto:et:al:2026}.
In other domains, LLM-assisted text has been found in about 24\% of corporate and 14\% of UN press releases, 18\% of consumer complaints, and almost 10\% of the job postings of small firms~\cite{Liang:et:al:2025}.
Of 186,507 articles published by 1,528 US newspapers in mid-2025, 9.1\% were partly or fully AI-generated according to a commercial detector, and this use was rarely disclosed~\cite{Russell:et:al:2026}.
LLM-generated text has also been found on social media~\cite{Sun:et:al:2025,LaCava:et:al:2025} and across the web more generally~\cite{Dolezal:et:al:2026,Visokay:et:al:2026}.
This raises concerns, as LLMs can produce inaccurate or biased information and can be misused to spread misinformation or influence public opinion~\cite{Kobak:et:al:2025,Sun:et:al:2025}.
In educational research, for example, in studies of critical online reasoning (COR) \citep{Molerov:et:al:2020}, students' skills and strategies are assessed by examining their search and writing behavior~\cite{Hartig:et:al:2026}.
Here, the validity of performance assessments may depend on determining whether and to what extent students relied on generative AI in producing their responses.
Supporting such assessments requires linguistically interpretable evidence that raters can critically examine, including the dimensions along which a text resembles AI-generated writing, rather than merely an aggregate detection score.
Previous evaluations of AI-generated text detectors in academic contexts have revealed substantial limitations in their accuracy and reliability.
Specifically, aggregate detection scores alone provide students with little insight into the grounds on which a classification could be verified or contested~\cite{WeberWulff:et:al:2023}.
Consequently, in higher education, students are increasingly exposed to AI-generated texts, which may influence their writing even in the absence of direct AI assistance. Yet reliable methods for detecting AI involvement in text production and characterizing its direct and indirect linguistic manifestations remain limited.

In political communication, the undisclosed use of generative AI is particularly problematic, as it may undermine the transparency and perceived authenticity of texts intended to represent a person's views, while responsibility for their content remains with the person to whom they are attributed~\cite{Suvanto:et:al:2026}.
Beyond these concerns about textual provenance and accountability, the increasing use of generative AI may also reshape the linguistic characteristics of entire discourse domains.
For example, the cohesion and readability of academic abstracts shifted after the release of ChatGPT~\cite{Bao:et:al:2025}, and the frequency of unspaced em dashes in US congressional press releases approximately doubled in 2025~\cite{Czuma:2026}.

The quantitative analysis of such linguistic developments draws on a long tradition of research on readability and text complexity.
For example, a decline in the complexity of parliamentary speeches delivered in the German Bundestag between 1991 and 2021 has been reported on the basis of a readability formula~\cite{Kittel:2025}.
However, conventional readability measures offer limited insight into the linguistic dimensions underlying this decline and the extent to which subsequent changes exhibit characteristics associated with AI-generated language.
Originally developed for educational purposes, readability formulas have been criticized as measures of the complexity of political language~\cite{Benoit:et:al:2019}.
More generally, reducing multidimensional differences between texts to a single numerical measure is \enquote{often conceptually perilous}~\cite{Gallagher:et:al:2021}.
A similar limitation applies to AIGT detection: despite increasing research attention, most detectors focus on determining whether a text is AI-generated rather than characterizing the linguistic dimensions along which it differs from human-written text (HWT)~\cite{Mitchell:et:al:2023,Verma:et:al:2024,Glickenhaus:et:al:2026}.
Detection performance also tends to deteriorate for \enquote{fusion} texts, which combine human-written and AI-generated segments~\cite{Zhang:et:al:2024,Su:et:al:2025,Schaaf:et:al:2026}.
Studies of the linguistic properties of AIGT have identified systematic differences between AIGT and HWT in grammatical and rhetorical style~\cite{Reinhart:et:al:2025,MunozOrtiz:et:al:2024,Herbold:et:al:2023}.
However, this line of research has predominantly focused on English, with comparatively little work addressing German~\cite{Irrgang:et:al:2024}.

A multilevel view of text, encompassing a broad range of dimensions of textuality that can inform the linguistic characterization of AIGT and the post-hoc interpretation of detection results, is provided by Coh-Metrix~\cite{Graesser:et:al:2004,McNamara:et:al:2014}.
Its linguistic indices have been used across diverse research fields and for a variety of analytical tasks, including readability assessment~\cite{Crossley:et:all:2008,Crossley:et:al:2011} and the comparison of learner writing with ChatGPT-generated text~\cite{Zhou:et:al:2023}.
Coh-Metrix has been adapted to Portuguese~\cite{Scarton:Aluisio:2010,Leal:et:al:2023}, Spanish~\cite{Quispesaravia:et:al:2016,Luis:Cabezudo:2026}, and Italian~\cite{Tonelli:et:al:2012}, but, to the best of our knowledge, no corresponding implementation is available for German.
Building on the extensive research on linguistic complexity in German~\cite[cf.][]{Hancke:et:al:2012,Weiss:Meurers:2018,Weiss:2024}, we address this gap by developing a German adaptation of Coh-Metrix and use both this adaptation and our English reimplementation of Coh-Metrix to characterize AIGT and investigate linguistic change in parliamentary speeches delivered in the German Bundestag.

In this paper, we address the following research questions:
\begin{itemize}
    \item[RQ1] %
    To what extent does our reimplementation reproduce the indices of the original Coh-Metrix and capture known differences in text difficulty in English and German?
    \item[RQ2] %
    To what extent are the Coh-Metrix indices comparable across English and German?
    \item[RQ3] %
    Along which linguistic dimensions does AIGT differ from human written text (HWT), how robust are these differences across genres, generators, and languages, and to what extent can the corresponding indices be used to detect AIGT and fusion texts?
    \item[RQ4] %
    How has the language of parliamentary speeches delivered in the German Bundestag changed since 2017, and to what extent has it become more similar to AI-generated language since generative AI became widely available?
\end{itemize}

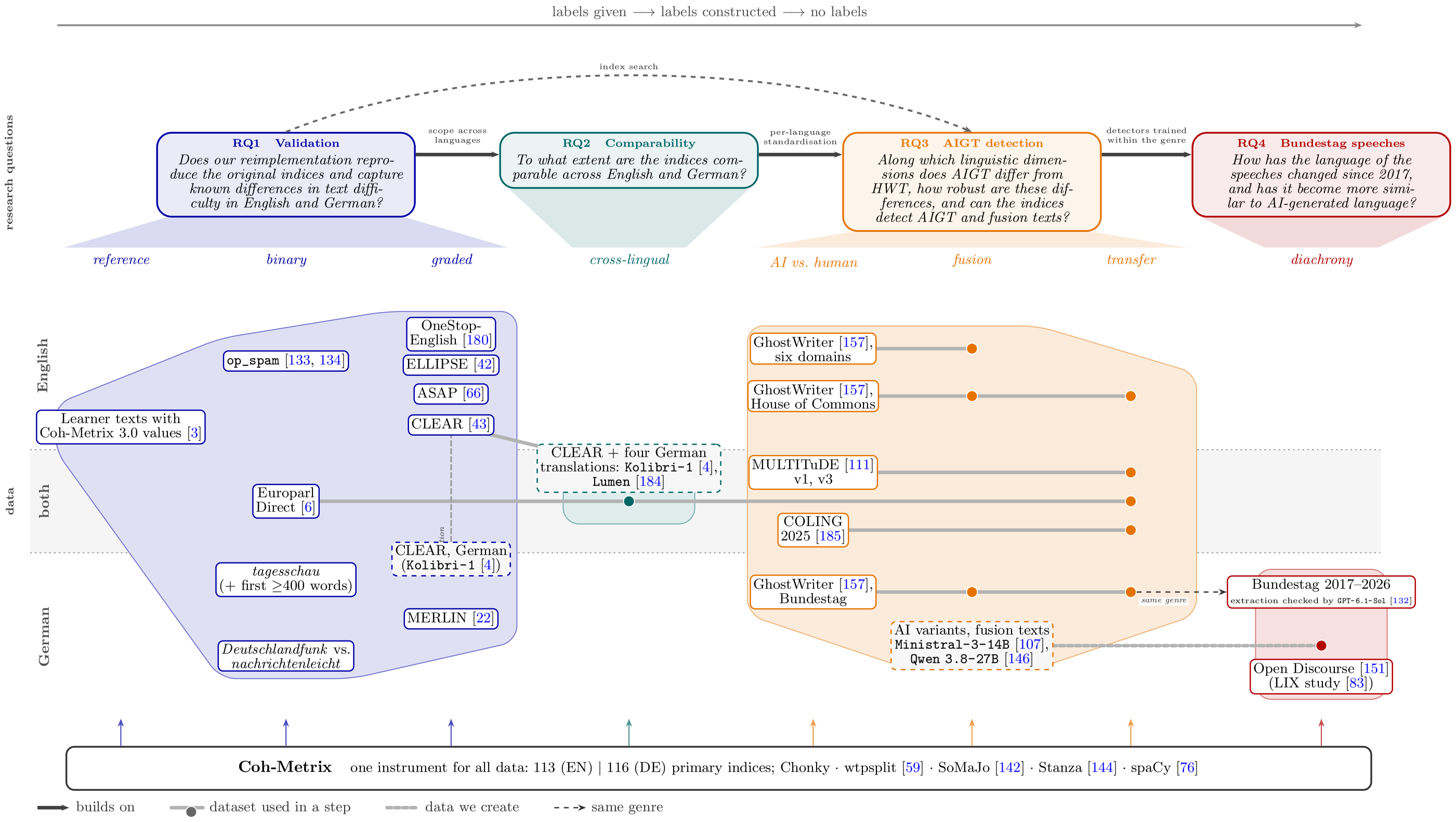
\begin{figure}[p]
\centering
\edef\overviewmaxheight{\the\dimexpr0.80\textwidth\relax}%
\rotatebox{90}{%
\begin{minipage}{\textheight}
\centering
\adjustbox{max width=\linewidth, max totalheight=\overviewmaxheight}{%
\begin{tikzpicture}[
    font=\scriptsize,
    >={Stealth[length=1.8mm]},
    pill/.style={draw=#1, fill=white, line width=0.8pt, rounded corners=3pt, align=center, inner sep=1.8pt},
    madepill/.style={pill=#1, dashed, fill=black!3},
    dot/.style={circle, fill=#1, draw=white, line width=0.6pt, inner sep=0pt, minimum size=2.4mm},
    track/.style={line width=2.2pt, draw=black!30, line cap=round},
    madetrack/.style={track, dash pattern=on 3pt off 2pt},
    dep/.style={->, thick, dashed, draw=black!80},
    deplabel/.style={font=\tiny\itshape, text=black!80, align=center, fill=white, fill opacity=0.85, text opacity=1, inner sep=1pt},
]
\colorlet{cRQone}{blue!65!black}
\colorlet{cRQtwo}{teal!80!black}
\colorlet{cRQthree}{orange!90!black}
\colorlet{cRQfour}{red!70!black}

\fill[black!4] (-2.0,1.136) rectangle (27.759999999999998,-1.136);
\draw[black!45, dash pattern=on 1pt off 2pt, line width=0.6pt] (-2.0,1.136) -- (27.759999999999998,1.136);
\draw[black!45, dash pattern=on 1pt off 2pt, line width=0.6pt] (-2.0,-1.136) -- (27.759999999999998,-1.136);
\node[font=\small\bfseries, text=black!70, rotate=90] at (-1.7,2.989) {English};
\node[font=\small\bfseries, text=black!70, rotate=90] at (-1.7,0.000) {both};
\node[font=\small\bfseries, text=black!70, rotate=90] at (-1.7,-2.989) {German};
\filldraw[fill=cRQone!12, draw=cRQone!55, line width=0.6pt, rounded corners=10pt] (-1.45,1.136) -- (2.19,-3.909) -- (5.09,-3.909) -- (8.73,-3.091) -- (8.73,4.182) -- (5.83,4.182) -- (2.19,3.591) -- (-1.45,2.136) -- cycle;
\filldraw[fill=cRQtwo!12, draw=cRQtwo!55, line width=0.6pt, rounded corners=10pt] (9.75,-0.5) -- (12.65,-0.5) -- (12.65,1.227) -- (9.75,1.227) -- cycle;
\filldraw[fill=cRQthree!14, draw=cRQthree!55, line width=0.6pt, rounded corners=10pt] (13.81,-2.5) -- (17.31,-3.682) -- (20.21,-3.682) -- (23.71,-2.5) -- (23.71,2.818) -- (20.21,3.864) -- (13.81,3.864) -- cycle;
\filldraw[fill=cRQfour!12, draw=cRQfour!55, line width=0.6pt, rounded corners=10pt] (25.01,-4.364) -- (27.91,-4.364) -- (27.91,-1.5) -- (25.01,-1.5) -- cycle;
\draw[track] (3.6399999999999997,0.000) -- (11.2,0.000) -- (22.259999999999998,0.000);
\draw[track] (7.279999999999999,1.682) -- (11.2,0.727);
\draw[track] (15.26,3.364) -- (18.759999999999998,3.364);
\draw[track] (15.26,2.318) -- (18.759999999999998,2.318) -- (22.259999999999998,2.318);
\draw[track] (15.26,0.636) -- (22.259999999999998,0.636);
\draw[track] (15.26,-0.636) -- (22.259999999999998,-0.636);
\draw[track] (15.26,-2.000) -- (18.759999999999998,-2.000) -- (22.259999999999998,-2.000);
\draw[madetrack] (18.759999999999998,-3.182) -- (26.459999999999997,-3.182);
\draw[madetrack, line width=1pt, draw=black!40] (7.279999999999999,1.682) -- (7.279999999999999,-1.273);
\node[deplabel, rotate=90, fill opacity=0] at ([xshift=-2.2mm]7.279999999999999,-1.053) {translation};
\node[pill=cRQone] (albo-ref) at (0.0,1.636) {Learner texts with\\Coh-Metrix~3.0 values \citep{Albo:et:al:2020}};
\node[pill=cRQone] (opspam-bin) at (3.6399999999999997,3.091) {\modelname{op_spam}~\cite{Ott:et:al:2011,Ott:et:al:2013}};
\node[pill=cRQone] (epl-bin) at (3.6399999999999997,0.000) {Europarl\\Direct~\cite{AmponsahKaakyire:et:al:2021}};
\node[dot=cRQtwo] (epl-cro) at (11.2,0.000) {};
\node[dot=cRQthree] (epl-tra) at (22.259999999999998,0.000) {};
\node[pill=cRQone] (tag-bin) at (3.6399999999999997,-1.727) {\textit{tagesschau}\\(+ first $\geq$400 words)};
\node[pill=cRQone] (dlf-bin) at (3.6399999999999997,-3.409) {\textit{Deutschlandfunk} vs.\\\textit{nachrichtenleicht}};
\node[pill=cRQone] (ose-gra) at (7.279999999999999,3.682) {OneStop-\\English~\cite{Vajjala:Lucic:2018}};
\node[pill=cRQone] (ell-gra) at (7.279999999999999,3.000) {ELLIPSE~\cite{Crossley:et:al:2023b}};
\node[pill=cRQone] (asap-gra) at (7.279999999999999,2.364) {ASAP~\cite{Hamner:et:al:2012}};
\node[pill=cRQone] (clear-gra) at (7.279999999999999,1.682) {CLEAR~\cite{Crossley:et:al:2023}};
\node[madepill=cRQtwo] (clear-cro) at (11.2,0.727) {CLEAR + four German\\translations: \modelname{Kolibri-1}~\cite{AlephAlpha:2026},\\\modelname{Lumen}~\cite{Wang:et:al:2026}};
\node[madepill=cRQone] (clde-gra) at (7.279999999999999,-1.273) {CLEAR, German\\(\modelname{Kolibri-1}~\cite{AlephAlpha:2026})};
\node[pill=cRQone] (merlin-gra) at (7.279999999999999,-2.591) {MERLIN~\cite{Boyd:et:al:2014}};
\node[pill=cRQthree] (gwd-ai) at (15.26,3.364) {GhostWriter~\cite{Schaaf:et:al:2026},\\six domains};
\node[dot=cRQthree] (gwd-fus) at (18.759999999999998,3.364) {};
\node[pill=cRQthree] (gwh-ai) at (15.26,2.318) {GhostWriter~\cite{Schaaf:et:al:2026},\\House of Commons};
\node[dot=cRQthree] (gwh-fus) at (18.759999999999998,2.318) {};
\node[dot=cRQthree] (gwh-tra) at (22.259999999999998,2.318) {};
\node[pill=cRQthree] (mtd-ai) at (15.26,0.636) {MULTITuDE~\cite{Macko:et:al:2023}\\v1, v3};
\node[dot=cRQthree] (mtd-tra) at (22.259999999999998,0.636) {};
\node[pill=cRQthree] (col-ai) at (15.26,-0.636) {COLING\\2025~\cite{Wang:et:al:2025}};
\node[dot=cRQthree] (col-tra) at (22.259999999999998,-0.636) {};
\node[pill=cRQthree] (gwb-ai) at (15.26,-2.000) {GhostWriter~\cite{Schaaf:et:al:2026},\\Bundestag};
\node[dot=cRQthree] (gwb-fus) at (18.759999999999998,-2.000) {};
\node[dot=cRQthree] (gwb-tra) at (22.259999999999998,-2.000) {};
\node[madepill=cRQthree] (btai-fus) at (18.759999999999998,-3.182) {AI variants, fusion texts\\\modelname{Ministral-3-14B}~\cite{Liu:et:al:2026},\\\modelname{Qwen}~\modelname{3.8-27B}~\cite{Qwen:2026}};
\node[dot=cRQfour] (btai-dia) at (26.459999999999997,-3.182) {};
\node[pill=cRQfour] (bt-dia) at (26.459999999999997,-2.000) {Bundestag 2017--2026\\{\tiny extraction checked by \modelname{GPT-6.1-Sol}~\cite{OpenAI:2026}}};
\node[pill=cRQfour] (od-dia) at (26.459999999999997,-3.864) {Open Discourse~\cite{Richter:et:al:2020}\\(LIX study~\cite{Kittel:2025})};
\draw[dep] (gwb-tra) -- node[deplabel, pos=0.3, below=3pt] {same genre} (bt-dia);
\node[font=\scriptsize\itshape, text=cRQone, anchor=south] at (0.0,5.041) {reference};
\node[font=\scriptsize\itshape, text=cRQone, anchor=south] at (3.6399999999999997,5.041) {binary};
\node[font=\scriptsize\itshape, text=cRQone, anchor=south] at (7.279999999999999,5.041) {graded};
\node[font=\scriptsize\itshape, text=cRQtwo, anchor=south] at (11.2,5.041) {cross-lingual};
\node[font=\scriptsize\itshape, text=cRQthree, anchor=south] at (15.26,5.041) {AI vs.\ human};
\node[font=\scriptsize\itshape, text=cRQthree, anchor=south] at (18.759999999999998,5.041) {fusion};
\node[font=\scriptsize\itshape, text=cRQthree, anchor=south] at (22.259999999999998,5.041) {transfer};
\node[font=\scriptsize\itshape, text=cRQfour, anchor=south] at (26.459999999999997,5.041) {diachrony};
\node[draw=cRQone, line width=1.1pt, fill=cRQone!8, rounded corners=9pt, text width=5.4cm, align=center, inner sep=4pt, anchor=north] (rq1) at (3.6399999999999997,8.141) {{\footnotesize\bfseries\color{cRQone} RQ1\quad Validation}\\[2pt] {\scriptsize\itshape Does our reimplementation reproduce the original indices and capture known differences in text difficulty in English and German?}};
\node[draw=cRQtwo, line width=1.1pt, fill=cRQtwo!8, rounded corners=9pt, text width=5.4cm, align=center, inner sep=4pt, anchor=north] (rq2) at (11.2,8.141) {{\footnotesize\bfseries\color{cRQtwo} RQ2\quad Comparability}\\[2pt] {\scriptsize\itshape To what extent are the indices comparable across English and German?}};
\node[draw=cRQthree, line width=1.1pt, fill=cRQthree!8, rounded corners=9pt, text width=5.4cm, align=center, inner sep=4pt, anchor=north] (rq3) at (18.759999999999998,8.141) {{\footnotesize\bfseries\color{cRQthree} RQ3\quad AIGT detection}\\[2pt] {\scriptsize\itshape Along which linguistic dimensions does AIGT differ from HWT, how robust are these differences, and can the indices detect AIGT and fusion texts?}};
\node[draw=cRQfour, line width=1.1pt, fill=cRQfour!8, rounded corners=9pt, text width=5.4cm, align=center, inner sep=4pt, anchor=north] (rq4) at (26.459999999999997,8.141) {{\footnotesize\bfseries\color{cRQfour} RQ4\quad Bundestag speeches}\\[2pt] {\scriptsize\itshape How has the language of the speeches changed since 2017, and has it become more similar to AI-generated language?}};
\begin{scope}[on background layer]
\fill[cRQone!18, opacity=0.8] ([xshift=6pt]rq1.south west) -- ([xshift=-6pt]rq1.south east) -- (8.53,5.591) -- (-1.25,5.591) -- cycle;
\fill[cRQtwo!18, opacity=0.8] ([xshift=6pt]rq2.south west) -- ([xshift=-6pt]rq2.south east) -- (12.45,5.591) -- (9.95,5.591) -- cycle;
\fill[cRQthree!18, opacity=0.8] ([xshift=6pt]rq3.south west) -- ([xshift=-6pt]rq3.south east) -- (23.509999999999998,5.591) -- (14.01,5.591) -- cycle;
\fill[cRQfour!18, opacity=0.8] ([xshift=6pt]rq4.south west) -- ([xshift=-6pt]rq4.south east) -- (27.709999999999997,5.591) -- (25.209999999999997,5.591) -- cycle;
\end{scope}
\draw[->, line width=2.2pt, draw=black!75] (rq1.east |- 0,7.641) -- node[above=2pt, font=\tiny, align=center, text=black!85] {scope across\\languages} (rq2.west |- 0,7.641);
\draw[->, line width=2.2pt, draw=black!75] (rq2.east |- 0,7.641) -- node[above=2pt, font=\tiny, align=center, text=black!85] {per-language\\standardisation} (rq3.west |- 0,7.641);
\draw[->, line width=2.2pt, draw=black!75] (rq3.east |- 0,7.641) -- node[above=2pt, font=\tiny, align=center, text=black!85] {detectors trained\\within the genre} (rq4.west |- 0,7.641);
\draw[->, line width=1.2pt, draw=black!60, dashed] (rq1.north) to[out=22, in=158, looseness=0.75] node[above, font=\tiny, text=black!85] {index search} (rq3.north);
\draw[->, line width=1.2pt, black!45] (-1.4,10.491) -- node[above, font=\scriptsize, text=black!70] {labels given $\longrightarrow$ labels constructed $\longrightarrow$ no labels} (27.36,10.491);
\node[font=\footnotesize\bfseries, text=black!75, rotate=90] at (-2.45,7.241) {research questions};
\node[font=\footnotesize\bfseries, text=black!75, rotate=90] at (-2.45,0) {data};
\node[draw=black!80, line width=1.1pt, fill=white, rounded corners=5pt, minimum width=28.76cm, minimum height=0.95cm, anchor=north, align=center] (cm) at (13.180,-5.391) {\normalsize\bfseries Coh-Metrix\quad{\normalfont\scriptsize one instrument for all data: 113 (EN) \textbar{} 116 (DE) primary indices; Chonky $\cdot$ wtpsplit~\cite{Frohmann:et:al:2024} $\cdot$ SoMaJo~\cite{Proisl:Uhrig:2016} $\cdot$ Stanza~\cite{Qi:et:al:2020} $\cdot$ spaCy~\cite{Honnibal:et:al:2020}}};
\draw[->, line width=0.7pt, cRQone!70] (0.0,-5.391) -- (0.0,-4.791);
\draw[->, line width=0.7pt, cRQone!70] (3.6399999999999997,-5.391) -- (3.6399999999999997,-4.791);
\draw[->, line width=0.7pt, cRQone!70] (7.279999999999999,-5.391) -- (7.279999999999999,-4.791);
\draw[->, line width=0.7pt, cRQtwo!70] (11.2,-5.391) -- (11.2,-4.791);
\draw[->, line width=0.7pt, cRQthree!70] (15.26,-5.391) -- (15.26,-4.791);
\draw[->, line width=0.7pt, cRQthree!70] (18.759999999999998,-5.391) -- (18.759999999999998,-4.791);
\draw[->, line width=0.7pt, cRQthree!70] (22.259999999999998,-5.391) -- (22.259999999999998,-4.791);
\draw[->, line width=0.7pt, cRQfour!70] (26.459999999999997,-5.391) -- (26.459999999999997,-4.791);
\node[anchor=north west, font=\scriptsize, align=left, text=black!80] at (-2.0,-6.491) {%
  \tikz[baseline=-0.6ex]\draw[->, line width=2.2pt, draw=black!75] (0,0) -- (0.7,0); builds on \qquad
  \tikz[baseline=-0.6ex]{\draw[track] (0,0) -- (0.7,0); \node[dot=black!60] at (0.35,0) {};} dataset used in a step \qquad
  \tikz[baseline=-0.6ex]\draw[madetrack] (0,0) -- (0.7,0); data we create \qquad
  \tikz[baseline=-0.6ex]\draw[dep] (0,0) -- (0.7,0); same genre};
\end{tikzpicture}%
}
\caption{%
    Overview of the study.
    Top: the research questions and what each of them passes on to the next.
    Bottom: the data, with the steps as columns, from labels given (reference, binary, graded) through the comparison of a text with its translation and constructed labels (AI versus human, fusion, transfer) to the diachronic analysis without labels, and the language as lanes.
    Each dataset is a track whose stations mark the steps it is used in; each coloured hull is a research question (a hyperedge over the datasets it uses), and tracks that leave a hull are shared by several research questions.
    All data are measured with the same Coh-Metrix indices (bottom); dashed: data we create.}
\label{fig:overview}
\end{minipage}%
}
\end{figure}

To answer these questions (see \autoref{fig:overview} for an overview of our study), we first validate our implementation against the original software and evaluate its ability to capture known differences in text difficulty in English and German (RQ1).
We demonstrate the utility of the indices for additional analytical tasks and assess their cross-linguistic comparability using parallel texts (RQ2).
We then use Coh-Metrix as a measurement tool to characterize the linguistic dimensions along which AIGT differs from HWT and identify the indices that are informative for detecting AIGT and fusion texts (RQ3).
Finally, we apply Coh-Metrix to parliamentary speeches delivered in the German Bundestag between 2017 and 2026 (RQ4):
we revisit previous findings on the decline in speech complexity, examine whether parliamentary speeches have become more AI-like, and investigate how the indices vary with government and opposition status, audience reactions, and periods of crisis.
Our results reveal a multilevel linguistic profile of AIGT that is partially shared across genres and languages and toward which parliamentary speeches in the German Bundestag have converged along some linguistic dimensions since 2025 (\autoref{tab:discussion:synthesis}).
Our work thus connects two lines of research: multilevel text analysis and AIGT detection.
This paper contributes both a multilevel text analysis tool and an empirical investigation of the linguistic differences between AIGT and HWT and their utility for AIGT detection.
Our contributions are as follows:
\begin{enumerate}
    \item An open-source, extensible implementation of Coh-Metrix for English and German.
    \item %
    An evaluation of the fidelity of the English indices to the original implementation, a validation of the English and German indices on corpora with known differences in text difficulty, and an assessment of their cross-linguistic comparability.
    \item %
    A multilevel linguistic characterization of AIGT and fusion texts in English and German, including an evaluation of the utility of the indices for their detection.
    \item %
    A diachronic analysis of parliamentary discourse in the German Bundestag that revisits the reported decline in speech complexity, identifies the linguistic dimensions underlying this decline, quantifies changes in AI-likeness, and demonstrates the utility of multilevel text analysis for political science.
\end{enumerate}

Our Coh-Metrix implementation is available on GitHub\footnote{\url{https://github.com/texttechnologylab/duui-uima/tree/main/duui-coh-metrix}} as an open-source component for the NLP framework \textit{Docker Unified UIMA Interface}\footnote{\url{https://github.com/texttechnologylab/DockerUnifiedUIMAInterface}} (DUUI)~\cite{Leonhardt:et:al:2023} under the AGPL license.
Distributed as a container image, it can be deployed on local infrastructure, facilitating the computational reproducibility of analyses based on it~\cite{Schoch:et:al:2024}.
In addition, we provide a Python package implementing the linguistic indices\footnote{\url{https://ta.texttechnologylab.org}} and a web service\footnote{\url{https://cohmetrix.core.texttechnologylab.org/}} for interactive exploration and the processing of small corpora.

This paper is organized as follows:
\autoref{sec:related_work} reviews related work;
\autoref{sec:methods} describes our implementation of Coh-Metrix and the methodology of our validation studies and empirical analyses, the results of which are presented in \autoref{sec:results}.
We discuss our adaptation, empirical findings, and limitations in \autoref{sec:discussion} and conclude in \autoref{sec:conclusion}.
\autoref{sec:appendix} provides details on the implementation of each Coh-Metrix index.

\section{Related work}\label{sec:related_work}

In this section, we situate our Coh-Metrix implementation and its applications within four lines of research.
We first review Coh-Metrix and its language-specific adaptations, then examine research on linguistic complexity in German and cross-linguistic comparisons of English and German, followed by research on AIGT detection and parliamentary discourse.

\subsection{Coh-Metrix and its adaptations}

Coh-Metrix computes linguistic indices at multiple levels of text analysis, encompassing lexical and syntactic properties, referential and semantic cohesion, and aspects of the situation model~\cite{Graesser:et:al:2004,McNamara:et:al:2014}.
For learners of English, three Coh-Metrix indices---word frequency, syntactic similarity, and content word overlap---predicted cloze scores for 31 academic passages more accurately than traditional readability formulas~\cite{Crossley:et:all:2008}.
A readability index combining these three measures also classified 300 intuitively simplified news texts into three difficulty levels more accurately than the Flesch readability formulas~\cite{Crossley:et:al:2011}.
However, cohesion indices do not always provide additional information beyond sentence length and word frequency.
In a study of French language-learning textbooks, only 6 of 65 cohesion features remained significantly correlated with text difficulty levels after controlling for sentence length and word frequency~\cite{Todirascu:et:al:2016}.
For English, openly available tools provide more fine-grained analyses of individual linguistic dimensions, including cohesion~\cite{Crossley:et:al:2016,Crossley:et:al:2019}, lexical sophistication~\cite{Kyle:Crossley:2015,Kyle:et:al:2018}, syntactic complexity~\cite{Lu:2010,Kyle:2016}, sentiment~\cite{Crossley:et:al:2017}, and conceptual complexity~\cite{Stajner:et:al:2020}.
Other tools integrate multiple readability formulas~\cite{Choi:Crossley:2021}.
The development of some of these tools was motivated by practical limitations of the original Coh-Metrix, whose freely accessible web interface allowed users to process only one text at a time~\cite{Kyle:Crossley:2015,Kyle:2016}.

The first adaptation of Coh-Metrix to another language, Coh-Metrix-Port for Brazilian Portuguese, implemented a subset of the indices provided by Coh-Metrix~2.0.
It did not employ a full syntactic parser, and the implementation of parser-based indices was left for future work~\cite{Scarton:Aluisio:2010}.
Its successor, NILC-Metrix, computes 200 metrics organized similarly to those of Coh-Metrix~3.0 to facilitate comparisons~\cite{Leal:et:al:2023}.
For Spanish, Coh-Metrix-Esp adapted 45 indices from eight of the eleven categories of Coh-Metrix~3.0, relying on shallow parsing~\cite{Quispesaravia:et:al:2016}.
Using these indices, the authors distinguished 50 children's fables from 50 stories for adults, achieving an F-measure of 0.9.
However, the index values were not compared with those obtained using the original Coh-Metrix implementation.
PUCP-Metrix extends the Spanish adaptation to 182 metrics, which are used for readability assessment and machine-generated text detection.
In the latter task, a gradient-boosting model using these metrics achieved performance comparable to that of a fine-tuned transformer~\cite{Luis:Cabezudo:2026}.
For Italian, \citet{Tonelli:et:al:2012} adapted the indices of the online version of Coh-Metrix and presented them as a multilevel linguistic profile rather than a single readability score, enabling users to identify the linguistic dimensions that contribute to text difficulty.
Multilingual tools provide comparable linguistic indices for multiple languages within a unified architecture, including MultiAzterTest for English, Spanish, and Basque~\cite{Bengoetxea:GonzalezDios:2021} and ReaderBench for English, French, Romanian, and Dutch~\cite{Dascalu:et:al:2017}.
Further tools compute related linguistic indices based on their own operationalizations, either for individual languages, such as 
Dutch~\cite{PanderMaat:et:al:2014}, 
Chinese~\cite{Sung:et:al:2016,Cui:et:al:2022}, 
Korean~\cite{Kim:et:al:2024}, 
Italian~\cite{DellOrletta:et:al:2011}, 
Swedish~\cite{Falkenjack:et:al:2013}, 
Spanish~\cite{Palma:et:al:2021}, and 
Russian~\cite{Corlatescu:et:al:2022}, 
or across multiple languages~\cite{Brunato:et:al:2020,CruzNeri:et:al:2022,Hansen:et:al:2023,Lee:Lee:2023,Linders:Louwerse:2024}.

Beyond readability assessment, such indices have been used in Portuguese-language research for tasks such as fake news detection and computer-assisted dementia assessment~\cite{Aluisio:et:al:2016}, as reviewed by \citet{Leal:et:al:2023}.
The platform most closely related to our implementation is the Common Text Analysis Platform (CTAP), which implements linguistic complexity measures as reusable UIMA components~\cite{Chen:Meurers:2016} and has been extended to support German and Italian~\cite{Okinina:et:al:2020}.
\citet{Okinina:et:al:2020} advocate a unified multilingual tool, arguing that language-specific tools differ in their feature sets and underlying technologies, potentially yielding different values even for nominally identical features.
CTAP and the other multilingual tools discussed above, however, implement their own sets of linguistic indices rather than aiming to reproduce the index values of Coh-Metrix.
A survey of readability research also identifies the scarcity of readily accessible feature extraction tools and their insufficient 
validation as major limitations of the field~\cite{Vajjala:2022}.
Thus, adaptations or successors of Coh-Metrix are available for Portuguese, Spanish, and Italian, and linguistic complexity indices for German are provided by CTAP and other multilingual tools.
However, to the best of our knowledge, no implementation specifically designed to reproduce and adapt the Coh-Metrix indices for German is available.

\subsection{Complexity and readability of German}

A feature-based approach to readability classification for German, covering a broad range of linguistic dimensions, was presented 
by \citet{Hancke:et:al:2012}.
The authors distinguished articles from the magazine GEO from those published in its children's edition, GEOlino, achieving an accuracy of 89.7\%, and identified morphological features as the most predictive individual feature group.
\citet{Weiss:Meurers:2018} extended this approach to approximately 400 linguistic measures, including 48 measures of cohesion, and achieved near-perfect classification of subtitles from the \textit{tagesschau} news program and the children's news program \textit{logo!}.
Similar feature sets have been used to analyze the writing of German schoolchildren in grades 1 through 8~\cite{Weiss:Meurers:2019} and the linguistic complexity of German geography textbooks, whose complexity increased only along some linguistic dimensions with 
grade level and school track~\cite{Berendes:et:al:2018}.
\citet{Weiss:et:al:2021} computed 312 linguistic features using the same methodology for English and German, including overlap 
indices originally introduced in Coh-Metrix:
classifiers trained on one language exhibited poor cross-linguistic transfer, and the authors normalized the features separately for each language to mitigate language-specific differences in feature values, such as sentence length.
For sentence-level readability assessment for learners of German, models based on a broad range of linguistic features outperformed 
German readability formulas, whereas the formulas sufficed to distinguish simplified sentences from their original versions~\cite{Weiss:Meurers:2022}.

Learner ratings of 1,000 German Wikipedia sentences~\cite{Naderi:et:al:2019} formed the basis of the GermEval 
2022 shared task.
Most participating systems combined transformer-based models with linguistic features, and the organizers identified explainability 
as a goal for future work~\cite{Mohtaj:et:al:2022}.
Resources for \textit{Leichte Sprache} (easy language) and \textit{Einfache Sprache} (plain language), two forms of linguistically simplified German, are surveyed by \citet{Madina:et:al:2023}.
Language models have also been adapted to generate simplified German, using, among other resources, articles from \textit{nachrichtenleicht}\footnote{\url{https://www.nachrichtenleicht.de/}}~\cite{Anschuetz:et:al:2023}.

The grammars of English and German differ systematically~\cite{Gast:Koenig:2018}.
Corpus studies of cohesion indicate that German makes greater use of grammatical cohesion than English, although these cross-linguistic differences vary across registers and may be smaller than differences between registers or between written and spoken 
language~\cite{Kunz:et:al:2021}.
Comparable registers do not necessarily exhibit the same linguistic characteristics in English and German, making direct cross-linguistic comparisons of feature frequencies potentially misleading.
To account for language-specific differences, \citet{Neumann:2014} compares each register with a reference corpus of the respective 
language.
In an early cross-linguistic comparison of Coh-Metrix implementations, only 31 metrics of the English and Portuguese versions were directly comparable, and Flesch readability scores indicated either greater or lower text difficulty depending on the direction of 
translation~\cite{Pasqualini:et:al:2011}.
Likewise, language-specific readability formulas assigned the same binary difficulty level to all four language versions of a Europarl sentence in at most 26\% of cases, compared with 85\% for a unified multilingual model based on shallow, morphological, syntactic, and semantic features~\cite{Azpiazu:et:al:2020}.
Research on linguistic complexity in German is extensive but has primarily focused on readability assessment and proficiency classification using independently developed feature sets.
To the best of our knowledge, the cross-linguistic comparability of individual Coh-Metrix indices in English and German has not yet been systematically investigated.

\subsection{AI-generated text}

Statistics-based approaches to AIGT detection exploit probability distributions provided by language models~\cite{Wu:Yang:et:al:2025}.
They include zero-shot methods such as DetectGPT, which estimates probability curvature~\cite{Mitchell:et:al:2023}, and supervised methods such as Ghostbuster, which derives classification features from the token probabilities of surrogate language models~\cite{Verma:et:al:2024}.
Other approaches employ deep neural classifiers, such as the commercial detector Pangram~\cite{Glickenhaus:et:al:2026}.
Although AIGT detectors can achieve high accuracy in-domain, their performance tends to deteriorate on unseen domains and generators~\cite{Li:et:al:2024} and on short texts~\cite{Verma:et:al:2024}.
Cross-linguistic transfer poses a further challenge: supervised detectors trained on English performed poorly on German texts~\cite{Mitchell:et:al:2023}.
Moreover, the outputs of such detectors often provide little insight into the linguistic basis of their predictions.
Ghostbuster derives its features from combinations of token probabilities rather than from explicit linguistic 
properties~\cite{Verma:et:al:2024}, the Pangram report acknowledges the limited interpretability of its predictions~\cite{Glickenhaus:et:al:2026}, and detection tools used in educational contexts provide little evidence that users can critically examine~\cite{WeberWulff:et:al:2023}.

Hybrid human--AI texts pose additional challenges for AIGT detection, particularly in the case of fusion texts, which combine human-written and AI-generated segments and constitute the focus of our analysis of hybrid texts:
Zero-shot detectors performed close to chance on hybrid texts produced either by LLM-based revision of human-written texts or by human revision of AI-generated texts~\cite{Zhang:et:al:2024}.
Word-level attribution in co-authored texts generalized poorly across revision rocedures~\cite{Su:et:al:2025}, while fusion texts in which human-written and AI-generated sentences alternate require detection at the sentence level to distinguish their constituent segments~\cite{Jiang:et:al:2025}.
In the PAN~2025 shared task on distinguishing six types of human--AI collaboration, the best-performing system achieved a macro-averaged recall of 64.46\%~\cite{Bevendorff:et:al:2025}.
IdeaLens further distinguishes the provenance of a text's ideas from that of its linguistic realization, showing that conventional AIGT detectors struggle to identify AI involvement in human-written texts based on AI-generated outlines~\cite{Rajendhran:et:al:2026}.

Other studies focus on the linguistic differences between AIGT and HWT rather than on detection performance.
Human-written news texts exhibit greater variation in sentence length and higher lexical diversity than LLM-generated continuations~\cite{MunozOrtiz:et:al:2024}, while ChatGPT-generated essays contain more nominalizations and exhibit greater syntactic complexity than student essays~\cite{Herbold:et:al:2023}.
More generally, LLM-generated texts differ from human-written texts in grammatical and rhetorical style~\cite{Reinhart:et:al:2025}.
Coh-Metrix itself has been applied to AIGT in small-scale studies of English texts.
For example, a comparison of 40 learner narratives and 40 ChatGPT-generated narratives revealed lower deep cohesion scores for the latter~\cite{Zhou:et:al:2023}.
Classifiers based on such indices can achieve competitive detection performance while retaining linguistically interpretable features, as demonstrated for machine-generated text in Spanish~\cite{Luis:Cabezudo:2026}.
For German, \citet{Irrgang:et:al:2024} complemented AIGT detection with an analysis of 75 linguistic features, identifying lemma repetition and sentence similarity as among the most distinctive features.
However, the detector exhibited poor generalization to unseen generators and genres.
Interpretable, multilevel analyses of AIGT have thus predominantly focused on English and individual genres.
To the best of our knowledge, no study has systematically applied an established set of linguistic indices across multiple languages, genres, and generators while also examining fusion texts.

\subsection{Parliamentary language}

The complexity of political speech is often assessed using conventional readability formulas, which aggregate surface-level properties, such as word and sentence length, into a single score~\cite{Benoit:et:al:2019,Kittel:2025}.
\citet{Benoit:et:al:2019} argue that conventional readability formulas are poorly suited to assessing the complexity of political texts.
Nevertheless, conventional readability formulas have also been used to assess the complexity of parliamentary speeches in the German Bundestag~\cite{Lin:Osnabruegge:2018}.
Large-scale comparative studies have applied the Flesch--Kincaid Grade Level, originally developed for English, to parliamentary speeches from several countries, including Germany, to investigate the relationship between linguistic complexity and ideology~\cite{Schoonvelde:et:al:2019} as well as ambient temperature~\cite{ConteKeivabu:Widmann:2024}.
\citet{Kittel:2025} applied the Swedish LIX readability formula and reported a decline in speech complexity between 1991 and 2021, with the AfD exhibiting the highest measured linguistic complexity among parties during the 19th legislative period.
However, such an aggregate score alone reveals neither the relative contributions of its constituent measures to the observed differences nor changes along linguistic dimensions not covered by the formula.
\citet{Kittel:2025} notes that the LIX formula captures neither lexical rarity nor the complexity of the concepts discussed.
The authors of the temperature study call for more sophisticated linguistic measures~\cite{ConteKeivabu:Widmann:2024}.
Regarding the study of ideology, PLOS ONE issued an expression of concern, citing the failure of the Flesch--Kincaid method to meet community standards for linguistic analysis~\cite{PLOSONE:2022}.

Research on AI-generated political discourse is comparatively recent.
GPT-generated State of the Union addresses contain longer words and sentences and use the first-person plural pronoun \enquote{we} more frequently than actual presidential addresses~\cite{Savoy:2025}.
An interpretable linear classifier distinguished speeches generated by small LLMs from speeches delivered in the UK Parliament, achieving F1 scores ranging from 0.962 to 0.973~\cite{Suvanto:Wahde:2026}.
In the parliaments of the United Kingdom and Sweden, paragraphs classified as AI-generated were identified in written statements and motions~\cite{Suvanto:et:al:2026}.
In US newspapers, opinion pieces, many of them authored by politicians, executives, and scientists, were 6.4 times more likely to contain text classified as AI-generated than news articles published by the same outlets~\cite{Russell:et:al:2026}.
For the German Bundestag, studies going beyond conventional readability formulas have so far focused on individual linguistic dimensions:
a dictionary-based measure of cognitive complexity was applied to immigration policy debates in the 18th 
Bundestag~\cite{Kesting:et:al:2018}, and dependency-based measures of syntactic complexity were applied to sentences from German parliamentary records spanning the period from 1867 to 2022~\cite{Chen:et:al:2026}.
To the best of our knowledge, whether parliamentary speeches in the German Bundestag have become more AI-like has so far been investigated only in journalistic analyses using the commercial AIGT detector Pangram:
Of 853 speeches delivered in 2026, 76 were classified as fully AI-generated~\cite{Werner:2026}, and the estimated proportion of AI-generated text increased from 2025 to 2026~\cite{TwentyEight:2026}.
Such detection scores allow the proportion of flagged speeches to be estimated but reveal neither how these speeches differ linguistically from the remaining speeches nor along which linguistic dimensions parliamentary discourse has changed.

\subsection{Interim conclusion}

Taken together, these lines of research reveal a common methodological gap: 
the lack of an established set of interpretable indices covering multiple linguistic dimensions that is available for German and allows for systematic comparison with English.
Coh-Metrix provides such a set for English, has been used for a wide range of analytical tasks since its 
introduction~\cite{Graesser:et:al:2004,McNamara:et:al:2014}, and has been adapted to Portuguese, Spanish, and Italian, but, to the best of our knowledge, not to German.
Linguistic complexity indices for German are available in CTAP~\cite{Okinina:et:al:2020} and other multilingual tools~\cite{CruzNeri:et:al:2022,Linders:Louwerse:2024}.
However, these tools employ their own operationalizations and are not specifically designed to reproduce the Coh-Metrix indices, limiting the direct comparability of their results with those of previous Coh-Metrix research on English.
A unified implementation of Coh-Metrix for English and German, validated against the original English implementation, enables us to investigate the cross-linguistic comparability of individual indices, characterize the linguistic dimensions along which AIGT differs from HWT across languages, genres, and generators, and examine linguistic changes in German parliamentary discourse beyond aggregate readability and AIGT detection scores.
The present paper addresses these gaps.

\section{Methods}\label{sec:methods}

In \autoref{sec:methods:adaption}, we describe how we reimplemented the Coh-Metrix indices, adapted them to German, and integrated the resulting implementation into DUUI \cite{Leonhardt:et:al:2023} as a reusable component.
We also explain where and how our implementation differs from the original.
In \autoref{sec:methods:validation}, we describe how we validated our implementation using multiple corpora, and in \autoref{sec:methods:comparability}, how we assessed the cross-linguistic comparability of the English and German indices.
In \autoref{sec:methods:aigt}, we describe how we used the indices to characterize and detect AIGT across genres and languages. 
Finally, in \autoref{sec:methods:bundestag}, how we apply them to the diachronic analysis of parliamentary speeches delivered in the German Bundestag.

\subsection{Coh-Metrix implementation}\label{sec:methods:adaption}

In this section, we provide an overview of the software architecture, linguistic preprocessing, and resources underlying our Coh-Metrix implementation.
We specify which indices differ from those of the original Coh-Metrix implementation, describe the modifications made, and explain how the indices were adapted to German.

\paragraph{Architecture}\label{sec:methods:adaption:architecture}

Our Coh-Metrix implementation is integrated into DUUI as a reusable NLP component.
DUUI is a framework for distributed NLP that adopts a pipeline-based architecture in which individual tools operate as independent, modular components accessed through different types of drivers.
These drivers support different deployment scenarios, including REST-based access to externally hosted components (\enquote{RemoteDriver}) and the deployment and execution of containerized components using Docker (\enquote{DockerDriver}) \cite{Leonhardt:et:al:2023} or Podman (\enquote{PodmanDriver}) \cite{Abrami:et:al:2025}.
Internally, documents and their annotations are represented using the UIMA Common Analysis System 
(CAS)~\cite{Ferrucci:Lally:2004}.
Annotations are encoded as typed feature structures within a common type system, facilitating interoperability and the replacement of compatible pipeline components.
The component takes a tokenized, sentence-segmented, and syntactically parsed document as input, computes the Coh-Metrix indices, and stores each index value as an annotation in the CAS.
Each annotation contains the index label, the computed value (or the reason why no value could be computed), and the version of the component.
This architecture allows us to reuse existing DUUI components for preprocessing and provide an extensible, open-source Coh-Metrix implementation that supports scalable, distributed NLP processing on computing clusters.
The component can be extended to support additional languages and linguistic resources while reusing existing DUUI components for tasks such as preprocessing.
The core functionality of our implementation, comprising the computation of the linguistic indices, is also available as a standalone Python package, independent of DUUI.

Our Coh-Metrix implementation is available on GitHub as open-source software under the AGPL license.
We provide a web interface\footnote{\url{https://cohmetrix.core.texttechnologylab.org}} for using our Coh-Metrix implementation, along with additional documentation on its setup and integration into NLP pipelines.

\paragraph{Preprocessing}\label{sec:methods:adaption:preprocessing}

The computation of Coh-Metrix indices requires prior segmentation of the input document into paragraphs, sentences, and tokens.
In addition, part-of-speech tags, morphological features, and lemmas are required for each token, along with dependency structures and word vectors.
We provide a default preprocessing pipeline for our analyses, with all constituent tools available as DUUI components.
The preprocessing pipeline comprises the following five tools, all available as DUUI components:
\begin{enumerate}
    \item 
\textbf{Paragraphs} are identified using Chonky\footnote{\url{https://github.com/mirth/chonky}} (model \modelname{chonky_mmbert_small_multilingual_1}), unless paragraph boundaries are already annotated in the 
source corpus, in which case we reuse the existing annotations.
\item \textbf{Sentences} are identified within each paragraph using wtpsplit (SaT, model \modelname{sat-12l-sm})~\cite{Frohmann:et:al:2024}.
\item \textbf{Tokens} are identified within each sentence using SoMaJo~\cite{Proisl:Uhrig:2016} with the language-specific tokenizers \modelname{en_PTB} for English and \modelname{de_CMC} for German.
\item %
We use Stanza~\cite{Qi:et:al:2020} (package \modelname{default_accurate}) for lemmatization, part-of-speech 
tagging, morphological analysis, and dependency parsing according to the Universal Dependencies (UD) framework.
Stanza also expands German contractions such as \textit{zum} into their constituent syntactic words, \textit{zu} and \textit{dem}.
We expand German contractions using a lookup table derived from the We expand German contractions using a lookup table derived from the German UD treebanks GSD~\cite{McDonald:et:al:2013} and HDT~\cite{BorgesVoelker:et:al:2019}, supplemented with four additional forms: \textit{hinterm}, \textit{hinters}, \textit{überm}, and \textit{vors}.
\item %
The final preprocessing tool is spaCy~\cite{Honnibal:et:al:2020}, which provides word vectors from its \textit{large} models. 
These vectors are assigned to the Stanza-generated words, spaCy's own segmentation and parser are not used.
These vectors are assigned to the syntactic words identified by Stanza, without using spaCy's own tokenizer or syntactic parser.
\end{enumerate}

Since each of these segmentation or annotation steps operates within the spans established by the preceding steps, every token belongs to exactly one sentence and every sentence to exactly one paragraph, with no overlapping spans at any given segmentation level.
For the corpora used in our evaluation, paragraph boundaries are provided by the original sources for \textit{Deutschlandfunk}\footnote{See \autoref{sec:validation:simple_german} for the \textit{Deutschlandfunk} corpus.}, CLEAR~\cite{Crossley:et:al:2023}\footnote{\url{https://github.com/scrosseye/CLEAR-Corpus}}, Europarl~\cite{AmponsahKaakyire:et:al:2021,AmponsahKaakyire:et:al:2021b}\footnote{\url{https://zenodo.org/records/5596238}}, and the Bundestag parliamentary records\footnote{\url{https://www.bundestag.de/services/opendata}}, and are detected automatically for \textit{tagesschau}\footnote{See \autoref{sec:validation:simple_german} for the \textit{tagesschau} corpus.} and GhostWriter~\cite{Schaaf:et:al:2026}\footnote{\url{https://huggingface.co/datasets/TheItCrOw/GhostWriter}}.

\paragraph{Indices}\label{sec:methods:adaption:indices}

We implement all 106 indices of Coh-Metrix~3.0, retaining their organization into eleven categories~\cite{McNamara:et:al:2014} (see \autoref{sec:appendix}).
In addition, we implement eleven readability formulas that are not included in Coh-Metrix but are widely used in readability research.
These include the Gunning Fog Index \cite{Gunning:1952}, SMOG \cite{McLaughlin:1969}, the Automated Readability Index (ARI) \cite{Smith:Senter:1967}, the Coleman--Liau Index \cite{Coleman:Liau:1975}, Linsear Write \cite{OHayre:1966,Klare:1974}, the Dale--Chall \cite{Dale:Chall:1948,Chall:Dale:1995} and Spache readability formulas \cite{Spache:1953}, and, for German, the four Vienna readability formulas (\textit{Wiener Sachtextformeln}) \cite{Bamberger:Vanecek:1984}.
We implement these formulas directly, using the corresponding Coh-Metrix index values as input, and alternatively compute them using the textstat library\footnote{\url{https://github.com/textstat/textstat}}, 
which performs its own preprocessing.
For the latter, we extend the Easy-Word list to support German.
In this way, we provide alternative implementations and fallback options for selected indices, including different implementations of readability formulas and two sets of corpus-based models for the text easability indices.
Indices targeting linguistic phenomena that have no direct counterpart in a given language are neither computed nor replaced with language-specific approximations, as in the case of gerund density for German.
Including all alternative implementations, fallbacks, and extensions, our implementation provides up to 145 indices for a German document and up to 138 for an English document.
However, in most of our experiments, we use only the primary set of indices, comprising 116 indices for German and 113 for English.

\paragraph{Resources}\label{sec:methods:adaption:resources}

The computation of 55 indices in the original Coh-Metrix implementation requires external linguistic resources in addition to linguistic preprocessing.
These resources include corpora and lexicons that are either specific to English or not publicly available.
In our implementation, we replace non-public resources where necessary and integrate German-language alternatives for language-specific resources.
In \autoref{sec:appendix:implementation}, we specify the resources used for each index and provide details on its implementation.
We replace the CELEX word frequencies used in the original Coh-Metrix implementation with SUBTLEX frequencies for English and German~\cite{Brysbaert:New:2009,Brysbaert:et:al:2011}.
For English, we use WordNet~3.0~\cite{Miller:1995} as provided by NLTK~\cite{Bird:et:al:2009}, and for German, we integrate GermaNet~18.0~\cite{Hamp:Feldweg:1997,Henrich:Hinrichs:2010}.
We replace the psycholinguistic word ratings originally obtained from the MRC database~\cite{Coltheart:1981,Wilson:1988} with alternative resources.
For age of acquisition, we use the ratings of \citet{Kuperman:et:al:2012} for English and those of 
\citet{Birchenough:et:al:2017} for German.
For English concreteness ratings, we use the resource of \citet{Brysbaert:et:al:2014}, and for German concreteness and imageability ratings, that of \citet{Koeper:SchulteimWalde:2016}.
For German, we approximate familiarity and meaningfulness ratings because no suitable German-language resources are available to us.
To this end, we translate the English words in the MRC database into German using the DeepL API\footnote{\url{https://developers.deepl.com/}}, map the translations to German lemmas, and average the ratings of all English words mapped to the same German lemma.
We use the discourse connective lexicons DiMLex for German~\cite{Stede:Umbach:1998,Scheffler:Stede:2016} and 
DiMLex-Eng for English~\cite{Das:et:al:2018}.
English adverbs that can function as discourse connectives are weighted according to the relative frequency of their connective use in the GUM corpus~\cite{Zeldes:2017}.
For the indices originally based on latent semantic analysis (LSA) \cite{Landauer:Dumais:1997}, we replace the vector representations derived from the non-public TASA corpus with static word vectors provided by spaCy~\cite{Honnibal:et:al:2020}, while retaining the original index labels.
For three parts of our evaluation, that is, the comparison with the original Coh-Metrix implementation, the comparison of simplified and standard German (\autoref{sec:results:validation}), and the cross-linguistic comparison of English and German (\autoref{sec:results:comparability}), we instead use multilingual static embeddings trained using Matryoshka Representation Learning (MRL)~\cite{Kusupati:et:al:2022,Aarsen:2025}\footnote{\url{https://huggingface.co/sentence-transformers/static-similarity-mrl-multilingual-v1}} and text easability components refitted using indices computed from these embeddings.
All remaining experiments use our Coh-Metrix implementation with spaCy word vectors.
The indices in the text easability category are based on principal components originally fitted using the TASA corpus.
We refit these components separately for each language using the respective reference corpora (REFa for English and REFv1 for German), each covering nine registers.
Each corpus comprises 9,000 passages (1,000 per register) of 250--350 words, covering nine registers: news reports, personal narratives, encyclopedia articles, informational descriptions, research and expert texts, how-to texts, opinion pieces and reviews, persuasive and commercial texts, and fiction.
For English, the passages are drawn from FineWeb~\cite{Penedo:et:al:2024}, Wikipedia, Wikinews, the economics journal Intereconomics, and fiction published between 1900 and 1918 from the PG-19 corpus (Project Gutenberg)~\cite{Rae:et:al:2019}.
For German, they are drawn from FineWeb-2~\cite{Penedo:et:al:2025}, Wikipedia, Wikinews, the economics journal Wirtschaftsdienst, and a corpus of German fiction published between 1900 and 1930~\cite{Rohrbacher:2025}.
As an alternative operationalization of the text easability indices, we fit the principal components using the CLEAR corpus~\cite{Crossley:et:al:2023} for English and a German translation of this corpus generated using the Kolibri-1 LLM\footnote{\url{https://huggingface.co/Hob-forge/Kolibri-1-GGUF}}~\cite{AlephAlpha:2026} (prompt in \autoref{sec:appendix:translation_prompts}).
With the exception of GermaNet, all resources are freely available for download but cannot be redistributed under their respective licenses.
We provide a separate script for automatically downloading the freely available resources (see the Coh-Metrix GitHub repository\footnote{The resource downloader script is available at \url{https://github.com/texttechnologylab/duui-uima/blob/main/duui-coh-metrix/download_resources.py} and can be used to automatically download and prepare the external resources for use in our Coh-Metrix implementation.}).

\paragraph{German adaptation}\label{sec:methods:adaption:german}

In our implementation, indices defined in terms of English grammatical phenomena are adapted to their German counterparts where linguistically appropriate.
Syntactic left embeddedness (\texttt{SYNLE}) measures the mean number of words preceding the main verb of a sentence:
For English, we identify the main verb as the lexical verb of the main clause.
For German, we count the words preceding the finite verb of the main clause to avoid conflating left embeddedness with the verb-final order of subordinate clauses.
Temporal cohesion (\texttt{SMTEMP}) measures the consistency of tense and aspect across adjacent sentences.
For German, we derive tense and aspect from morphological features following the tense annotation scheme proposed by \citet{Ramm:et:al:2017}.
Syllable counts for the readability indices and the basic syllable count indices \texttt{DESWLsy} and \texttt{DESWLsyd} are derived from orthographic vowel nuclei for German and obtained from the CMU Pronouncing Dictionary\footnote{\url{http://www.speech.cs.cmu.edu/cgi-bin/cmudict}} for English.
German words not found in GermaNet are first looked up using their pre-reform spelling and, if unsuccessful, using their compound head, where applicable.
Indices for which no linguistically equivalent German counterpart exists, such as gerund density, are not computed for German.
For the Flesch Reading Ease score (\texttt{RDFRE}), we use the German adaptation of the original formula proposed by \citet{Amstad:1978}.

\paragraph{Differences from the original}\label{sec:methods:adaption:differences}

Our implementation follows the definitions of the Coh-Metrix indices provided by \citet{Graesser:et:al:2004} and \citet{McNamara:et:al:2014}.
In addition to documenting the resources described above, we provide a detailed account of deviations from the original Coh-Metrix implementation, including those necessitated by ambiguities in the published specifications.
In total, 62 indices retain their original definitions, 4 involve minor modifications, and the remaining 40 involve more extensive modifications.
This includes, for example, the word frequency indices, which we compute as the mean of log-transformed word 
frequencies, whereas the original publication specifies the arithmetic mean of untransformed frequencies.
A complete account of the index definitions and their deviations from the original implementation is provided 
in \autoref{sec:appendix:implementation}.
Each index is reported using its Coh-Metrix~3.0 label (e.g., \texttt{WRDFRQc}), which is identical across languages.
We additionally provide a secondary, internal label that identifies the specific resources or operational definitions on which each index depends, such as \modelname{WRDFRQc_SUBTLEX} or \modelname{WRDPOLc_GN}.
These internal labels are unique and may differ across languages, making explicit which index values are based 
on the same operationalization and can thus be directly compared.
Indices sharing an internal label are computed using the same operationalization, whereas indices sharing a Coh-Metrix label measure the same underlying construct but may differ in their resources or operational definitions.
For 17 English and 22 German indices, we provide fallback values when the required resources are unavailable, using, for example, word frequencies derived from a Wikipedia-based corpus instead of SUBTLEX or LLM-generated word lists instead of GermaNet.
A value of $0$ is returned only if the index can be computed and its value is zero.
If an index cannot be computed, for example, because a text contains fewer than two paragraphs for calculating paragraph overlap, its value is marked as undefined and accompanied by the reason for non-computability.

The methodological adaptations described above raise questions of fidelity to the original implementation and cross-linguistic comparability, which we address in the following section.

\subsection{Validation}\label{sec:methods:validation}

To address RQ1, we validate our implementation by comparing its outputs with those of the original Coh-Metrix software and by testing whether the indices capture established differences in text difficulty in both languages.
For the latter, we rely on corpora in which text difficulty has been established independently of the indices under evaluation.
We use two sets of corpora:
(1) two corpora of simplified and standard German news texts compiled for this evaluation, in which the distinction in text difficulty is based on editorial decisions to use simplified language;
(2) published benchmark corpora in which difficulty levels are established through text rewriting or human ratings.
These benchmarks also allow us to compare our performance with the published results of other systems on the same tasks, providing additional evidence of the validity of our implementation.
Finally, we use additional benchmarks to assess the utility of the indices for tasks beyond text difficulty assessment.

Unless otherwise stated, we use linear models implemented with scikit-learn~\cite{Pedregosa:et:al:2011}, taking the index values as input features:
a linear SVM (\modelname{LinearSVC}) with a fixed regularization parameter of $C=0.5$ for classification and ridge regression for score prediction.
The ridge penalty $\alpha$ is chosen on the validation part from 25 values evenly spaced on a logarithmic scale between $10^{-2}$ and $10^{4}$ (lowest mean squared error), and the model with this $\alpha$ is fitted on the training part.
Missing values are imputed using the median of the corresponding index in the training set, and each index is standardized using its training-set mean and standard deviation.
We split the texts into training (80\%), validation (10\%), and test (10\%) sets.
To prevent data leakage, texts that belong together are always assigned to the same set: all variants of a source text, including AI-generated rewrites, or, depending on the corpus, all texts of the same day, session, speaker or writing task (see the descriptions of the corpora).
For each random seed, the groups of texts are shuffled and divided into ten equal parts; in each of the ten folds, one part serves as the test set, the next as the validation set and the remaining eight as the training set, so that every text is tested exactly once per seed. The training and validation sets are never merged: models are fitted on the training set only, and the validation set is used only to choose hyperparameters (where any are chosen) and as the fitness of the index search. Unless stated otherwise, we report the mean and standard deviation (SD) of the test scores across seeds.
For classification experiments, we report the macro-averaged F1 score and the area under the receiver operating characteristic curve (AUROC). 
The AUROC corresponds to the probability that a randomly selected text from the positive class receives a higher decision score than a randomly selected text from the negative class, with ties counted as half.
The use of linear models with standardized input features facilitates interpretation of the direction and relative magnitude of the contribution of each Coh-Metrix index to the model predictions.
In our evaluations, we use only the primary indices, excluding fallback and alternative variants.

\paragraph{Index search}\label{sec:methods:validation:search}
To find small sets of indices that suffice for a task, we use a genetic algorithm implemented with DEAP~\cite{Fortin:et:al:2012}.
A candidate set consists of at most $k$ indices, which serve as the input features of the linear SVM with $C=0.5$ described above.
The SVM is fitted on the training set, and the set is scored on the validation set:
for a single corpus by the macro-averaged F1 score;
for several corpora searched together by the smallest share of the possible gain that the set reaches on any of them, $(F_1 - F_1^{\text{floor}})/(F_1^{\text{all}} -F_1^{\text{floor}})$, where $F_1^{\text{floor}}$ is the macro-averaged F1 score of always predicting the larger class of the training set and $F_1^{\text{all}}$ that of all indices;
and for two languages searched together by the smaller of the two ratios $F_1/F_1^{\text{all}}$.
The population holds 50 sets, whose initial sizes are drawn uniformly between 1 and $k$.
Parents are chosen by tournament selection (tournament size 3) and recombined by two-point crossover with probability 0.7; with probability 0.2, a set is mutated by switching each index on or off with probability 0.05, and sets with more than $k$ indices are reduced to $k$ by removing indices at random.
The best set found so far is kept in every generation; the search runs for at most 30 generations and stops after 10 generations without improvement, and of two sets with the same score the one with fewer indices is preferred.
The best set is then fitted on the training set and evaluated once on the test set.
We repeat each search on 30 splits (three random seeds $\times$ ten folds) and report the mean test score, the share of the splits in which each index is chosen, and the sign of its coefficient in the linear SVM, i.e., whether a higher value of the index moves the decision towards the positive class, holding all other indices constant.
Unless stated otherwise, we use $k \in \{1,2,3,5,10\}$ and a search without a limit, and for searches over several corpora also $k=20$.

\paragraph{Comparison with the original}

We compare the outputs of our implementation of the English Coh-Metrix indices with those of the original software.
Given differences in preprocessing tools and linguistic resources, we do not expect most indices to yield numerically identical values, but we expect them to exhibit similar patterns of variation across texts.
We use the corpus published by \citet{Albo:et:al:2020}, which comprises 67 documents along with their corresponding Coh-Metrix~3.0 index values.
We first recompute the published indices using the original Coh-Metrix software and then compute them using our English implementation.
For each index, we report the Pearson correlation coefficient between the values obtained from the original implementation and those obtained from ours across all documents.

\begin{table}[!htbp]
    \caption{Descriptive statistics of the corpora used for translation detection and cross-linguistic comparison.
    \textit{Europarl Direct}: German and English texts from European Parliament debates with known source languages.
    Original denotes texts originally produced in the respective language, whereas Translated denotes their counterparts translated from the other language by the Parliament's translators.
    For translation detection, we use paragraphs from the test split; for cross-linguistic comparison, we reconstruct complete speeches from their constituent paragraphs across all splits.
    \textit{CLEAR}: English excerpts from the test half of the corpus and four variants of their German machine translations (prompts in \autoref{sec:appendix:translation_prompts}), used to estimate the translation ceiling.
    Mean (SD) and range refer to the document-level distributions of word and sentence counts.}
    \label{tab:corpus_translation}
    \centering
    \small
    \setlength{\tabcolsep}{3.5pt}
    \renewcommand{\arraystretch}{1.15}
    \begin{tabularx}{\textwidth}{@{}X r rrr rrr@{}}
        \toprule
         & & \multicolumn{3}{c}{Words}
           & \multicolumn{3}{c}{Sentences} \\
        \cmidrule(lr){3-5}
        \cmidrule(l){6-8}
         & Docs
         & Total & Mean (SD) & Range
         & Total & Mean (SD) & Range \\
        \midrule
        \multicolumn{8}{@{}l}{\textbf{Europarl Direct paragraphs (German)}} \\
        \quad Original
         & 3\,163
         & 277\,298 & 87.7 (42.3) & 3--330
         & 13\,567 & 4.3 (2.3) & 1--15 \\
        \quad Translated
         & 3\,163
         & 236\,326 & 74.7 (38.0) & 3--404
         & 10\,926 & 3.5 (1.9) & 1--17 \\
        \hline\addlinespace[0.2em]
        \multicolumn{8}{@{}l}{\textbf{Europarl Direct paragraphs (English)}} \\
        \quad Original
         & 3\,163
         & 243\,779 & 77.1 (38.9) & 3--419
         & 10\,685 & 3.4 (1.9) & 1--18 \\
        \quad Translated
         & 3\,163
         & 311\,662 & 98.5 (47.6) & 4--329
         & 13\,042 & 4.1 (2.3) & 1--16 \\
        \hline\addlinespace[0.2em]
        \multicolumn{8}{@{}l}{\textbf{Europarl Direct complete speeches (German)}} \\
        \quad Original
         & 4\,089
         & 1\,023\,621 & 250.3 (170.7) & 6--1\,411
         & 50\,624 & 12.4 (8.4) & 1--64 \\
        \quad Translated
         & 2\,714
         & 410\,444 & 151.2 (110.1) & 6--936
         & 19\,062 & 7.0 (5.2) & 1--46 \\
        \hline\addlinespace[0.2em]
        \multicolumn{8}{@{}l}{\textbf{Europarl Direct complete speeches (English)}} \\
        \quad Original
         & 2\,714
         & 423\,794 & 156.2 (113.0) & 6--913
         & 18\,474 & 6.8 (5.2) & 1--44 \\
        \quad Translated
         & 4\,089
         & 1\,153\,127 & 282.0 (191.1) & 8--1\,521
         & 48\,233 & 11.8 (8.1) & 1--75 \\
        \hline\addlinespace[0.2em]
        \multicolumn{8}{@{}l}{\textbf{CLEAR excerpts and German machine translations}} \\
        \quad English
         & 2\,361
         & 414\,987 & 175.8 (17.3) & 131--213
         & 22\,561 & 9.6 (4.3) & 2--36 \\
        \multicolumn{8}{@{}l}{\quad German, Kolibri-1, by prompt} \\
        \qquad Short
         & 2\,361
         & 394\,313 & 167.0 (19.2) & 105--220
         & 22\,441 & 9.5 (4.3) & 1--36 \\
        \qquad Translator
         & 2\,361
         & 396\,969 & 168.1 (18.9) & 111--217
         & 22\,428 & 9.5 (4.3) & 1--36 \\
        \multicolumn{8}{@{}l}{\quad German, Lumen, by prompt} \\
        \qquad Genre
         & 2\,361
         & 398\,467 & 168.8 (23.3) & 17--223
         & 22\,196 & 9.4 (4.4) & 2--36 \\
        \qquad Short
         & 2\,361
         & 397\,215 & 168.2 (23.3) & 17--219
         & 22\,186 & 9.4 (4.4) & 2--36 \\
        \bottomrule
    \end{tabularx}
\end{table}

\begin{table}[!htbp]
    \caption{Descriptive statistics of the benchmark corpora used for readability assessment and learner text evaluation.
    \textit{CLEAR}: all 4,722 reading passages for US schools in the corpus, with teachers' pairwise judgments of reading ease, and their German machine translations.
    \textit{OneStopEnglish}: news articles rewritten at three reading levels, with each article represented at all three levels.
    \textit{MERLIN}: German learner texts grouped by CEFR proficiency level according to the rough fair ratings.
    \textit{ELLIPSE}: English learner essays from the published training and test sets.
    \textit{ASAP}: student essays written in response to eight prompts; one essay for Prompt~4 lacks a score and is excluded from the experiments.
    Mean (SD) and range refer to the document-level distributions of word and sentence counts.}
    \label{tab:corpus_readability}
    \centering
    \small
    \setlength{\tabcolsep}{3.5pt}
    \renewcommand{\arraystretch}{1.15}
    \begin{tabularx}{\textwidth}{@{}X r rrr rrr@{}}
        \toprule
         & & \multicolumn{3}{c}{Words}
           & \multicolumn{3}{c}{Sentences} \\
        \cmidrule(lr){3-5}
        \cmidrule(l){6-8}
         & Docs
         & Total & Mean (SD) & Range
         & Total & Mean (SD) & Range \\
        \midrule
        \multicolumn{8}{@{}l}{\textbf{CLEAR (teachers' ease ratings)}} \\
        \quad English
         & 4\,722
         & 829\,704 & 175.7 (17.4) & 131--219
         & 45\,004 & 9.5 (4.4) & 2--40 \\
        \quad German (MT)
         & 4\,722
         & 787\,896 & 166.9 (19.2) & 101--223
         & 44\,837 & 9.5 (4.4) & 1--40 \\
        \hline\addlinespace[0.2em]
        \multicolumn{8}{@{}l}{\textbf{OneStopEnglish (three reading levels)}} \\
        \quad Elementary
         & 189
         & 102\,750 & 543.7 (105.1) & 271--898
         & 6\,197 & 32.8 (8.7) & 15--74 \\
        \quad Intermediate
         & 189
         & 130\,844 & 692.3 (118.6) & 329--1\,105
         & 6\,829 & 36.1 (9.4) & 15--73 \\
        \quad Advanced
         & 189
         & 158\,995 & 841.2 (166.3) & 361--1\,395
         & 7\,479 & 39.6 (11.6) & 14--84 \\
        \hline\addlinespace[0.2em]
        \multicolumn{8}{@{}l}{\textbf{MERLIN (German learner texts, CEFR levels)}} \\
        \quad A1
         & 57
         & 1\,942 & 34.1 (11.8) & 8--67
         & 464 & 8.1 (2.8) & 3--19 \\
        \quad A2
         & 306
         & 18\,658 & 61.0 (23.2) & 24--142
         & 3\,270 & 10.7 (3.5) & 4--22 \\
        \quad B1
         & 331
         & 39\,354 & 118.9 (47.6) & 29--283
         & 5\,267 & 15.9 (5.5) & 5--33 \\
        \quad B2
         & 293
         & 57\,641 & 196.7 (46.5) & 65--357
         & 5\,826 & 19.9 (6.1) & 6--38 \\
        \quad C1
         & 42
         & 9\,569 & 227.8 (50.4) & 153--368
         & 692 & 16.5 (4.5) & 8--26 \\
        \quad C2
         & 4
         & 985 & 246.2 (48.7) & 192--305
         & 59 & 14.8 (4.9) & 10--21 \\
        \hline\addlinespace[0.2em]
        \multicolumn{8}{@{}l}{\textbf{ELLIPSE (English learner essays, grades 8--12)}} \\
        \quad Training set
         & 3\,911
         & 1\,709\,833 & 437.2 (194.8) & 14--1\,272
         & 85\,233 & 21.8 (10.5) & 1--105 \\
        \quad Test set
         & 2\,571
         & 1\,106\,378 & 430.3 (195.1) & 27--1\,292
         & 55\,110 & 21.4 (10.3) & 1--107 \\
        \hline\addlinespace[0.2em]
        \multicolumn{8}{@{}l}{\textbf{ASAP (essay scoring)}} \\
        \quad Prompt 1
         & 1\,783
         & 661\,886 & 371.2 (121.3) & 8--800
         & 41\,408 & 23.2 (8.8) & 1--67 \\
        \quad Prompt 2
         & 1\,800
         & 697\,288 & 387.4 (157.8) & 32--1\,072
         & 37\,503 & 20.8 (9.3) & 2--86 \\
        \quad Prompt 3
         & 1\,726
         & 189\,371 & 109.7 (53.8) & 10--377
         & 11\,585 & 6.7 (3.3) & 1--22 \\
        \quad Prompt 4
         & 1\,772
         & 168\,691 & 95.2 (52.1) & 2--364
         & 8\,861 & 5.0 (2.9) & 1--22 \\
        \quad Prompt 5
         & 1\,805
         & 222\,634 & 123.3 (57.9) & 4--418
         & 13\,139 & 7.3 (3.4) & 1--23 \\
        \quad Prompt 6
         & 1\,800
         & 278\,562 & 154.8 (56.3) & 3--463
         & 14\,995 & 8.3 (3.1) & 1--19 \\
        \quad Prompt 7
         & 1\,569
         & 267\,722 & 170.6 (87.2) & 5--609
         & 20\,171 & 12.9 (7.6) & 1--59 \\
        \quad Prompt 8
         & 723
         & 444\,752 & 615.1 (205.6) & 5--893
         & 25\,939 & 35.9 (15.3) & 1--94 \\
        \bottomrule
    \end{tabularx}
\end{table}

\begin{table}[!htbp]
    \caption{Descriptive statistics of the hotel review corpus used to evaluate the Coh-Metrix indices in deception detection.
    The \modelname{op_spam} corpus~\citep{Ott:et:al:2011,Ott:et:al:2013} comprises truthful reviews written by customers and deceptive reviews produced by paid writers, covering 20 hotels in Chicago.
    The corpus is balanced with respect to both veracity (truthful vs.\ deceptive) and sentiment (positive vs.\ negative).
    Mean (SD) and range refer to the document-level distributions of word and sentence counts.}
    \label{tab:corpus_other}
    \centering
    \small
    \setlength{\tabcolsep}{3.5pt}
    \renewcommand{\arraystretch}{1.15}
    \begin{tabularx}{\textwidth}{@{}X r rrr rrr@{}}
        \toprule
         & & \multicolumn{3}{c}{Words}
           & \multicolumn{3}{c}{Sentences} \\
        \cmidrule(lr){3-5}
        \cmidrule(l){6-8}
        Class & Docs
         & Total & Mean (SD) & Range
         & Total & Mean (SD) & Range \\
        \midrule
        \multicolumn{8}{@{}l}{\textbf{\modelname{op_spam} hotel reviews (deception detection)}} \\
        \quad Truthful, positive
         & 400
         & 49\,968 & 124.9 (69.1) & 29--438
         & 3\,636 & 9.1 (5.1) & 2--35 \\
        \quad Truthful, negative
         & 400
         & 72\,653 & 181.6 (101.9) & 35--764
         & 4\,685 & 11.7 (6.6) & 1--48 \\
        \quad Deceptive, positive
         & 400
         & 46\,874 & 117.2 (62.3) & 25--433
         & 3\,139 & 7.8 (4.0) & 1--34 \\
        \quad Deceptive, negative
         & 400
         & 71\,995 & 180.0 (94.7) & 32--797
         & 4\,218 & 10.5 (5.3) & 1--35 \\
        \bottomrule
    \end{tabularx}
\end{table}

\paragraph{Simple and standard German}\label{sec:validation:simple_german}

Easy-to-read German news is intended for readers or listeners with limited reading proficiency and is therefore expected to differ from standard news along linguistic dimensions captured by the Coh-Metrix indices.
For our validation, we compile two corpora, each comprising simple and standard German news texts (\autoref{tab:corpus_simple}).

\begin{table}[!htbp]
    \caption{Simple vs.\ standard German news texts, with one row per class. 
    \textit{tagesschau}: the 8 p.m.\ edition (standard language) vs.\ \textit{tagesschau in Einfacher Sprache} (plain language), with one transcript per class and broadcast date.
    First 400 words: transcripts truncated at the first sentence boundary after 400 words (used in the present analysis).
    Full transcripts: complete transcripts used in an earlier run of our pipeline, in which text length (measured by the number of tokens) alone separates the classes.
    \textit{Deutschlandfunk}: standard news items vs.\ \textit{nachrichtenleicht} (\textit{Deutschlandfunk}'s easy-language news service), matched by publication date.
    Word counts exclude punctuation.}
    \label{tab:corpus_simple}
    \centering
    \small
    \setlength{\tabcolsep}{3.5pt}
    \begin{tabularx}{\textwidth}{@{}X r rrr rrr@{}}
        \toprule
         & & \multicolumn{3}{c}{Words}
           & \multicolumn{3}{c}{Sentences} \\
        \cmidrule(lr){3-5}
        \cmidrule(l){6-8}
        Class & Docs
         & Total & Mean (SD) & Range
         & Total & Mean (SD) & Range \\
        \midrule
        \multicolumn{8}{@{}l}{%
          \textbf{\textit{tagesschau} --- truncated transcripts}} \\
        \quad Standard
         & 489
         & 198\,486 & 405.9 (4.6) & 400--429
         & 20\,547 & 42.0 (4.4) & 31--60 \\
        \quad Simple
         & 489
         & 197\,802 & 404.5 (3.6) & 399--421
         & 25\,598 & 52.3 (5.2) & 38--70 \\
        \hline\addlinespace[0.2em]
        \multicolumn{8}{@{}l}{%
          \textbf{\textit{tagesschau} --- full transcripts}} \\
        \quad Standard
         & 489
         & 872\,509 & 1\,784.3 (116.9) & 1\,423--2\,476
         & 91\,964 & 188.1 (13.3) & 147--254 \\
        \quad Simple
         & 489
         & 373\,663 & 764.1 (131.8) & 423--1\,170
         & 49\,054 & 100.3 (18.9) & 52--159 \\
        \hline\addlinespace[0.2em]
        \multicolumn{8}{@{}l}{\textbf{\textit{Deutschlandfunk}}} \\
        \quad Standard
         & 3\,657
         & 588\,709 & 161.0 (106.6) & 50--949
         & 39\,984 & 10.9 (7.5) & 3--65 \\
        \quad Simple
         & 3\,767
         & 583\,970 & 155.0 (38.8) & 54--383
         & 60\,919 & 16.2 (4.2) & 5--53 \\
        \bottomrule
    \end{tabularx}
\end{table}

\textbf{\textit{tagesschau}}\ \ 
Using German subtitles of television news broadcasts, we compare the regular \textit{tagesschau 20 Uhr} (8 p.m.\ news program) with \textit{tagesschau in Einfacher Sprache} (plain-language edition) (see \autoref{tab:corpus_simple}).
As both editions cover the same day's news, we compile a corpus of texts paired by broadcast date to assess whether the plain-language edition is measurably simpler than the standard edition.
We collect subtitles for both editions from the official archive\footnote{\url{https://www.tagesschau.de/archiv/sendungen}} and retain only broadcast dates for which both editions are available.
The subtitles are published in EBU-TT-D format and converted to plain text using \modelname{ttconv}\footnote{\url{https://github.com/sandflow/ttconv}}.
Following \citet{Weiss:Meurers:2018}, we remove non-speech annotations from the subtitles and treat the resulting transcript of each broadcast as a single document.
We additionally remove subtitle credits.
In total, we collected subtitles for \numprint{490} broadcast dates between October 16, 2024, and October 9, 2026.
We excluded the broadcast date of March 6, 2026, because the subtitles contained only a notice, leaving 489 paired broadcasts.
As the two editions differ in length by design (a mean of \numprint{1784} words for the standard edition versus \numprint{764} for the plain-language edition, with non-overlapping word count ranges), we construct a length-controlled corpus by extracting from each transcript the shortest initial sequence of complete sentences comprising at least \numprint{400} words.
The extracted passages cover 16\%--28\% of the respective standard-edition transcripts and 33\%--92\% (median: 52\%) of the plain-language transcripts.
The shortest plain-language transcript comprises \numprint{423} words.

\textbf{\textit{Deutschlandfunk}}\ \
For our second German corpus, we collect news items from the radio broadcaster \textit{Deutschlandfunk}\footnote{\url{https://www.deutschlandfunk.de}} and \textit{nachrichtenleicht}\footnote{\url{https://www.nachrichtenleicht.de}}, its easy-language news service 
(see \autoref{tab:corpus_simple}).
Unlike the \textit{tagesschau} corpus, this corpus is unpaired at the level of individual news items, as the two news services may cover different topics on the same day.
The two corpora thus complement each other: the \textit{tagesschau} corpus controls for broadcast date and text length through pairing and truncation, whereas the \textit{Deutschlandfunk} corpus comprises individual news items of comparable length without controlling for topic.
We compile the corpus using the search functions of the respective websites, retaining only news items from dates on which both services published news.
The corpus covers 654 publication dates between February 24, 2023, and October 14, 2026.
Before 2025, \textit{nachrichtenleicht} published news items almost exclusively on Fridays (\numprint{1331} of \numprint{1354} items), extending publication to other days of the week in January 2025.
We match the two news services by collecting \textit{Deutschlandfunk} articles only on dates on which \textit{nachrichtenleicht} also published articles.
For \textit{nachrichtenleicht}, we query the website's search function separately for each date, applying a date filter without specifying a search term.
As the \textit{Deutschlandfunk} search function requires a search term, we use \enquote{der}, the most frequent word in German news texts according to the frequency list of the Leipzig Corpora Collection\footnote{\url{https://cls.wortschatz-leipzig.de/en/deu_news_2024_30K/3.2.1_The\%20Most\%20Frequent\%2050\%20Words.html}}~\cite{Eckart:Quasthoff:2013}.
The search results are limited to 80 articles per query, and we retain the websites' default sorting order, which prioritizes the most recent articles.
For each publication date, we select as many \textit{Deutschlandfunk} articles as are available from \textit{nachrichtenleicht}, retaining the highest-ranked articles in the search results.
We extract the article content from the embedded article data and convert the resulting HTML fragments to plain text using {Beautiful~Soup}\footnote{\url{https://www.crummy.com/software/BeautifulSoup/bs4/doc/}}.
We exclude \numprint{111} 11 p.m.\ news bulletins, 15 weather forecasts, 45 live tickers, and 45 empty pages, all from \textit{Deutschlandfunk}, leaving \numprint{3809} articles per news service.
In some cases, multiple versions of the same news story are published, for example, when an article is updated.
We remove exact duplicates within each news service, retaining only the earliest version (110 \textit{Deutschlandfunk} and 42 \textit{nachrichtenleicht} articles removed).
We also exclude articles containing fewer than 50 words (42 single-line sports results from \textit{Deutschlandfunk}).
This leaves \numprint{3657} \textit{Deutschlandfunk} and \numprint{3767} \textit{nachrichtenleicht} articles.
In our experiments, we group articles by publication date, assigning all articles from the same date to the same data split.
Publication dates linked by near-duplicate articles, defined as pairs of articles from the same news service with a word 5-gram Jaccard similarity of at least $0.3$, are merged into a single group.
This criterion identifies 377 article pairs, predominantly Friday republications of \textit{nachrichtenleicht} articles, resulting in 415 groups of publication dates.
All articles belonging to the same group are assigned to the same data split, ensuring that no such pair is distributed across the training, validation, and test sets.
Unlike the \textit{tagesschau} transcripts, the news items from the two \textit{Deutschlandfunk} services are already similar in mean length, so we do not apply additional length controls.

We use the Coh-Metrix indices as input features to train binary classifiers that distinguish between simple and standard language.
To compare index groups, we train three classifiers, that is, logistic regression, a linear SVM, and a random forest, with hyperparameters selected by the macro-averaged F1 score on the validation set (logistic regression and linear SVM: $C \in \{0.01, 0.1, 1, 10, 100\}$; random forest: 300 trees, maximum number of features per split $\in \{\sqrt{n}, 0.3n\}$ and minimum leaf size $\in \{1, 5\}$).
We split the data into training (80\%), validation (10\%), and held-out test (10\%) sets.
We use ten folds with ten random seeds, i.e., 100 splits; in each split, the chosen model is fitted on the training set and evaluated once on the test set. We report the mean test macro-averaged F1 score over the 100 splits with a 95\% confidence interval from the corrected resampled $t$-test~\cite{Nadeau:Bengio:2003}.
In addition to using all indices as input features, we train separate classifiers using only the indices of each index group to assess their individual discriminative power.
We use two length-based baselines: one comprising all 24 length-related indices and one restricted to the numbers of words, sentences, and paragraphs.
For each model, we compare the performance obtained using all indices, all non-length indices, and each individual index group against the length-based baseline, applying Holm's correction for multiple comparisons within each model~\cite{Holm:1979}.
Moving from index groups to individual indices, we run the index search (\autoref{sec:methods:validation:search}) on each of the two corpora, with $k \in \{1,2,3,5,10\}$ and without a limit.

\paragraph{Published benchmarks}

As a second step in validating the Coh-Metrix indices, we evaluate their predictive performance on four corpora with independently established reading difficulty or learner proficiency ratings and compare our results with previously published benchmark results (see \autoref{tab:corpus_readability}).
The \textbf{CLEAR} benchmark~\cite{Crossley:et:al:2023}, which we also use to fit the text easability components, comprises \numprint{4724} excerpts of 125--205 words each from reading passages intended for US school students.
Each excerpt is assigned a reading ease score estimated from teachers' pairwise judgments using a Bradley--Terry model~\cite{Bradley:Terry:1952}.
We use the \numprint{4722} excerpts translated into German using the \modelname{Kolibri-1} model~\cite{AlephAlpha:2026}, retaining the reading ease scores of the English originals.
The translation prompts are given in \autoref{sec:appendix:translation_prompts}.

The \textbf{OneStopEnglish} benchmark~\cite{Vajjala:Lucic:2018} comprises 189 news articles, each available in three versions corresponding to elementary, intermediate, and advanced reading levels.
We predict the reading ease scores of CLEAR and the reading levels of OneStopEnglish using 80/10/10 splits of the respective datasets into training, validation, and test sets.
For CLEAR, the excerpts are not grouped: each excerpt is assigned to the training, validation, or test set independently of all other excerpts, as each excerpt occurs only once per language. Although the two languages are modeled separately, the same splits are used for both languages, ensuring that an English excerpt and its German translation are always assigned to the same set.
For OneStopEnglish, all three versions of an article are assigned to the same data split.
We additionally report pairwise ordering accuracy, defined as the proportion of within-article version pairs (elementary vs.\ intermediate, elementary vs.\ advanced, and intermediate vs.\ advanced) for which the predicted reading levels follow the correct order ($0.5$ corresponds to chance performance).
We also report the macro-averaged F1 score obtained using a three-class logistic regression classifier.
In the learner proficiency corpora, texts are assigned proficiency levels by trained raters.
Texts at higher proficiency levels are expected to exhibit greater linguistic complexity, which should be reflected in the Coh-Metrix indices.

The \textbf{MERLIN} benchmark~\cite{Boyd:et:al:2014} comprises \numprint{1033} German learner texts produced in response to 16 writing tasks, each assigned one of the six proficiency levels (A1--C2) of the \textit{Common European Framework of Reference for Languages} (CEFR)\footnote{\url{https://www.coe.int/en/web/common-european-framework-reference-languages}}.
We predict CEFR proficiency levels using data splits grouped by writing task, ensuring that texts produced in response to the same task are assigned to the same split.

The \textbf{ELLIPSE} benchmark~\cite{Crossley:et:al:2023b} comprises \numprint{6482} essays written by English language learners in grades 8--12, each annotated with six analytic scores (cohesion, syntax, vocabulary, phraseology, grammar, and conventions) and an overall proficiency score.
We use the published training set (\numprint{3911} essays) for training and the published test set (\numprint{2571} essays) for evaluation; the ridge penalty is chosen on a random 20\% of the training set and the model is fitted on the other 80\%.
For each proficiency score, we fit a separate ridge regression model using scikit-learn, with all primary Coh-Metrix indices as input features.
To assess the added predictive value of the Coh-Metrix indices beyond traditional readability formulas, we compare four feature sets on each benchmark: all primary indices, all primary indices excluding the text easability components, the text easability components alone, and the Coh-Metrix readability formulas alone.
Where possible, we follow the data splitting protocol of the respective benchmark and report the mean and standard deviation of the evaluation scores across 10 random seeds.
Depending on the benchmark, we report Pearson's correlation coefficient ($r$) between predicted and reference scores, pairwise ordering accuracy, macro-averaged F1, classification accuracy, or quadratic weighted kappa (QWK).
For our validation, we expect models based on the Coh-Metrix indices to achieve performance comparable to that of other systems evaluated on the same benchmarks.
For each benchmark, we compare our results with those of the most methodologically comparable published system, i.e., one that uses handcrafted features and a linear model and is evaluated on the same texts using the same evaluation metric.
We also report published results for other model architectures to provide a broader context for comparison.

\paragraph{Additional benchmarks}

Finally, we assess the utility of the Coh-Metrix indices as general-purpose features for text classification and scoring tasks beyond text difficulty assessment.
We consider three such tasks for which published results are available for comparable models using handcrafted features and evaluated on the same texts (see \autoref{tab:corpus_translation}, \autoref{tab:corpus_readability}, and \autoref{tab:corpus_other}).
As Coh-Metrix was not designed for these tasks, we do not expect models based on its indices to achieve state-of-the-art performance, but rather to perform comparably to models using other handcrafted feature sets.

The \textbf{Europarl Direct} dataset~\cite{AmponsahKaakyire:et:al:2021} comprises speeches delivered in the European Parliament along with their translations and source language annotations.
For this evaluation, we classify paragraphs from the test split as original or translated (\numprint{6326} paragraphs per language, evenly distributed between the two classes), using cross-validation folds grouped by parliamentary session date.

The \textbf{\modelname{op_spam}} dataset~\cite{Ott:et:al:2011,Ott:et:al:2013} comprises \numprint{1600} reviews of 20 hotels in Chicago, balanced with respect to both veracity (truthful vs.\ deceptive) and sentiment (positive vs.\ negative).
Half of the reviews are genuine customer reviews, whereas the other half are deceptive reviews produced by paid crowdworkers.
We classify reviews as truthful or deceptive separately for each sentiment polarity, using the five published cross-validation folds.

Finally, the \textbf{ASAP} dataset~\cite{Hamner:et:al:2012} comprises \numprint{12977} student essays written in response to eight prompts, each with its own scoring scale.
We predict essay scores using separate ridge regression models for each prompt and report the mean QWK across all eight prompts.

\subsection{Comparability}\label{sec:methods:comparability}

In this section, we analyze the cross-linguistic comparability of the indices in our English and German Coh-Metrix implementations.
While RQ1 addresses the validity of the indices for assessing text difficulty in both languages, it does not address their cross-linguistic comparability.
For RQ2, we assess the extent to which the English and German versions of each index measure the same linguistic property and yield comparable values.
Even identical rankings of texts do not imply that the index values themselves are directly comparable, since the two versions use different resources, which are not necessarily comparable~\cite{Weiss:et:al:2021}, and the two languages differ in their linguistic structure~\cite{Zhou:et:al:2025,Dipper:et:al:2012}.
For example, in the news corpora analyzed by \citet{Zhou:et:al:2025}, the mean sentence length is 14.4 words in German compared to 17.9 words in English.
Cross-linguistic studies should therefore compare the relative positions of texts within language-specific reference distributions, for example, by standardizing index values separately for each language, as done by \citet{Weiss:et:al:2021}.
For our evaluation, we therefore assess the extent to which each index exhibits comparable behavior across the two languages:
we compute the index values for corresponding English and German versions of each text and calculate Pearson's $r$ between the two sets of values across all text pairs.
A high positive correlation would indicate that texts with relatively high index values in one language tend to have relatively high values in the other, regardless of differences in the location and scale of the two distributions.
We summarize cross-linguistic comparability by the median correlation across indices, both overall and within each index group, excluding the five count-based indices that directly measure text length, such as word count (\texttt{DESWC}). 
We also compare the index-specific correlations across the two corpora.

Many indices are sensitive to text length, and texts and their translations tend to be similar in length.
To assess the extent to which cross-linguistic correlations are attributable to text length, we regress each index on the log-transformed word count, fitting separate linear regression models for each language.
We then compute cross-linguistic correlations between the regression residuals (observed minus predicted index values) rather than between the original index values.
Missing index values, e.g., when an index is undefined for short texts, are imputed using the median of the observed values of the respective index within each language.
In addition to comparing individual indices, we compare the complete index vectors of corresponding English and German texts in Europarl:
we compute the cosine similarity between the English and German index vectors of each text, after standardizing each index separately within each language, and compare it with the cross-linguistic cosine similarity between randomly paired texts.
We summarize this comparison using AUROC, which quantifies the probability that a corresponding text pair receives a higher similarity score than a randomly paired pair of texts.

We use two corpora comprising parallel English and German texts (see \autoref{tab:corpus_translation}):
Europarl Direct~\cite{AmponsahKaakyire:et:al:2021} and the CLEAR corpus~\cite{Crossley:et:al:2023}.
Europarl contains speeches delivered in the European Parliament along with translations produced by its official translators.
We use all 6803 speeches in the corpus, of which 4089 were originally delivered in German and 2714 in English.
To cover a second genre, we use the \numprint{2361} excerpts from the CLEAR test split and their German translations, drawn from the parallel corpus created for fitting the text easability components.
We generate three additional German translation variants: 
two using the \modelname{Lumen} model~\cite{Wang:et:al:2026} and one using the \modelname{Kolibri-1} model.
All four variants use different prompts, which are listed in \autoref{sec:appendix:translation_prompts}.
In this way, we can estimate the extent to which index values vary as a function of the translation process alone.
Even if both language versions of an index measured exactly the same linguistic property, their correlation could fall below 1 because translations do not necessarily preserve all linguistic properties of their source texts.
We assume that the German index value for a translated excerpt can be decomposed into two components: one shared across all translations of the excerpt and one specific to the individual translation.
We further assume that the translation-specific component is uncorrelated with the shared component, the translation-specific components of the other translations, and the index value of the English source text.
Under these assumptions, and assuming equal variances of the translation-specific components, the correlation between two translations produced by different models estimates the proportion of variance accounted for by the shared component. 
The square root of this proportion provides a theoretical upper bound on the German--English correlation, following the principle of correction for attenuation~\cite{Spearman:1904}.

We estimate this ceiling from the mean correlation across the four cross-model pairs of translations produced by \modelname{Kolibri 1} and \modelname{Lumen}, and compute the German--English correlation as the mean of the correlations between the English source texts and their four German 
translation variants. 
Both estimates are based on the \numprint{2169} excerpts for which all four translations contain the same number of paragraphs.
We report the ratio of the observed German--English correlation to the estimated ceiling, which, under the above assumptions, estimates the correlation between the English index and the shared component of the German index:
a ratio close to 1 indicates that the cross-linguistic correlation is close to the maximum attainable given translation-specific variation.
We consider the German--English correlation of an index to be significantly below its estimated ceiling if the upper bound of the 95\% bootstrap confidence interval for the ratio is below 1.
The estimated ceiling represents an upper bound, since all translations may share systematic deviations from the source texts, and is specific to the CLEAR corpus and the translation models used.
To assess the cross-linguistic correspondence of the relationships among indices, we correlate the corresponding off-diagonal entries of the German and English index correlation matrices and assess the significance of this correlation using a Mantel test~\cite{Mantel:1967} with \numprint{2000} permutations.
For each German index, we also identify the English index with which it exhibits the strongest correlation and count how often the identified index is either its English counterpart or a near-duplicate thereof, defined as an index that correlates with this counterpart at $|r| \geq 0.9$ within English.
We report 95\% bootstrap confidence intervals based on \numprint{1000} resamples, using parliamentary sitting dates for Europarl and excerpts for CLEAR as the resampling units.
\begin{table}[!htbp]
    \caption{Descriptive statistics of human-written (Human) and AI-generated (AI) texts from the MULTITuDE~\citep{Macko:et:al:2023} and COLING 2025 GenAI detection (Task~1)~\citep{Wang:et:al:2025} benchmarks.
    MULTITuDE (v1 and v3) comprises human-written news articles and texts generated by 7--8 LLMs; German is a test-only language in v1.
    For the German subsets of MULTITuDE, statistics are reported both before and after excluding texts written in languages other than German.
    For the COLING 2025 benchmark, we consider the German and English subsets.
    Mean (SD) and range refer to the document-level distributions of word and sentence counts.
    $^{*}$Four texts generated by \modelname{opt-iml-max-30b} in the German subset of MULTITuDE v3 consist solely of dots or dashes. 
    They are included in the document count but excluded from the word and sentence count statistics.}
    \label{tab:corpus_mgt}
    \centering
    \footnotesize
    \setlength{\tabcolsep}{3.5pt}
    \renewcommand{\arraystretch}{1.15}
    \begin{tabularx}{\textwidth}{@{}X r rrr rrr@{}}
        \toprule
         & & \multicolumn{3}{c}{Words}
           & \multicolumn{3}{c}{Sentences} \\
        \cmidrule(lr){3-5}
        \cmidrule(l){6-8}
        Class & Docs
         & Total & Mean (SD) & Range
         & Total & Mean (SD) & Range \\
        \midrule
        \multicolumn{8}{@{}l}{\textbf{MULTITuDE v1, German (all texts)}} \\
        \quad Human
         & 292
         & 33\,813 & 115.8 (43.5) & 8--200
         & 2\,178 & 7.5 (3.1) & 1--17 \\
        \quad AI
         & 2\,393
         & 292\,651 & 122.3 (60.7) & 6--390
         & 17\,978 & 7.5 (4.1) & 1--31 \\
        \hline\addlinespace[0.2em]
        \multicolumn{8}{@{}l}{\textbf{MULTITuDE v1, German (German-language texts only)}} \\
        \quad Human
         & 292
         & 33\,813 & 115.8 (43.5) & 8--200
         & 2\,178 & 7.5 (3.1) & 1--17 \\
        \quad AI
         & 2\,310
         & 281\,824 & 122.0 (59.6) & 7--295
         & 17\,206 & 7.4 (4.0) & 1--31 \\
        \hline\addlinespace[0.2em]
        \multicolumn{8}{@{}l}{\textbf{MULTITuDE v1, English (test set)}} \\
        \quad Human
         & 277
         & 58\,237 & 210.2 (67.3) & 6--324
         & 2\,739 & 9.9 (3.7) & 1--21 \\
        \quad AI
         & 2\,214
         & 504\,388 & 227.8 (93.2) & 10--445
         & 22\,541 & 10.2 (4.3) & 1--30 \\
        \hline\addlinespace[0.2em]
        \multicolumn{8}{@{}l}{\textbf{MULTITuDE v1, English (training set)}} \\
        \quad Human
         & 2\,820
         & 590\,478 & 209.4 (65.3) & 6--358
         & 27\,422 & 9.7 (3.7) & 1--24 \\
        \quad AI
         & 24\,149
         & 5\,270\,082 & 218.2 (103.0) & 4--463
         & 236\,390 & 9.8 (4.7) & 1--38 \\
        \hline\addlinespace[0.2em]
        \multicolumn{8}{@{}l}{\textbf{MULTITuDE v3, German (all texts)}} \\
        \quad Human
         & 1\,300
         & 176\,254 & 135.6 (51.6) & 8--243
         & 11\,112 & 8.5 (3.8) & 1--23 \\
        \quad AI$^{*}$
         & 9\,039
         & 1\,297\,246 & 143.6 (71.0) & 5--483
         & 77\,417 & 8.6 (4.5) & 1--56 \\
        \hline\addlinespace[0.2em]
        \multicolumn{8}{@{}l}{\textbf{MULTITuDE v3, German (German-language texts only)}} \\
        \quad Human
         & 1\,298
         & 175\,923 & 135.5 (51.6) & 8--243
         & 11\,077 & 8.5 (3.7) & 1--23 \\
        \quad AI
         & 8\,558
         & 1\,214\,774 & 141.9 (69.2) & 5--372
         & 72\,481 & 8.5 (4.3) & 1--33 \\
        \hline\addlinespace[0.2em]
        \multicolumn{8}{@{}l}{\textbf{MULTITuDE v3, English}} \\
        \quad Human
         & 1\,299
         & 289\,976 & 223.2 (66.4) & 10--357
         & 13\,477 & 10.4 (3.7) & 1--24 \\
        \quad AI
         & 9\,039
         & 2\,197\,443 & 243.1 (86.7) & 5--512
         & 99\,993 & 11.1 (4.6) & 1--79 \\
        \hline\addlinespace[0.2em]
        \multicolumn{8}{@{}l}{\textbf{COLING 2025 MGT detection, German}} \\
        \quad Human
         & 333
         & 84\,154 & 252.7 (75.2) & 151--543
         & 4\,872 & 14.6 (8.2) & 3--75 \\
        \quad AI
         & 6\,419
         & 2\,342\,570 & 364.9 (79.0) & 156--606
         & 136\,718 & 21.3 (6.4) & 8--72 \\
        \hline\addlinespace[0.2em]
        \multicolumn{8}{@{}l}{\textbf{COLING 2025 MGT detection, English}} \\
        \quad Human
         & 2\,997
         & 988\,837 & 329.9 (254.0) & 78--1\,537
         & 67\,797 & 22.6 (19.5) & 2--285 \\
        \quad AI
         & 3\,001
         & 912\,203 & 304.0 (178.0) & 100--1\,525
         & 53\,588 & 17.9 (15.3) & 1--135 \\
        \bottomrule
    \end{tabularx}
\end{table}
\begin{table}[!htbp]
    \caption{Descriptive statistics of human-written (Human), AI-generated (AI), and human--AI fusion texts (Fusion) across eight corpora based on GhostWriter~\citep{Schaaf:et:al:2026}. 
    Human denotes the original texts, AI denotes texts generated by LLMs on the same topics, and Fusion denotes human-written texts incorporating LLM-generated passages.
    The Bundestag corpus comprises 1,500 German source speeches and their AI and fusion variants.
    The House of Commons corpus is restricted to the first 1,500 source speeches and their variants to match the number of source speeches in the Bundestag corpus.
    For each of the remaining six English corpora, we consider the first 500 source groups.
    Mean (SD) and range refer to the document-level distributions of word and sentence counts.}
    \label{tab:corpus_ghostwriter}
    \centering
    \footnotesize
    \setlength{\tabcolsep}{3.5pt}
    \renewcommand{\arraystretch}{1.15}
    \begin{tabularx}{\textwidth}{@{}X r rrr rrr@{}}
        \toprule
         & & \multicolumn{3}{c}{Words}
           & \multicolumn{3}{c}{Sentences} \\
        \cmidrule(lr){3-5}
        \cmidrule(l){6-8}
        Class & Docs
         & Total & Mean (SD) & Range
         & Total & Mean (SD) & Range \\
        \midrule
        \multicolumn{8}{@{}l}{\textbf{Bundestag (German)}} \\
        \quad Human
         & 1\,500
         & 892\,536 & 595.0 (377.6) & 10--6\,216
         & 54\,802 & 36.5 (21.6) & 1--284 \\
        \quad AI
         & 2\,041
         & 850\,556 & 416.7 (210.5) & 7--5\,245
         & 51\,175 & 25.1 (12.6) & 1--303 \\
        \quad Fusion
         & 1\,807
         & 1\,129\,414 & 625.0 (300.8) & 34--5\,361
         & 68\,874 & 38.1 (17.9) & 2--259 \\
        \hline\addlinespace[0.2em]
        \multicolumn{8}{@{}l}{\textbf{House of Commons (English)}} \\
        \quad Human
         & 1\,500
         & 841\,445 & 561.0 (300.9) & 113--1\,337
         & 36\,092 & 24.1 (13.3) & 1--69 \\
        \quad AI
         & 2\,200
         & 1\,046\,599 & 475.7 (223.0) & 9--1\,603
         & 53\,414 & 24.3 (12.9) & 1--88 \\
        \quad Fusion
         & 1\,930
         & 886\,933 & 459.6 (324.0) & 24--8\,304
         & 39\,783 & 20.6 (13.9) & 2--324 \\
        \hline\addlinespace[0.2em]
        \multicolumn{8}{@{}l}{\textbf{arXiv papers (English)}} \\
        \quad Human
         & 485
         & 4\,308\,389 & 8\,883.3 (4\,627.3) & 993--23\,112
         & 214\,797 & 442.9 (224.1) & 47--1\,213 \\
        \quad AI
         & 924
         & 751\,221 & 813.0 (354.2) & 10--2\,885
         & 44\,639 & 48.3 (22.0) & 1--136 \\
        \quad Fusion
         & 904
         & 6\,324\,935 & 6\,996.6 (4\,182.9) & 978--26\,405
         & 315\,638 & 349.2 (201.3) & 35--1\,108 \\
        \hline\addlinespace[0.2em]
        \multicolumn{8}{@{}l}{\textbf{Blog Authorship Corpus (English)}} \\
        \quad Human
         & 500
         & 97\,233 & 194.5 (303.7) & 1--4\,766
         & 7\,713 & 15.4 (25.0) & 1--428 \\
        \quad AI
         & 608
         & 108\,623 & 178.7 (192.6) & 3--1\,522
         & 7\,978 & 13.1 (12.1) & 1--86 \\
        \quad Fusion
         & 426
         & 90\,787 & 213.1 (297.0) & 9--4\,815
         & 7\,142 & 16.8 (25.0) & 2--416 \\
        \hline\addlinespace[0.2em]
        \multicolumn{8}{@{}l}{\textbf{CNN news (English)}} \\
        \quad Human
         & 500
         & 328\,426 & 656.9 (314.6) & 123--1\,775
         & 17\,201 & 34.4 (17.5) & 6--118 \\
        \quad AI
         & 716
         & 397\,268 & 554.8 (229.1) & 10--1\,949
         & 20\,279 & 28.3 (12.4) & 1--82 \\
        \quad Fusion
         & 422
         & 229\,266 & 543.3 (282.5) & 47--1\,725
         & 11\,955 & 28.3 (15.6) & 3--101 \\
        \hline\addlinespace[0.2em]
        \multicolumn{8}{@{}l}{\textbf{ECHR court cases (English)}} \\
        \quad Human
         & 499
         & 802\,618 & 1\,608.5 (1\,809.4) & 97--15\,636
         & 34\,899 & 69.9 (80.4) & 6--681 \\
        \quad AI
         & 742
         & 424\,477 & 572.1 (323.4) & 10--4\,049
         & 24\,006 & 32.4 (21.0) & 1--267 \\
        \quad Fusion
         & 742
         & 1\,011\,561 & 1\,363.3 (1\,763.0) & 77--20\,715
         & 44\,215 & 59.6 (71.5) & 3--763 \\
        \hline\addlinespace[0.2em]
        \multicolumn{8}{@{}l}{\textbf{Student essays (English)}} \\
        \quad Human
         & 500
         & 218\,551 & 437.1 (202.5) & 48--1\,052
         & 10\,787 & 21.6 (9.7) & 3--63 \\
        \quad AI
         & 634
         & 269\,273 & 424.7 (194.0) & 55--1\,135
         & 17\,032 & 26.9 (11.4) & 3--77 \\
        \quad Fusion
         & 574
         & 228\,187 & 397.5 (387.9) & 77--8\,891
         & 11\,553 & 20.1 (16.9) & 6--382 \\
        \hline\addlinespace[0.2em]
        \multicolumn{8}{@{}l}{\textbf{Project Gutenberg books (English)}} \\
        \quad Human
         & 165
         & 1\,621\,270 & 9\,825.9 (6\,420.8) & 11--27\,971
         & 93\,286 & 565.4 (455.7) & 1--3\,391 \\
        \quad AI
         & 631
         & 471\,738 & 747.6 (325.6) & 9--2\,395
         & 26\,168 & 41.5 (22.7) & 1--175 \\
        \quad Fusion
         & 243
         & 2\,241\,983 & 9\,226.3 (5\,919.6) & 3--24\,686
         & 127\,788 & 525.9 (423.8) & 1--3\,768 \\
        \bottomrule
    \end{tabularx}
\end{table}

\subsection{AIGT detection}\label{sec:methods:aigt}

In the next step, we use the Coh-Metrix indices to characterize and detect AIGT.
To this end, we use three published corpora that collectively cover multiple genres and text generation models in both languages (see \autoref{tab:corpus_ghostwriter} and \autoref{tab:corpus_mgt}).
\textbf{GhostWriter}~\cite{Schaaf:et:al:2026} comprises human-written texts from eight domains, LLM-generated texts on the same topics, and fusion texts in which parts of human-written texts are rewritten by LLMs.
We use its only German domain (Bundestag speeches) and the corresponding English parliamentary domain (House of Commons speeches), with \numprint{1500} human-written source texts per domain and all associated AI-generated and fusion variants, yielding \numprint{5348} and \numprint{5630} texts, respectively.
These two subsets constitute our main corpora:
the Bundestag speeches represent the genre examined in our subsequent analysis, while the House of Commons speeches represent the same genre in English, enabling cross-linguistic comparisons within a shared genre.
Additionally, we use \numprint{500} human-written source texts from each of the six remaining English domains (arXiv papers, blogs, CNN news, ECHR court cases, student essays, and Project Gutenberg books), along with their AI-generated and fusion variants, yielding between \numprint{1039} and 
\numprint{2313} texts per domain.

The \textbf{MULTITuDE} dataset~\cite{Macko:et:al:2023} comprises human-written and AI-generated news articles in several languages, with seven to eight LLMs used for text generation, depending on the dataset version.
We use the English and German texts from both the original (v1) and a later (v3) version of the dataset.
In the published data splits of v1, German texts are included exclusively in the test set.

The \textbf{COLING 2025} dataset~\cite{Wang:et:al:2025}, released as part of the multilingual shared task on machine-generated text detection, comprises \numprint{6752} German texts, of which 333 are human-written.
The German texts comprise news and Wikipedia articles from the published training and development sets, with all AI-generated texts produced by \modelname{GPT-3.5-turbo}.
Additionally, we use a sample of \numprint{5998} English texts from the development set, balanced across class labels and stratified by source.

For each GhostWriter domain, we train a binary classifier to distinguish HWT from AIGT, assigning fusion texts to the AIGT class, and a three-class classifier to distinguish HWT, AIGT, and fusion texts.
For the two parliamentary speech corpora, we additionally train detectors using only readability indices or only text easability indices.
We train a linear SVM on the standardized Coh-Metrix indices as described above, using an 80/10/10 split into training, development, and test sets, grouped by source text, with 10 folds in which each part of the data is the test set once; as the linear SVM uses the fixed $C=0.5$, the development set is not used here.
For GhostWriter, each human-written source text and all texts derived from it are assigned to the same data partition or cross-validation fold. 
For COLING, where no such source--variant links are available, we stratify the splits by class.
We report macro-averaged F1 and AUROC and, for the three-class models, class-specific F1 scores, with all metrics averaged across the ten test folds.
For the comparison with models using only readability or text easability indices, we repeat the 10-fold cross-validation five times with different random seeds, yielding 50 test folds. 
For COLING, we use ten repetitions; here the scores are computed on the pooled test predictions of each repetition and averaged over the ten repetitions.

To characterize the direction and magnitude of differences between AI-generated and human-written texts independently of the detection model, we compute, for each index, the difference between the two group means divided by the standard deviation of the human-written texts (Glass's $\Delta$~\cite{McGaw:Glass:1980}). 
We report 95\% bootstrap confidence intervals (BCa~\cite{Efron:1987}, \numprint{10000} resamples), using all texts in each corpus.
For GhostWriter, each AI-generated or fusion text is compared with its corresponding human-written source text, and bootstrapping is performed at the level of the source texts, jointly resampling each source text and its derived variants.
For MULTITuDE and COLING, human-written and AI-generated texts are resampled separately within their respective groups.
Given the large group sizes (several hundred to several thousand texts), even small differences may be statistically significant. We therefore focus on the magnitude of the effect sizes rather than on their statistical significance.
For the Bundestag speeches, we investigate how the detectors used in our subsequent analysis (\autoref{sec:methods:bundestag}) respond to varying proportions of AI-generated content.

We replicate two previously published evaluations.
For GhostWriter, we follow the original training protocol, using logistic regression, XGBoost~\cite{Chen:et:al:2016}, and LightGBM~\cite{Ke:et:al:2017} with default hyperparameters. 
We evaluate the classifiers using both the published train--test split and our source-based grouped split.
For MULTITuDE, we train the classifiers using the authors' sampling code, random seeds, and data splits.
As in the original study, we train exclusively on English texts, using all \numprint{26969} English training texts, and evaluate the classifiers on both English and German texts.
We train a separate detector for each generator and a joint detector across all generators, and compare their performance with that of the fine-tuned detectors of \citet{Macko:et:al:2023} on the same test texts (552 to 554 English and 588 to 592 German texts per generator).
These detectors exclude the 16 text easability components and use only indices that yield values for single-paragraph texts:
94 indices for the English test texts and, for the German test texts, the 93 of these indices that are also implemented in German under the same names.
We compare our results with those of the best-performing published detectors, reporting 95\% bootstrap confidence intervals for the paired performance differences (\numprint{1000} resamples of the test texts).

To assess the robustness of detection performance across languages, genres, and dataset versions, we train on one corpus and test on another:
between the German and English GhostWriter speech corpora, between the German GhostWriter speeches and the German MULTITuDE articles, and between the two versions of MULTITuDE.
Additionally, for each language, we apply the detector trained on GhostWriter to the COLING texts in the same language.
For cross-linguistic transfer, we use the 109 indices that are implemented in both languages and yield values in both corpora. Since all texts consist of a single paragraph, the three indices computed over paragraph pairs are undefined and are therefore excluded.
We compare two standardization strategies: standardizing the test corpus using the statistics of the training corpus and standardizing each corpus using its own statistics.
The second strategy removes corpus-specific differences in the location and scale of index distributions, potentially arising from differences in language or genre, and retains the relative position of each text within its respective corpus.

To identify the indices most informative for AIGT detection, we use the index search described in \autoref{sec:methods:validation:search}.
First, we search on each corpus separately.
To identify a set of indices suitable for AIGT detection across genres, we search on the three German corpora together, maximizing the smallest share of the possible gain (see above).
To assess the generalizability of the selected feature subsets, we repeat the search on each combination of two corpora and evaluate the resulting subsets on the held-out third corpus.
To identify feature subsets that generalize across languages, we jointly optimize feature selection on the German and English GhostWriter speech corpora, and likewise on the original and translated paragraphs of Europarl Direct. In each case, we maximize the minimum ratio across the two languages of the macro-averaged F1 achieved with the selected subset to that achieved with all indices.
We then train a classifier using the selected feature subset in one language and evaluate it in the other.

\subsection{Bundestag speeches}\label{sec:methods:bundestag}

In our main study, we apply our Coh-Metrix implementation to speeches delivered in the German Bundestag.
We first replicate a study of the linguistic complexity of parliamentary speeches, then quantify their AI-likeness, and finally address three further research questions concerning political discourse.

\paragraph{Data}

We use the official plenary proceedings of the 19th through 21st German Bundestag\footnote{\url{https://www.bundestag.de/services/opendata}}, covering the period from October 24, 2017, to November 5, 2026.
We define a speech as the sequence of paragraphs attributed to the main speaker, excluding contributions by the chair, turns by other MPs, and annotations of interjections.
The XML format of the plenary proceedings remains unchanged between the 20th and 21st legislative terms, with identical document type definitions, paragraph classes, and character usage.
Thus, differences in the linguistic indices between speeches delivered before and after the 2025 election are unlikely to result from changes in the underlying data format.
We validate the speeches and reactions extracted from the XML proceedings against an independent reading of the printed proceedings by \modelname{GPT-6.1-Sol}~\cite{OpenAI:2026}, without providing the model with the XML-based extraction results.
To this end, we use a stratified sample of 600 speech units and 402 interjection annotations (see \autoref{tab:appendix:bundestag:reliability} in the appendix).
We include all speeches of at least 150 words delivered by members of the six parliamentary groups CDU/CSU, SPD, Grüne, FDP, AfD, and Die Linke, yielding a total of \numprint{47422} speeches (see \autoref{tab:corpus_parliament} for details).
We exclude contributions during government question time, as these consist of questions and answers rather than debate speeches. As a robustness check, we repeat all analyses with these contributions included.
To facilitate comparisons between speeches on similar topics, we cluster all speeches into 40 topical clusters using $k$-means on TF-IDF vectors reduced to 100 dimensions via truncated singular value decomposition (SVD).
\begin{table}[!htbp]
    \caption{Bundestag texts used in the main study: official XML plenary proceedings of the 19th (2017--2021), 20th (2021--2025), and 21st (2025--2026) German Bundestag, from October 24, 2017, to November 5, 2026.
    All texts: one document per speech or question-time turn, as extracted from the XML proceedings.
    Analyzed speeches: oral contributions classified as speeches, of at least 150 words according to whitespace-based tokenization, delivered by members of one of the six parliamentary groups, excluding government question time; the minimum in the table is lower because Coh-Metrix excludes punctuation from word counts.
    Words exclude punctuation; Mean (SD) and Range are per document.}
    \label{tab:corpus_parliament}
    \centering
    \small
    \setlength{\tabcolsep}{3.5pt}
    \begin{tabularx}{\textwidth}{@{}X r rrr rrr@{}}
        \toprule
         & & \multicolumn{3}{c}{Words} & \multicolumn{3}{c}{Sentences} \\
        \cmidrule(lr){3-5} \cmidrule(l){6-8}
         & Docs & Total & Mean (SD) & Range & Total & Mean (SD) & Range \\
        \midrule
        \multicolumn{8}{@{}l}{\textbf{All texts}, by electoral term} \\
        \quad 19th & 32\,886 & 15\,296\,628 & 465.1 (338.2) & 1--7\,117 & 929\,407 & 28.3 (21.0) & 1--377 \\
        \quad 20th & 30\,450 & 13\,676\,218 & 449.1 (318.5) & 1--9\,443 & 840\,597 & 27.6 (19.9) & 1--600 \\
        \quad 21st & 15\,964 & 6\,416\,560 & 401.9 (311.6) & 1--6\,019 & 421\,008 & 26.4 (20.4) & 1--338 \\
        \quad Total & 79\,300 & 35\,389\,406 & 446.3 (326.3) & 1--9\,443 & 2\,191\,012 & 27.6 (20.5) & 1--600 \\
        \midrule
        \multicolumn{8}{@{}l}{\textbf{Analyzed speeches}} \\
        \quad 19th--21st & 47\,422 & 29\,890\,821 & 630.3 (263.0) & 148--9\,443 & 1\,870\,107 & 39.4 (16.4) & 2--600 \\
        \bottomrule
    \end{tabularx}
\end{table}
\paragraph{Speech complexity}

As a first step in our analysis of parliamentary speeches, we replicate a study of linguistic complexity in the German Bundestag.
\citet{Kittel:2025} assesses the linguistic complexity of Bundestag speeches from 1991 to 2021 using the readability formula LIX~\cite{Bjornsson:1968}, which adds the mean sentence length (in words) and the percentage of words consisting of at least seven letters:
$\frac{W}{S} + \frac{100 \cdot C}{W}$, where $W$ is the number of words, $S$ the number of sentences, and $C$ the number of words consisting of at least seven letters.
The study finds that linguistic complexity declines over time and that speeches by AfD members exhibit the highest LIX scores during the 19th legislative term.
We compute LIX for both Open Discourse~\cite{Richter:et:al:2020}, the corpus used in the original study, and the official XML proceedings described above, restricting both corpora to speeches of at least 150 words and excluding contributions by the chair.
We estimate the temporal trend in LIX by regressing LIX scores on time and compare the scores across parliamentary groups within the 19th legislative term, using 95\% confidence intervals based on standard errors clustered at the MP level.
Open Discourse also includes speeches that were submitted for the record but not delivered orally.
We therefore repeat the trend analysis on the subset of Open Discourse speeches that begin with a salutation.
In the official XML proceedings, which explicitly distinguish between spoken and written contributions, 97\% of spoken speeches and 1.7\% of written speeches begin with a salutation.
Since Coh-Metrix does not include LIX, we select the two indices most closely related to its components, namely mean sentence length (\texttt{DESSL}) and mean word length in letters (\texttt{DESWLlt}), along with the readability formulas.
We assess how much of the variance in LIX scores these indices explain and examine the extent to which the two components of LIX contribute to differences across parliamentary groups and over time.
For this analysis, we use the \numprint{47422} speeches described above.

\paragraph{AI-likeness}\label{sec:methods:bundestag:ai}

To quantify AI-likeness, we train a detector on speeches delivered before generative AI became widely accessible and on AI-generated versions of these speeches.
The \numprint{17304} speeches of 150 to 1200 words delivered between October 2017 and December 2021 serve as our human-written reference texts (\autoref{tab:corpus_parliament_ai}).
For each speech, we generate two types of AI variants: 
(1) a rewritten version of the original speech and 
(2) a newly generated speech on the same topic. 
Both variants are produced using two open-weight LLMs, namely \modelname{Ministral-3-14B}~\cite{Liu:et:al:2026} and \modelname{Qwen~3.8-27B}~\cite{Qwen:2026}.
The prompts used for both rewriting and generating speeches are provided in the appendix \autoref{sec:appendix:bundestag_prompts}.
For each of the two LLMs, we train a linear SVM as described above to distinguish human-written speeches from their AI-generated variants, combining rewritten and newly generated speeches into a single class.
As input features, we use 110 of the 116 indices, excluding the five paragraph-related indices and the index of syntactic similarity between sentences across paragraphs (\texttt{SYNSTRUTt}). These six indices provide no discriminative information because each speech is represented as a single paragraph.
A speech is flagged as AI-like if its SVM decision score exceeds zero.
Speeches exceeding \numprint{1200} words (986 of the \numprint{47422} analyzed speeches, or 2.1\%) are scored in the same way, although the human-written training texts do not cover this length range.
Using 10-fold cross-validation grouped by MP, we score each speech with a detector that has not been trained on any speeches by the same MP. We then report the proportion of speeches flagged as AI-like per quarter and parliamentary group.
For the period before 2022, when generative AI was not yet widely accessible, this proportion provides an estimate of the detector's false-positive rate on actual parliamentary speeches.
We also report an adjusted proportion that accounts for the detector's false-positive rate (FPR), that is, the proportion of human-written source speeches flagged as AI-like, and its true-positive rate (TPR), using the Rogan--Gladen estimator~\cite{Rogan:Gladen:1978}:
\begin{equation}
    \hat{p}_{\mathrm{adj}} =
    \frac{p_{\mathrm{flagged}}-\mathrm{FPR}}
         {\mathrm{TPR}-\mathrm{FPR}}.
\end{equation}

Since the detectors are trained exclusively on fully human-written and fully AI-generated speeches, we assess their performance on fusion texts in the subsequent analysis.
We construct fusion texts by replacing sentences of a speech with sentences from its corresponding AI-generated rewrite, targeting replacement proportions of 25\%, 50\%, and 75\% by word count. The replacements form either a single contiguous block or multiple segments distributed throughout the speech, with the original opening sentence retained in both cases.
As a control, we construct analogous texts using sentences from another human-written speech delivered by the same MP instead of sentences from the AI-generated rewrite.
This allows us to distinguish the effects of incorporating AI-generated content from those of combining sentences from different texts.
Each text is scored by a detector that has not been trained on any speeches by the corresponding MP or on AI-generated variants thereof.

\begin{table}[!htbp]
    \caption{Texts used to train and test the AI detectors (\autoref{sec:methods:bundestag:ai}).
    Calibration: the human-written source speeches (Human; regular plenary speeches of 150--1,200 words delivered between October 24, 2017, and December 31, 2021) and, per LLM (Ministral: \modelname{Ministral-3-14B}; Qwen: \modelname{Qwen~3.8-27B}), a rewritten version of each speech (Rewrite) and a newly generated speech on the same topic (Generate).
    Fusion texts: source speeches in which about 25\%, 50\%, or 75\% of the words are replaced by sentences from the LLM's rewrite of the same speech, as one block or distributed over the speech (up to six texts per source speech); the controls (Control) take the replacing sentences from another speech by the same MP.
    Words exclude punctuation; Mean (SD) and Range are per document.}
    \label{tab:corpus_parliament_ai}
    \centering
    \footnotesize
    \setlength{\tabcolsep}{3.5pt}
    \begin{tabularx}{\textwidth}{@{}X r rrr rrr@{}}
        \toprule
         & & \multicolumn{3}{c}{Words} & \multicolumn{3}{c}{Sentences} \\
        \cmidrule(lr){3-5} \cmidrule(l){6-8}
         & Docs & Total & Mean (SD) & Range & Total & Mean (SD) & Range \\
        \midrule
        \multicolumn{8}{@{}l}{\textbf{Calibration}} \\
        \quad Human & 17\,304 & 10\,886\,875 & 629.2 (187.5) & 149--1\,223 & 673\,351 & 38.9 (12.8) & 2--104 \\
        \multicolumn{8}{@{}l}{\quad Ministral} \\
        \qquad Rewrite & 17\,262 & 11\,734\,433 & 679.8 (211.9) & 137--1\,780 & 730\,686 & 42.3 (14.8) & 6--156 \\
        \qquad Generate & 17\,292 & 12\,095\,191 & 699.5 (238.0) & 142--1\,861 & 688\,587 & 39.8 (15.3) & 7--133 \\
        \multicolumn{8}{@{}l}{\quad Qwen} \\
        \qquad Rewrite & 17\,304 & 11\,020\,402 & 636.9 (200.9) & 122--1\,471 & 695\,121 & 40.2 (12.9) & 2--98 \\
        \qquad Generate & 17\,289 & 12\,492\,685 & 722.6 (204.3) & 141--2\,274 & 709\,568 & 41.0 (14.6) & 4--259 \\
        \midrule
        \multicolumn{8}{@{}l}{\textbf{Fusion texts}} \\
        \quad Ministral & 103\,566 & 77\,037\,475 & 743.8 (228.8) & 142--2\,026 & 4\,657\,415 & 45.0 (14.9) & 6--151 \\
        \quad Qwen & 103\,818 & 71\,905\,986 & 692.6 (220.7) & 133--1\,761 & 4\,475\,504 & 43.1 (14.2) & 5--122 \\
        \quad Control & 103\,566 & 80\,530\,999 & 777.6 (234.9) & 175--3\,503 & 4\,758\,576 & 45.9 (13.8) & 9--323 \\
        \bottomrule
    \end{tabularx}
    \end{table}

To assess whether changes in the proportion of AI-like speeches may reflect increased AI use, we examine two alternative explanations: changes in government following elections and changes in the composition of parliament due to newly elected MPs.
An election itself changes the parliamentary context, for example, by altering the roles of parliamentary groups in government and opposition. An increase in AI-likeness may therefore reflect changes in parliamentary discourse rather than increased AI use by MPs.
We therefore perform a within-MP comparison, restricting the analysis to MPs who deliver speeches both before and after an election:
for each MP, we compare speeches delivered during the 12 months preceding election day with those delivered during the first 12 months following the constituent sitting of the newly elected parliament.
By including MP fixed effects in the regression, we estimate changes within individual MPs, thereby controlling for changes in parliamentary composition. Topic fixed effects additionally account for differences in the distribution of topics debated before and after an election.
To account for potential dependencies among speeches delivered by the same MP or on the same sitting day, we use two-way cluster-robust standard errors, clustering by MP and sitting day.
We apply the same comparison to the 2021 election, when generative AI was not yet widely accessible, to establish a historical baseline for changes in the AI-likeness of speeches associated with a change in parliament.
If increased AI use contributes to the change in AI-likeness, we expect a larger increase following the 2025 election than following the 2021 election. We therefore test the difference between the two estimated changes.
We report both the proportion of speeches flagged as AI-like and the detector scores, expressed in units of the standard deviation of scores for human-written speeches before 2022.
To assess whether parliamentary speeches are becoming more AI-like, we correlate the within-MP changes in index values with the corresponding differences between AI-generated variants and their human-written source texts, using Spearman's $\rho$ across indices.
This correlation is computed across 109 indices, namely the 110 indices used by the detector excluding the lexical diversity index \texttt{LDVOCDa}, which is undefined for 5.4\% of all texts extracted from the plenary proceedings (specifically, turns of at most 57 words).
For each index, we express both the within-MP change and the difference between AI-generated variants and their human-written source texts in units of the standard deviation of the index across all \numprint{33289} texts extracted from the plenary proceedings between October 2017 and December 2021, including contributions during government question time, interventions, and written contributions.
We also count the indices exhibiting statistically significant changes after Bonferroni correction for multiple testing across the 109 indices.
To assess whether the language of the parliamentary groups has converged since generative AI became widely accessible, we quantify, for each year and index, the dispersion of the mean index values of the five parliamentary groups represented throughout the observation period, controlling for topic and adjusting for sampling variability.
We summarize this dispersion by its median across the 108 indices used in the subsequent analyses and obtain bootstrap confidence intervals by resampling MPs.
We compare the dispersion in 2025 and 2026 with that in the period from 2018 to 2024 and perform an analogous analysis of the dispersion among MPs within parliamentary groups.

\paragraph{Political language}

We also explore the utility of Coh-Metrix indices for analyzing political discourse beyond AI-likeness by addressing three further questions:
(1) Does the language of an MP change depending on whether their party is in government or in opposition?
We compare within-MP changes in language before and after their party enters or leaves government, as in the case of CDU/CSU in December 2021 and May 2025, with corresponding changes among MPs whose parties retain their government or opposition status.
We estimate a difference-in-differences regression for each index, using the government or opposition status of the MP's party as the explanatory variable and including fixed effects for MP, topic, and quarter, restricting the analysis to speeches delivered by MPs who do not hold government office.
As a robustness check, we also cluster standard errors by parliamentary group and quarter rather than by MP and sitting day.
(2) Based on the interjection annotations in the speeches, we examine which linguistic features are associated with applause and heckling.
For this analysis, we decompose the interjection annotations within each speech into individual reactions.
We then regress four outcome variables on each index separately: the number of instances of applause from the speaker's own parliamentary group, the number of heckles from other groups, the number of instances of laughter, and whether the speech receives applause from any other parliamentary group.
As in the preceding analysis, we include fixed effects for MP, topic, and quarter.
The model additionally controls for the government or opposition status of the speaker's parliamentary group.
In addition, we characterize patterns of intergroup reactions by computing the number of instances of applause and heckling per speech for each combination of the speaker's parliamentary group and the parliamentary group identified in the reaction annotation.
(3) Finally, we examine whether the language of parliamentary speeches changed following the onset of the COVID-19 pandemic in 2020 and Russia's full-scale invasion of Ukraine in 2022.
To this end, we use interrupted time series regression with a level shift and a change in slope at two interruption points: the WHO's declaration of COVID-19 as a pandemic on March 11, 2020, and the Russian invasion of Ukraine on February 24, 2022. We include fixed effects for MP and topic.
The COVID-19 analysis covers speeches delivered from March 11, 2018, to February 23, 2022, ending immediately before Russia's full-scale invasion of Ukraine.
The analysis of the invasion covers speeches delivered from March 11, 2020, to November 30, 2022, ending on the day ChatGPT was publicly released.
We assess the robustness of the COVID-19 interruption point by testing alternative break dates between January and May 2020.
To illustrate the empirical patterns underlying these models, we also compute quarterly means of the index values after adjusting for MP- and topic-specific means.
For each of the three analyses, we use the 108 indices remaining after excluding paragraph-related indices, count-based indices, and indices with missing values in more than 5\% of the speeches.
We standardize each index across all speeches, apply Bonferroni correction for multiple testing across the 108 indices, and use two-way cluster-robust standard errors, clustering by MP and sitting day.
Additionally, we control for speech length by including the log-transformed word count in each regression model.
To characterize the statistical sensitivity of these analyses, we report the minimum detectable effect (MDE)~\cite{Bloom:1995}.
The MDE is the smallest true effect that can be detected with 80\% statistical power at a significance level of $\alpha = 0.05$, corresponding to approximately 2.8 times the cluster-robust standard error under the normal approximation for a two-sided test.

\section{Results}\label{sec:results}

We present our results in the order of the four research questions.
We first validate our Coh-Metrix implementation in \autoref{sec:results:validation} and then assess the cross-linguistic comparability of its indices in 
\autoref{sec:results:comparability}.
We then present the results of AIGT characterization and detection using the Coh-Metrix indices in \autoref{sec:results:aigt}.
Finally, in our main analysis of speeches delivered in the German Bundestag (\autoref{sec:results:bundestag}), we replicate a study of their linguistic complexity, apply AIGT detectors trained on AI-generated variants of historical Bundestag speeches to quantify AI-likeness, and examine further patterns of linguistic variation and change in parliamentary discourse.

\subsection{Validation}\label{sec:results:validation}

\paragraph{Comparison with the original Coh-Metrix}

\begin{table*}[!htbp]
\centering
\small
\caption{Comparison of our implementation with the original Coh-Metrix by index group, including explanations for the observed discrepancies.}
\label{tab:results:original:causes}
\begin{tabularx}{\textwidth}{@{}l r l X@{}}
\toprule
Index group & Indices & $r$ & Cause \\
\midrule
Descriptive & 11 & 0.82 -- 1.00 & P: sentence splitting and tokenisation (115 vs.\ 106 sentences) \\
Text easability & 16 & $-$0.23 -- 0.84 & M: components refitted on other reference corpora \\
Referential cohesion & 10 & 0.33 -- 0.82 & P: lemmas and part of speech; few sentence pairs per text \\
LSA & 8 & 0.46 -- 0.86 & R: word vectors instead of the LSA space; D: \texttt{LSAGN}; S: paragraph indices \\
Lexical diversity & 4 & 0.79 -- 1.00 & P: content words for \texttt{LDTTRc}; \texttt{LDVOCD} open \\
Connectives & 9 & $-$0.10 -- 0.55 & R: DiMLex-Eng connective lexicon \\
Situation model & 8 & 0.00 -- 0.50 & R: verb lists from WordNet, DiMLex-Eng, word vectors; D: \texttt{SMTEMP} \\
Syntactic complexity & 7 & $-$0.33 -- 0.90 & P: dependency parser; D: \texttt{SYNNP}, \texttt{SYNLE}; S: \texttt{SYNMED*}, \texttt{SYNSTRUTt} \\
Syntactic pattern density & 8 & 0.50 -- 0.98 & P: phrases from dependency trees, part-of-speech tagger \\
Word information & 22 & 0.13 -- 1.00 & P: part-of-speech counts; R: SUBTLEX frequencies, other norms, WordNet; D: \texttt{WRDFRQc} \\
Readability & 3 & 0.60 -- 0.95 & P: \texttt{RDFRE}, \texttt{RDFKGL}; D and R: \texttt{RDL2} \\
\bottomrule
\end{tabularx}
\medskip
\footnotesize\raggedright
$r$: range of the Pearson correlations between our and the original values of the indices of a group, over 67 English texts~\cite{Albo:et:al:2020} (indices over adjacent sentences: 31 texts); 1.00: $r > 0.999$.
P: preprocessing (segmentation, tagger, parser);
R: replaced resource;
D: different or more specific definition;
M: refitted model;
S: undefined values (the original returns 0, ours no value).
\end{table*}

The results of the comparison between the index values computed using the original Coh-Metrix software and our implementation are summarized by index group in \autoref{tab:results:original:causes}.
In \autoref{fig:results:original} (see appendix), we additionally provide scatter plots for each index, comparing the values computed by the original implementation (x-axis) with those computed by our implementation (y-axis). \autoref{fig:results:original_dist} presents histograms of the index values obtained from the different sources.
Our run of the original Coh-Metrix software reproduces the index values published with the corpus for all but three indices, supporting its use as a reference for evaluating our implementation.
The texts are very short, averaging 38 words and 1.6 sentences according to the original implementation's sentence segmentation, compared to 1.7 sentences in ours. Consequently, indices computed over adjacent sentence pairs are defined for only 31 texts, resulting in less reliable estimates of the correlations between the two implementations.
The median Pearson correlation between the two implementations is 0.66 across the 98 indices for which a correlation can be computed.
For the remaining eight indices, at least one of the two implementations returns either a constant value across all texts or no values at all.
For three of these indices (\texttt{DESPC}, \texttt{DESPLd}, and \texttt{WRDPRP1s}), both implementations return the same constant value, whereas their outputs differ for the remaining five (see \autoref{sec:discussion}).
Of the 98 indices for which correlations can be computed, 15 reach $r \geq 0.9$, 42 reach $r \geq 0.7$, and 21 exhibit correlations below 0.3.
The discrepancies can be attributed to five sources:
(1) the use of different tools for text preprocessing;
(2) the use of different linguistic resources, such as SUBTLEX instead of CELEX or MRL word vectors instead of the original LSA space;
(3) differences in the operational definitions of indices;
(4) the refitting of the text easability components;
and (5) the handling of undefined index values, for which the original implementation returns zero, whereas ours returns no value.

\paragraph{Distinguishing simple and standard German}

\begin{figure}[!htbp]
    \centering
    \includegraphics[width=\linewidth]{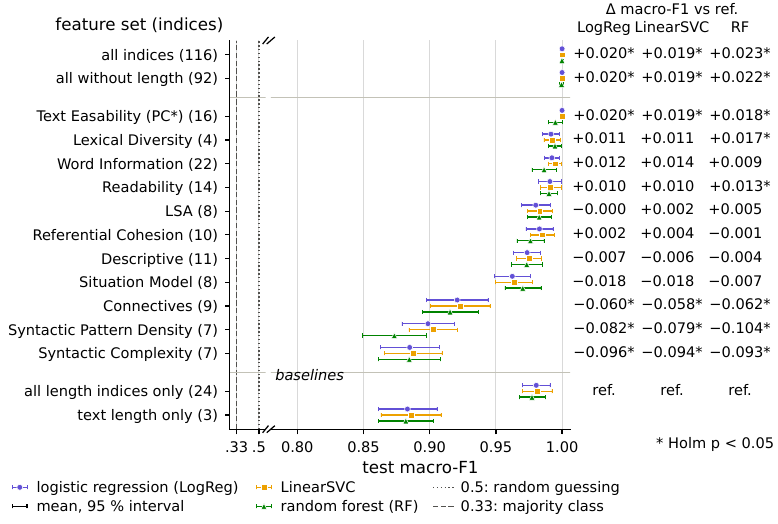}
    
    \caption{%
    Classification of simple vs.\ standard German by Coh-Metrix index group on \textit{tagesschau in Einfacher Sprache} and \textit{tagesschau 20 Uhr} (978 transcripts from 489 broadcast days, truncated at the first sentence boundary after 400 words; splits grouped by broadcast day).
    Points: mean test macro-averaged F1 across 100 splits (80/10/10, 10 folds $\times$ 10 random seeds) for logistic regression, linear SVM, and random forest; bars: 95\% confidence intervals based on the corrected resampled $t$-test.
    The broken x-axis displays the majority-class baseline (dashed, 0.333) and random guessing (dotted, 0.500) on the left.
    Right panel: difference in macro-averaged F1 relative to models using only length-related indices (* denotes statistical significance after Holm correction within each classifier across 13 comparisons; the text-length-only baseline is excluded from these comparisons).
    Numbers following the feature set names indicate the number of indices per set; text length only comprises word, sentence, and paragraph counts.}
    \label{fig:results:german_simple:tagesschau}
\end{figure}
\begin{figure}[!htbp]
    \centering    
    \centering
    \includegraphics[width=\linewidth]{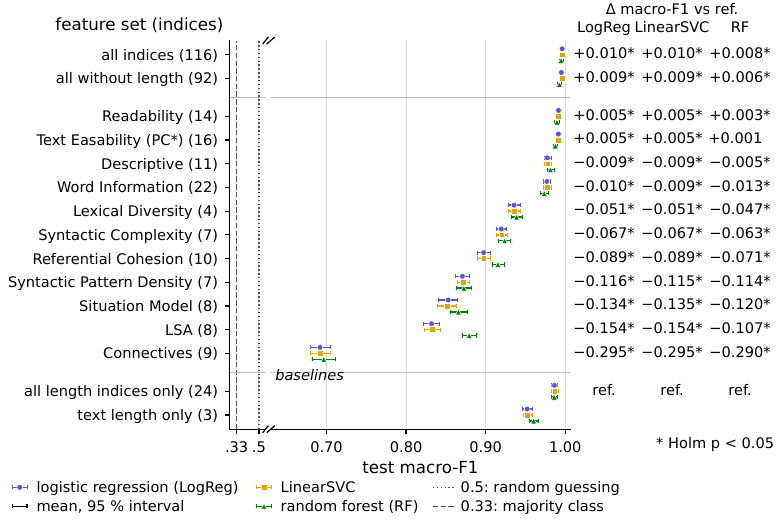}

    \caption{Classification of simple vs.\ standard German by Coh-Metrix index group on \textit{nachrichtenleicht} and \textit{Deutschlandfunk} (\numprint{7424} full news articles: \numprint{3767} from \textit{nachrichtenleicht} and \numprint{3657} from \textit{Deutschlandfunk}; splits grouped by publication date, with dates linked by near-duplicate articles merged into the same group).
    Points, bars, broken x-axis, and right panel as in \autoref{fig:results:german_simple:tagesschau}.
    Numbers following the feature set names indicate the number of indices per set.}
    \label{fig:results:german_simple:dlf}
\end{figure}

The classification results for distinguishing simple from standard German in the two news corpora are presented in \autoref{fig:results:german_simple:tagesschau} and \autoref{fig:results:german_simple:dlf}.
Using all Coh-Metrix indices yields near-perfect discrimination between simple and standard German in both corpora, with macro-averaged F1 scores ranging from 0.995 to 1.000 across all three classifiers.
For \textit{tagesschau}, using all indices yields a mean macro-averaged F1 of 1.000 for both logistic regression and the linear SVM (no misclassifications in any split) and 0.9999 for the random forest, with 95\% confidence intervals extending at most $\pm 0.001$ around the means.
The results for \textit{Deutschlandfunk} are similarly high, with mean macro-averaged F1 scores ranging from 0.995 to 0.996 (95\% confidence intervals of $\pm 0.002$).
In both corpora, models using all indices significantly outperform those using only length-related indices, with gains in macro-averaged F1 of 0.019 to 0.023 for \textit{tagesschau} ($p \leq 0.010$) and 0.008 to 0.010 for \textit{Deutschlandfunk} ($p < 0.001$).
These results demonstrate that Coh-Metrix indices can distinguish simple from standard German, even when text length is controlled for, as in the \textit{tagesschau} corpus.
When restricting the feature set to a single index group, models based on eight of the 11 groups achieve a mean macro-averaged F1 above 0.95 on \textit{tagesschau}.
These include the text easability, readability, and descriptive index groups. Even models based on the two lowest-performing groups, syntactic pattern density and syntactic complexity, achieve mean macro-averaged F1 scores ranging from 0.873 to 0.903.
For \textit{Deutschlandfunk}, performance varies more across index groups:
models using readability, text easability, descriptive, or word information indices achieve mean macro-averaged F1 scores above 0.97, whereas those using connective indices achieve only 0.692 to 0.697.
Only a few individual index groups yield significantly better classification performance than length-related indices alone.
For \textit{tagesschau}, this holds for text easability with all three classifiers and for lexical diversity and readability with the random forest only. For \textit{Deutschlandfunk}, this holds for readability with all three classifiers and for text easability with logistic regression and the linear SVM.
Although text length is controlled for in the \textit{tagesschau} corpus, sentence length is not.
Using all indices or excluding the length-related indices yields near-identical, near-perfect classification performance, with differences in macro-averaged F1 of at most 0.002.
Models using length-related indices alone achieve scores above 0.97 in both corpora, whereas models using only text length achieve scores of 0.882 to 0.886 for \textit{tagesschau} and 0.952 to 0.960 for \textit{Deutschlandfunk}, where text length is not controlled for.
Taken together, these results show that although length-related features are highly informative for distinguishing simple from standard German, all Coh-Metrix index groups provide predictive information well beyond chance level.

To identify the indices most informative for distinguishing simple from standard German, we use the index search described in \autoref{sec:methods:validation:search}.
The results for five values of $k$ ranging from 1 to 10 show that even a single index is sufficient to distinguish simple from standard German with high accuracy, yielding mean macro-averaged F1 scores of 0.969 for \textit{Deutschlandfunk} and 0.987 for \textit{tagesschau} (see \autoref{tab:results:german_simple_evo} in the appendix).
Without a constraint on subset size, the evolutionary search selects an average of 31.3 indices for \textit{Deutschlandfunk} and 4.9 for \textit{tagesschau}, yielding mean macro-averaged F1 scores of 0.995 and 0.984, respectively.
For comparison, using all indices yields mean macro-averaged F1 scores of 0.996 and 1.000, respectively.
For \textit{tagesschau}, increasing the maximum subset size does not substantially improve test performance, with mean macro-averaged F1 scores ranging from 0.987 to 0.988 across all values of $k$. Many feature subsets already achieve perfect classification on the small validation set, so the tie-breaking criterion favors smaller subsets.
The most frequently selected indices differ between the two corpora.
For \textit{Deutschlandfunk}, the search with $k=1$ selects a readability index in 27 of the 30 runs: \texttt{RDSPACHE} (18), \texttt{RDL2} (6), \texttt{RDLW} (2), and \texttt{RDSMOG} (1).
The remaining three runs select a word frequency index (\texttt{WRDFRQc} or \texttt{WRDFRQa}).
The two most frequently selected readability indices contribute to the classification decision in opposite directions: higher values of \texttt{RDSPACHE} favor the standard-language class, whereas higher values of \texttt{RDL2} favor the simple-language class.
In contrast, no readability index is selected for \textit{tagesschau} with $k=1$.
The most frequently selected indices belong to the lexical diversity group: \texttt{LDTTRc} (13), \texttt{LDTTRa} (7), and \texttt{LDMTLDa} (3), followed by the LSA indices \texttt{LSAGNd} (3) and \texttt{LSAGN} (2), and the word frequency index \texttt{WRDFRQc} (2).
For the lexical diversity indices, higher values favor the standard-language class.
Increasing the maximum subset size to $k=2$ does not change the two most frequently selected indices for \textit{Deutschlandfunk} (\texttt{RDSPACHE}: 15, 
\texttt{RDL2}: 7).
However, indices from other groups, such as \texttt{LDTTRc} (7) and \texttt{DESSL} (4), are now also selected.
This trend continues:
the proportion of readability indices among all selections decreases from 90\% for $k=1$ to 53\%, 36\%, 22\%, and 21\% for $k=2,3,5,10$, respectively.
For $k=10$, mean sentence length (\texttt{DESSL}, 12) becomes the most frequently selected index, followed by \texttt{LDTTRc} and content word frequency 
(\texttt{WRDFRQc}, 10 each), with 78 distinct indices selected at least once across the 30 runs.
For \textit{tagesschau}, this number is considerably lower (35), as the search selects only two indices on average even for $k=10$.
Here, \texttt{RDL2} (6), \texttt{LDTTRa}, and \texttt{WRDFRQc} (5 each) are selected most frequently, whereas \texttt{LDTTRc}, the most frequently selected index for $k=1$, is selected only twice.

\paragraph{Published benchmarks}
\begin{table}[t]
    \centering
    \caption{Validation on published benchmarks: Coh-Metrix (all indices) and published results.}\label{tab:results:benchmarks}
    \footnotesize
    \setlength{\tabcolsep}{3.5pt}
    \renewcommand{\arraystretch}{1.15}
    \begin{tabularx}{\textwidth}{@{}X l r@{}}
        \toprule
        System & Measure & Value \\
        \midrule
        \multicolumn{3}{@{}l}{\textbf{CLEAR, English (\numprint{4722} excerpts)}} \\
        \quad Coh-Metrix 
            & $r$ & 0.751 $\pm$ 0.001 \\
            & $R^2$ & 0.564 $\pm$ 0.001 \\
        \quad 28 linguistic indices, linear regression~\cite{Crossley:et:al:2023} 
            & $r$ / $R^2$ & 0.712 / 0.507\textsuperscript{a} \\
        \quad Readability formulas, no fitting~\cite{Crossley:et:al:2023} 
            & $r$ & 0.52--0.58\textsuperscript{b} \\
        \quad Split-half reliability of the scores~\cite{Crossley:et:al:2023} 
            & $r$ & 0.63\textsuperscript{c} \\
        \hline\addlinespace[0.2em]
        \multicolumn{3}{@{}l}{\textbf{CLEAR, German machine translation (\numprint{4722} excerpts)}} \\
        \quad Coh-Metrix 
            & $r$ & 0.696 $\pm$ 0.002 \\
            & $R^2$ & 0.484 $\pm$ 0.003 \\
        \hline\addlinespace[0.2em]
        \multicolumn{3}{@{}l}{\textbf{OneStopEnglish, English (567 texts, 3 levels)}} \\
        \quad Coh-Metrix 
            & $r$ & 0.853 $\pm$ 0.005 \\
            & Pairs & 0.995 $\pm$ 0.000 \\
            & Macro F1 & 0.789 $\pm$ 0.010 \\
        \quad 155 linguistic features, linear SVM~\cite{Vajjala:Lucic:2018} 
            & Accuracy & 0.781\textsuperscript{d} \\
        \quad Handcrafted features, logistic regression~\cite{Lee:et:al:2021} 
            & Accuracy / F1 & 0.778 / 0.770\textsuperscript{e} \\
        \quad Hierarchical attention network~\cite{Martinc:et:al:2021} 
            & Accuracy / w.\ F1 & 0.787 / 0.789\textsuperscript{e} \\
        \quad Neural pairwise ranking (BERT)~\cite{Lee:Vajjala:2022} 
            & Articles & 0.979\textsuperscript{f} \\
        \hline\addlinespace[0.2em]
        \multicolumn{3}{@{}l}{\textbf{MERLIN, German (\numprint{1033} texts, CEFR levels)}} \\
        \quad Coh-Metrix 
            & $r$ & 0.834 $\pm$ 0.009 \\
            & QWK & 0.786 $\pm$ 0.014 \\
        \quad Majority class~\cite{Hancke:Meurers:2013} 
            & Accuracy & 0.330\textsuperscript{g} \\
        \quad SVM, \numprint{3821} linguistic features~\cite{Hancke:Meurers:2013} 
            & Accuracy & 0.645\textsuperscript{g} \\
        \quad Domain features, logistic regression~\cite{Vajjala:Rama:2018} 
            & W.\ F1 & 0.533\textsuperscript{g} \\
        \quad Word $n$-grams and domain features~\cite{Vajjala:Rama:2018} 
            & W.\ F1 & 0.686\textsuperscript{g} \\
        \hline\addlinespace[0.2em]
        \multicolumn{3}{@{}l}{\textbf{ELLIPSE, English (\numprint{2571} test essays)}} \\
        \quad Coh-Metrix 
            & $r$ & 0.596 $\pm$ 0.002 \\
            & QWK & 0.540 $\pm$ 0.008 \\
        \quad Two human raters~\cite{Crossley:et:al:2023b} 
            & Kappa & 0.599\textsuperscript{h} \\
        \bottomrule
    \end{tabularx}
    \medskip
    \footnotesize\raggedright
    Coh-Metrix: all indices (English 113, German 116), linear model, mean $\pm$ standard deviation over 10 seeds.
    $r$: Pearson correlation between predicted and true score; pairs: share of an article's version pairs in the right order (0.5 = chance); articles: share of articles with all three versions in the right order; w.\ F1: weighted F1; QWK: quadratic weighted kappa.
    \textsuperscript{a}~Same texts (all \numprint{4724}; we use \numprint{4722}) and measures; 10-fold cross-validation, indices selected on the full corpus.
    \textsuperscript{b}~Flesch Reading Ease, Flesch-Kincaid, SMOG, Dale-Chall and CAREC against the scores.
    \textsuperscript{c}~Reliability of the target: scores from two random halves of the teachers' comparisons.
    \textsuperscript{d}~Protocol not stated.
    \textsuperscript{e}~Stratified 5-fold cross-validation; versions of one article in training and test.
    \textsuperscript{f}~Stricter than pairs; 5-fold cross-validation.
    \textsuperscript{g}~\numprint{1027}--\numprint{1029} texts, A1--C1, 10-fold cross-validation not grouped by writing task (task and level are confounded); held-out accuracy of the SVM: 0.572.
    \textsuperscript{h}~Agreement before adjudication on the first \numprint{8890} essays (before the corpus was pruned); weighting not stated.
\end{table}
Using existing benchmarks for text difficulty and learner proficiency across four corpora, we compare the performance of Coh-Metrix-based models with published results.
The results are shown in \autoref{tab:results:benchmarks}:
where comparisons with published systems are possible, the Coh-Metrix-based models match or even outperform them.
On CLEAR, we exceed the published result, achieving a Pearson correlation of $r=0.751$ compared with $r=0.712$ on the same texts, although \citet{Crossley:et:al:2023} selected their indices on the full corpus.
For our German translation, no published results are available for comparison, but we obtain a comparable correlation of $r=0.696$.
On OneStopEnglish, the three reading levels are predicted with a macro-averaged F1 score of 0.789, matching the best published system and outperforming the feature-based systems. Notably, one of the latter~\cite{Lee:et:al:2021} allows versions of the same article to appear in both the training and test sets, whereas we assign all versions of an article to the same split (the splitting protocol of \citet{Vajjala:Lucic:2018} is not specified).
Within articles, the Coh-Metrix-based model correctly orders 99.5\% of all pairs of versions by reading level.
For the German learner texts of MERLIN, predicted and reference proficiency levels correlate at $r=0.834$, while for the ELLIPSE essays, the QWK of 0.540 remains below the inter-rater agreement of 0.599.
Across all benchmarks, models using the full set of indices outperform those using only the readability formulas implemented in Coh-Metrix, e.g., with 
$r=0.751$ vs.\ 0.645 on CLEAR, QWK scores of 0.786 vs.\ 0.697 on MERLIN, and 0.540 vs.\ 0.191 on ELLIPSE (\autoref{tab:appendix:benchmarks:featuresets}).
These results provide evidence that our Coh-Metrix implementation captures linguistic properties relevant to assessing text difficulty and learner proficiency.

\paragraph{Additional benchmarks}

\begin{table}[t]
\centering
\small
\caption{Additional benchmarks: performance of Coh-Metrix-based models using all indices and previously published results for the same texts.
$^\dagger$~Most comparable system in terms of feature type (handcrafted features), model architecture (linear model), evaluation texts, and performance measure.}\label{tab:results:benchmarks:additional}
\begin{tabularx}{\linewidth}{@{}X l r@{}}
\toprule
System & Measure & Value \\
\midrule
\multicolumn{3}{@{}p{\linewidth}@{}}{\textit{Europarl Direct, original vs.\ translated (\numprint{6326} paragraphs per language); German/English}} \\
\textbf{Coh-Metrix, all indices} & accuracy & \textbf{0.734} / \textbf{0.652} \\
108 hand-crafted features, linear SVM$^\dagger$~\cite{Pylypenko:et:al:2021} & accuracy & 0.715 / 0.676\textsuperscript{a} \\
108 hand-crafted features, SVM$^\dagger$~\cite{AmponsahKaakyire:et:al:2021} & accuracy & 0.711 / 0.696\textsuperscript{b} \\
POS trigrams, SVM~\cite{Pylypenko:et:al:2021} & accuracy & 0.766 / 0.731\textsuperscript{a} \\
Multilingual BERT, fine-tuned~\cite{Pylypenko:et:al:2021} & accuracy & 0.924 / 0.907\textsuperscript{a} \\
\addlinespace
\multicolumn{3}{@{}p{\linewidth}@{}}{\textit{\modelname{op_spam}, deceptive vs.\ truthful (800 reviews per polarity, five published folds); positive/negative}} \\
\textbf{Coh-Metrix, all indices} & accuracy & \textbf{0.766} / \textbf{0.736} \\
LIWC, SVM$^\dagger$~\cite{Ott:et:al:2011} & accuracy & 0.768 / -- \\
POS, SVM$^\dagger$~\cite{Ott:et:al:2011} & accuracy & 0.730 / -- \\
Bigrams, SVM~\cite{Ott:et:al:2011} & accuracy & 0.896 / -- \\
LIWC + bigrams, SVM~\cite{Ott:et:al:2011} & accuracy & 0.898 / -- \\
Unigrams + bigrams, SVM~\cite{Ott:et:al:2013} & accuracy & -- / 0.860 \\
Three human judges~\cite{Ott:et:al:2011,Ott:et:al:2013} & accuracy & 0.531--0.619 / 0.575--0.650\textsuperscript{c} \\
\addlinespace
\multicolumn{3}{@{}p{\linewidth}@{}}{\textit{ASAP, essay scores (\numprint{12977} essays, 8 prompts)}} \\
\textbf{Coh-Metrix, all indices} & mean QWK & \textbf{0.725} \\
EASE features, Bayesian linear ridge$^\dagger$~\cite{Phandi:et:al:2015} & mean QWK & 0.705\textsuperscript{d} \\
25 hand-crafted features, logistic regression$^\dagger$~\cite{Uto:et:al:2020} & mean QWK & 0.702\textsuperscript{d} \\
CNN + LSTM ensemble~\cite{Taghipour:Ng:2016} & mean QWK & 0.761\textsuperscript{e} \\
BERT + hand-crafted features~\cite{Uto:et:al:2020} & mean QWK & 0.801\textsuperscript{d} \\
Human rater 1 vs.\ rater 2~\cite{Taghipour:Ng:2016} & mean QWK & 0.754\textsuperscript{e} \\
\bottomrule
\end{tabularx}
\medskip
\footnotesize\raggedright
Coh-Metrix: all indices, linear model, mean over 10 seeds (SD $\leq 0.003$ for Europarl and ASAP); \modelname{op_spam} on the five published folds.
\textsuperscript{a}~Same test texts; trained on the \numprint{30000} paragraphs of the training split (mean of 5 runs); we cross-validate within the test split, grouped by session date.
\textsuperscript{b}~Trained on 29k, tested on the 6k test split.
\textsuperscript{c}~One fold (160 reviews per polarity).
\textsuperscript{d}~Same prompts and measure; 5-fold cross-validation within each prompt; we use 80/10/10.
\textsuperscript{e}~5-fold cross-validation (60/20/20 per fold).
\end{table}

Beyond text difficulty, we evaluate the predictive utility of the Coh-Metrix indices on three additional tasks: translation detection (Europarl Direct), deceptive review detection (\modelname{op_spam}), and automated essay scoring (ASAP).
On these tasks, the Coh-Metrix-based models achieve performance comparable to that of published systems using similar feature sets (\autoref{tab:results:benchmarks:additional}).
Although systems using $n$-grams or fine-tuned language models achieve higher scores on all three tasks, our comparison focuses on methodologically comparable systems.
For translation detection on Europarl Direct, the Coh-Metrix-based models achieve accuracies of 0.734 for German and 0.652 for English, compared with 0.715 and 0.676 for the handcrafted features of \citet{Pylypenko:et:al:2021}, and 0.711 and 0.696 for those of \citet{AmponsahKaakyire:et:al:2021}, respectively.
For deceptive review detection on \modelname{op_spam}, we achieve an accuracy of 0.766 on positive reviews, matching the performance of the LIWC features evaluated by \citet{Ott:et:al:2011} (0.768) and outperforming their part-of-speech features (0.730). On negative reviews, we achieve an accuracy of 0.736.
Finally, the Coh-Metrix indices also capture linguistic properties relevant to automated essay scoring:
on the ASAP corpus, they yield a mean QWK of 0.725, compared with 0.705 and 0.702 for the most comparable published systems of \citet{Phandi:et:al:2015} and 
\citet{Uto:et:al:2020}, respectively.
The higher performance of other systems is not unexpected, as they can exploit information beyond the linguistic properties operationalized by Coh-Metrix, including text-specific content.
Taken together, these results demonstrate that the predictive utility of Coh-Metrix extends beyond text difficulty and learner proficiency, supporting its use as a general-purpose framework for linguistic text characterization.

\subsection{Comparability}\label{sec:results:comparability}

\begin{table}[t]
\centering
\small
\caption{Agreement of German and English index values per index group.}
\label{tab:results:comparability:families}
\begin{tabular}{@{}l r r r r r@{}}
\toprule
 & & \multicolumn{2}{c}{Cross-language $r$} & \multicolumn{2}{c}{CLEAR} \\
\cmidrule(lr){3-4} \cmidrule(l){5-6}
Index group & Indices & Europarl & CLEAR & Ceiling & Share \\
\midrule
Readability & 10 & 0.76 & 0.90 & 0.98 & 0.93 \\
Descriptive & 6 & 0.66 & 0.87 & 0.96 & 0.90 \\
Word information & 22 & 0.52 & 0.83 & 0.96 & 0.87 \\
Syntactic complexity & 7 & 0.50 & 0.81 & 0.93 & 0.86 \\
Connectives & 9 & 0.64 & 0.79 & 0.95 & 0.85 \\
Syntactic pattern density & 7 & 0.61 & 0.76 & 0.94 & 0.84 \\
Referential cohesion & 10 & 0.63 & 0.77 & 0.94 & 0.82 \\
LSA & 8 & 0.64 & 0.75 & 0.95 & 0.81 \\
Lexical diversity & 4 & 0.66 & 0.76 & 0.95 & 0.81 \\
Text easability & 16 & 0.46 & 0.76 & 0.95 & 0.80 \\
Situation model & 8 & 0.39 & 0.50 & 0.89 & 0.59 \\
\midrule
All (median) & 107 & 0.61 & 0.79 & 0.95 & 0.84 \\
\bottomrule
\end{tabular}
\medskip
\footnotesize\raggedright
Medians over the indices of a group, without the count indices.
Cross-language $r$: Pearson correlation between the German and the English values of the same texts (Europarl Direct: \numprint{6803} speeches, human translation; CLEAR: \numprint{2361} excerpts, machine translation).
Ceiling: square root of the correlation between two machine translations by different models; share: cross-language $r$ divided by the ceiling (\numprint{2169} CLEAR excerpts).
\end{table}

Having shown that the indices capture text difficulty in both languages, we now investigate the extent to which corresponding German and English indices measure the same linguistic properties.
Comparing Coh-Metrix indices across the two languages, we find that index values for corresponding texts are correlated, although less strongly in Europarl than in CLEAR.
Across the \numprint{107} indices retained after excluding the five count indices from the 112 shared indices, the median English--German correlation is 
$r=0.791$ $[0.779, 0.799]$ for CLEAR (\numprint{2361} excerpts) and $r=0.609$ $[0.593, 0.617]$ for Europarl (\numprint{6803} complete speeches).
After controlling for text length, the median correlations remain nearly unchanged (0.785 and 0.594, respectively), indicating that text length contributes little to the observed cross-linguistic correlations.
The index-specific English--German correlations are themselves strongly correlated across the two corpora ($r=0.82$; see \autoref{fig:appendix:comparability:europarl_clear} in the appendix), indicating that indices with high cross-linguistic correlations in CLEAR also tend to exhibit high correlations in Europarl.
However, the overall strength of these correlations differs systematically between the corpora: all eleven index groups exhibit higher median English--German correlations in CLEAR than in Europarl (\autoref{tab:results:comparability:families}).

\begin{figure*}[!htbp]
    \centering
    \includegraphics[width=1\linewidth]{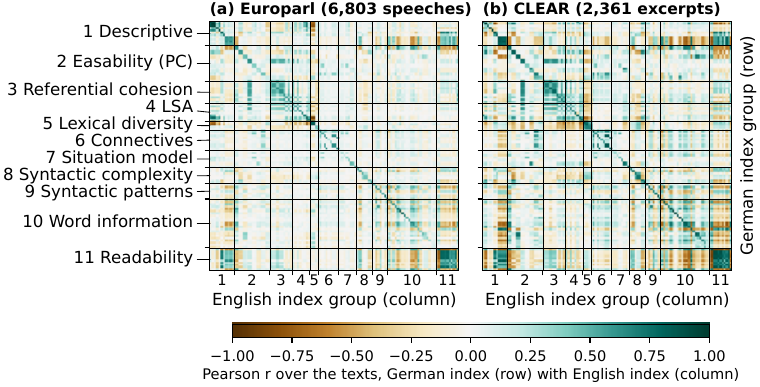}
    \caption{Cross-linguistic correlations between all pairs of German indices (rows) and English indices (columns) across corresponding texts in (a) Europarl (\numprint{6803} speeches, human translation) and (b) CLEAR (\numprint{2361} excerpts, machine translation).
    Both axes comprise 112 indices in Coh-Metrix order, with thin lines separating the eleven index groups.
    Green indicates positive correlations, brown negative correlations, and white correlations close to zero.
    A dark green diagonal indicates strong correlations between corresponding indices across languages, whereas off-diagonal green cells indicate positive 
    correlations between different indices across languages.}
    \label{fig:results:comparability}
\end{figure*}

German machine translations of the same CLEAR excerpts produced by different models exhibit a median inter-translation correlation of $0.902$, yielding 
an estimated median ceiling of $0.950$ for the English--German correlation.
Across the \numprint{2169} CLEAR excerpts included in the ceiling analysis, the median English--German correlation is $0.794$.
Relative to their index-specific ceilings, the indices attain a median proportion of $0.836$ (95\% confidence interval $[0.828, 0.844]$), i.e., approximately 84\% of the estimated maximum correlation attainable given inter-translation variability.
All \numprint{107} indices fall significantly below their respective estimated ceilings (\autoref{fig:appendix:comparability:ceiling} in the appendix).
Thus, inter-translation variability accounts for only a small part of the observed departure from perfect cross-linguistic correlation.
The remaining departure from the estimated ceiling may reflect typological differences between the languages, differences in the tools and linguistic resources used by the two implementations, systematic deviations shared by all machine translations, or implementation errors -- the ceiling analysis cannot distinguish between these causes.
The readability formulas and descriptive indices, many of which are based on sentence and word length, attain the highest proportions of their estimated ceilings (0.93 and 0.90, respectively).
The situation model indices attain the lowest proportion (0.59) and likewise exhibit the lowest median cross-linguistic correlation in Europarl ($r=0.39$).

The interrelationships among indices are also highly similar across the two languages:
the German and English inter-index correlation matrices correlate at $r=0.925$ $[0.918, 0.926]$ for Europarl and $r=0.953$ $[0.947, 0.953]$ for CLEAR (Mantel test, $p<0.001$).
For each German index, we additionally identify the English index with which it correlates most strongly.
Of all 112 indices, including the count indices, this is the corresponding English index for 81\% of the indices in both Europarl and CLEAR, and either the corresponding index or a near-duplicate of it (an English index correlating with the corresponding English index at $|r|\geq 0.9$) for 88\%.
\autoref{fig:results:comparability} visualizes these cross-linguistic correlations:
for most indices, the highest correlation in the respective row occurs on the diagonal.
The complete index vectors of corresponding texts are also highly similar across languages.
In Europarl, the median cosine similarity between the German and English index vectors of the same speech is 0.587, compared with $-0.003$ for randomly paired speeches.
An AUROC of 0.973 indicates that the cosine similarity of a corresponding pair exceeds that of a randomly paired set of speeches with a probability of approximately 97.3\%.

\subsection{AIGT detection}\label{sec:results:aigt}
\begin{table}[t]
    \centering
    \small
    \caption{AI detection on the eight GhostWriter domains with all Coh-Metrix indices (linear SVM, our grouped 80/10/10 split, mean over 10 test folds): macro F1, with the AUROC in parentheses. Binary: human vs.\ AI, with fusion texts counted as AI. Three classes: human, AI and fusion; the macro F1 is the mean of the F1 of the three classes. For the six English domains other than the House of Commons, the first 500 source texts with all their variants.}
    \label{tab:results:aigt:ghostwriter}
    \begin{tabular}{@{}l r c c@{}}
        \toprule
        Domain & Texts & Binary & Three classes \\
        \midrule
        Bundestag speeches (de) & \numprint{5348} & 0.798 (0.914) & 0.793 (0.931) \\
        House of Commons (en) & \numprint{5630} & 0.833 (0.935) & 0.824 (0.945) \\
        arXiv papers (en) & \numprint{2313} & 0.734 (0.890) & 0.753 (0.931) \\
        Blogs (en) & \numprint{1534} & 0.696 (0.806) & 0.613 (0.828) \\
        CNN news (en) & \numprint{1638} & 0.799 (0.904) & 0.731 (0.912) \\
        ECHR cases (en) & \numprint{1983} & 0.814 (0.926) & 0.817 (0.945) \\
        Student essays (en) & \numprint{1708} & 0.849 (0.936) & 0.828 (0.947) \\
        Gutenberg books (en) & \numprint{1039} & 0.707 (0.885) & 0.670 (0.923) \\
        \bottomrule
    \end{tabular}
\end{table}
Our experiments on the detection of AI-generated texts provide the methodological basis for the subsequent analysis of AI-likeness in Bundestag speeches.
Using the Coh-Metrix indices as input features for the binary detector, we obtain macro-averaged F1 scores of 0.798 for German Bundestag speeches and 0.833 for English House of Commons speeches on our grouped splits of GhostWriter, with AUROC values of 0.914 and 0.935, respectively.
For comparison, \citet{Schaaf:et:al:2026} report macro-averaged F1 scores of 0.588 and 0.731 for their feature-based classifier (LightGBM) and 0.853 and 0.834 for their fine-tuned RoBERTa model on Bundestag and House of Commons speeches, respectively, albeit on their full published test split.
We train their three feature-based classifiers using the Coh-Metrix indices as input features.
On their published split, these classifiers achieve macro-averaged F1 scores ranging from 0.739 to 0.780 for Bundestag speeches and from 0.822 to 0.830 for 
House of Commons speeches.
On our grouped splits, the corresponding scores range from 0.801 to 0.808 and from 0.826 to 0.834, respectively.
Since our evaluation covers only a subset of the texts in their evaluation, these scores are not directly comparable with the published results.

Including fusion texts as a third class yields nearly unchanged macro-averaged F1 scores of 0.793 and 0.824, respectively.
The AI-generated texts are identified with high accuracy (class-specific F1 scores of 0.964 and 0.971), whereas fusion texts are identified less reliably (0.720 and 0.756).
Fusion texts are rarely misclassified as AI-generated texts (4.5\% and 3.9\%), but approximately a quarter are misclassified as human-written texts (25\% and 24\%). 
Thus, the Coh-Metrix-based classifiers distinguish fusion texts more reliably from fully AI-generated texts than from human-written texts.
\autoref{tab:results:aigt:ghostwriter} summarizes the performance of both classification models across all eight GhostWriter domains.

Across the six other English domains, the binary detector achieves macro-averaged F1 scores ranging from 0.696 (blogs) to 0.849 (student essays).
When fusion texts are included as a third class, the macro-averaged F1 scores remain close to those of binary classification in six of the eight domains.
Substantially lower scores are observed only for blogs (0.613 vs.\ 0.696) and CNN news (0.731 vs.\ 0.799).
The sensitivity of detectors to partially AI-written speeches is examined in \autoref{sec:results:bundestag}, using the detectors developed for the Bundestag analysis.
On the two speech corpora, models using only the Coh-Metrix readability indices achieve macro-averaged F1 scores of 0.663 and 0.753, while those using only the text easability indices achieve 0.732 and 0.764, compared with 0.796 and 0.833 when using all indices under the same experimental conditions.
These results show that neither index group alone captures the full discriminative potential of the multidimensional Coh-Metrix representation.

On COLING, the detector achieves macro-averaged F1 scores of 0.870 for German news and Wikipedia texts and 0.833 for English texts (AUROC: 0.984 and 0.909, respectively).
Models using only the text easability components achieve macro-averaged F1 scores of 0.644 and 0.675, while those using only the readability indices achieve 0.567 and 0.666. Excluding only the text easability components from the full index set results in a marginal decrease in performance (0.868 and 0.828).
On the German articles of MULTITuDE, the detector achieves macro-averaged F1 scores of 0.812 for v3 and 0.700 for v1 (AUROC: 0.931 and 0.872, respectively).
Except for MULTITuDE v1, these results are comparable to those obtained on the parliamentary speeches.

The preceding results demonstrate good separability within individual corpora; we now examine cross-linguistic transfer.
On the English test texts of MULTITuDE v1, the Coh-Metrix-based detectors achieve generator-specific macro-averaged F1 scores ranging from 0.745 (\modelname{OPT-66B}) to 0.942 (\modelname{GPT-4}), while the best fine-tuned detectors reported by \citet{Macko:et:al:2023} achieve scores ranging from 0.933 to 0.998 for the same generators.
When applied to German texts, our English-trained detectors achieve lower macro-averaged F1 scores, ranging from 0.341 to 0.778, while their AUROC values range from 0.714 to 0.942.
The ranking of texts by AI-likeness thus appears to transfer across languages more reliably than the decision threshold.

We also train a single detector across all generators.
It achieves macro-averaged F1 scores of 0.587 and 0.586 on the English and German test texts, respectively.
The fine-tuned detectors of \citet{Macko:et:al:2023}, likewise trained exclusively on English texts, achieve scores ranging from 0.846 to 0.945 on English and from 0.428 to 0.645 on German.
We compare each of our detectors with the best-performing published detector on the same test texts: 
eight individual generators and all generators combined, each evaluated on English and German texts, yielding 18 comparisons.
Our detectors perform significantly worse in all 18 comparisons, with the 95\% bootstrap confidence intervals for the paired performance differences lying entirely below zero (the upper bound closest to zero is $-0.002$ for \modelname{OPT-66B} on German).
In cross-linguistic transfer, a model trained on the English GhostWriter speeches achieves an AUROC of 0.786 on the German speeches when standardization is based on the training corpus and 0.808 when each corpus is standardized separately, compared with a within-language AUROC of 0.913 for German using the 109 indices shared by both languages.
In the opposite direction, the AUROC decreases from 0.934 to 0.544 and 0.721, respectively, and the macro-averaged F1 score from 0.830 to 0.210.
Transfer between German corpora representing different genres is less successful:
from GhostWriter to MULTITuDE v3, the AUROC reaches 0.693 when standardization is based on the training corpus and 0.735 when each corpus is standardized separately, whereas transfer between the two MULTITuDE versions, which share the same genre, yields AUROC values between 0.849 and 0.893.
When applied to COLING, detectors trained on the GhostWriter speeches achieve AUROC values of only 0.689 for German and 0.559 for English.
These results indicate that the linguistic differences between AIGT and HWT are partly shared across languages within the same genre but exhibit substantial genre dependence.

\begin{figure}[!htbp]
    \centering
    \includegraphics[width=1\linewidth]{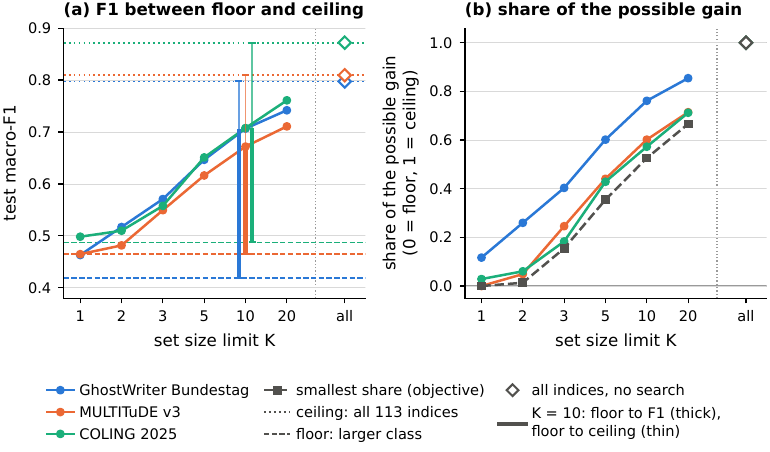}
    \caption{%
        Joint feature selection across three German AI-generated text detection corpora (GhostWriter Bundestag speeches, MULTITuDE v3 news articles, and COLING 2025 news and Wikipedia texts).
        The evolutionary search selects a shared subset of at most $k$ indices, with a separate linear SVM trained for each corpus using the selected indices (mean test performance across 30 splits: 10 grouped folds $\times$ 3 random seeds).
        (a) Test macro-averaged F1 scores for each corpus relative to its floor (dashed line: majority-class baseline) and ceiling (dotted line: all 113 indices); the brackets at $k=10$ indicate the full gap between floor and ceiling (thin) and the proportion of this gap covered by the selected subset (thick).
        (b) Proportion of the gap covered for each corpus, defined as $(\mathrm{F1}-\mathrm{floor})/(\mathrm{ceiling}-\mathrm{floor})$: for $k=10$, 76\% for GhostWriter, 60\% for MULTITuDE v3, and 57\% for COLING.
        The search maximizes the minimum of these three proportions (dashed line with square markers; 53\% at $k=10$).
        Hollow diamonds indicate performance using all indices without feature selection.}
    \label{fig:results:aigt:three_corpora}
\end{figure}

All detectors evaluated above use the full set of Coh-Metrix indices.
We now investigate the extent to which comparable detection performance can be achieved with smaller subsets of indices.
Compared with the macro-averaged F1 scores of 0.797 and 0.833 obtained using all indices for AIGT detection on German Bundestag and English House of Commons speeches, a single index yields scores of 0.648 and 0.703, respectively, while increasing the maximum subset size to ten indices improves performance to 0.739 and 0.793.
Performance scores obtained using all indices vary slightly across analyses, e.g., from 0.796 to 0.798 for Bundestag speeches, from 0.809 to 0.812 for MULTITuDE~v3, and from 0.870 to 0.872 for COLING, because they are averaged across different numbers of splits (10, 30, or 50; e.g., for MULTITuDE~v3, 10 grouped folds vs.\ the 30 splits used for evolutionary feature selection).
For individual random seeds, the mean scores range from 0.792 to 0.800.
With a shared subset of at most ten indices jointly selected across all three German corpora, the classifiers achieve macro-averaged F1 scores of 0.707 on GhostWriter, 0.672 on MULTITuDE~v3, and 0.708 on COLING, compared with 0.797, 0.809, and 0.872 when using all indices (\autoref{fig:results:aigt:three_corpora}).
The majority-class baselines already yield macro-averaged F1 scores ranging from 0.418 to 0.487 across these corpora, limiting the direct comparability of the raw performance scores.
We therefore additionally report the proportion of the performance gap between the majority-class baseline and the model using all indices that the selected subset closes:
76\% for GhostWriter, 60\% for MULTITuDE~v3, and 57\% for COLING.

We also select a subset of at most ten indices on two of the corpora and evaluate its transferability to the third corpus, which is excluded from the search (see \autoref{fig:appendix:aigt:heldout} in the appendix).
The resulting AUROC values range from only 0.536 to 0.610.
Using all indices yields only moderately better transfer performance, with AUROC values ranging from 0.584 to 0.683.
The search thus fails to identify a small subset of indices that reliably detects AIGT across genres.
In cross-linguistic transfer, subsets of indices jointly selected on the German and English GhostWriter speeches outperform the full index set when transferring from German to English (AUROC: 0.802--0.835 vs.\ 0.716) and perform nearly as well in the opposite direction (0.776--0.794 vs.\ 0.807; see \autoref{fig:appendix:aigt:cross_language} in the appendix).
On the Europarl paragraphs, where the task is to distinguish translated from original texts, all selected subsets yield below-chance performance in both transfer directions (AUROC: 0.300--0.404), indicating a systematic reversal of the ranking of original and translated paragraphs across languages.
For $k=10$, the joint search across the three German corpora selects the lexical diversity index \texttt{LDMTLDa} in all 30 splits, followed by the word concreteness index \texttt{WRDCNCc} (57\% of the splits) and the semantic overlap component \texttt{PCVERBp} (50\%).
In the linear SVMs fitted separately for each corpus, higher values of \texttt{PCVERBp} favor the AIGT class and higher word concreteness values favor the HWT class across all three corpora, whereas higher lexical diversity values favor the AIGT class in the Bundestag speeches and COLING but the HWT class in MULTITuDE.

The joint search across the two GhostWriter languages does not select any index as consistently.
The most frequently selected indices are the part-of-speech edit distance \texttt{SYNMEDpos} (43\% of the splits), the third-person narration component \texttt{PCTEMPp} (40\%), and the first-person plural pronoun index \texttt{WRDPRP1p} (37\%).
Higher values of \texttt{WRDPRP1p} and \texttt{PCTEMPp} favor the classification of texts as AI-generated or fusion texts, whereas a greater part-of-speech edit distance between sentences favors their classification as human-written texts.
The language-specific searches yield different results.
For the German speeches, the most frequently selected indices include those identified by the joint search as well as the semantic overlap between sentences (\texttt{LSASSp}, 43\% of the splits, favoring AIGT).
For the English speeches, three lexical diversity indices are among the most frequently selected (\texttt{LDVOCDa}, \texttt{LDTTRa}, and \texttt{LDMTLDa}, in 30\% to 37\% of the splits), with higher values of all three favoring AIGT.
Note that these directions reflect the signs of the coefficients in multivariate classification models rather than differences between the mean index values of human-written and AI-generated texts, and correlations among indices may affect these signs.
\autoref{tab:results:aigt:selection} lists all indices selected in at least 30\% of the splits in at least one of the searches.
In addition to the indices discussed above, these include, for the joint search across the three German corpora, LSA-based verb overlap (\texttt{SMCAUSlsa}, favoring AIGT except in COLING) and adverbial phrase density (\texttt{DRAP}, favoring HWT).
For the English speeches, they additionally include the referential cohesion component (\texttt{PCREFp}, favoring HWT), temporal cohesion (\texttt{SMTEMP}), and the second-person pronoun index (\texttt{WRDPRP2}, both favoring AIGT).
Except for \texttt{LDMTLDa} in the joint search across the three German corpora, no index is selected in more than 57\% of the splits in any search.
Thus, the predictive utility of compact index subsets contrasts with the limited selection stability of individual indices, suggesting that the linguistic distinctions between human-written and AI-involved texts can be captured by alternative feature configurations.

To characterize the direction of linguistic differences independently of the classification models, \autoref{tab:results:aigt:selection} also reports the difference between the mean index values of AI-generated and human-written texts, expressed in units of the standard deviation of the human-written texts (Glass's $\Delta$; see \autoref{tab:appendix:aigt:directions} for all indices).
For the parliamentary speeches, these differences are consistent with the signs of the model coefficients:
in both languages, AI-generated speeches exhibit a higher incidence of first-person plural pronouns ($\Delta=1.21$ in German and $1.94$ in English), higher values of \texttt{PCTEMPp} (1.86 and 1.63), and a smaller part-of-speech edit distance between sentences ($-1.44$ and $-0.99$).
In German, AI-generated speeches exhibit greater semantic overlap between sentences (\texttt{LSASSp}, $\Delta=1.60$), and in English, greater lexical diversity (\texttt{LDVOCDa}, $\Delta=2.36$; \texttt{LDTTRa}, $\Delta=1.12$), although the difference in \texttt{LDTTRa} is partly attributable to text length, as the AI-generated speeches are shorter than their human-written sources ($\Delta=-0.30$ for word count).
In the feature subsets identified by the evolutionary searches, the coefficient signs of all these indices agree with the signs of $\Delta$ in the respective corpora, whereas models using all indices assign opposite signs to two of them in most splits (\texttt{LDMTLDa} for German and \texttt{LDVOCDa} for English speeches).
Across the three German corpora, AI-generated texts use less concrete words ($\Delta$ ranging from $-1.07$ to $-0.52$) and exhibit higher values of \texttt{PCVERBp} ($0.59$ to $1.26$), whereas their lexical diversity is higher than that of human-written texts in the Bundestag speeches and COLING (\texttt{LDMTLDa}, $\Delta=0.50$ and $0.86$, respectively) but lower in MULTITuDE ($-0.91$).
Fusion texts occupy an intermediate position between human-written and AI-generated speeches:
among the indices for which AI-generated speeches differ from their human-written sources by at least 0.5 standard deviations, fusion texts exhibit differences in the same direction but of smaller magnitude for all 71 such indices in German and 66 of 70 in English, typically amounting to approximately one-quarter of the corresponding differences between AI-generated and human-written speeches (median ratios of 0.24 and 0.29, respectively).
Thus, fusion texts largely preserve the direction of the linguistic differences characteristic of fully AI-generated speeches while exhibiting substantially attenuated effect sizes.

\begin{table*}[t]
    \centering
    \small
    \caption{%
        Indices selected for AIGT detection (subset size $k \le 10$; 30 splits per search).
        Listed are all indices selected in at least 30\% of the splits of at least one of four searches: the three German corpora jointly (Three German), the German and English GhostWriter speeches jointly (Both speeches), and each speech corpus alone.
        Chosen: percentage of splits that select the index.
        Arrows: predominant sign of the linear SVM coefficient in these splits ($\uparrow$ favors AI-involved texts, $\downarrow$ human-written texts; $^*$ signs vary; $\updownarrow$ tie); Three German: one arrow per corpus (Bundestag, MULTITuDE~v3, COLING; separate classifiers); Both speeches: pooled over both languages.
        Signs are multivariate model coefficients, not mean differences.
        $\Delta$: Glass's $\Delta$, AI minus human, in standard deviations of the human-written texts (GhostWriter: AI-generated speeches vs.\ their source speeches, without fusion texts).
        $^{\circ}$: 95\% confidence interval includes zero (\autoref{tab:appendix:aigt:directions}).}
    \label{tab:results:aigt:selection}
    \footnotesize
    \setlength{\tabcolsep}{3pt}
    \begin{adjustbox}{max width=\textwidth}
        \begin{tabular}{@{}l l r r r r r r r r@{}}
            \toprule
             & & \multicolumn{4}{c}{Chosen (\%), sign} & \multicolumn{4}{c}{$\Delta$ AI $-$ human} \\
            \cmidrule(lr){3-6}\cmidrule(l){7-10}
             & & \multicolumn{1}{c}{Three} & \multicolumn{1}{c}{Both} & \multicolumn{2}{c}{Speeches alone} & \multicolumn{1}{c}{Bundes-} & \multicolumn{1}{c}{House of} & \multicolumn{1}{c}{MULTI-} & \multicolumn{1}{c}{COLING} \\
            \cmidrule(lr){5-6}
            Group & Index & \multicolumn{1}{c}{German} & \multicolumn{1}{c}{speeches} & \multicolumn{1}{c}{de} & \multicolumn{1}{c}{en} & \multicolumn{1}{c}{tag} & \multicolumn{1}{c}{Commons} & \multicolumn{1}{c}{TuDE v3} & \multicolumn{1}{c}{de} \\
            \midrule
            Descriptive & \texttt{DESWC} & 30 $\downarrow^{*}\,\downarrow^{*}\,\uparrow$ &  & 3 $\downarrow$ & 10 $\uparrow$ & $-$0.47 & $-$0.30 & 0.12 & 1.49 \\
            LSA & \texttt{LSASSp} & 3 $\uparrow\,\downarrow\,\uparrow$ & 33 $\uparrow$* & 43 $\uparrow$ & 3 $\downarrow$ & 1.60 & $-$0.61 & 0.60 & 0.13 \\
            Lexical diversity & \texttt{LDMTLDa} & 100 $\uparrow^{*}\,\downarrow\,\uparrow$ & 23 $\uparrow$* &  & 30 $\uparrow$ & 0.50 & 4.43 & $-$0.91 & 0.86 \\
            Lexical diversity & \texttt{LDTTRa} & 37 $\downarrow^{*}\,\uparrow^{*}\,\downarrow$ & 20 $\uparrow$* & 10 $\uparrow$ & 33 $\uparrow$* & 0.36 & 1.12 & $-$0.88 & $-$0.41 \\
            Lexical diversity & \texttt{LDVOCDa} & 7 $\updownarrow\,\updownarrow\,\downarrow$ & 10 $\uparrow$* & 3 $\uparrow$ & 37 $\uparrow$ & $-$0.32 & 2.36 & $-$0.93 & 0.78 \\
            Readability & \texttt{RDL2} & 3 $\downarrow\,\downarrow\,\downarrow$ & 30 $\downarrow$ & 7 $\downarrow$ & 27 $\downarrow$ & $-$1.52 & $-$3.30 & 0.35 & 0.38 \\
            Situation model & \texttt{SMCAUSlsa} & 40 $\uparrow\,\uparrow\,\downarrow$ & 17 $\uparrow$* & 13 $\uparrow$ & 10 $\uparrow$ & 1.17 & $-$1.29 & 0.64 & $-$0.63 \\
            Situation model & \texttt{SMTEMP} & 13 $\uparrow\,\uparrow\,\downarrow$ & 20 $\uparrow$ & 10 $\uparrow$ & 30 $\uparrow$ & 0.81 & 1.03 & 0.10 & $-$1.30 \\
            Syntactic complexity & \texttt{SYNMEDpos} & 30 $\downarrow\,\downarrow\,\downarrow$ & 43 $\downarrow$ & 40 $\downarrow$ & 17 $\downarrow$ & $-$1.44 & $-$0.99 & $-$0.88 & 0.13 \\
            Syntactic pattern density & \texttt{DRAP} & 40 $\downarrow\,\downarrow\,\downarrow^{*}$ & 30 $\downarrow$* & 27 $\downarrow$ & 3 $\uparrow$ & $-$1.87 & 0.34 & $-$0.44 & 0.91 \\
            Text easability & \texttt{PCREFp} & 13 $\downarrow\,\uparrow\,\downarrow$ & 23 $\downarrow$* & 13 $\downarrow$ & 33 $\downarrow$ & $-$0.78 & $-$2.23 & 0.84 & $-$0.74 \\
            Text easability & \texttt{PCTEMPp} &  & 40 $\uparrow$ & 43 $\uparrow$ & 27 $\uparrow$ & 1.86 & 1.63 & 0.16 & 0.04$^{\circ}$ \\
            Text easability & \texttt{PCVERBp} & 50 $\uparrow\,\uparrow\,\uparrow^{*}$ & 10 $\uparrow$ & 10 $\uparrow$ & 7 $\uparrow$ & 0.93 & 0.54 & 1.26 & 0.59 \\
            Word information & \texttt{WRDCNCc} & 57 $\downarrow\,\downarrow\,\downarrow^{*}$ & 13 $\downarrow$ & 13 $\downarrow$ & 13 $\downarrow$ & $-$1.07 & $-$1.20 & $-$0.52 & $-$0.69 \\
            Word information & \texttt{WRDPRP1p} &  & 37 $\uparrow$ & 33 $\uparrow$ & 27 $\uparrow$ & 1.21 & 1.94 & 0.13 & 4.08 \\
            Word information & \texttt{WRDPRP2} & 10 $\uparrow^{*}\,\downarrow\,\uparrow$ & 3 $\uparrow$ &  & 30 $\uparrow$ & $-$0.13 & 0.45 & $-$0.11 & 0.48 \\
            \bottomrule
        \end{tabular}
    \end{adjustbox}
\end{table*}

\subsection{Bundestag speeches}\label{sec:results:bundestag}

We first examine how the linguistic complexity of Bundestag speeches changes over time.
We then analyze temporal changes in their AI-likeness and finally explore the applicability of Coh-Metrix to the broader analysis of political discourse.

The speeches and reactions extracted from the XML protocols agree closely with those identified independently by \modelname{GPT-6.1-Sol} (\autoref{tab:appendix:bundestag:reliability} in the appendix):
the speaker identities match in all 600 speech units, and the speakers' own words match in 98.5\% of them.
Across the 402 interjection annotations, the reaction types match for all 480 individual reactions, and the parties identified match for 97.7\% of them.

\paragraph{Speech complexity}

\begin{figure}[!htbp]
    \centering
    \includegraphics[width=1\linewidth]{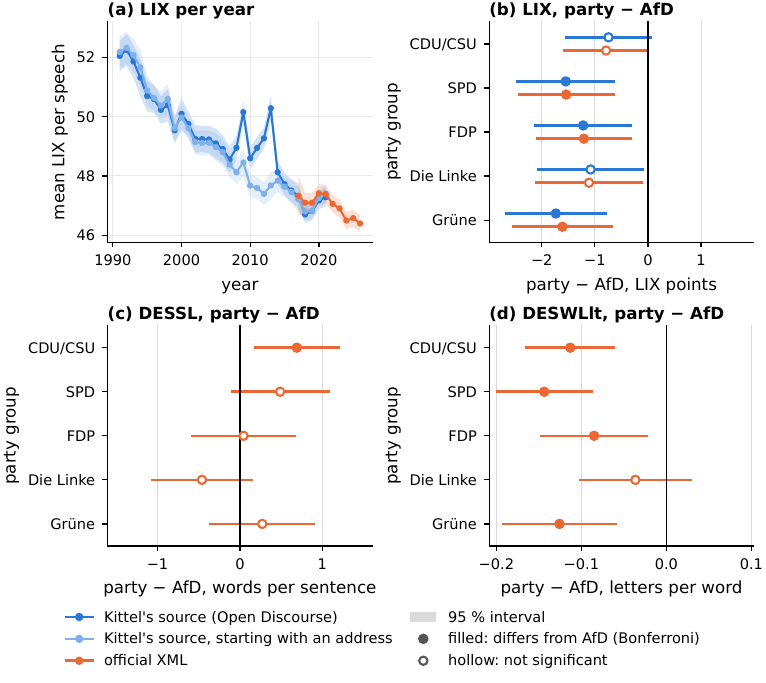}
    \caption{%
        Replication and extension of the analysis by \citet{Kittel:2025}; higher LIX values indicate greater linguistic complexity.
        (a) Annual mean LIX of Bundestag speeches in Kittel's source corpus (Open Discourse), its subset of speeches beginning with a form of address, and the corpus extracted from the official XML protocols (speeches of at least 150 words, excluding contributions by the chair; years with at least 200 speeches; 95\% confidence intervals clustered by MP).
        (b) Differences in mean LIX between each party and the AfD during the 19th legislative term, for both source corpora.
        (c, d) Corresponding differences in mean sentence length (\texttt{DESSL}, words per sentence) and mean word length (\texttt{DESWLlt}, letters per word), respectively, based on the official XML protocols.
        (b--d) Bars indicate 95\% confidence intervals clustered by MP; filled markers indicate statistically significant differences from the AfD after Bonferroni correction for five comparisons, and hollow markers indicate nonsignificant differences.}
    \label{fig:results:replication}
\end{figure}

We test whether a previously reported finding on the readability of Bundestag speeches can be reproduced using our implementation.
Our replication of \citet{Kittel:2025} confirms the decline in LIX scores in the Open Discourse corpus from the 12th to the 19th legislative term (\autoref{fig:results:replication}).
The mean LIX decreases from 51.9 in the 12th legislative term to 47.0 in the 19th, compared with approximately 50 and 46, respectively, in Kittel's study.
This corresponds to a decline of 1.5 LIX points per decade.
For the subset of Open Discourse speeches beginning with a form of address, which excludes most speeches submitted in writing for the parliamentary record, the decline is steeper, at 1.7 LIX points per decade.
The decline continues in the official XML data, with LIX decreasing by 1.2 points per decade from 2017 to 2026.
This decline is driven by the period after 2021, during which LIX decreases by 1.6 points per decade.
From 2017 to 2021, LIX increases by 1.1 points per decade, although this increase is not statistically significant ($p=0.052$).
The AfD exhibits the highest mean LIX in both corpora, but its mean LIX is significantly higher than those of only three of the five other parliamentary groups (SPD, FDP, and Grüne), with no statistically significant differences from CDU/CSU or Die Linke.
Our replication thus confirms the ranking but does not establish that the AfD differs significantly from every other parliamentary group.
Mean sentence length and mean word length (Coh-Metrix indices \texttt{DESSL} and \texttt{DESWLlt}) jointly explain 85\% of the variance in LIX, while the full set of Coh-Metrix readability indices explains 96\%.
The two indices also help explain the differences in LIX between parliamentary groups: the AfD uses longer words but not longer sentences, suggesting that its higher LIX primarily reflects lexical rather than sentence length.
The results also reveal opposing temporal trends in sentence and word length: sentences become shorter (from 17.0 to 15.3 words between 2021 and 2026, with almost the entire decrease occurring in 2025 and 2026), while words become slightly longer (by 0.06 letters, or approximately 1\%).
The aggregate LIX score obscures these contrasting trends (see \autoref{fig:appendix:kittel:lix_cohmetrix} in the appendix for an overview of the temporal changes).
Our replication thus confirms the decline in LIX and the ranking of parliamentary groups reported by \citet{Kittel:2025}, while the Coh-Metrix indices reveal differences obscured by LIX: the higher LIX of the AfD primarily reflects longer words rather than longer sentences.
Since most of the decrease in sentence length occurs in 2025 and 2026, we next investigate whether Bundestag speeches have become linguistically more similar to AI-generated texts.

\paragraph{AI-likeness of parliamentary speeches}

\begin{figure}[!htbp]
    \centering
    \includegraphics[width=1\linewidth]{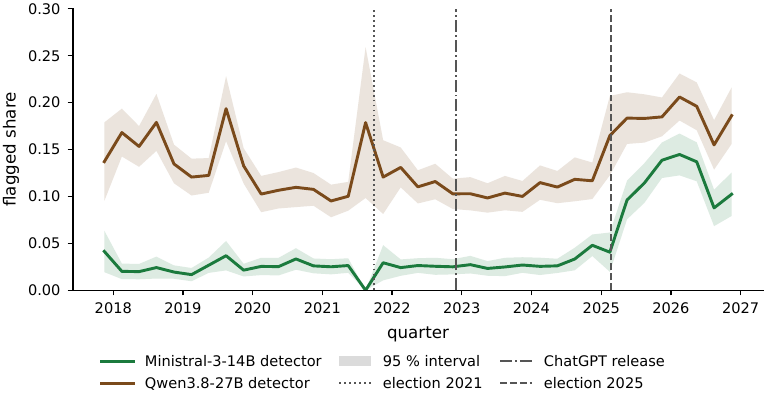}
    \caption{%
        Percentage of Bundestag speeches flagged as AI-like by quarter by detectors trained on speech versions generated by Ministral and Qwen (95\% confidence intervals clustered by MP), with vertical lines marking the federal elections on September 26, 2021, and February 23, 2025, and the release of ChatGPT on November 30, 2022.
        The corresponding within-MP analysis of changes around the two elections is shown in \autoref{fig:results:bundestag:ai_use_mps}.
        The third quarter of 2021 comprises only 84 speeches due to the summer recess and election campaign, none of which are flagged by the Ministral-based detector.}
    \label{fig:results:bundestag:ai_use}
\end{figure}

The detectors distinguish human-written speeches from their AI-rewritten and newly generated counterparts with high performance:
the Ministral-based detector achieves a macro-averaged F1 score of 0.982 (AUROC: 0.999, false-positive rate: 2.4\%), and the Qwen-based detector achieves 0.904 (AUROC: 0.969, false-positive rate: 11\%).
The detectors correctly flag 98.9\% (Ministral) and 92.8\% (Qwen) of the AI-generated versions, corresponding to their respective true-positive rates.
AI-rewritten speeches are more difficult to detect than newly generated speeches, with macro-averaged F1 scores of 0.977 and 0.987 for Ministral and 0.871 and 0.942 for Qwen, respectively.

\begin{figure}[!htbp]
    \centering
    \includegraphics[width=1\linewidth]{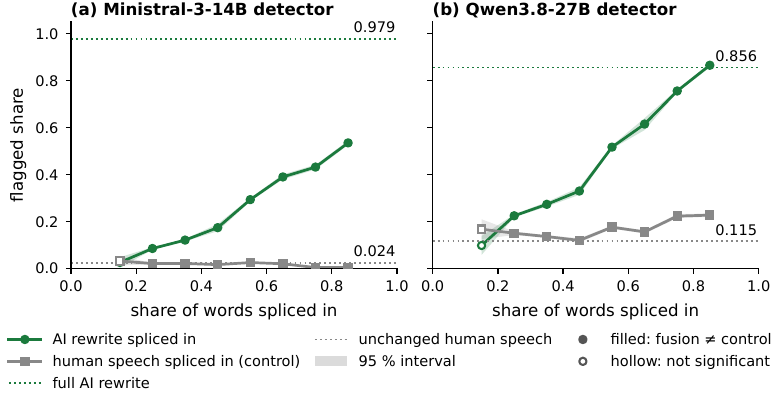}
    \caption{%
        Proportion of partially AI-written speeches flagged as AI-generated by the (a) Ministral-based and (b) Qwen-based detectors as a function of the proportion of words inserted from the AI rewrite (green; bin width of 0.1, with points plotted at bin centers), compared with control texts constructed by inserting sentences from another human-written speech by the same MP (gray).
        Dotted lines indicate the proportions flagged for unchanged human-written speeches and fully AI-rewritten speeches.
        Shaded bands indicate 95\% confidence intervals clustered by source speech; filled markers indicate statistically significant differences between the proportions of flagged fusion and control texts within a bin after Bonferroni correction for eight comparisons, and hollow markers indicate nonsignificant differences.}
    \label{fig:results:bundestag:fusion}
\end{figure}

For partially AI-written speeches, the proportion of flagged texts increases with the proportion of AI-generated content (\autoref{fig:results:bundestag:fusion}).
The Ministral-based detector flags 9.2\% to 12\% of the speeches with a target replacement proportion of 25\% (with 31\% of their words originating from the AI rewrite).
For target proportions of 50\% (58\% of the words) and 75\% (81\% of the words), the detector flags 27\% to 37\% and 49\% of the speeches, respectively.
For comparison, 98\% of the fully AI-rewritten speeches are flagged.
The detector appears to respond primarily to the AI-generated content rather than to the splicing procedure itself, as speeches incorporating parts of another human-written speech by the same MP are flagged in at most 4.1\% of cases.
The Qwen-based detector flags fusion texts more frequently than the Ministral-based detector (20\% to 80\%), but also flags a higher proportion of the human-only control texts (12\% to 23\%).
The limited sensitivity of the Ministral-based detector to partially AI-written speeches thus suggests that the observed proportion of flagged speeches may underestimate the prevalence of AI involvement when AI is used to write only parts of speeches.

\begin{table}[t]
    \centering
    \small
    \caption{%
        Percentage of speeches flagged as AI-generated by parliamentary group and legislative term (19th: October 2017 to October 2021; 20th: October 2021 to March 2025; 21st: March 25, 2025, to November 2026).}
    \label{tab:results:bundestag:parties}
    \begin{tabular}{l rrr rrr}
        \toprule
         & \multicolumn{3}{c}{Ministral} & \multicolumn{3}{c}{Qwen} \\
        \cmidrule(lr){2-4}\cmidrule(lr){5-7}
        Party & 19th & 20th & 21st & 19th & 20th & 21st \\
        \midrule
        AfD       & 4.2 & 4.5 & 18 & 22 & 17 & 27 \\
        CDU/CSU   & 1.4 & 2.2 & 9.5 & 13 & 11 & 20 \\
        Die Linke & 3.3 & 3.6 & 18 & 11 & 6.9 & 17 \\
        FDP       & 3.6 & 3.4 & --  & 12 & 10 & -- \\
        Grüne     & 2.5 & 1.7 & 7.6 & 8.0 & 8.8 & 8.8 \\
        SPD       & 1.5 & 2.7 & 9.9 & 9.4 & 11 & 15 \\
        \bottomrule
    \end{tabular}
\end{table}

From 2018 to 2024, the proportions of speeches flagged as AI-generated remain close to the respective false-positive rates of the two detectors, ranging from 2.0\% to 3.3\% for Ministral and from 10\% to 15\% for Qwen.
\autoref{fig:results:bundestag:ai_use} shows the temporal evolution of these proportions.
No discernible change coincides with the release of ChatGPT at the end of 2022.
In 2025, the proportions increase for both detectors, reaching 12\% for Ministral and 18\% for Qwen, and remain at similarly elevated levels in 2026 (12\% and 19\%, respectively).
As the format of the XML protocols remains unchanged across the 2025 election, this increase cannot readily be attributed to a change in the data format.
After adjusting for the false-positive and true-positive rates of the respective detectors, the estimated proportions of AI-like speeches in 2025 and 2026 amount to approximately 9\%--10\% for Ministral and 8\%--9\% for Qwen, compared with approximately 0\% before 2025.
During the 21st legislative term, the proportion of speeches flagged by the Ministral-based detector varies across parliamentary groups, ranging from 7.6\% (Grüne) to 18\% (AfD and Die Linke).
The proportions also differ across parliamentary groups before 2025, amounting, for example, to 4.2\% for the AfD and 1.4\% for the CDU/CSU during the 19th legislative term.
By the 21st legislative term, these proportions increase to 18\% and 9.5\%, respectively.
\autoref{tab:results:bundestag:parties} provides a breakdown by parliamentary group for the 19th through 21st legislative terms.

\begin{figure}[!htbp]
    \centering
    \includegraphics[width=1\linewidth]{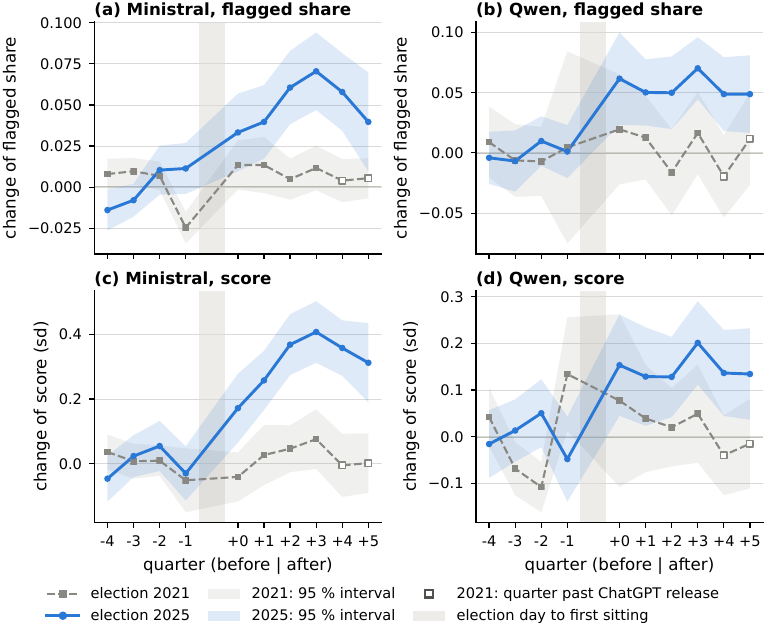}
    \caption{Within-MP changes in AI-likeness before and after the federal elections of 2021 (gray) and 2025 (blue), measured using detectors trained on texts generated by Ministral (a, c) and Qwen (b, d).
    (a, b) Changes in the proportion of speeches flagged as AI-generated; (c, d) changes in detector scores, expressed in units of the standard deviation of scores for human-written speeches from October 2017 to December 2021.
    Changes are estimated relative to each MP's mean across the four quarters preceding the respective election, controlling for MP and topic.
    Quarters comprise 91 days and are counted backward from election day ($-4$ to $-1$) and forward from the constituent sitting of the new Bundestag ($+0$ to $+5$); the shaded gap represents the period between these two events.
    Only MPs who delivered at least one speech in both the year preceding the election and the first year following it are included (95\% confidence intervals based on two-way clustering by MP and sitting day).
    Hollow squares indicate quarters following the 2021 election that extend beyond the release of ChatGPT on November 30, 2022.
    Differences between the changes observed around the two elections are reported in \autoref{sec:results:bundestag}.}
    \label{fig:results:bundestag:ai_use_mps}
\end{figure}

The increase in the proportion of AI-like speeches coincides with the 2025 federal election, which also brought changes in the composition of the Bundestag and the formation of a new government.
In the within-MP comparison (see \autoref{fig:results:bundestag:ai_use_mps}), the proportion of speeches flagged by the Ministral-based detector increases by 0.2 percentage points around the 2021 election and by 5.4 percentage points around the 2025 election.
For the Qwen-based detector, the corresponding increases are 0.6 and 5.7 percentage points.
Thus, the increase in the proportion of flagged speeches is greater around the 2025 election than around the 2021 election by 5.2 percentage points (Ministral, $\pm 2.0$) and 5.1 percentage points (Qwen, $\pm 2.8$), respectively (both $p<0.001$).
For the Ministral-based detector, the mean detector score across all speeches also increases more around the 2025 election than around the 2021 election (by 0.31 SD, $p<0.001$).
For the Qwen-based detector, however, the mean score already increased around the 2021 election, and the difference between the increases is not statistically significant (0.07 SD, $p=0.16$).

\textit{Do these linguistic changes follow the direction of the differences between AI-generated and human-written texts?}
Around the 2025 election, within-MP changes in index values are positively correlated with the differences between AI-generated and human-written texts (Spearman's $\rho=0.40$ and $0.27$ for Ministral and Qwen, respectively), whereas around the 2021 election, these correlations are negative ($\rho=-0.28$ and $-0.24$, respectively).
After Bonferroni correction for 109 comparisons, 22 indices exhibit significant within-MP changes around the 2025 election and eight around the 2021 election, based on 370 and 427 returning MPs, respectively.
Of these 22 indices, twelve change in the direction of the differences between AI-generated and human-written speeches for both LLMs: the same MPs use rarer and longer words, more nouns and adjectives, fewer adverbs and adverbial phrases, denser noun phrases, and less variable sentence lengths, and exhibit greater temporal cohesion, higher values of the third-person narration component, and a higher incidence of first-person plural pronouns.
The latter exhibit the largest standardized change ($+0.17$ SD, 95\% CI $[0.11, 0.24]$).
Nine indices change in the opposite direction: MPs use more connectives and causal verbs, exhibit less syntactic left embeddedness, and produce shorter sentences.
Mean sentence length decreases by 0.09 SD (95\% CI $[0.05, 0.12]$, $p<0.001$), corresponding to approximately 0.45 words per sentence, whereas the LLMs produce longer sentences when generating speeches from scratch (17.95 and 18.16 words for Ministral and Qwen, respectively, compared with 16.58 for human-written speeches) and slightly shorter sentences when rewriting them (16.40 and 16.03 words, respectively).
The results remain essentially unchanged when contributions made during government question time are included.
Including these contributions, the Ministral-based detector flags 11\% of the speeches in 2025, compared with 12\% when they are excluded.
With government question time included, the difference in the increases in flagged proportions around the two elections is 4.9 percentage points for Ministral and 4.5 percentage points for Qwen, compared with 5.2 and 5.1 percentage points, respectively, when these contributions are excluded.

Speeches exceeding 1200 words, a length range in which all training texts were AI-generated, are flagged by the Qwen-based detector in 51\% of cases, compared with 12\% for shorter speeches, whereas the corresponding proportions for the Ministral-based detector are 2.6\% and 4.6\%.
Excluding speeches exceeding 1200 words, the within-MP increases in the proportions of flagged speeches around the 2025 election amount to 5.5 percentage points for Ministral and 4.9 percentage points for Qwen, compared with 5.4 and 5.7 percentage points, respectively, when these speeches are included (both $p<0.001$).
When controlling for speech length in the comparisons before and after the elections, the difference between the changes around the two elections remains unchanged for Ministral and decreases by approximately 10\% for Qwen (both $p<0.001$), while the continuous detector scores for Qwen again exhibit no statistically significant difference between the changes around the two elections.

We find no evidence of linguistic convergence among parliamentary groups since 2025.
The median dispersion of parliamentary group means ranges from 0.15 to 0.19 SD in every year from 2018 to 2026 and remains essentially unchanged in 2025 and 2026 compared with 2018--2024 ($+0.002$ SD, 95\% CI $[-0.026, 0.037]$).
Likewise, the dispersion among MPs within parliamentary groups, ranging from 0.44 to 0.46 SD, shows no significant change ($+0.002$ SD, 95\% CI $[-0.011, 0.022]$).
Overall, these results indicate that Bundestag speeches have become more AI-like since 2025, even within individual MPs, whereas no comparable change coincides with the release of ChatGPT.
Note, however, that the detectors measure linguistic similarity to AI-generated texts rather than actual AI authorship.
The observed increase in AI-likeness may therefore also reflect other changes in speechwriting practices, such as changes in speechwriting staff following the formation of a new government.
The increase in AI-likeness is thus not accompanied by evidence of linguistic homogenization, either across parliamentary groups or among MPs within them.

\begin{figure}[!htbp]
    \centering
    \includegraphics[width=\linewidth,height=0.85\textheight,keepaspectratio]{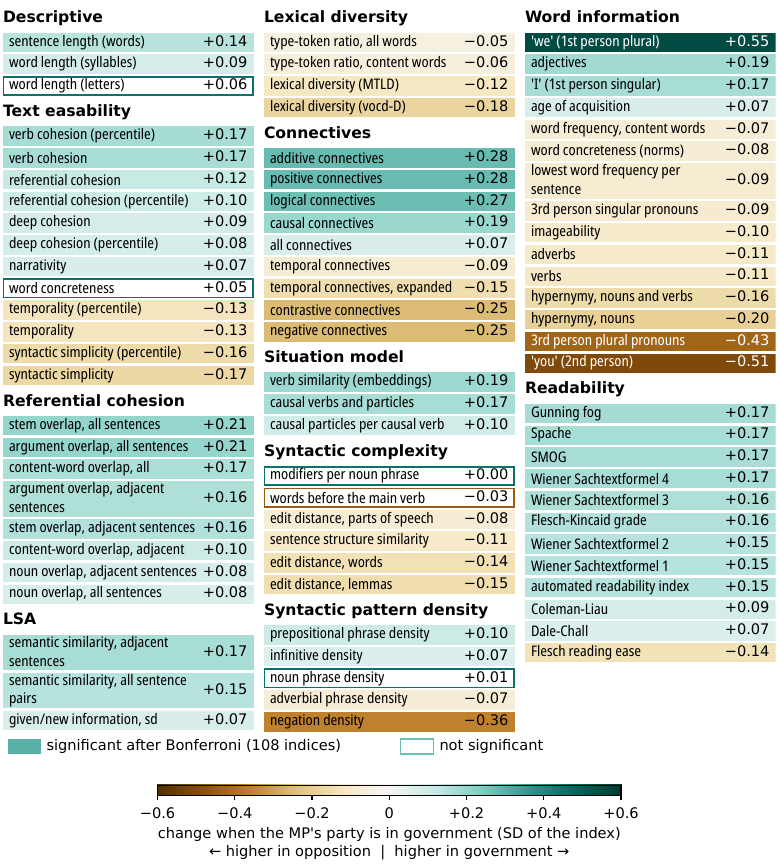}
    \caption{%
        Within-MP differences in Coh-Metrix indices between government and opposition roles, expressed in units of the standard deviation of the respective index (fixed effects for MP, topic, and quarter; controlling for the log number of words; standard errors clustered by MP and sitting day).
        Green indicates higher values in government, brown higher values in opposition; the number in each tile is the estimated coefficient.
        Shown are all 75 indices exhibiting significant differences after Bonferroni correction for 108 comparisons (filled tiles) and the five of the 24 key indices that do not exhibit significant differences (white tiles with colored outlines).
        Indices are grouped by Coh-Metrix index group and sorted by their estimated coefficients within each group.}

    \label{fig:results:bundestag:government}
\end{figure}

\begin{figure*}[!htbp]
    \centering
    \includegraphics[width=1\linewidth]{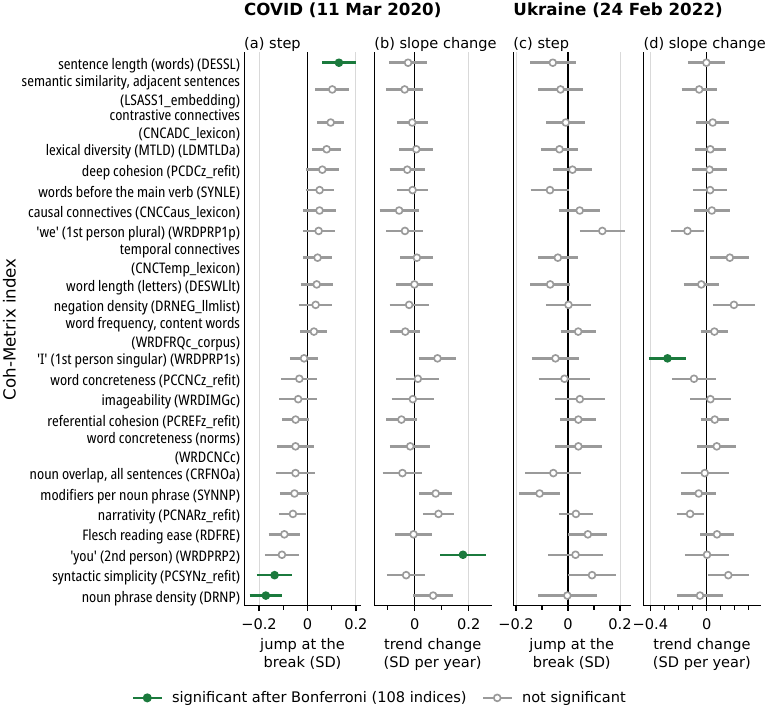}
    \caption{%
        Crisis-related linguistic changes: immediate level changes (step) and changes in annual trends (slope) for 24 key Coh-Metrix indices at the WHO pandemic declaration on March 11, 2020 (a, b), and the onset of Russia's full-scale invasion of Ukraine on February 24, 2022 (c, d).
        A separate interrupted time series model is fitted for each crisis and index, controlling for MP and topic.
        Level changes are expressed in units of the standard deviation of the respective index (SD), and slope changes in SD per year (post-break slope minus pre-break slope).
        Bars indicate 95\% confidence intervals clustered by MP and sitting day; filled markers indicate statistical significance after Bonferroni correction for 108 comparisons.
        Indices are sorted by their estimated level changes at the pandemic declaration.}
    \label{fig:results:bundestag:covid}
\end{figure*}

\paragraph{Political language}

Beyond the analysis of AI-likeness in Bundestag speeches, we examine how MPs' linguistic behavior relates to their roles in government and opposition, parliamentary reactions, and political crises.
The same MPs speak differently depending on whether their parliamentary group is in government or opposition (\autoref{fig:results:bundestag:government}):
the largest linguistic changes concern pronoun use and negation.
When their parliamentary group is in government, MPs use more first-person plural pronouns (\enquote{we}, $+0.55$ SD), whereas in opposition, they use more second-person pronouns (\enquote{you}, $+0.51$ SD), more third-person plural pronouns ($+0.43$ SD), and more negation ($+0.36$ SD).
Overall, 75 of the 108 Coh-Metrix indices exhibit statistically significant changes (88 when standard errors are clustered by parliamentary group and quarter).
When contributions made during government question time are included, 76 indices exhibit significant changes.
Regarding parliamentary reactions, applause from the speaker's own parliamentary group is associated with shorter sentences (0.36 fewer instances of applause per one-SD increase in mean sentence length, compared with a mean of 5.5 instances per speech).
Overall, applause from the speaker's own parliamentary group is significantly associated with 64 of the 108 Coh-Metrix indices.
Applause from other parliamentary groups is significantly associated with fewer indices (19 of 108).
These associations are sensitive to the inclusion of contributions made during government question time: the number of significant indices increases to 30, and the coefficient estimates from the two analyses correlate at $r=0.70$.
Heckling from other parliamentary groups is significantly associated with 94 of the 108 indices, with the strongest association observed for second-person pronouns: a one-SD increase in the incidence of \enquote{you} is associated with 1.2 additional instances of heckling, compared with a mean of 4.7 per speech.
Laughter is significantly associated with 49 of the 108 indices.
Descriptively, applause comes predominantly from the speaker's own parliamentary group and follows coalition alignments, whereas heckling occurs primarily across political camps (see \autoref{fig:appendix:bundestag:reactions} in the appendix).
AfD speakers receive an average of approximately 0.01 instances of applause per speech from each of the other parliamentary groups.

Finally, we examine linguistic changes in Bundestag speeches around major crises (see \autoref{fig:results:bundestag:covid}).
At the WHO's declaration of COVID-19 as a pandemic, 20 of the 108 indices exhibit significant level changes, including an increase in mean sentence length ($+0.13$ SD).
However, more indices exhibit significant changes when alternative break dates in January and February 2020 are considered, suggesting that the observed changes are not specific to the date of the pandemic declaration.
When contributions made during government question time are included, the estimates for COVID-19 correlate with those obtained without these contributions at $r=0.99$ for level changes and $r=0.98$ for changes in temporal trends.
The quarterly means further indicate that a single structural break does not adequately capture the temporal developments:
mean sentence length increases in 2020 and decreases steadily from 2023 onward (see \autoref{fig:appendix:bundestag:series} in the appendix).
At the onset of Russia's invasion of Ukraine, no index exhibits a significant level change, and only one exhibits a significant change in trend (a decline in the incidence of first-person singular pronouns, $-0.28$ SD per year).
When contributions made during government question time are included, the corresponding estimates correlate with those obtained without these contributions at $r=0.96$ for level changes and $r=0.98$ for changes in temporal trends.
However, this analysis covers only nine months following the invasion.
For the median index, the minimum detectable effect is 0.11 SD for a level change and 0.18 SD per year for a change in trend.

Beyond AI-likeness, the Coh-Metrix indices thus reveal how the linguistic behavior of individual MPs varies with their roles in government and opposition and which linguistic characteristics of speeches are associated with parliamentary reactions.
For the two crises, however, we find no clear evidence of crisis-specific linguistic changes.

\section{Discussion}\label{sec:discussion}

Our results demonstrate the predictive utility of Coh-Metrix indices for detecting AI-generated texts.
We reimplemented Coh-Metrix to provide an extensible, open-source framework for future development and first evaluated the validity of our implementation (RQ1).
In the direct comparison with the original software, only 18 of the 106 original indices exhibit either a correlation of $r\geq 0.9$ or identical constant values, leaving 88 indices with lower correlations or noncomparable outputs.
\Autoref{sec:appendix:implementation} provides a detailed account of the implementation of each index and its deviations from the original.
Overall, our implementation largely reproduces the original results where both implementations use the same operationalization, with the largest discrepancies occurring where linguistic resources have been replaced or index definitions have been modified, while differences in preprocessing primarily affect indices computed over sentence pairs.

The 15 indices with $r\geq 0.9$ primarily capture counts, lengths, and lexical diversity, which are operationalized identically or very similarly in both implementations:
these include word count, sentence length, word length in syllables and letters, the type--token ratio of all words, the MTLD measure of lexical diversity~\cite{McCarthy:Jarvis:2010}, the incidence of first-person plural, second-person, and third-person plural pronouns, the incidence of negation, the number of modifiers per noun phrase, and the Flesch and Flesch--Kincaid readability formulas, which are derived from word, sentence, and syllable counts.
The incidence of adjectives and adverbs ($r=0.86$ and $0.87$, respectively) and word familiarity based on the same MRC ratings \citep{Wilson:1988} ($r=0.84$) also exhibit relatively high correlations, with the remaining discrepancies presumably arising primarily from differences in part-of-speech tagging.

The largest discrepancies arise from the replacement of linguistic resources and differences in the operationalization of index definitions (\autoref{sec:methods:adaption:resources}).
Some of these changes are necessitated by the lack of publicly available original resources, while others reflect closer adherence to published definitions or better agreement with gold-standard annotations.
Further discrepancies arise from approximations in our implementation or cannot be explained on the basis of the published descriptions of the original implementation.

The original implementation obtains word frequencies from CELEX and measures semantic similarity using an LSA space trained on the non-public TASA corpus.
For word frequencies, we use the freely available SUBTLEX norms, which predict word processing times better than older frequency norms, including CELEX~\cite{Brysbaert:New:2009}.
This resource substitution also lowers the L2 readability scores (\texttt{RDL2}), whose formula incorporates word frequency, from a mean of 19.4 to 3.1.
For the LSA indices, we use static word embeddings, representing each sentence by the unweighted arithmetic mean of its word vectors.
The resulting indices correlate with their original counterparts at $r=0.46$ for the semantic similarity of adjacent sentences and $r=0.48$ for that of all sentence pairs.
For age of acquisition and concreteness, we replace the MRC ratings with norms providing broader lexical coverage: they cover 76\% and 87\% of the word tokens in the CLEAR corpus, compared with 8\% and 71\%, respectively, for the MRC ratings.
The replacement norms also differ in their measurement scales, as illustrated by the distributions in \autoref{fig:results:original_dist}: for example, our age-of-acquisition ratings are expressed in years, whereas the original implementation uses the MRC scale ranging from 100 to 700.

For the connective indices, we count occurrences of entries in the DiMLex-Eng lexicon only when the syntactic analysis supports a connective reading, achieving a precision of 0.835 and a recall of 0.920 against the gold-standard connective annotations of the GUM corpus.
The original implementation identifies almost twice as many connectives (88 vs.\ 47 per 1,000 words), possibly because it also counts non-connective uses of these lexical items, and the correlations between the connective indices range from $r=0.10$ to $0.55$.
For left embeddedness (\texttt{SYNLE}), we follow the example provided by \citet{Graesser:et:al:2011}, counting the words preceding the lexical verb, including auxiliaries, and our counts agree with those derived from the gold-standard syntactic trees of two English treebanks in 92\% of the sentences.
Our values are higher on average than those of the original implementation (3.5 vs.\ 2.8 words) and correlate only moderately with them ($r=0.70$), even when restricting the comparison to texts for which both implementations produce identical sentence segmentations.
This suggests that the original implementation may terminate the count at an earlier word, such as an auxiliary.
For the phrase density indices, our implementation identifies phrases based on dependency trees in both languages rather than the constituency trees used by the original parser, yielding correlations ranging from $r=0.50$ to $0.69$.

For causal and intentional verbs, our implementation relies on an approximation:
we count verbs associated with selected WordNet synsets and their hyponyms, such as the synset for \textit{cause} for causal verbs and those for \textit{intend} and \textit{plan} for intentional verbs.
This list contains verbs about intending rather than intentional actions themselves, and in a hand count it found only 1 of 266 intentional actions.
The causal verb index (\texttt{SMCAUSv}) and the intentional verb index (\texttt{SMINTEp}) exhibit virtually no correlation between the two implementations ($r=0.05$ and $0.00$, respectively), suggesting that the original implementation identifies these semantic verb classes differently.

For three further indices, the discrepancies cannot be explained on the basis of the published descriptions of the original implementation, and our operationalizations may differ from the original ones.
For verb overlap (\texttt{SMCAUSwn}), our implementation requires verbs to share at least one WordNet synset, whereas the original implementation yields values approximately six times as high on average (mean: 0.48 vs.\ 0.08; $r=0.06$).
The original implementation may also establish overlap between verbs with semantically related rather than identical WordNet senses.
For noun hypernymy (\texttt{WRDHYPn}), our implementation selects the sense with the greatest depth in the WordNet hypernym hierarchy for each noun, whereas the original implementation yields lower values on average (mean: 6.3 vs.\ 7.8; $r=0.13$), which would be consistent with averaging hypernym depths across senses.
For expanded temporal connectives (\texttt{CNCTempx}), our implementation counts temporal connectives used in non-conjunctive functions, such as \textit{then}.
The original implementation yields considerably higher values on average (8.6 vs.\ 2.9 per 1,000 words), with a negligible negative correlation ($r=-0.10$), suggesting that it may use a different inventory of temporal connectives or different criteria for identifying them.

Six of our refitted text easability components retain their original labels, whereas two are renamed because their loading patterns do not adequately reflect the original constructs:
the temporality component (\texttt{PCTEMP}) is characterized primarily by high loadings of third-person pronoun indices and is therefore renamed third-person narration, while the component of verb cohesion (\texttt{PCVERB}), whose marker indices (\texttt{SMCAUSwn}, \texttt{SMCAUSlsa}) correlate only weakly with their original counterparts, is renamed semantic overlap.

Our preprocessing tools differ from those of the original implementation, affecting indices in 7 of the 11 index groups (\autoref{tab:results:original:causes}).
These differences primarily reduce agreement for indices computed over sentence pairs, largely due to the characteristics of the texts used for comparison.
The texts consist of short answers written by language learners, several of which contain run-on sentences with clauses joined by commas or without intervening sentence-final punctuation.
Our sentence segmentation identifies more sentences than the original software in 7 of the 67 texts, 4 of which are treated as single sentences by the original implementation, which consequently returns 0 (or $-2$ for \texttt{SMTEMP}) for every index computed over sentence pairs.
Given that only 31 texts contain two or more sentences, these 4 texts substantially reduce the correlations.
When restricting the comparison to the 60 texts for which both implementations identify the same number of sentences, 25 rather than 15 indices reach $r\geq 0.9$.
For the 20 indices over sentence pairs other than the text easability components, the median correlation rises from 0.66 to 0.85.
For the 20 indices computed over sentence pairs, excluding the text easability components, the median correlation increases from 0.66 to 0.85.
For example, the noun overlap index for adjacent sentences (\texttt{CRFNO1}) then yields values identical to those of the original implementation, up to rounding to three decimal places, while the temporal cohesion index (\texttt{SMTEMP}) reaches $r=0.85$ rather than $0.04$.
These results illustrate that discrepancies between implementations may reflect differences in preprocessing and the handling of undefined values rather than differences in the operationalization of the linguistic constructs themselves.

For eight indices, no correlation can be computed because at least one of the implementations returns a constant value or no value across all texts.
Three of these indices yield identical constant values in both implementations, whereas the discrepancies for the remaining five appear to reflect characteristics of the comparison texts or the behavior of the original software.
For example, the original implementation returns 0 for the incidence of third-person singular pronouns (\texttt{WRDPRP3s}) in all texts, although 35 of them contain \textit{it} or \textit{its}, and likewise returns 0 for \texttt{LDVOCD} across all texts, all of which contain fewer than 100 words.

For comparisons with studies using the original software, the indices that exhibit sufficiently close agreement can therefore be used directly.
The remaining indices operationalize their respective constructs using different resources or rules, so their values should be compared only across texts and corpora processed with the same version of our implementation, rather than directly with published Coh-Metrix norms.
Since our implementation is based on the DUUI NLP framework, in which each preprocessing tool constitutes a separate component (\autoref{sec:methods:adaption:architecture}), individual tools can be replaced without modifying the Coh-Metrix component, e.g., by replacing wtpsplit with spaCy for sentence segmentation.
Users can thus adapt the preprocessing pipeline to the linguistic characteristics of their texts, such as run-on sentences in learner texts, or assess the sensitivity of their results to alternative preprocessing tools.
However, as the comparison with the original implementation demonstrates, replacing preprocessing tools can affect the resulting index values, so values obtained using different pipelines should not be compared directly without establishing their comparability.

For German, no original Coh-Metrix implementation exists, so direct validation against the original software is possible only for the English version.
For German, we therefore rely on two corpora of simple and standard news that we compiled, in which the distinction between simple and standard language is determined by the editorial decisions of the broadcasters rather than by our linguistic measures (\autoref{sec:methods:validation}).
Plain or Simple German (\textit{Einfache Sprache}) is a simplified variant of German for which no generally accepted set of rules exists~\cite{Madina:et:al:2023}, so the simplification of the news editions reflects the editorial practices of the respective broadcasters.
The Coh-Metrix indices distinguish simple from standard news almost perfectly in both corpora, even when the \textit{tagesschau} transcripts are truncated to approximately the same length (\autoref{sec:results:validation}).
Much of this separation can already be achieved using length-related indices and, in the length-controlled transcripts, primarily through the number of sentences:
the simplified editions use shorter sentences and shorter, more frequent words.
This is expected, since text simplification addresses both vocabulary and grammatical structures~\cite{Madina:et:al:2023}, and sentence and word length have long been central to readability formulas.
\citet{Weiss:Meurers:2018} even note that the adaptation of texts to their intended audience may be limited to adjustments in text, sentence, and word length.
For validation purposes, near-perfect classification alone would therefore not establish that the indices capture linguistic distinctions beyond length-related properties.

The results for the individual index groups demonstrate that they do.
Each index group alone distinguishes the editions well above chance, and the text easability components, which integrate information from multiple linguistic levels, significantly outperform the length-related indices in both corpora.
The differences between the editions thus extend beyond sentence and word length to vocabulary, syntactic structures, and intersentential cohesion, consistent with the multidimensional adaptation reported by \citet{Weiss:Meurers:2018} for German news and magazines targeting children.
Only the connective indices exhibit substantially lower discriminative performance on the \textit{Deutschlandfunk} news items, suggesting that the editors modify explicit cohesive relations between sentences less systematically than the linguistic structures of the sentences themselves.
Our results for \textit{tagesschau} are comparable to those of \citet{Weiss:Meurers:2018}, who also distinguish the 8 p.m. edition almost perfectly from the children's news program \textit{logo!} using 400 linguistic complexity measures.
In contrast, our corpus comprises the standard and plain-language editions of the same broadcaster on the same broadcast dates, and our results demonstrate that near-perfect separation persists when transcript length is controlled, using an open-source implementation that provides a largely shared inventory of indices for English and German.

Which individual indices best distinguish the editions depends on the corpus:
readability formulas for the written \textit{Deutschlandfunk} news items, which vary in length and topic, and lexical diversity indices for the length-controlled \textit{tagesschau} transcripts, in which the plain-language edition exhibits greater lexical repetition.
A single index or readability formula can thus distinguish the editions with high accuracy within a given corpus, but it does not reveal the full range of linguistic differences, and the most informative index varies across corpora.
The full set of indices reveals the linguistic levels at which the editions differ, illustrating the value of the multilevel view of text that motivates our implementation.
Both corpora contrast two levels of text difficulty within a single genre and thus demonstrate that the indices capture substantial differences in difficulty, but not how sensitively they distinguish finer gradations of difficulty.

To address this limitation, we consider published benchmarks that provide graded difficulty levels, scores assigned by teachers and trained raters, and learner texts in both languages.
These benchmarks complement the comparison with the original software.
Although many of our indices yield values that differ from those of the original implementation, the full set of indices predicts text difficulty and learner proficiency as well as the most comparable published feature sets and, on OneStopEnglish, achieves performance comparable to that of a neural model (\autoref{tab:results:benchmarks}).
The replacement of resources and the modification of index definitions thus affect individual index values without compromising the overall predictive utility of the index set relative to comparable published approaches.
For users, this means that the indices are empirically validated for modeling text difficulty and learner proficiency, although their numerical values should be interpreted within the context of our implementation rather than directly against published Coh-Metrix norms.
The results also support the predictive validity of the German implementation: the indices predict the CEFR levels of the MERLIN learner texts well and the reading ease scores of the translated CLEAR excerpts almost as well as those of the English originals.
This provides initial evidence of cross-linguistic comparability in the measurement of text difficulty, which we examine more systematically in RQ2 below.

The comparison with the readability formulas reveals the extent to which text difficulty is associated with linguistic properties beyond length.
The formulas, which primarily combine measures of sentence and word length, capture much of the variation in difficulty among texts selected, written, or rewritten for particular reading levels, as in CLEAR, OneStopEnglish, and, as discussed above, the simple German news.
In contrast, they capture only a small proportion of the differences in learner proficiency reflected in the ELLIPSE essays (\autoref{tab:appendix:benchmarks:featuresets}).
When authors adapt texts to their intended readers, shortening sentences and words appears to be a particularly effective strategy, which may explain why simple and standard texts are readily distinguishable.
Learner proficiency, by contrast, is also reflected in lexical, syntactic, and cohesive properties that are more directly captured by the other Coh-Metrix indices.
This may partly reflect the relatively limited variation in sentence and word length among essays written by students at similar grade levels.
A multilevel approach to measuring linguistic complexity is therefore particularly informative when length-related properties alone cannot adequately account for differences in text difficulty or learner proficiency.

The text easability components summarize the linguistic properties captured by the indices along eight dimensions but provide little additional predictive utility:
excluding them barely affects performance on any benchmark, while using them alone yields consistently lower performance than using the full set of indices.
The components are thus useful for describing and comparing texts along a few interpretable dimensions, whereas prediction benefits from the more fine-grained representation provided by the individual indices.

The additional benchmarks demonstrate the predictive utility of the indices beyond text difficulty.
Although Coh-Metrix was not designed specifically for these tasks, models based on its indices achieve performance comparable to that of task-specific feature sets, such as the LIWC features used for deceptive review detection~\cite{Ott:et:al:2011}.
They even outperform the most comparable published feature sets for translation detection in German and automated essay scoring (\autoref{tab:results:benchmarks:additional}).
As expected, models based on $n$-grams or fine-tuned language models achieve higher scores, as these tasks also depend on text-specific content and lexical choices that are not directly represented by the indices.
Our Coh-Metrix implementation thus primarily characterizes how a text is written rather than what it says, providing an interpretable representation across linguistic levels, tasks, and languages, which we subsequently use to characterize AIGT.

Our answer to RQ1 is thus twofold:
(1) on the 67 learner texts, our implementation closely reproduces the original Coh-Metrix primarily for indices based on counts, lengths, and lexical diversity (15 of the 106 indices with $r\geq 0.9$), while discrepancies for other indices largely reflect resource substitutions, differences in operationalization, and preprocessing;
(2) validation on texts of known difficulty and on published benchmarks demonstrates that the indices capture differences in text difficulty and learner proficiency in both languages (\autoref{sec:results:validation}).

Across the two languages, the indices rely partly on different linguistic resources, such as WordNet and GermaNet, and operate on different linguistic structures.
This raises the question of the extent to which corresponding indices measure the same linguistic properties in English and German (RQ2).

The comparison of corresponding texts in both languages indicates that the two implementations largely capture the same linguistic properties.
Although no index ranks the texts identically in English and German, the cross-linguistic correlations reach a substantial proportion of their estimated ceilings imposed by inter-translation variability, and they cannot be explained by the similar lengths of source texts and their translations alone.
Part of the remaining discrepancy may reflect systematic translation effects shared by the machine translation models, which cannot be identified through comparisons between their translations.
If so, the cross-linguistic correspondence between the indices may be stronger than our results indicate.
The interrelationships among the indices are also largely preserved across languages, partly because several indices are derived from the same underlying counts, and for most indices, the strongest cross-linguistic correlation is with their corresponding index.
A text and its translation are therefore characterized by similar multidimensional linguistic profiles.
However, a similar ordering of texts does not imply numerical comparability of index values, since the two implementations rely on different resources and the languages differ in their structure.
Cross-linguistic studies should therefore consider the relative position of a text within its language-specific reference distribution, e.g., by standardizing index values separately for each language.
Our experiments on AIGT detection show that such relative linguistic representations also facilitate comparisons between texts that are not translations of one another (\autoref{sec:results:aigt}).
A detector trained on parliamentary speeches in one language and applied to speeches in the other performs better when index values are standardized separately for each language than when standardization is based on the training language alone.
In the latter case, systematic cross-linguistic differences in index distributions remain unaccounted for, and transfer from German to English performs only slightly above chance (AUROC: 0.544).
Language-specific standardization instead represents each speech relative to its language-specific reference distribution and improves transfer in both directions, although performance remains below that of within-language classification.
Thus, although the numerical values of the indices differ across languages, the relative linguistic position of a text within its language is partly preserved across languages.
Subsets of indices jointly selected across both languages transfer better from German to English than the full index set, suggesting that cross-linguistic studies may benefit from selecting indices with shared predictive utility.

The degree of cross-linguistic correspondence of an index appears to depend partly on its underlying linguistic resources.
Most index groups attain similar proportions of their estimated ceilings imposed by inter-translation variability.
The readability formulas and descriptive indices, which rely primarily on sentence and word length and are largely independent of lexical resources, come closest to their respective ceilings.
The most notable exception is the situation model group, whose indices of causal, intentional, and temporal relations rely on lexical inventories constructed differently for the two languages.
Other indices relying on lexical resources, such as the word frequency and psycholinguistic rating indices in the word information group, exhibit high cross-linguistic correlations, suggesting that the lower correlations arise not from the use of lexical resources per se but from differences in their construction.
The comparison of index groups alone does not identify the underlying cause, but a small-scale manual inspection of CLEAR excerpts and their translations identifies the same causal and intentional events in both languages despite differences in the corresponding verb counts.
This suggests that the lexical inventories capture these events only partially and inconsistently across languages, as discussed above for English intentional verbs.
The situation model indices also exhibit substantial discrepancies from their counterparts in the original software (\autoref{tab:results:original:causes}), further suggesting that these discrepancies may arise from the lexical inventories that we replaced for English and constructed for German.
Indices based on length and part-of-speech information can thus generally be compared across languages with greater confidence than the situation model indices.
Improving the lexical inventories underlying the situation model indices therefore appears particularly promising, e.g., by adopting a consistent methodology for constructing them across languages and identifying verbs in their causal or intentional readings in context.

Beyond the linguistic resources, cross-linguistic comparability also depends on the corpus: across all eleven index groups, corresponding German and English index values correlate more strongly for the CLEAR excerpts than for the Europarl speeches.
The CLEAR excerpts were machine-translated, whereas the Europarl speeches were translated by professional translators; machine translation may preserve the linguistic structures of the source texts more closely, while human translators may restructure sentences more freely.
The tendency of machine translation to preserve source-language structures is consistent with the finding that machine-translated texts more closely reproduce source-language part-of-speech sequences than human-translated texts do~\cite{Toral:2019}.
In addition, the CLEAR excerpts span a wide range of difficulty levels, whereas the Europarl speeches belong to a single register, so that the more restricted variation among the latter may attenuate cross-linguistic correlations.
Cross-linguistic comparability is therefore not a fixed property of an index but depends on the characteristics of the texts and the translation procedure.
However, the corpus appears to affect primarily the overall strength of cross-linguistic correlations rather than their relative strength across indices, as indices that correlate strongly across languages in CLEAR also tend to do so in Europarl (\autoref{fig:appendix:comparability:europarl_clear}).
The relative cross-linguistic comparability of individual indices is thus largely preserved across our two corpora, whereas the strength of their correspondence should be assessed on the texts under investigation.

Our answer to RQ2 is that the indices are largely comparable across languages in terms of the linguistic properties they measure, but not necessarily in terms of their numerical values:
the English and German versions exhibit substantial cross-linguistic correspondence, attaining a median proportion of 0.84 of their estimated correlation ceilings based on inter-translation variability in CLEAR, although none of the indices reaches its respective ceiling.
Multidimensional linguistic profiles can therefore be compared across languages after language-specific standardization, whereas absolute index values should generally be compared within each language.
Cross-linguistic correspondence is strongest for indices based on sentence and word length and weakest for the situation model indices, whose underlying lexical inventories are constructed differently for the two languages (\autoref{tab:results:comparability:families}).
While the relative comparability of individual indices is largely preserved across corpora, the strength of their cross-linguistic correspondence depends on the texts under investigation.

In our first application, we used the Coh-Metrix indices to characterize and detect AIGT (RQ3).
Here, the question is not only whether AIGT can be detected but also at which linguistic levels it differs from human-written text and to what extent these differences generalize across genres, generators, and languages.

The indices distinguish AI-generated from human-written texts well when detectors are trained and tested within the same corpus.
This holds for parliamentary speeches in both languages and for the six other GhostWriter domains, ranging from scientific papers to student essays, although performance is lower for blogs and books (\autoref{tab:results:aigt:ghostwriter}).
It also holds for the news and Wikipedia texts of COLING and for MULTITuDE~v3, whereas detection performance is lower on MULTITuDE~v1 (\autoref{sec:results:aigt}).
On the published GhostWriter split, classifiers using Coh-Metrix indices outperform the feature-based classifiers reported by the GhostWriter authors and, for the English speeches, approach the performance of their fine-tuned language model, although our evaluation covers only a subset of their test texts.
On MULTITuDE, however, the Coh-Metrix-based detectors perform worse than the fine-tuned detectors for every generator and in both languages.
As with the additional benchmarks, this is not unexpected, since fine-tuned language models can exploit text-specific wording and content, whereas the Coh-Metrix indices primarily characterize how a text is written.
Coh-Metrix thus provides a linguistic representation for AIGT detection that is competitive with other feature-based approaches.
An advantage of this representation is that classification decisions are based on explicitly defined linguistic properties whose values and contributions to the decision can be inspected.

Research on critical online reasoning \citep{Molerov:et:al:2020} illustrates why this distinction matters (\autoref{sec:introduction}).
In this context, students' skills are assessed by examining their information-seeking and writing behavior, with the submitted text representing the outcome of these processes.
If parts of the text are generated by an LLM, the submitted text may no longer adequately reflect the student's own reasoning, potentially compromising the validity of the assessment.
AI involvement need not extend to the entire text: a student may, for example, use an LLM to revise individual paragraphs or reformulate an AI-generated answer in their own words.
For the rater, the relevant question is therefore not merely whether a text is AI-generated but which parts and linguistic properties may reflect AI involvement, a distinction that motivates our construction of fusion texts and cannot be captured by a single aggregate detection score.
The indices provide the rater with interpretable linguistic evidence at the level of the submitted text, complementing the process-related evidence obtained from students' information-seeking and writing behavior.
Since the linguistic differences between AI-generated and human-written texts depend on genre, as discussed below, a detector for such an assessment would need to be trained on responses to comparable tasks and validated against responses produced by students without AI assistance.

The indices selected by the evolutionary search for AIGT detection provide insights into the linguistic dimensions along which AI-generated and human-written texts differ (\autoref{tab:results:aigt:selection}).
Only one lexical diversity index (\texttt{LDMTLDa}) is selected in every split of one search, whereas all other indices are selected in at most 57\% of the splits, indicating considerable variability in the selected feature subsets.
AIGT thus appears to be characterized by configurations of properties across multiple linguistic levels rather than by individual linguistic markers.
These configurations encompass vocabulary, syntactic structure, and intersentential cohesion:
in most corpora, higher lexical diversity, a higher incidence of first- and second-person pronouns, greater semantic and temporal cohesion, as reflected in semantic overlap between sentences, verb overlap, and consistency of tense and aspect, as well as higher values of two text easability components, favor the classification of texts as AI-generated.
Conversely, greater word concreteness, greater variation in syntactic structure across sentences, a higher incidence of adverbial phrases, and, in English, higher referential cohesion scores favor the classification of texts as human-written.
Indices selected in multiple searches generally retain the direction of their contribution to the classification decision, including across languages, suggesting that this linguistic pattern is not entirely corpus-specific.
However, the linguistic levels most frequently represented in the selected feature subsets differ between languages: cohesion and syntactic structure predominate for the German speeches, whereas lexical diversity predominates for the English speeches.
The readability indices and text easability components alone yield lower detection performance than the full set of indices, including on COLING, whereas excluding the text easability components from the full set has little effect on performance.
The linguistic differences between AI-generated and human-written texts thus extend beyond readability and encompass multiple linguistic levels.
These directions, however, reflect the signs of the model coefficients, which depend on the other indices in the selected subset:
when two indices capture similar linguistic properties, such as two measures of lexical diversity, a model may distribute its weights across them or even assign one of them a coefficient with the opposite sign.
We therefore compare these coefficient signs with the differences between the mean index values of AI-generated and human-written texts, which are independent of the classification models.
For the parliamentary speeches, the two largely agree:
in both languages, AI-generated speeches exhibit a higher incidence of first-person plural pronouns, higher values of \texttt{PCTEMPp}, and less variation in part-of-speech structure across sentences than human-written speeches, as well as greater semantic overlap between sentences in German and greater lexical diversity in English.
Only the models using the full set of indices assign opposite signs to individual indices, which may reflect dependencies among correlated predictors.
Across corpora, however, the same index can exhibit differences in opposite directions: the lexical diversity of AI-generated texts is higher than that of human-written texts in the parliamentary speeches and COLING but lower in MULTITuDE.
A selected index thus identifies a linguistic property that contributes to distinguishing AIGT from HWT, whereas the direction of the linguistic difference must be established empirically for the respective corpus.
Since each index is an explicitly defined and documented linguistic measure (\autoref{sec:appendix:implementation}), the classification decision can be traced back to the contributions of interpretable linguistic properties, such as the lexical diversity of a text.

These linguistic differences appear to depend more strongly on genre than on language.
A detector trained on English parliamentary speeches transfers better to German parliamentary speeches than a detector trained on German parliamentary speeches transfers to German news articles, and the evolutionary search fails to identify a small subset of indices that reliably detects AIGT across the three German corpora.
In contrast, within the news genre, detectors transfer well between the two versions of MULTITuDE.
The linguistic properties distinguishing AIGT from HWT are thus not necessarily universal characteristics of LLM-generated texts but also depend on the characteristics of human-written texts in the respective genre and, in cross-linguistic transfer, on the standardization procedure discussed above for RQ2.
Even where the ranking of texts transfers relatively well, the decision threshold may not, as illustrated by the German MULTITuDE texts, for which AUROC remains relatively high while macro-averaged F1 decreases (\autoref{sec:results:aigt}).
Applying a detector to a new corpus may therefore require recalibration of its decision threshold.
Detection performance also depends on the generator, with generator-specific macro-averaged F1 scores on the English MULTITuDE texts ranging from 0.745 for \modelname{OPT-66B} to 0.942 for \modelname{GPT-4}.

We expect texts in which only parts are written or revised by an LLM, such as our fusion texts, to become increasingly common in practice, posing a greater challenge for AIGT detection.
When fusion texts are included as a third class, classification performance decreases only slightly relative to binary classification in most domains, indicating that partial AI involvement also leaves linguistic traces captured by the indices.
For parliamentary speeches, however, approximately a quarter of the fusion texts are misclassified as human-written texts, whereas very few are misclassified as fully AI-generated texts.
Their linguistic profiles occupy an intermediate position between those of human-written and fully AI-generated speeches, with index values typically shifting in the same direction as those of AI-generated speeches but by only about a quarter of the magnitude, making them more difficult to distinguish from human-written texts.
When parts of a speech are replaced by its AI rewrite, the Ministral-based detector used in the Bundestag analysis exhibits limited sensitivity, flagging only about half of the speeches with a target replacement proportion of 75\% (\autoref{fig:results:bundestag:fusion}).
The detector appears to respond primarily to the AI-generated content rather than to the splicing procedure itself, since speeches constructed by combining parts of two human-written speeches by the same MP are rarely flagged.
As the indices characterize the text as a whole, the linguistic characteristics of a short AI-generated passage may be diluted by those of the surrounding human-written text, potentially leaving individual paragraphs revised by an LLM undetected, as in the example of students' texts discussed above.
For such texts, the question shifts from binary detection to estimating the extent and locating the instances of AI involvement.
Since the indices can also be computed for individual passages, they could potentially help localize linguistically distinctive passages rather than averaging over the entire text. 
Moreover, where successive drafts of a text are recorded, as in assessments of students' writing processes, the indices could be used to characterize linguistic changes between intermediate drafts and the final text.
We leave both directions to future work.

For the analysis of Bundestag speeches, these findings motivate training and validating detectors on texts from the same genre.
We therefore trained detectors on Bundestag speeches delivered before generative AI became widely available and on AI-generated versions of these speeches, used the false-positive rates estimated on held-out historical speeches as baselines, and evaluated the sensitivity of the detectors to partial AI involvement (\autoref{sec:methods:bundestag}).
For political speeches, the interpretability of the indices is particularly important: since MPs remain responsible for the content of their speeches, evidence of possible AI involvement should be substantiated by identifiable linguistic properties rather than expressed solely in terms of an aggregate detection score.
By identifying the linguistic levels at which human-written speeches differ from their AI-generated counterparts, the indices enable us to characterize how parliamentary discourse changes over time rather than merely assess whether it becomes more AI-like.

For RQ3, we find that AIGT differs from human-written text primarily in its vocabulary, syntactic variation, and intersentential cohesion, as indicated by the indices selected for classification.
These differences vary considerably across genres and generators, but within the genre of parliamentary speeches, detectors transfer to some extent across languages, with better performance when each language is standardized separately.
Within corpora, Coh-Metrix-based detectors are competitive with other feature-based detectors but generally perform below fine-tuned language models.
Partly AI-written texts are rarely misclassified as fully AI-generated but frequently as human-written.
An advantage of the Coh-Metrix-based detectors is that individual classification decisions can be traced back to the contributions of explicitly defined linguistic properties.

In our main study, we use the indices to analyze how the language of Bundestag speeches has changed since 2017 (RQ4).
Political speeches are a case in which a single score is insufficient:
their linguistic complexity raises questions of audience accessibility, while their production with AI assistance raises questions of authorship and speaker agency, even though MPs remain responsible for what is said~\cite{Suvanto:et:al:2026}.

\citet{Kittel:2025} relates the linguistic complexity of parliamentary speeches to political representation, arguing that simpler language helps MPs communicate policies to a broad audience.
Our replication supports the finding that parliamentary speeches have become simpler in terms of aggregate readability, but the indices reveal that this simplification does not extend uniformly across linguistic levels (\autoref{sec:results:bundestag}):
sentences have become shorter, whereas words have become slightly longer, and the greater linguistic complexity of AfD speeches, consistent with her findings for populist actors, manifests itself primarily in word length rather than sentence length.
Whether parliamentary speeches have become easier for citizens to follow thus cannot be inferred from changes at a single linguistic level, and an aggregate measure that combines word and sentence length can obscure changes in one dimension through opposing changes in the other.
This partly addresses the criticism of readability formulas as measures of political language~\cite{Benoit:et:al:2019,Gallagher:et:al:2021}:
the indices distinguish these linguistic dimensions and capture additional properties, such as pronoun use and negation, that readability formulas based solely on word and sentence length cannot account for.

The rise in the proportion of AI-like speeches suggests that generative AI may affect not only written genres, such as academic abstracts~\cite{Bao:et:al:2025} or parliamentary statements and motions~\cite{Suvanto:et:al:2026}, but also parliamentary debates.
The fact that this increase coincides with the 2025 election rather than the release of ChatGPT suggests that the availability of generative AI tools alone is insufficient to explain the observed development, although our data do not establish why the increase coincides with the election.
Unlike an aggregate detection score, the indices reveal the linguistic levels at which the speeches have changed: the same MPs use less frequent and longer words, fewer adverbial phrases, less variable sentence lengths, more temporal cohesion, higher values of the third-person narration component, and more first-person plural pronouns, largely mirroring the linguistic differences between AI-generated and human-written speeches identified in RQ3.
Along other linguistic dimensions, however, the speeches diverge from their AI-generated counterparts, exhibiting more connectives, simpler syntactic structures, and shorter sentences.
The decrease in sentence length thus coincides with the rise in AI-likeness, but newly generated speeches exhibit longer sentences, consistent with findings for GPT-generated State of the Union speeches~\cite{Savoy:2025}, whereas AI-rewritten speeches exhibit only slightly shorter sentences than their human-written counterparts.
Our findings therefore provide little support for attributing the decrease in sentence length to AI use, and its cause remains unclear.
Similarly, the decline in the readability score after 2021, driven primarily by shorter sentences, cannot readily be explained by the observed increase in AI-likeness.
However, the convergence toward AI-generated text along some linguistic dimensions does not in itself establish AI use.
The language of the same MPs also changed around the 2021 election, before generative AI became widely available, but these changes tended to run counter to the linguistic differences between AI-generated and human-written texts (\autoref{sec:results:bundestag}).
A single election preceding the widespread adoption of generative AI is insufficient to establish the extent to which linguistic changes may align with the characteristics of AI-generated text in the absence of AI use.
Our primary evidence for the increase in AI-likeness is therefore the rise in the proportion of speeches flagged by the detectors.
The indices also illustrate why such changes are difficult to attribute to AI use:
a change in political role, such as a parliamentary group entering government, is likewise associated with an increase in the use of first-person plural pronouns, the index exhibiting the largest change around the 2025 election.
However, the proportion of flagged speeches increases across all parliamentary groups from the 20th to the 21st legislative term, with the largest increases occurring for the AfD and Die Linke, both of which remained in opposition (\autoref{tab:results:bundestag:parties}).
Changes in government and opposition roles alone therefore cannot account for the overall increase in AI-likeness, although they may contribute to the observed changes in individual indices.
In any case, the detectors measure the linguistic similarity of speeches to AI-generated texts rather than establish their authorship, and the limited sensitivity of the Ministral-based detector to partly AI-written speeches suggests that the proportion of flagged speeches may underestimate the prevalence of partial AI involvement (RQ3).

Such measurements also raise a question of fairness.
Even before generative AI became widely available, the Ministral-based detector flags speeches from some parliamentary groups several times as often as those from others (\autoref{sec:results:bundestag}), indicating that it is sensitive to group-specific linguistic characteristics rather than exclusively to AI involvement.
A similar bias has been documented for widely used AIGT detectors, which misclassify essays by non-native English writers as AI-generated substantially more often than those by native English writers~\cite{Liang:et:al:2023}.
Without group-specific baselines, differences in political style may thus be misinterpreted as evidence of AI use.
Speeches delivered before the widespread adoption of generative AI provide such baselines for each parliamentary group, while within-MP comparisons control for time-invariant differences between individual speakers.
Comparisons between parliamentary groups should therefore focus on changes relative to their respective historical baselines rather than on absolute detection rates.
These observations have implications for research on critical online reasoning \citep{Molerov:et:al:2020} more generally, as raters relying on automated AIGT detectors to assess students' written responses may erroneously attribute linguistic characteristics associated with learners' L1 or L2 proficiency to AI involvement.

Beyond AIGT detection, the same indices characterize political language more generally.
The observation that most index values change for the same MPs when their parliamentary groups move between government and opposition suggests that political roles shape linguistic behavior and should therefore be accounted for in diachronic analyses of parliamentary discourse.
The associations between the indices and parliamentary reactions, such as applause and heckling, provide insights into the relationship between the linguistic form of speeches and their reception without establishing a causal effect of linguistic form on parliamentary reactions.
The absence of crisis-specific linguistic changes in our analysis does not establish that no such changes occurred, given the limited statistical power to detect smaller effects within the periods examined.

Together with the findings for RQ3, these results clarify the utility and limitations of the indices.
For AIGT detection, classifiers based on these indices perform below fine-tuned language models on some corpora, require domain-specific training and calibration, and exhibit limited sensitivity to short AI-written passages within otherwise human-written texts.
Their advantage, however, is that classification decisions can be traced back to documented linguistic properties, false-positive rates can be contextualized using human-written texts from the same genre and linguistic population, and the same measurements characterize texts independently of their AI-likeness.
This interpretability is particularly important wherever detection results may have consequences for individuals, such as MPs who remain responsible for their speeches or students whose writing is assessed, since an aggregate detection score alone provides little insight into the underlying linguistic evidence that could be examined or contested~\cite{WeberWulff:et:al:2023}.
The indices are therefore most useful as an interpretable framework for measuring linguistic variation and change, with AIGT detection as one of its applications, rather than as a replacement for the most accurate detectors.
Such a framework also makes it possible to address questions beyond AIGT detection, such as whether the language of different speakers becomes more similar, motivated by the finding that stories written with ideas supplied by an LLM are more similar to one another than stories written without such assistance~\cite{Doshi:Hauser:2024}.
For the Bundestag, we find no evidence of such linguistic convergence to date, as differences between parliamentary groups and between MPs within these groups remain comparable to those observed before 2025.
However, since government and opposition roles are associated with different linguistic profiles, the changing roles of parliamentary groups such as CDU/CSU and Die Grünen following the 2025 election may affect their linguistic distances and potentially mask an underlying convergence.

For RQ4, we find that Bundestag speeches have become simpler in terms of sentence length but not word length, and that their AI-likeness has increased not with the release of ChatGPT but around the 2025 election, with this increase also evident in within-MP comparisons.
The language of the same MPs has become more similar to AI-generated text in terms of vocabulary, temporal cohesion, and the use of \enquote{we}, but less similar in terms of sentence length and connective use, and the indices cannot establish whether these changes result from AI involvement or from changes in human writing practices.
Beyond AI, the indices reveal how the linguistic behavior of MPs varies with their roles in government or opposition and how it relates to parliamentary reactions, whereas we find no evidence of linguistic changes specific to the COVID-19 pandemic or Russia's full-scale invasion of Ukraine.

\begin{table}[!htbp]
    \centering
    \small
    \caption{%
    The multilevel profile of AI-generated text, and how the speeches of the same MPs in the Bundestag changed at the elections of 2021 and 2025.
    Rows: the 21 indices that differ between AI-generated and human-written text in the same direction in at least three of our five AI-detection corpora (GhostWriter Bundestag and House of Commons, MULTITuDE~v3 German, COLING German and English) and in the opposite direction in none;
    a corpus counts if the difference is at least 0.2 standard deviations and its 95\% interval excludes 0.
    $\Delta$: median difference (AI-generated minus human-written) over these corpora, in standard deviations of the human-written texts (Glass's $\Delta$);
    Corpora: number of corpora with such a difference.
    Bundestag: change of the index in the speeches of the same MPs from the 12 months before an election to the first 12 months of the new parliament (regression with a fixed effect per MP and per topic, \autoref{sec:methods:bundestag});
    2021: before generative AI was available.
    $\uparrow$ higher, $\downarrow$ lower after the election;
    empty: no significant change after Bonferroni correction over 109 indices.
    An arrow that points in the same direction as the difference of AI-generated text in its row ($\uparrow$ in the upper block, $\downarrow$ in the lower block) means that the speeches became more similar to AI-generated text on this index, an arrow in the other direction that they became less similar (\texttt{PCSYNp} in 2025).
    The Bundestag changes are measured on another scale than $\Delta$ (in standard deviations of all protocol speeches from 2017 to 2021), so only their direction is shown.
    Text easability components: percentile version (suffix p); the z-score version (suffix z) differs in the same direction.
    All values per corpus: \autoref{tab:appendix:aigt:directions}.}
    \label{tab:discussion:synthesis}
    \footnotesize
    \setlength{\tabcolsep}{3pt}
    \begin{tabular}{@{}l l l r r c c@{}}
        \toprule
         & & & & & \multicolumn{2}{c}{Bundestag} \\
        \cmidrule(l){6-7}
        Group & Index & Measures & \multicolumn{1}{c}{$\Delta$} & \multicolumn{1}{c}{Corpora} & 2021 & 2025 \\
        \midrule
        \multicolumn{7}{@{}l}{\textit{Higher in AI-generated text}} \\
        Word information & \texttt{WRDPRP1p} & first-person plural pronouns & 1.94 & 3 of 5 &  & $\uparrow$ \\
        Text easability & \texttt{PCTEMPp} & third-person narration component & 1.63 & 3 of 5 &  & $\uparrow$ \\
        Situation model & \texttt{SMINTEr} & intentional particles per verb & 1.26 & 3 of 5 &  &  \\
        Descriptive & \texttt{DESWLlt} & word length (letters) & 1.16 & 3 of 5 &  & $\uparrow$ \\
        Readability & \texttt{RDCLI} & Coleman--Liau index & 1.13 & 3 of 5 &  &  \\
        Word information & \texttt{WRDAOAc} & age of acquisition of content words & 0.99 & 3 of 5 &  &  \\
        Text easability & \texttt{PCVERBp} & semantic overlap component & 0.59 & 5 of 5 &  &  \\
        Word information & \texttt{WRDVERB} & verbs & 0.31 & 5 of 5 & $\uparrow$ &  \\
        \addlinespace
        \multicolumn{7}{@{}l}{\textit{Lower in AI-generated text}} \\
        Syntactic complexity & \texttt{SYNMEDpos} & POS edit distance of sentences & $-$0.93 & 4 of 5 &  &  \\
        Word information & \texttt{WRDCNCc} & concreteness of content words & $-$0.88 & 4 of 5 &  &  \\
        Text easability & \texttt{PCCNCp} & word concreteness & $-$0.60 & 4 of 5 &  &  \\
        Descriptive & \texttt{DESSLd} & SD of sentence length & $-$0.59 & 4 of 5 &  & $\downarrow$ \\
        Word information & \texttt{WRDHYPnv} & hypernymy of nouns and verbs & $-$0.57 & 3 of 5 &  &  \\
        Text easability & \texttt{PCDCp} & deep cohesion & $-$0.49 & 4 of 5 &  &  \\
        Word information & \texttt{WRDHYPv} & hypernymy of verbs & $-$0.43 & 3 of 5 &  &  \\
        Syntactic pattern density & \texttt{DRPP} & prepositional phrases & $-$0.43 & 3 of 5 &  &  \\
        Word information & \texttt{WRDIMGc} & imageability of content words & $-$0.43 & 3 of 5 &  &  \\
        LSA & \texttt{LSASS1d} & SD of similarity of adjacent sentences & $-$0.40 & 3 of 5 &  &  \\
        Text easability & \texttt{PCSYNp} & syntactic simplicity & $-$0.38 & 4 of 5 &  & $\uparrow$ \\
        Syntactic pattern density & \texttt{DRPVAL} & agentless passives & $-$0.35 & 3 of 5 &  &  \\
        Situation model & \texttt{SMCAUSwn} & verb overlap (shared synsets) & $-$0.25 & 3 of 5 &  &  \\
        \bottomrule
    \end{tabular}
\end{table}

\subsection{A multilevel linguistic profile of AI-generated text}\label{sec:discussion:synthesis}

Across our AIGT detection corpora, the same set of indices characterizes linguistic differences between AI-generated and human-written texts across genres and languages.
\autoref{tab:discussion:synthesis} summarizes the linguistic profile emerging from indices that exhibit consistent directions of difference across corpora and compares this profile with the linguistic changes observed for the same MPs in the Bundestag around the 2021 and 2025 elections.
Most indices, however, do not exhibit such directional consistency: of the 112 indices for which AI-generated and human-written texts differ by at least 0.2 standard deviations in at least two corpora (with 95\% confidence intervals excluding zero), 76 exhibit differences in opposite directions across corpora, underscoring the need for corpus-specific detector training.
The 21 indices listed in the table, in contrast, exhibit differences in the same direction in at least three of the five corpora:
AI-generated texts exhibit a higher incidence of first-person plural pronouns, longer words, words typically acquired later in life, and higher values of the third-person narration and semantic overlap components, whereas their words are less concrete and their sentences exhibit less variation in syntactic structure and length.

The Bundestag speeches illustrate both the analytical utility and the limitations of such a linguistic profile.
Around the 2025 election, the speeches of the same MPs exhibit significant changes in five of the 21 indices (last column of \autoref{tab:discussion:synthesis}).
Four of these changes are in the direction of AI-generated text:
MPs use more first-person plural pronouns, longer words, and less variable sentence lengths, and their speeches exhibit higher values of the third-person narration component.
The fifth change is in the opposite direction, with speeches exhibiting simpler syntactic structures.
Around the 2021 election, before generative AI became widely available, only one of the 21 indices changed significantly, namely the proportion of verbs, suggesting that the pattern observed in 2025 differs from that of the earlier election.
However, increasing linguistic similarity to AI-generated text does not in itself establish AI use, since the linguistic behavior of MPs also varies with their roles in government or opposition.
An aggregate detection score would merely indicate that the speeches have become more AI-like.
The linguistic profiling enabled by Coh-Metrix and our reimplementation additionally reveals the dimensions along which the speeches converge toward or diverge from AI-generated text, thereby providing a basis for disentangling potential explanations, such as AI involvement and changes in political roles, in subsequent analyses.

This is the multilevel view of text with which we set out:
a text is characterized by explicitly defined and documented linguistic properties that can be inspected individually, making the indices a tool for analyzing linguistic variation and change across phenomena ranging from text difficulty to AI involvement in text production, in both English and German.

\subsection{Limitations}\label{sec:discussion:limitations}

\paragraph{Re-implementation}
Our implementation follows the published definitions of the Coh-Metrix indices, but its index values are not interchangeable with those of the original software.
It relies on different preprocessing tools and linguistic resources, and for some indices whose exact operational definitions are not publicly documented, such as temporal cohesion (\texttt{SMTEMP}) and negation (\texttt{DRNEG}), we approximate the original implementations (\autoref{sec:appendix:implementation}).
The comparison with the original software is based on very short texts (averaging 38 words and 1.6 sentences), with indices measuring relations between adjacent sentences being defined for only 31 texts, thereby providing evidence of correspondence between the two implementations for short texts but leaving the extent of agreement for longer texts and other genres unresolved.
Since index computation relies on preprocessing outputs, including paragraph and sentence boundaries, tokens, lemmas, and syntactic parses, differences in preprocessing can result in different index values even when the operational definitions are identical to those of the original indices.
The refitted text easability components are labeled based on their associations with marker indices without requiring a minimum degree of correspondence, and two components are renamed because their loading patterns do not adequately reflect the original constructs (\autoref{sec:discussion}).
The component labels should therefore be understood as approximate characterizations of the linguistic dimensions captured by our refitted components.
Reproducibility and comparability across studies therefore require not only the same version of our implementation but also the same preprocessing configuration and linguistic resources.

\paragraph{Translated and generated resources}
Several resources for German are derived from English resources or generated rather than collected empirically from German data:
the German familiarity and meaningfulness ratings are derived from English MRC ratings \citep{Wilson:1988} through machine translation, assuming that these psycholinguistic properties are preserved across translation equivalents, and the lexical inventories underlying several indices, including those measuring negation, temporal cohesion, and intentional particles, were generated using an LLM (\autoref{sec:appendix:implementation}).
Such inventories may be incomplete or exhibit biases specific to the model used to generate them.
The German version of CLEAR consists of machine-translated texts that retain the ease scores of their English originals, so both the German benchmark results and the estimated ceiling for cross-linguistic correspondence depend on machine-translated texts.
The German benchmark thus assumes that relative text difficulty is preserved through translation rather than validating this assumption against independent human judgments of German texts.
The greater agreement between translations generated by the same model than between those generated by different models suggests that machine translations may exhibit correlated deviations, potentially violating the assumption of independent translation errors underlying the estimated ceiling.
Independent human translations would provide an additional reference for evaluating these assumptions.
Similarly, the extraction of speeches and parliamentary reactions from the Bundestag protocols is validated against an independent LLM-based extraction rather than against human annotations.

\paragraph{What the main study measures}
The detectors measure the linguistic similarity of speeches to texts generated by two open-weight LLMs rather than establish whether AI was used or who authored a speech (\autoref{sec:discussion}).
MPs may use other models, including commercial AI assistants, whose outputs may differ linguistically from those of Ministral and Qwen, and even the two detectors used here differ considerably in their false-positive rates (2.4\% and 11\%) and their behavior on speeches exceeding the maximum length of the human-written training speeches.
Since the human-written training speeches date from 2017 to 2021, subsequent changes in linguistic style toward the characteristics of AI-generated text may increase the proportion of flagged speeches regardless of their cause.
Within-MP comparisons across the two elections control for time-invariant speaker characteristics, but a single election preceding the widespread adoption of generative AI cannot establish the extent of linguistic variation associated with elections in the absence of AI involvement.
The limited sensitivity of the Ministral-based detector to partly AI-written speeches suggests that the proportion of flagged speeches may underestimate partial AI involvement, while the adjusted proportions rely on the assumption that the false-positive and true-positive rates of the detectors remain stable over time.
The speeches are represented as single blocks of text, precluding the use of indices requiring meaningful paragraph boundaries, and the data for 2026 extend only through November 5.
Moreover, the adjusted proportions depend on how representative our generated and rewritten speeches are of the actual forms and degrees of AI assistance in parliamentary speech production, which remain unknown.
The topic clusters used in our analyses provide only an approximation of the subjects debated.
In the analyses of political language, the relationships between linguistic properties and parliamentary reactions are associations rather than causal effects, and the relatively short observation period following Russia's invasion of Ukraine limits our statistical power to detect smaller linguistic changes.

\paragraph{Interpretation of single indices}
The indices selected by the evolutionary search vary across splits:
with the exception of \texttt{LDMTLDa} in the joint search across the three German corpora, no index is selected in more than 57\% of the splits of any search, suggesting that a selected index may represent a set of correlated indices with similar predictive utility.
The sign of an index's coefficient in a multivariate model depends on the other indices included in the model and may differ from the sign of the difference between group means, which is why we also report Glass's $\Delta$.
The direction of these differences is also corpus-dependent, as many indices exhibit differences in opposite directions across the AIGT corpora (\autoref{sec:discussion:synthesis}), limiting the generalizability of directional findings across genres.
With more than 100 indices per analysis, the number of statistically significant differences depends on both the correction for multiple testing and the statistical power of the respective analysis, so comparisons of such counts should be interpreted with caution.
Finally, each index quantifies a specific operationalization of a linguistic construct rather than the construct itself, so its interpretation must be grounded in its operational definition (\autoref{sec:appendix:implementation}).

\paragraph{Validation data}
Each of the two corpora contrasting simple and standard German comprises news texts from a single broadcaster and distinguishes only two categories of linguistic difficulty, demonstrating the ability of the indices to capture substantial differences in difficulty but not to distinguish finer gradations.
Much of this discriminatory power is already attributable to length-related indices.
The \textit{Deutschlandfunk} articles were sampled from the initial results returned by the broadcaster's search engine, which limits the number of articles to 80 per query, and differences in topic were not controlled for.
For English, validation relies on published benchmarks whose construction differs from that of our German news corpora, and comparisons with published results are limited by differences in evaluation protocols, such as feature selection on the full CLEAR corpus.
Although these experiments provide evidence of predictive validity in both languages, differences in corpus construction and evaluation protocols limit direct comparisons of predictive performance across languages.

\paragraph{Detection and transfer}
Detectors based on the indices perform below fine-tuned language models on some corpora, distinguish partly AI-written texts less reliably from human-written texts, and exhibit limited transferability across genres.
In cross-linguistic transfer, their decision thresholds may require recalibration even when their ability to rank texts is largely preserved.
The reported detection performance is therefore specific to the genres, languages, and generators represented in the respective training and evaluation corpora, and cannot be assumed to generalize beyond these settings.

\paragraph{Scope of validity and extensibility}

Taken together, these limitations constrain the comparability of our index values with those of the original Coh-Metrix, as well as the interpretation and generalizability of our findings, but do not invalidate the evidence from our validation experiments, which demonstrate that the indices capture differences in text difficulty in both languages and yield predictive performance comparable to that of published systems.
Since deviations from the original implementation, linguistic resources, and alternative operationalizations are documented for each index and identifiable through their internal labels, and since the implementation is open source, they can be independently examined and revised, for example, by replacing machine translations with human translations or incorporating resources developed specifically for German as they become available.

\section{Conclusion}\label{sec:conclusion}

We presented an open-source, extensible implementation of Coh-Metrix for English and German.
To the best of our knowledge, it is the first implementation of Coh-Metrix for German and is available as a component of the DUUI \citep{Leonhardt:et:al:2023, Abrami:et:al:2025} framework.
Although many of its index values differ from those of the original software due to differences in preprocessing, linguistic resources, and operational definitions, the indices capture differences in text difficulty in both languages and yield predictive performance comparable to that of published feature sets (RQ1).
Across the two languages, the indices largely capture corresponding linguistic properties and rank texts similarly, supporting cross-linguistic comparisons based on their relative values within each language rather than on their raw values (RQ2).

Used as a measurement tool, Coh-Metrix reveals that AI-generated text differs from human-written text across multiple linguistic levels rather than in readability alone.
Most differences, however, are corpus-dependent, necessitating corpus-specific training and calibration of detectors based on the indices, which are competitive with other feature-based detectors but generally perform below fine-tuned language models.
Partly AI-written texts are frequently misclassified as human-written (RQ3).
Applied to speeches of the German Bundestag, the indices reveal that the previously reported decline in linguistic complexity is driven primarily by shorter sentences rather than shorter words.
Since the 2025 election, the speeches have become more AI-like, including in within-MP comparisons, converging toward AI-generated text along some linguistic dimensions while diverging along others, although these changes do not establish whether AI was used.
Beyond AI, Coh-Metrix also reveals how the linguistic behavior of MPs varies with their roles in government or opposition (RQ4).

With the growing prevalence of AI-generated text, the question is no longer merely whether a text was written by AI but how language use within a domain is changing.
Coh-Metrix provides a framework for investigating such changes across multiple linguistic levels, and our open-source implementation makes this framework available for English and German and extensible to further languages.
Moreover, by demonstrating the analytical benefits of multidimensional linguistic profiles over single aggregate scores, this study highlights the continued relevance of classical feature engineering approaches grounded in linguistic theory.
Complementary linguistic feature sets, such as those developed for the assessment of critical online reasoning~\cite{Mehler:et:al:2026:a}, provide a starting point for extending this approach.
An important direction for future research is therefore to integrate such feature sets into a more comprehensive framework for linguistic text analysis and investigate their complementary descriptive and predictive value.

\backmatter

\section*{Declarations}

\subsection{Competing interests}

The authors declare that they have no competing interests

\subsection{Funding}

This work was supported by the research group \emph{Critical Online Reasoning in Higher Education} (CORE, FOR 5404, grant number 462702138) sub-projects B05 and C08, and the Infrastructure Priority Programme \emph{New Data Spaces for the Social Sciences} (SPP 2431, grant number 539634240) sub-project ENTAILab, both funded by the German Research Foundation (DFG).

\begin{appendices}

\section{Appendix}\label{sec:appendix}

\subsection{Implementation details}\label{sec:appendix:implementation}

\begin{figure}[htbp]
\centering
\includegraphics[width=\linewidth]{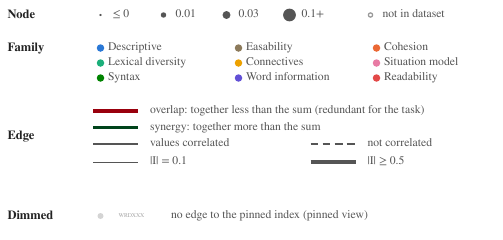}
\caption{Index relations by model performance. For each dataset, models (LinearSVC for a classification, ridge for a regression) trained on the 80\% training part and scored on the 10\% test part of the same 30 grouped splits as the searches (3 seeds $\times$ 10 folds; validation part unused). Performance $m$ of an index set: class separation $D^2$ of the decision values (classification) or $r^2$ of the predictions (regression). Interaction of two indices $I = [m(i,j) - m(i) - m(j)] / m(\text{all})$, mean over the splits; an edge is drawn when the correlated Bayesian $t$-test (Nadeau--Bengio variance, region of practical equivalence $\pm0.1$) gives $P(I < -0.1) > 0.95$ (red: overlap, redundant for the task) or $P(I > 0.1) > 0.95$ (green: synergy); width $|I|$ from 0.1 to $\geq 0.5$; solid: the two indices' values correlate, $|\rho| \geq 0.5$ (Spearman, all texts), dashed: weaker. Node size: Shapley value of performance (share of the all-index performance, models retrained on index subsets; shapiq Kernel SHAP, 20{,}000 subsets, mean over the splits); node colour: index family. Grey hollow nodes: index not available in the dataset (not computed for its language, without values, or constant in it). Pinned views show only the pinned index's edges and dim all other indices.}
\label{fig:appendix:idx-legend}
\end{figure}

\begin{figure}[htbp]
\centering
\makebox[\linewidth][c]{\includegraphics[width=1.1\linewidth]{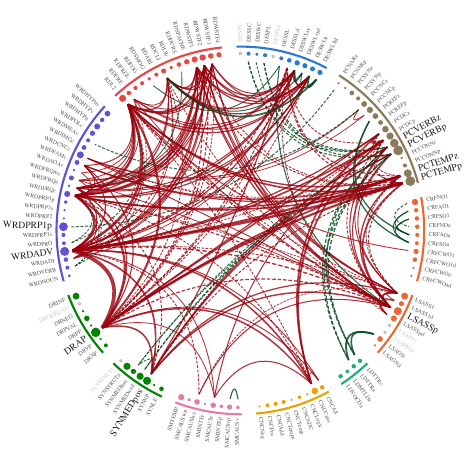}}
\caption{Overview, \textbf{Bundestag AI (German): human versus AI / fusion}: 111 indices, all 208 edges (168 red, 40 green); legend in Figure~\ref{fig:appendix:idx-legend}.}
\label{fig:appendix:overview:bundestag_ai_de}
\end{figure}

\begin{figure}[htbp]
\centering
\makebox[\linewidth][c]{\includegraphics[width=1.1\linewidth]{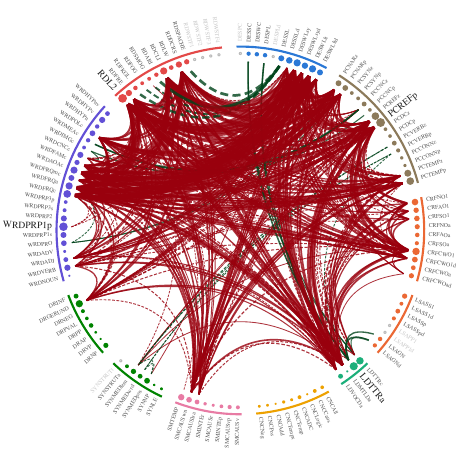}}
\caption{Overview, \textbf{GhostWriter (English, mirror): human versus AI / fusion}: 108 indices, all 470 edges (444 red, 26 green); legend in Figure~\ref{fig:appendix:idx-legend}.}
\label{fig:appendix:overview:ghostwriter_en}
\end{figure}

\begin{figure}[htbp]
\centering
\makebox[\linewidth][c]{\includegraphics[width=1.1\linewidth]{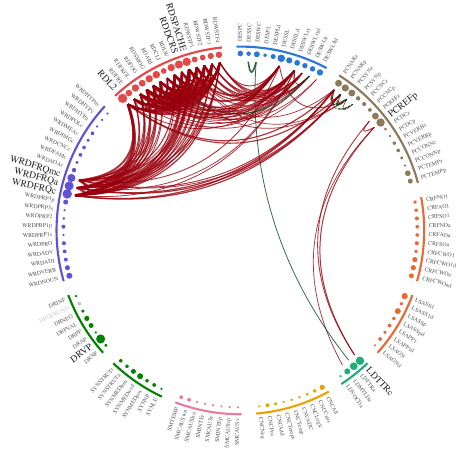}}
\caption{Overview, \textbf{DLF (German): standard versus simple news}: 116 indices, all 188 edges (181 red, 7 green); legend in Figure~\ref{fig:appendix:idx-legend}.}
\label{fig:appendix:overview:dlf_de}
\end{figure}

\begin{figure}[htbp]
\centering
\makebox[\linewidth][c]{\includegraphics[width=1.1\linewidth]{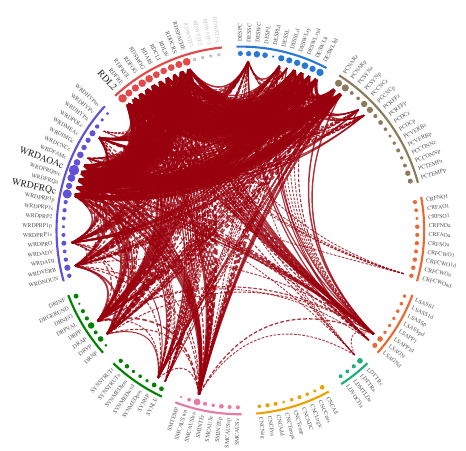}}
\caption{Overview, \textbf{CLEAR (English): reading ease}: 113 indices, all 534 edges (534 red, 0 green); legend in Figure~\ref{fig:appendix:idx-legend}.}
\label{fig:appendix:overview:clear_en}
\end{figure}

\begin{figure}[htbp]
\centering
\makebox[\linewidth][c]{\includegraphics[width=1.1\linewidth]{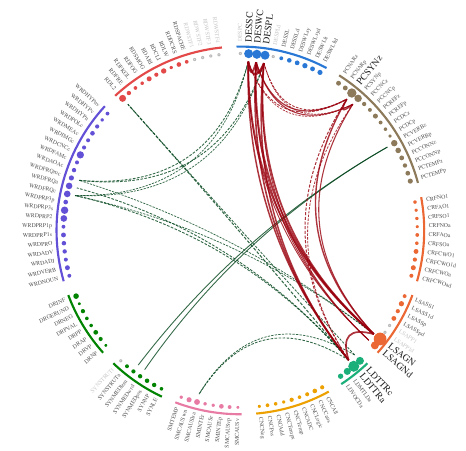}}
\caption{Overview, \textbf{ASAP (English): essay score}: 108 indices, all 38 edges (24 red, 14 green); legend in Figure~\ref{fig:appendix:idx-legend}.}
\label{fig:appendix:overview:asap_en}
\end{figure}

\begin{figure}[htbp]
\centering
\makebox[\linewidth][c]{\includegraphics[width=1.1\linewidth]{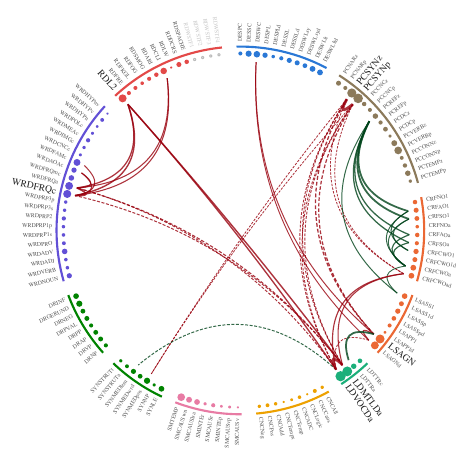}}
\caption{Overview, \textbf{ELLIPSE (English): learner proficiency}: 113 indices, all 45 edges (31 red, 14 green); legend in Figure~\ref{fig:appendix:idx-legend}.}
\label{fig:appendix:overview:ellipse_en}
\end{figure}

\begin{figure}[htbp]
\centering
\makebox[\linewidth][c]{\includegraphics[width=1.1\linewidth]{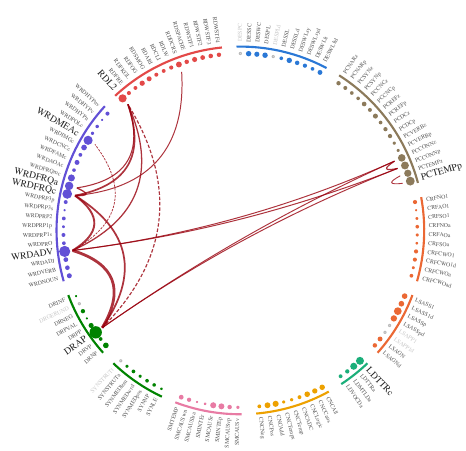}}
\caption{Overview, \textbf{Europarl (German): original versus translated}: 111 indices, all 16 edges (16 red, 0 green); legend in Figure~\ref{fig:appendix:idx-legend}.}
\label{fig:appendix:overview:europarl_de}
\end{figure}

\begin{figure}[htbp]
    \centering
    \includegraphics[width=\linewidth]{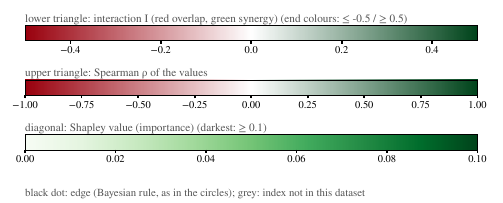}
    \caption{Index relations by model performance, all pairs. For each dataset, models (LinearSVC for a classification, ridge for a regression) trained on the 80\% training part and scored on the 10\% test part of the same 30 grouped splits as the searches (3 seeds $\times$ 10 folds; validation part unused). Performance $m$ of an index set: class separation $D^2$ of the decision values (classification) or $r^2$ of the predictions (regression). Lower triangle: interaction $I$ (red: overlap, green: synergy; colour saturated at $\pm0.5$); black dot: edge by the Bayesian rule of the circle figures. Upper triangle: Spearman $\rho$ of the indices' values. Diagonal: Shapley value. Grey: index not available in the dataset. Order and blocks: the appendix's index sections.}
    \label{fig:appendix:matrix-legend}
\end{figure}

\begin{figure*}[tp]
\centering
\includegraphics[width=1.1\linewidth]{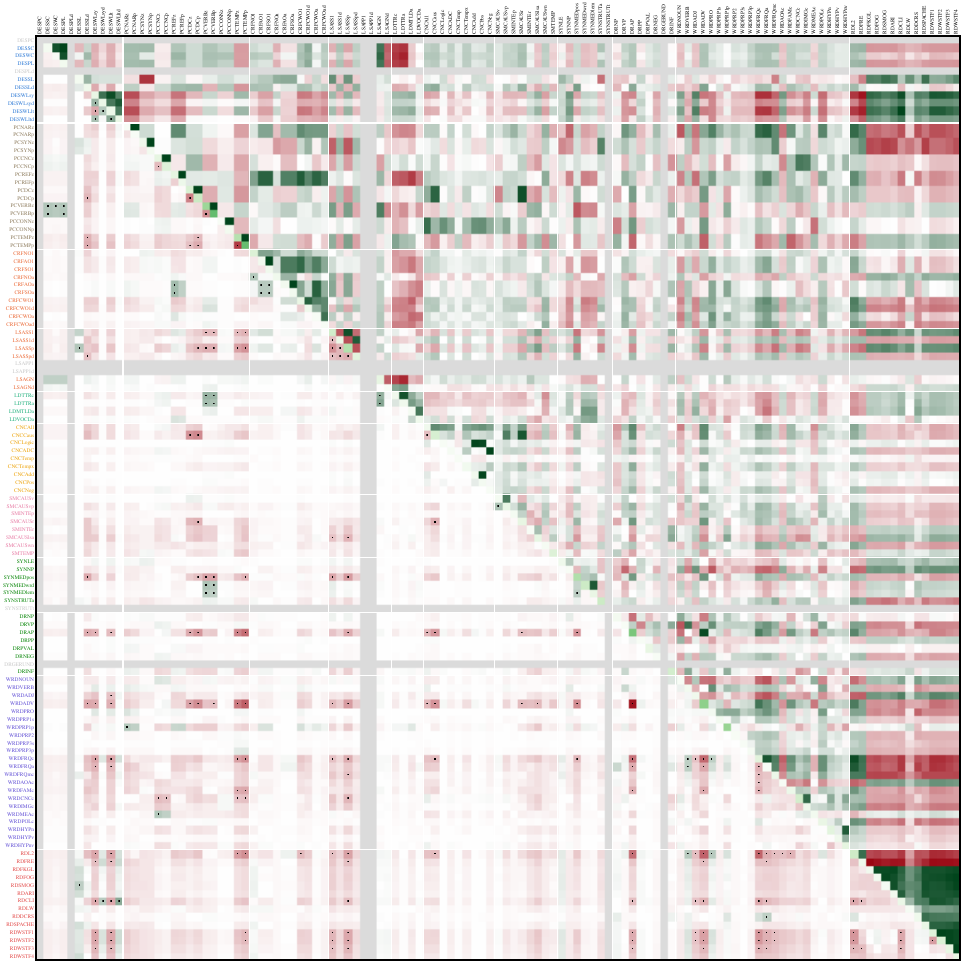}
\caption{All index pairs, \textbf{Bundestag AI (German): human versus AI / fusion}: 111 indices, 208 edges (black dots; 168 red, 40 green); legend in Figure~\ref{fig:appendix:matrix-legend}.}
\label{fig:appendix:matrix:bundestag_ai_de}
\end{figure*}

\begin{figure*}[tp]
    \centering
    \makebox[\linewidth][c]{\includegraphics[width=1.1\linewidth]{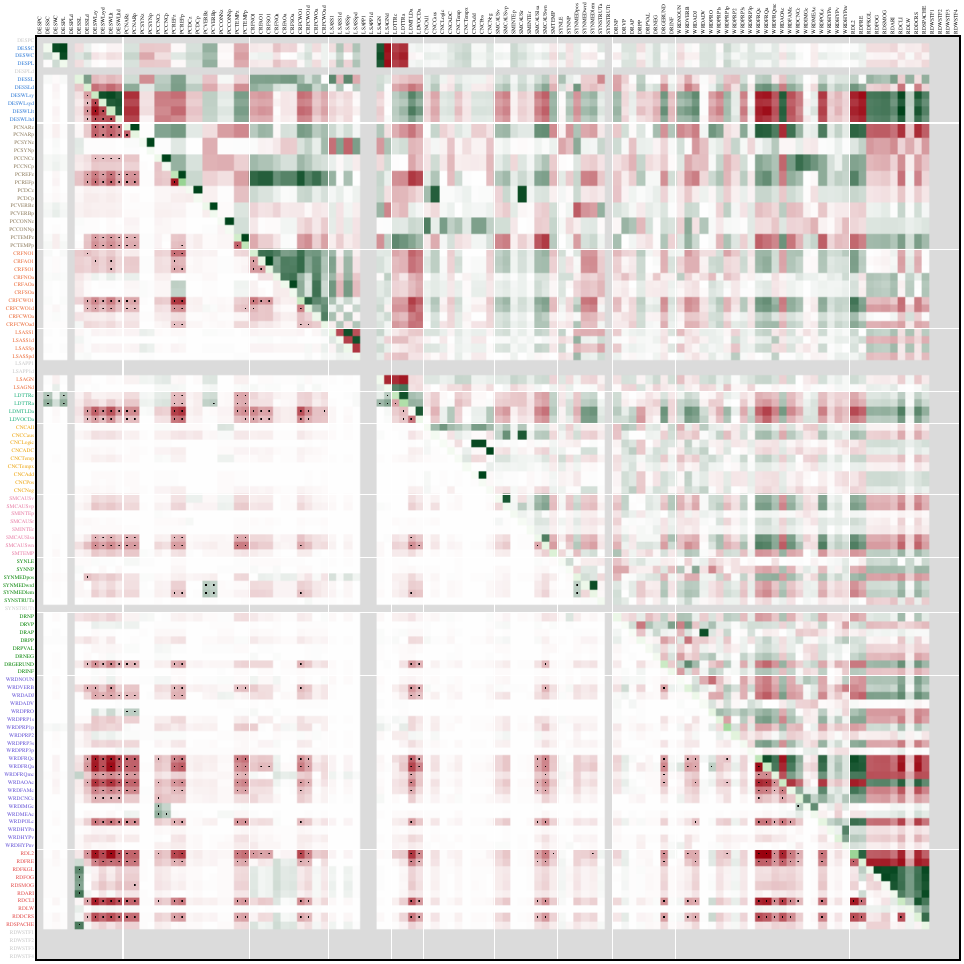}}
    \caption{All index pairs, \textbf{GhostWriter (English, mirror): human versus AI / fusion}: 108 indices, 470 edges (black dots; 444 red, 26 green); legend in Figure~\ref{fig:appendix:matrix-legend}.}
    \label{fig:appendix:matrix:ghostwriter_en}
\end{figure*}

\begin{figure*}[tp]
\centering
\makebox[\linewidth][c]{\includegraphics[width=1.1\linewidth]{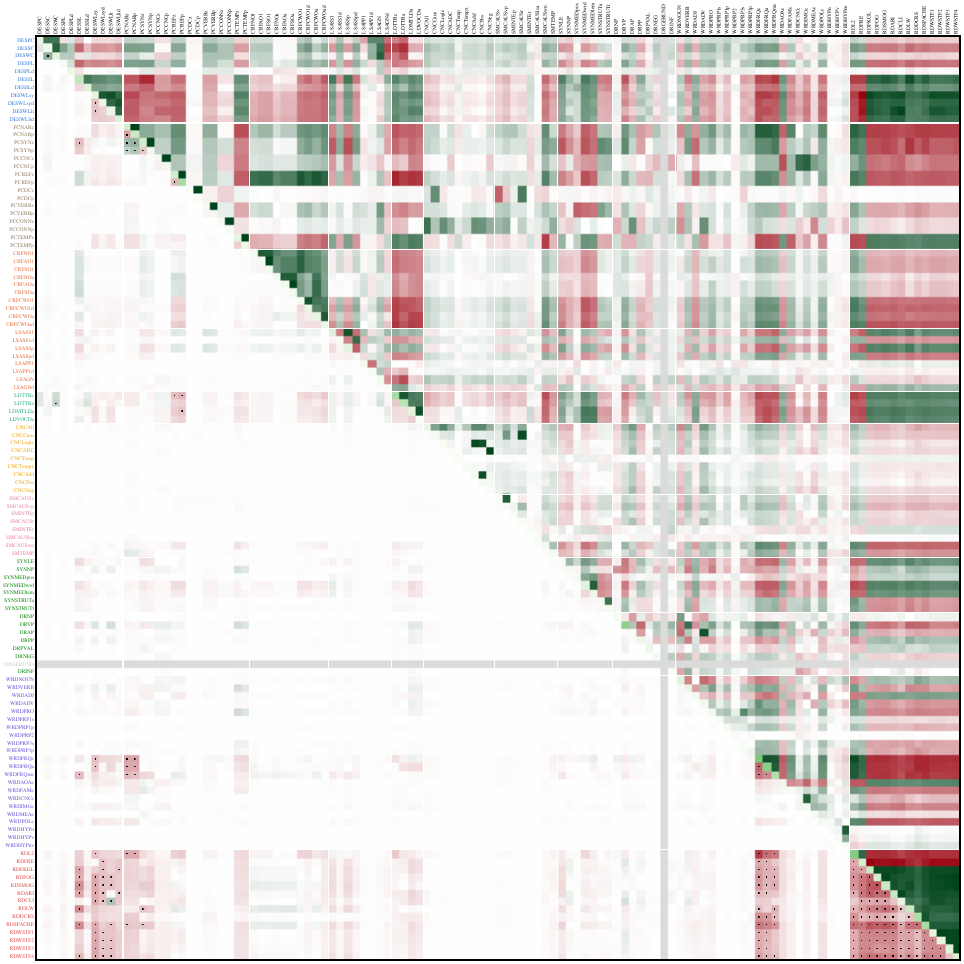}}
\caption{All index pairs, \textbf{DLF (German): standard versus simple news}: 116 indices, 188 edges (black dots; 181 red, 7 green); legend in Figure~\ref{fig:appendix:matrix-legend}.}
\label{fig:appendix:matrix:dlf_de}
\end{figure*}

\begin{figure*}[tp]
\centering
\makebox[\linewidth][c]{\includegraphics[width=1.1\linewidth]{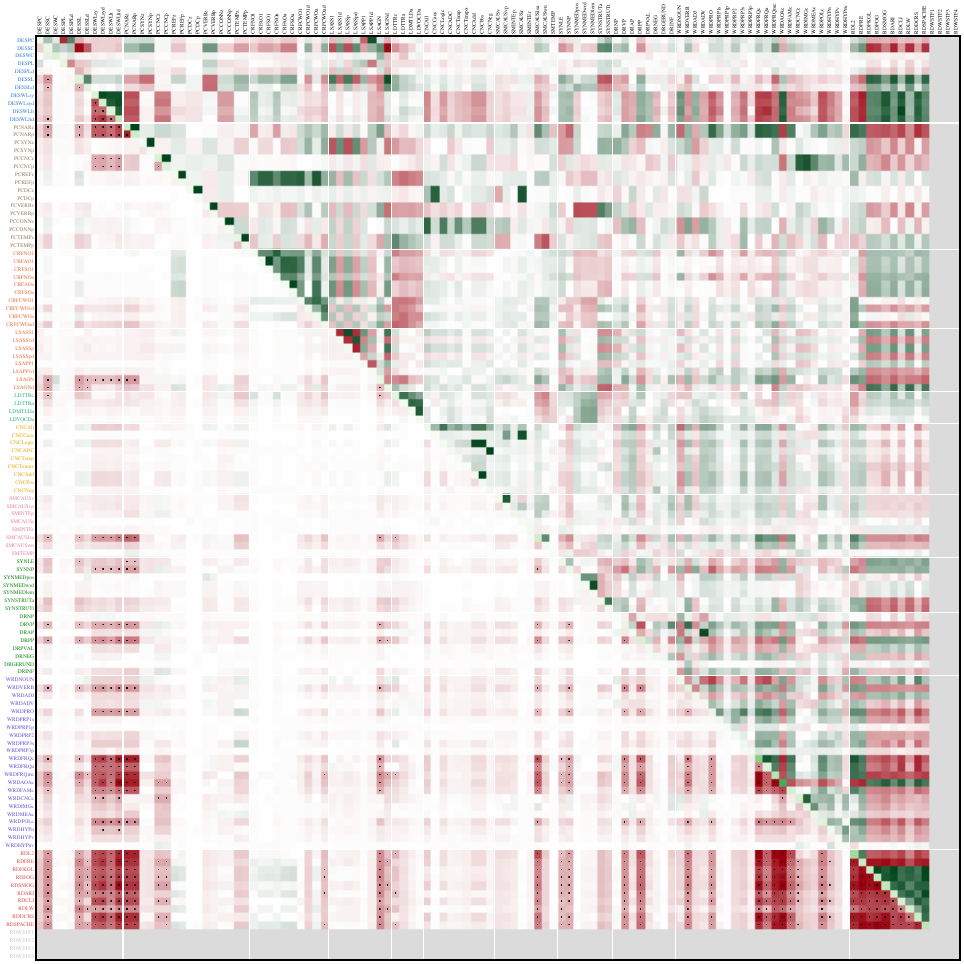}}
\caption{All index pairs, \textbf{CLEAR (English): reading ease}: 113 indices, 534 edges (black dots; 534 red, 0 green); legend in Figure~\ref{fig:appendix:matrix-legend}.}
\label{fig:appendix:matrix:clear_en}
\end{figure*}

\begin{figure*}[tp]
\centering
\makebox[\linewidth][c]{\includegraphics[width=1.1\linewidth]{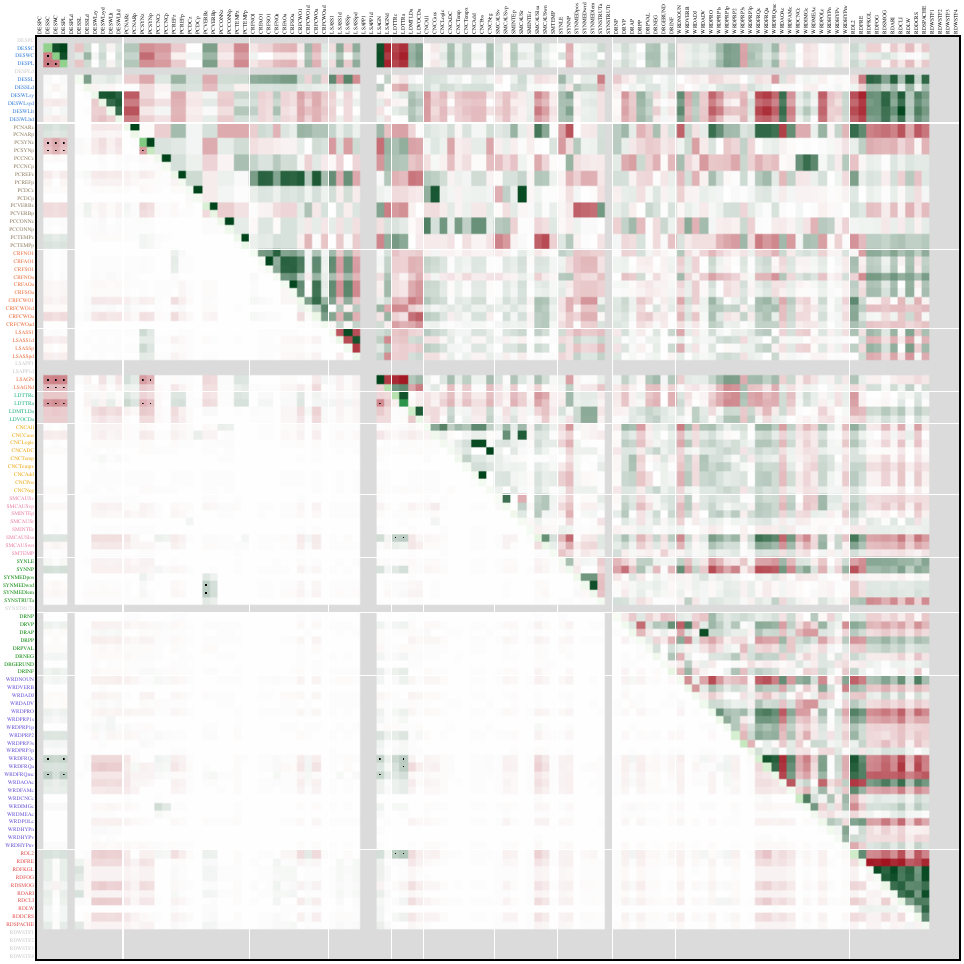}}
\caption{All index pairs, \textbf{ASAP (English): essay score}: 108 indices, 38 edges (black dots; 24 red, 14 green); legend in Figure~\ref{fig:appendix:matrix-legend}.}
\label{fig:appendix:matrix:asap_en}
\end{figure*}

\begin{figure*}[tp]
\centering
\makebox[\linewidth][c]{\includegraphics[width=1.1\linewidth]{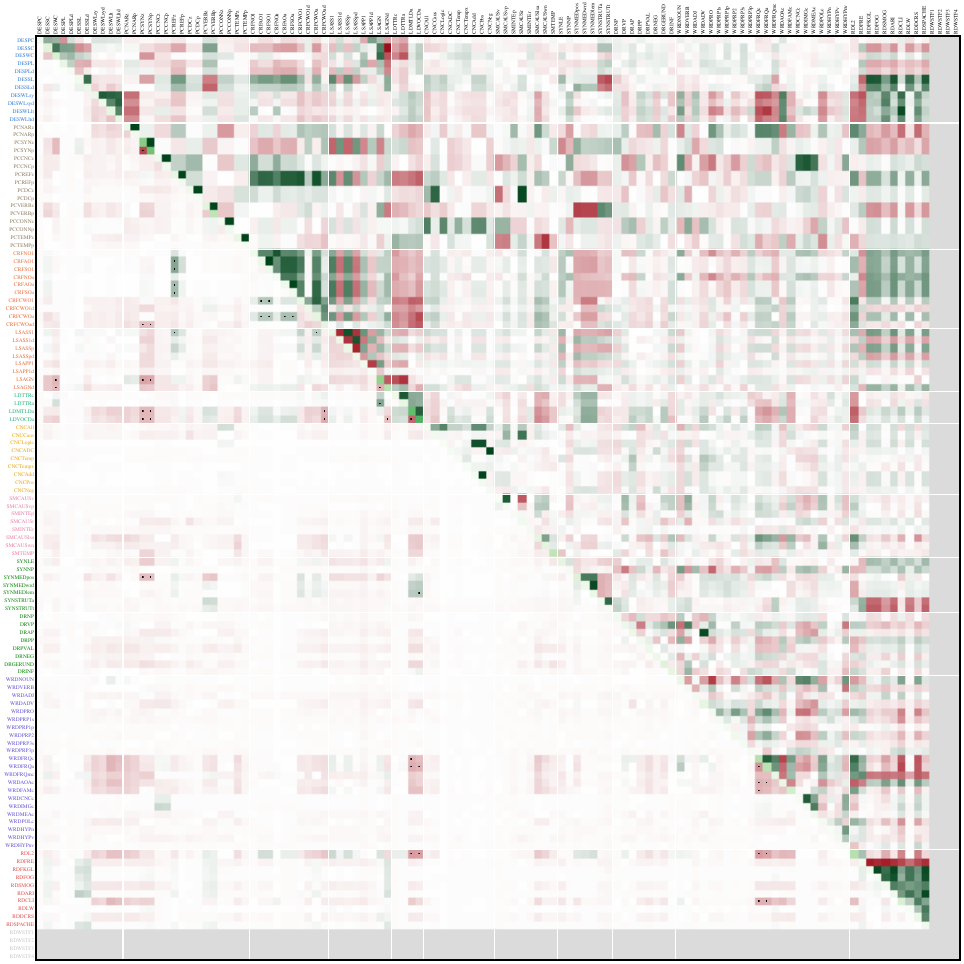}}
\caption{All index pairs, \textbf{ELLIPSE (English): learner proficiency}: 113 indices, 45 edges (black dots; 31 red, 14 green); legend in Figure~\ref{fig:appendix:matrix-legend}.}
\label{fig:appendix:matrix:ellipse_en}
\end{figure*}

\begin{figure*}[tp]
\centering
\makebox[\linewidth][c]{\includegraphics[width=1.1\linewidth]{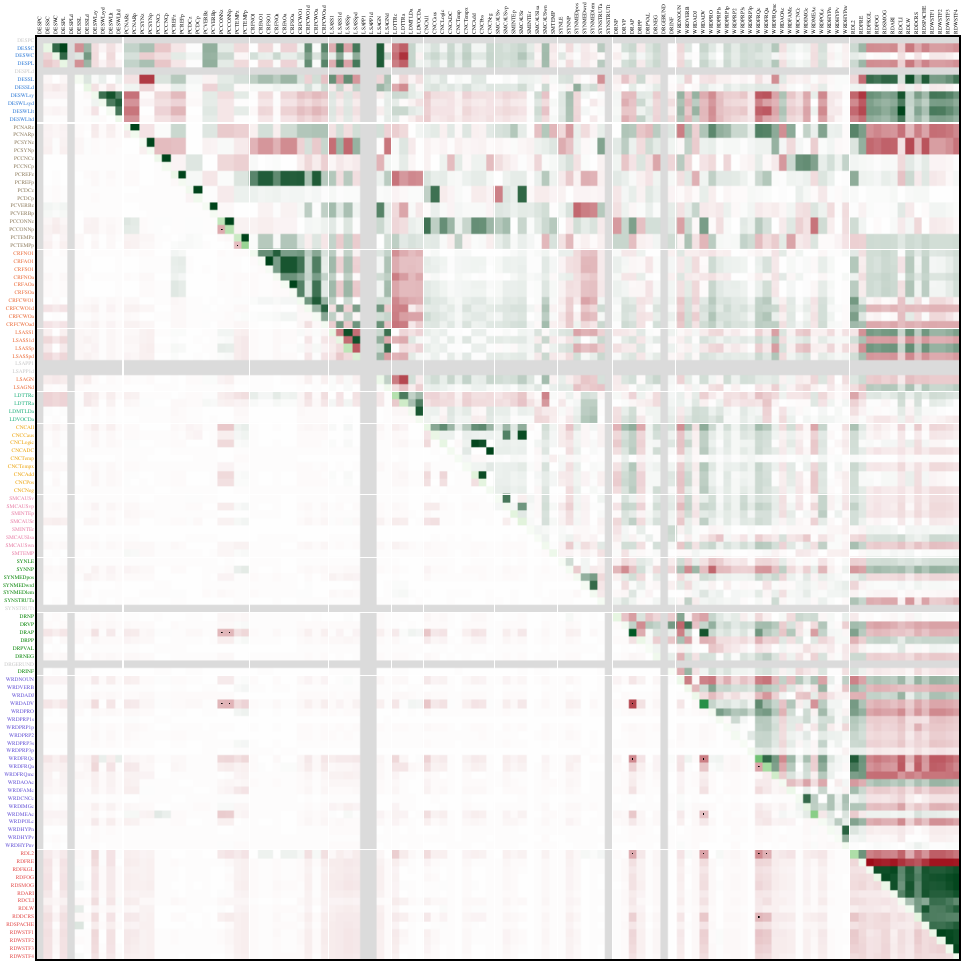}}
\caption{All index pairs, \textbf{Europarl (German): original versus translated}: 111 indices, 16 edges (black dots; 16 red, 0 green); legend in Figure~\ref{fig:appendix:matrix-legend}.}
\label{fig:appendix:matrix:europarl_de}
\end{figure*}

\clearpage

\subsubsection{Descriptive}
\label{sec:appendix:implementation:descriptive}

Indices belonging to the Descriptive category contain information about paragraphs, sentences, words and syllables~\citep[pp.~61--63]{McNamara:et:al:2014}.
To determine paragraphs we use Chonky\footnote{\url{https://github.com/mirth/chonky}} (model \modelname{chonky_mmbert_small_multilingual_1}), unless paragraph boundaries are already annotated in the source corpus, in which case we reuse them.
Sentences are determined by wtpsplit (SaT, model \modelname{sat-12l-sm})~\cite{Frohmann:et:al:2024} within each paragraph, with \modelname{split_on_input_newlines=true}.
For token segmentation SoMaJo~\cite{Proisl:Uhrig:2016} is used within each sentence (\modelname{de_CMC} for German and \modelname{en_PTB} for English).
Next follows word and sentence annotation using Stanza~\cite{Qi:et:al:2020} (package \modelname{default_accurate} for German and English) for POS tags, lemmas, morphology and UD dependencies.
For German, preposition--article contractions are expanded before Stanza annotation, using a fixed lookup table derived from the UD German GSD and HDT treebanks, supplemented with four additional forms (\enquote{hinterm}, \enquote{hinters}, \enquote{überm}, and \enquote{vors}).
Before calculation, sentences without non-punctuation tokens and paragraphs without sentences are removed; this is our own decision for handling this kind of structure, since Coh-Metrix~\cite{McNamara:et:al:2014} descriptions do not explicitly specify how punctuation-only sentences or paragraphs are handled.
Punctuation tokens are furthermore excluded from word counts and word-based denominators in our implementation.
Their use in other calculations follows the rules stated for each index; for example, the \texttt{SYNMED} indices include punctuation in the compared sequences.
This may also differ from the way Coh-Metrix implemented its indices, since its way of handling punctuation tokens is not clearly stated for every single index.
This decision stems from our interpretation of Coh-Metrix' description for the \texttt{DESWC} index~\cite[pp.~61--62]{McNamara:et:al:2014}. 
The standard deviations (\texttt{DESPLd}, \texttt{DESSLd}, \texttt{DESWLsyd} and \texttt{DESWLltd}) are population standard deviations (\texttt{numpy.std}~\cite{Harris:et:al:2020}), so a text with one paragraph, sentence or word has a value of 0.

\paragraph*{\normalfont\modelname{DESPC}}
\texttt{DESPC} is the number of paragraphs in the text~\citep[p.~61]{McNamara:et:al:2014}.
Coh-Metrix~3.0 defines paragraphs by hard returns~\citep[p.~61]{McNamara:et:al:2014}; we use the paragraphs of our preprocessing (see the introduction of this group).
Paragraphs that contain no sentence with a word are not counted.
Without any paragraph, the index is not defined.

\begin{figure}[H]
\centering
\hspace*{0.49\linewidth}\hfill
\includegraphics[width=0.49\linewidth]{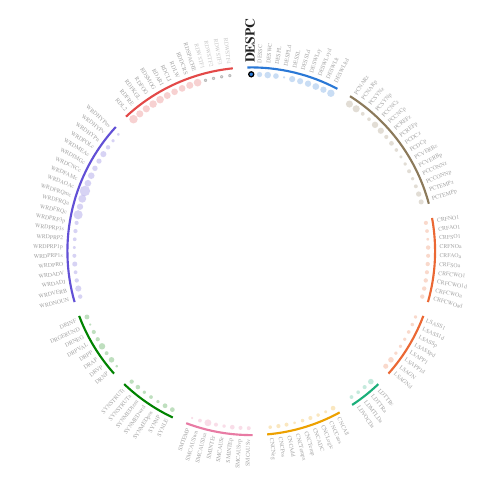}
\caption{\texttt{DESPC}: right CLEAR (English; reading ease); left empty: constant in Bundestag AI (every text has one paragraph); legend in Figure~\ref{fig:appendix:idx-legend}.}
\label{fig:appendix:idx:DESPC}
\end{figure}

\paragraph*{\normalfont\modelname{DESSC}}
\texttt{DESSC} is the number of sentences in the text~\citep[p.~61]{McNamara:et:al:2014}.
Coh-Metrix~3.0 identifies sentences with the OpenNLP sentence splitter~\citep[p.~61]{McNamara:et:al:2014}; we use the sentences of our preprocessing (see the introduction of this group).
Sentences that consist only of punctuation are not counted.
Without any sentence, the index is not defined.

\begin{figure}[H]
\centering
\includegraphics[width=0.49\linewidth]{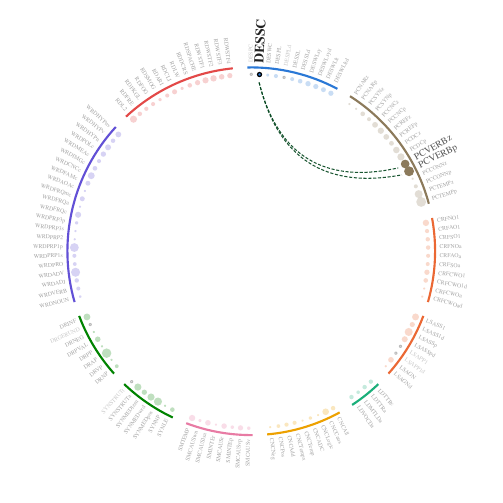}\hfill
\includegraphics[width=0.49\linewidth]{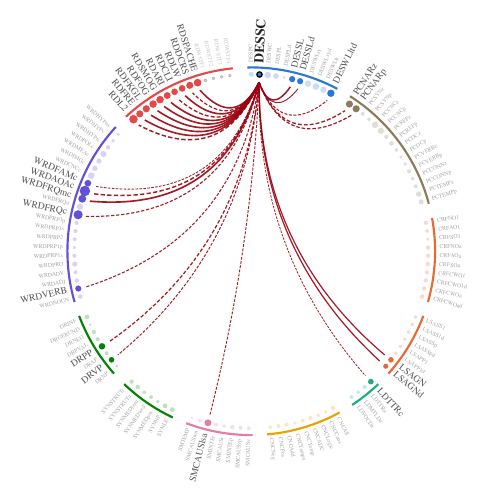}
\caption{\texttt{DESSC}: left Bundestag AI (German; human versus AI / fusion), right CLEAR (English; reading ease); legend in Figure~\ref{fig:appendix:idx-legend}.}
\label{fig:appendix:idx:DESSC}
\end{figure}

\paragraph*{\normalfont\modelname{DESWC}}
\texttt{DESWC} is the number of words in the text~\citep[pp.~61--62]{McNamara:et:al:2014}.
Coh-Metrix~3.0 takes the words from the leaves of the parse trees of the Charniak parser, which are words and punctuation marks~\citep[pp.~61--62]{McNamara:et:al:2014}; whether punctuation marks are counted is not stated.
We count all tokens except punctuation; the other indices of this group use the same words.
A German contraction of a preposition and an article counts as two words (\enquote{zum} $\rightarrow$ \enquote{zu} + \enquote{dem}), as it is split before the annotation (see the introduction of this group).
Without any word, the index is not defined.

\begin{figure}[H]
\centering
\includegraphics[width=0.49\linewidth]{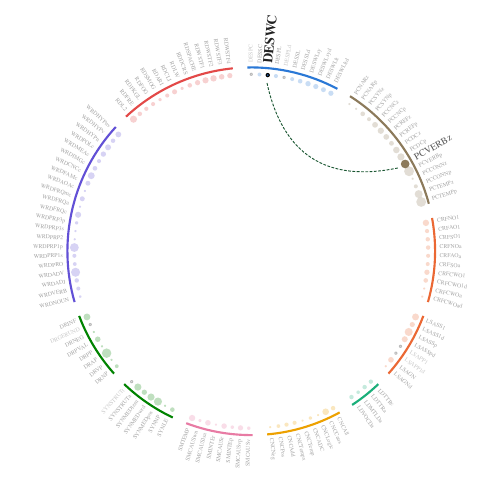}\hfill
\includegraphics[width=0.49\linewidth]{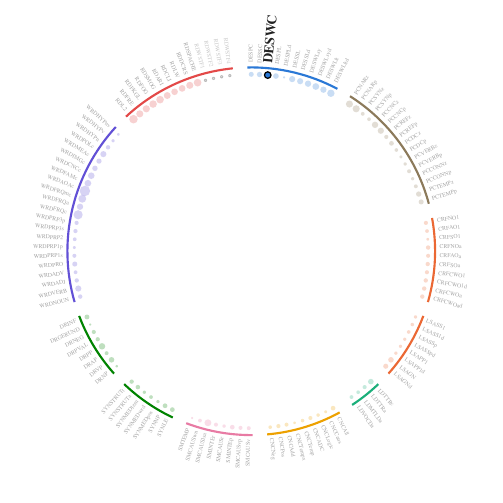}
\caption{\texttt{DESWC}: left Bundestag AI (German; human versus AI / fusion), right CLEAR (English; reading ease); legend in Figure~\ref{fig:appendix:idx-legend}.}
\label{fig:appendix:idx:DESWC}
\end{figure}

\paragraph*{\normalfont\modelname{DESPL}}
\texttt{DESPL} is the mean number of sentences per paragraph~\citep[p.~62]{McNamara:et:al:2014}.
Paragraphs and sentences are those of \texttt{DESPC} and \texttt{DESSC}.
\texttt{DESPL} is the mean of the sentence counts of the paragraphs; without any paragraph, it is not defined.

\begin{figure}[H]
\centering
\includegraphics[width=0.49\linewidth]{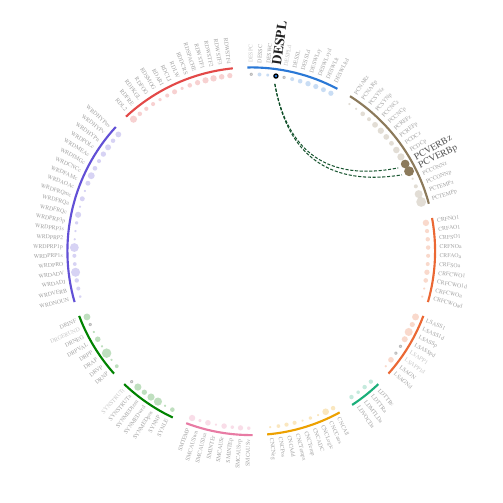}\hfill
\includegraphics[width=0.49\linewidth]{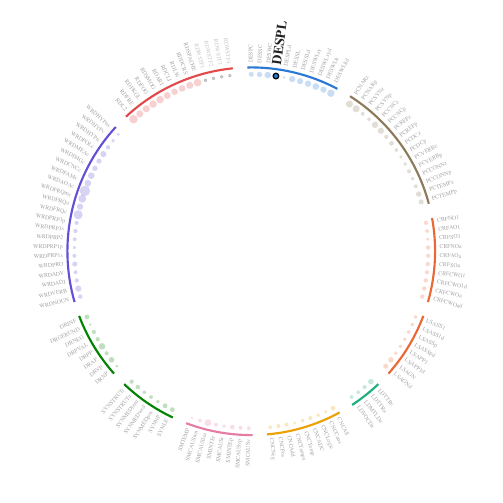}
\caption{\texttt{DESPL}: left Bundestag AI (German; human versus AI / fusion), right CLEAR (English; reading ease); legend in Figure~\ref{fig:appendix:idx-legend}.}
\label{fig:appendix:idx:DESPL}
\end{figure}

\paragraph*{\normalfont\modelname{DESPLd}}
\texttt{DESPLd} is the standard deviation of the number of sentences per paragraph~\citep[p.~62]{McNamara:et:al:2014}.
Paragraphs and sentences are those of \texttt{DESPL}.
Without any paragraph, the index is not defined.

\begin{figure}[H]
\centering
\hspace*{0.49\linewidth}\hfill
\includegraphics[width=0.49\linewidth]{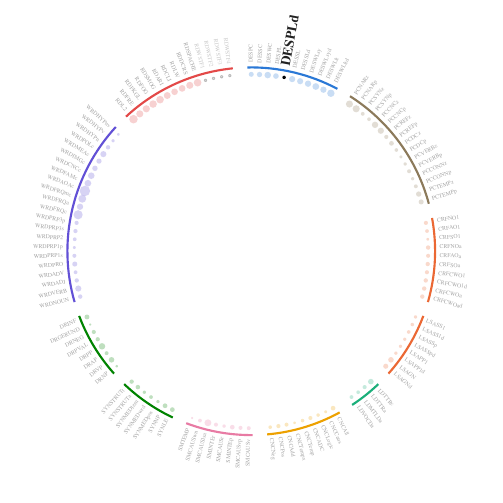}
\caption{\texttt{DESPLd}: right CLEAR (English; reading ease); left empty: constant in Bundestag AI (every text has one paragraph); legend in Figure~\ref{fig:appendix:idx-legend}.}
\label{fig:appendix:idx:DESPLd}
\end{figure}

\paragraph*{\normalfont\modelname{DESSL}}
\texttt{DESSL} is the mean number of words per sentence~\citep[p.~62]{McNamara:et:al:2014}.
Coh-Metrix~3.0 counts as a word anything that the Charniak parser tags with a part of speech~\citep[p.~62]{McNamara:et:al:2014}; we use the words of \texttt{DESWC} (all tokens except punctuation) and the sentences of \texttt{DESSC}.
\texttt{DESSL} is the mean of the word counts of the sentences; without any sentence, it is not defined.

\begin{figure}[H]
\centering
\includegraphics[width=0.49\linewidth]{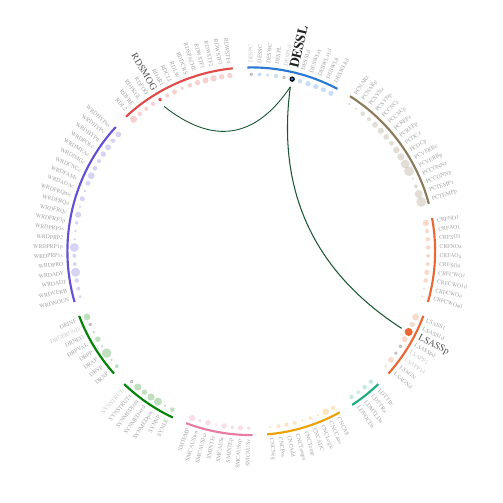}\hfill
\includegraphics[width=0.49\linewidth]{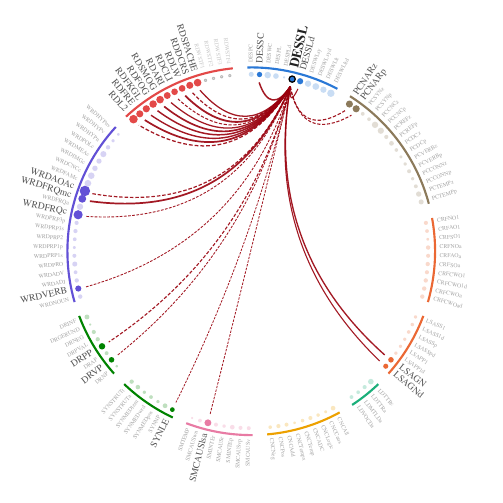}
\caption{\texttt{DESSL}: left Bundestag AI (German; human versus AI / fusion), right CLEAR (English; reading ease); legend in Figure~\ref{fig:appendix:idx-legend}.}
\label{fig:appendix:idx:DESSL}
\end{figure}

\paragraph*{\normalfont\modelname{DESSLd}}
\texttt{DESSLd} is the standard deviation of the number of words per sentence~\citep[p.~62]{McNamara:et:al:2014}.
Words and sentences are those of \texttt{DESSL}.
Without any sentence, the index is not defined.

\begin{figure}[H]
\centering
\includegraphics[width=0.49\linewidth]{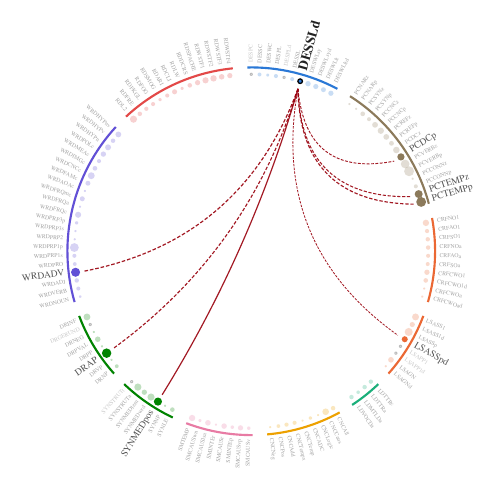}\hfill
\includegraphics[width=0.49\linewidth]{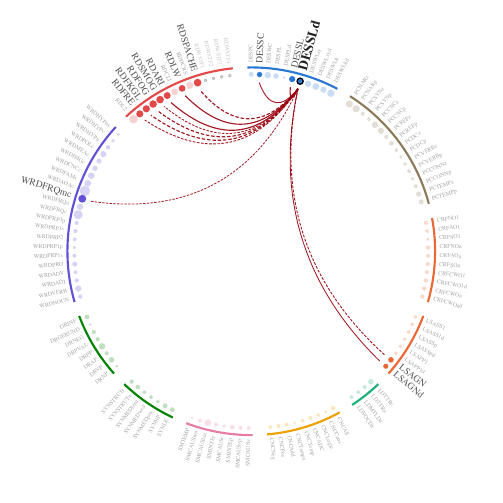}
\caption{\texttt{DESSLd}: left Bundestag AI (German; human versus AI / fusion), right CLEAR (English; reading ease); legend in Figure~\ref{fig:appendix:idx-legend}.}
\label{fig:appendix:idx:DESSLd}
\end{figure}

\paragraph*{\normalfont\modelname{DESWLsy}}
\texttt{DESWLsy} is the mean number of syllables per word~\citep[p.~62]{McNamara:et:al:2014}.
The book does not say how Coh-Metrix~3.0 counts syllables.
Words are those of \texttt{DESWC} (all tokens except punctuation).
For German, we count the vowel nuclei of the spelling: the vowels \enquote{a}, \enquote{e}, \enquote{i}, \enquote{o}, \enquote{u}, \enquote{ä}, \enquote{ö}, \enquote{ü} and \enquote{y}.
The combinations \enquote{äu}, \enquote{ai}, \enquote{au}, \enquote{ay}, \enquote{ei}, \enquote{ey}, \enquote{eu}, \enquote{ie}, \enquote{aa}, \enquote{ee}, \enquote{oo} and \enquote{io} count as one nucleus and \enquote{u} after \enquote{q} as none.
A hyphenated word counts the syllables of its parts, and a word of two to five letters with at least two capitals is read letter by letter (\enquote{SPD} and \enquote{AfD} have three syllables, \enquote{Y} counts three).
Of a split contraction, the first word counts its own syllables, which are those of the contracted form, and the second word counts 0 (\enquote{im} $\rightarrow$ \enquote{in} with one syllable + \enquote{dem} with 0).
For English, we count the vowels of the first pronunciation in the CMU Pronouncing Dictionary (as distributed with NLTK).
For a word that is not in the dictionary, we count the vowel groups of the spelling.
We subtract one for a silent final \enquote{e} (\enquote{make}, but not \enquote{table} or \enquote{free}) and for a final \enquote{ed} or \enquote{es} that adds no syllable (\enquote{walked}, \enquote{makes}, but not \enquote{wanted} or \enquote{boxes}).
An all-capital word of two to five letters is read letter by letter (\enquote{W} counts three).
A clitic split off by the tokeniser (\enquote{n't}, \enquote{'s}, \enquote{'ll}, \enquote{'re}, \enquote{'ve}, \enquote{'d}, \enquote{'m}) counts the syllables it adds to the preceding word.
This is the difference between the dictionary entries of the contracted form and of the preceding word (\enquote{n't} adds one syllable to \enquote{did} and none to \enquote{do}).
If one of them is not in the dictionary, the clitic counts 1 for \enquote{n't} after a consonant and for \enquote{'s} after a word ending in \enquote{s}, \enquote{x}, \enquote{z}, \enquote{ch}, \enquote{sh}, \enquote{ge} or \enquote{ce}, and 0 otherwise.
A word without a vowel, e.g., a number, counts one syllable (in English, if it is not in the dictionary).
\texttt{DESWLsy} is the mean over all words; without any word, it is not defined.

\begin{figure}[H]
\centering
\includegraphics[width=0.49\linewidth]{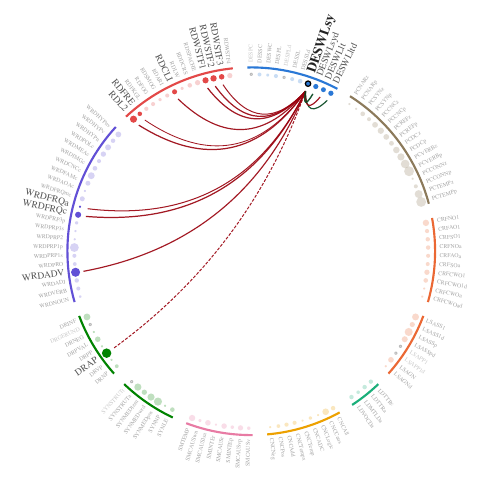}\hfill
\includegraphics[width=0.49\linewidth]{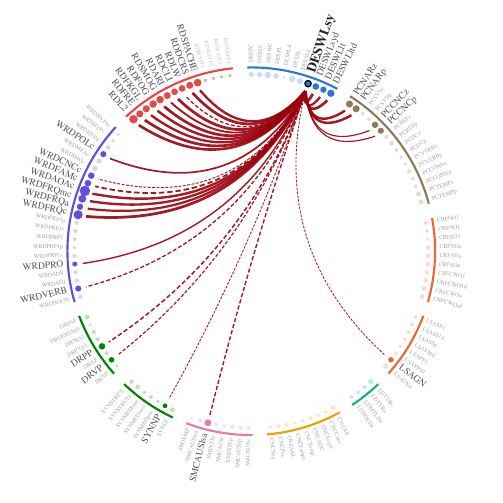}
\caption{\texttt{DESWLsy}: left Bundestag AI (German; human versus AI / fusion), right CLEAR (English; reading ease); legend in Figure~\ref{fig:appendix:idx-legend}.}
\label{fig:appendix:idx:DESWLsy}
\end{figure}

\paragraph*{\normalfont\modelname{DESWLsyd}}
\texttt{DESWLsyd} is the standard deviation of the number of syllables per word~\citep[p.~62]{McNamara:et:al:2014}.
Words and syllables are those of \texttt{DESWLsy}.
Without any word, the index is not defined.

\begin{figure}[H]
\centering
\includegraphics[width=0.49\linewidth]{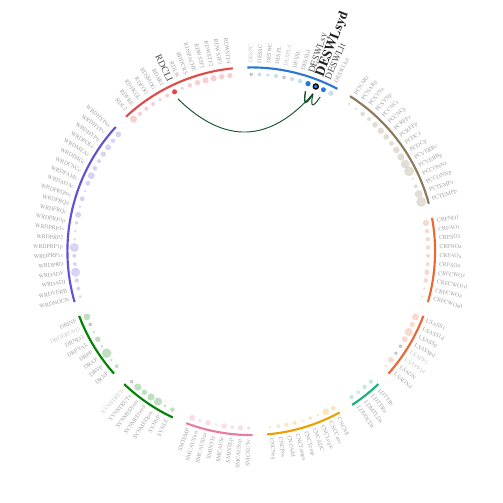}\hfill
\includegraphics[width=0.49\linewidth]{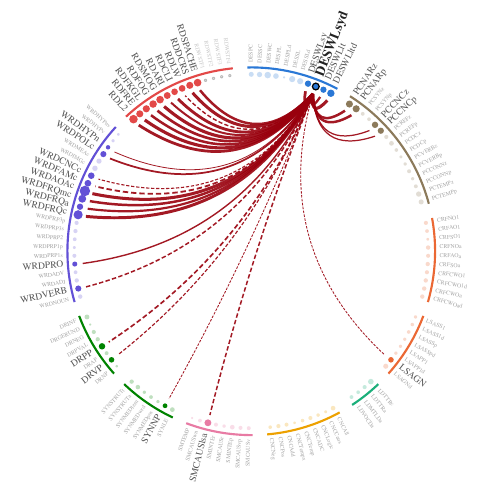}
\caption{\texttt{DESWLsyd}: left Bundestag AI (German; human versus AI / fusion), right CLEAR (English; reading ease); legend in Figure~\ref{fig:appendix:idx-legend}.}
\label{fig:appendix:idx:DESWLsyd}
\end{figure}

\paragraph*{\normalfont\modelname{DESWLlt}}
\texttt{DESWLlt} is the mean number of letters per word~\citep[p.~63]{McNamara:et:al:2014}.
Words are those of \texttt{DESWC} (all tokens except punctuation).
Letters are the characters for which Python's \texttt{str.isalpha()} is true, so digits and other symbols do not count, and a word without letters counts 0.
Of a split German contraction, the first word counts the letters of the contracted form and the second word counts 0, so \enquote{zum} contributes 3 letters and 2 words.
\texttt{DESWLlt} is the mean over all words; without any word, it is not defined.

\begin{figure}[H]
\centering
\includegraphics[width=0.49\linewidth]{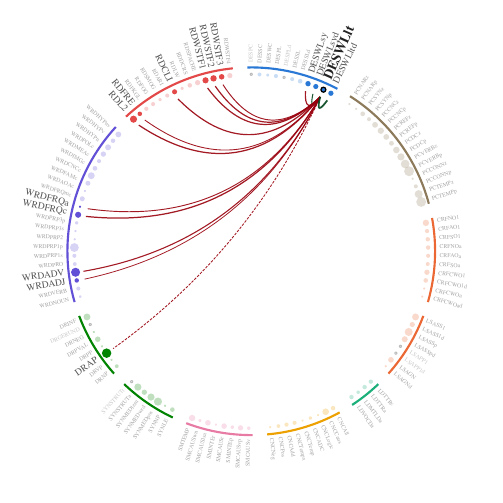}\hfill
\includegraphics[width=0.49\linewidth]{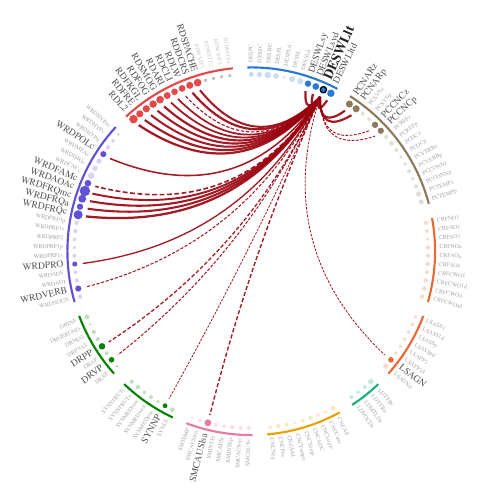}
\caption{\texttt{DESWLlt}: left Bundestag AI (German; human versus AI / fusion), right CLEAR (English; reading ease); legend in Figure~\ref{fig:appendix:idx-legend}.}
\label{fig:appendix:idx:DESWLlt}
\end{figure}

\paragraph*{\normalfont\modelname{DESWLltd}}
\texttt{DESWLltd} is the standard deviation of the number of letters per word~\citep[p.~63]{McNamara:et:al:2014}.
Words and letters are those of \texttt{DESWLlt}.
Without any word, the index is not defined.

\begin{figure}[H]
\centering
\includegraphics[width=0.49\linewidth]{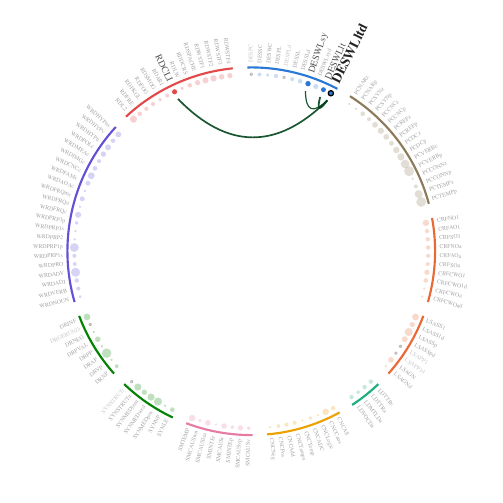}\hfill
\includegraphics[width=0.49\linewidth]{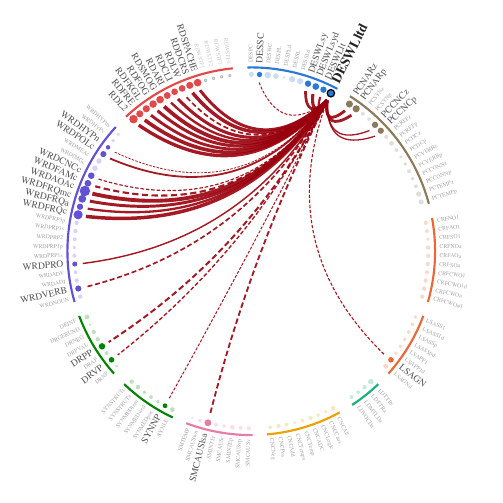}
\caption{\texttt{DESWLltd}: left Bundestag AI (German; human versus AI / fusion), right CLEAR (English; reading ease); legend in Figure~\ref{fig:appendix:idx-legend}.}
\label{fig:appendix:idx:DESWLltd}
\end{figure}

\subsubsection{Text Easability Principal Component Scores}
\label{sec:appendix:implementation:easability}
The Text Easability group consists of indices representing the z-score and percentile values~\citep[p.~84]{McNamara:et:al:2014}, derived from PCA models fitted on reference corpora.
Our standard models (REF models) are fitted separately for English and German on language-specific reference corpora, both comprising nine registers, each containing \numprint{1000} passages of 250--350 words.
These registers consist of news reports, personal narrative, encyclopedia, informational description, research and expert, how-to, opinion/review/advice, persuasion/commercial and fiction.
For English these passages come from FineWeb~\cite{Penedo:et:al:2024}, Wikipedia, Wikinews, the economics journal Intereconomics (research and expert texts) and fiction from 1900 to 1918 from PG-19~\cite{Rae:et:al:2019} (Project Gutenberg); for German they come from FineWeb-2~\cite{Penedo:et:al:2025}, Wikipedia, Wikinews, the economics journal Wirtschaftsdienst (research and expert texts) and German fiction of 1900 to 1930~\cite{Rohrbacher:2025}.
As an alternative we use the CommonLit Ease of Readability (CLEAR) corpus~\cite{Crossley:et:al:2023} for English and a translated version using Kolibri-1 (\modelname{Q4_K_M})~\cite{AlephAlpha:2026} for German (prompt in \autoref{sec:appendix:translation_prompts}), without the \numprint{55} excerpts whose translation was truncated or did not keep the paragraphs (\numprint{4669} of \numprint{4724} excerpts).
The original Coh-Metrix~3.0 Text Easability models were fitted on the TASA corpus~\citep[p.~228]{Graesser:et:al:2011}, \citep[p.~84]{McNamara:et:al:2014}.
To create a model, all indices, excluding the Text Easability indices, are calculated for every reference text.
The feature selection follows the 53 published features of \citet[p.~228]{Graesser:et:al:2011}.
They are listed in Table~1 of \citet[p.~229]{Graesser:et:al:2011}; the Coh-Metrix book reports 54 indices for the same analysis~\citep[p.~84]{McNamara:et:al:2014} but does not list them, so we follow the published list.
Since four of these features cannot be represented as separate inputs by the available Coh-Metrix~3.0 indices (Ratio of function words to content words, Lexical diversity---verbs, Verb tense repetition, Verb aspect repetition), our model created using the CLEAR corpus has 49 features for both languages.
For our REF models, we further reduced the features: of each pair of strongly correlating features ($|r|>0.90$), we removed the one that has the higher mean absolute correlation to the other features; this leads to an exclusion of the features Stem overlap---all sentences, Logical connectives, Word frequency (logarithm) and LSA overlap---adjacent sentences for English and Stem overlap---all sentences, Logical connectives and LSA overlap---adjacent sentences for German.
Additionally, we exclude the \texttt{SMINTEr} index from these models, since with it, narrativity and connectivity merged into one component and \texttt{SMINTEr} formed a component of its own.
This leads to 44 features for the English and 45 features for the German model.
The following mean imputation, feature standardisation and principal component analysis are implemented with scikit-learn~\cite{Pedregosa:et:al:2011}.
In the next step, missing values are substituted by the mean of the observed values of the respective feature in the reference corpus, then all values are standardised to a common scale:
\[
u_j = \frac{x_j - \mu_j}{s_j},
\]
with the feature value $x_j$, its mean $\mu_j$ and its population standard deviation $s_j$.
After that the PCA identifies orthogonal linear combinations of the standardised features that successively maximise the remaining variance among the reference texts.
To stay true to the original published procedure, we set a fixed number of eight components, regardless of the corpus~\citep[p.~228]{Graesser:et:al:2011}, \citep[p.~84]{McNamara:et:al:2014}.
For each input feature, a loading is computed on every component.
Loadings describe how strong the relationship between features and components is and in what direction it goes.
Next we use Varimax~\cite{Kaiser:1958} rotation, as \citet[p.~228]{Graesser:et:al:2011}, to obtain a simpler loading structure and a clearer separation between strong and weak loadings.
The eight dimensions stay orthogonal and the rotation does not change their total explained variance.
For the CLEAR models and the German REF model, predefined marker features and their expected directions are used to name the rotated components.
These predefined markers and their directions were derived from the component descriptions of Coh-Metrix~3.0~\citep[pp.~85--86]{McNamara:et:al:2014}, using the measures of \citet[p.~229, Table~1]{Graesser:et:al:2011}.
Of the 31 markers, 26 load primarily on the corresponding component in Table~1 of \citet[p.~229]{Graesser:et:al:2011} with the same sign.
The other five follow the descriptions of the components in Coh-Metrix~3.0, whose names and scope partly differ from the components of \citet[p.~229, note to Table~1]{Graesser:et:al:2011}:
Connectivity covers the logical relations that are explicitly conveyed by connectives~\citep[p.~86]{McNamara:et:al:2014}, so connectives and logical connectives are markers, although they load on causal cohesion in Table~1;
Temporality covers cues about temporality as well as its consistency~\citep[p.~86]{McNamara:et:al:2014}, so temporal connectives are a marker besides temporal cohesion, also because verb tense and aspect repetition are not among our inputs;
and Syntactic Simplicity covers sentences with fewer words and simpler, familiar syntactic structures~\citep[p.~85]{McNamara:et:al:2014}, so modifiers per noun phrase and the dissimilarity of parts of speech between sentences are negative markers, although they load on narrativity in Table~1.
For every candidate name and component, a marker score is calculated as the mean of the direction-adjusted marker loadings.
This results in an eight-by-eight matrix, with candidate names as rows and rotated components as columns.
The names are then assigned to the components by maximising the sum of the absolute marker scores.
Since assignments are optimised jointly, it is possible that a name is not assigned to the component with the highest fitting score, but to the component that best maximises the absolute score.
Each name and component is used exactly once.
Then the sign of each assigned component is adjusted so that its marker score is positive.
Since this assignment does not require a minimum marker score, an assigned name may fit its component only weakly.
Component names are model-specific assignments and are not to be mistaken as equivalent to the components of Coh-Metrix~3.0~\citep[pp.~85--86]{McNamara:et:al:2014}.
For the English REF model, naming and sign orientation are instead based on Tucker's congruence~\cite{Lorenzo:et:al:2006} with the German REF model.
Congruence is calculated for each pair of English and German components using their loading profiles across 44 shared input features.
This also results in an eight-by-eight matrix, where the one-to-one assignment maximises the sum of the absolute congruences.
The sign of each English component is adjusted in a way that its congruence with the matched German component is positive.
In the REF models, \texttt{PCVERB} is interpreted as semantic overlap and \texttt{PCTEMP} as third-person narration.
This is because their refitted loading patterns do not adequately match the original constructs verb cohesion and temporality~\citep[pp.~85--86]{McNamara:et:al:2014}: in the German REF model, \texttt{PCVERB} loads mainly on the dissimilarity of parts of speech between sentences (negative) and LSA givenness, and \texttt{PCTEMP} on third-person pronouns.
For these two components, the congruence between the English and the German model is low (0.73 and 0.43; 0.81 to 0.96 for the other six), so their names fit the English components less well.
The CLEAR models keep the original names~\citep[pp.~85--86]{McNamara:et:al:2014}.
For all models, the final component-score weights combine the PCA eigenvectors, scaling by the inverse square roots of the corresponding eigenvalues, and the Varimax rotation.
Component ordering and sign orientation are incorporated into these weights.
The resulting component scores have a mean of approximately zero and unit variance in the reference corpus.
The weights are stored for scoring new texts.
To determine the Text Easability Scores for a new text, the basic indices are calculated, standardised with the saved reference values and then their weighted sum is calculated.
The weighted sum for each of the eight components is their z-score.
The percentile is calculated by interpolation between \numprint{1001} saved quantiles from the reference corpus; a percentile of 80 would mean that the text's component is higher than approximately 80\% of the reference texts.
If an input label is present but its value is undefined, it counts as the reference mean if it was also undefined in some reference texts.
If an input was not computed at all, or its value is undefined although it was defined in all reference texts, all Text Easability indices are not defined.
Since the input labels name the resources used (e.g. the word vectors), inputs computed with other resources than those of the reference corpus also leave the indices undefined.
Each component is reported as a z-score (index names ending in \texttt{z}) and as a percentile (ending in \texttt{p}); as in Coh-Metrix~3.0, higher values mean an easier text~\citep[p.~84]{McNamara:et:al:2014}.
In Coh-Metrix~3.0, both refer to the TASA corpus~\citep[p.~84]{McNamara:et:al:2014}; in our refitted models, they refer to the reference corpus of the model.
The REF models give the main values of the indices (labels with \texttt{\_REFIT\_REFa} for English and \texttt{\_REFIT\_REFv1} for German), the CLEAR models additional values (\texttt{\_REFIT\_CLEAR} and \texttt{\_REFIT\_CLEARtr}; Table~\ref{tab:cohmetrix-resources}).

\paragraph*{\normalfont\modelname{PCNARz}}
\texttt{PCNARz} is the z-score~\citep[p.~84]{McNamara:et:al:2014} of the narrativity component~\citep[p.~85]{McNamara:et:al:2014} of our refitted Text Easability models (see the introduction of this group).
In Coh-Metrix~3.0, this component describes how far a text tells a story, with characters, events, places and things that are familiar to the reader; non-narrative texts on less familiar topics lie at the opposite end~\citep[p.~85]{McNamara:et:al:2014}.

\begin{figure}[H]
\centering
\includegraphics[width=0.49\linewidth]{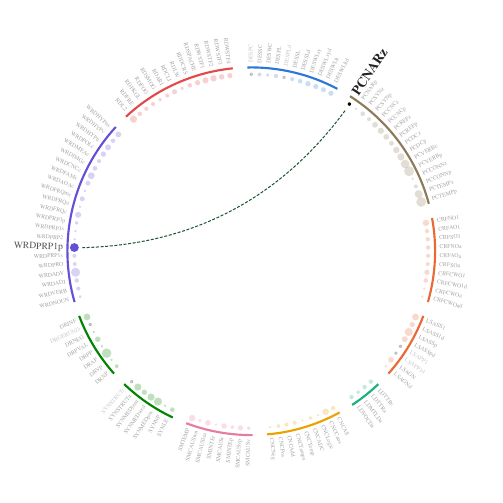}\hfill
\includegraphics[width=0.49\linewidth]{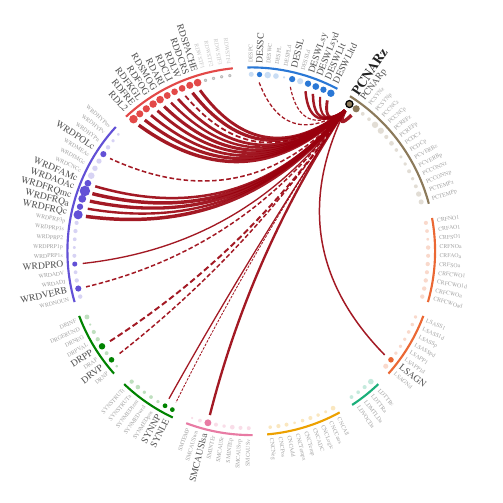}
\caption{\texttt{PCNARz}: left Bundestag AI (German; human versus AI / fusion), right CLEAR (English; reading ease); legend in Figure~\ref{fig:appendix:idx-legend}.}
\label{fig:appendix:idx:PCNARz}
\end{figure}

\paragraph*{\normalfont\modelname{PCNARp}}
\texttt{PCNARp} is the percentile~\citep[p.~84]{McNamara:et:al:2014} of the narrativity component~\citep[p.~85]{McNamara:et:al:2014} of our refitted Text Easability models, computed from \texttt{PCNARz} with the reference corpus of the model (see the introduction of this group).

\begin{figure}[H]
\centering
\includegraphics[width=0.49\linewidth]{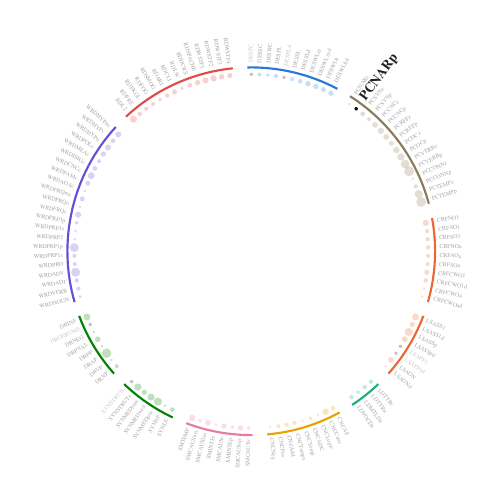}\hfill
\includegraphics[width=0.49\linewidth]{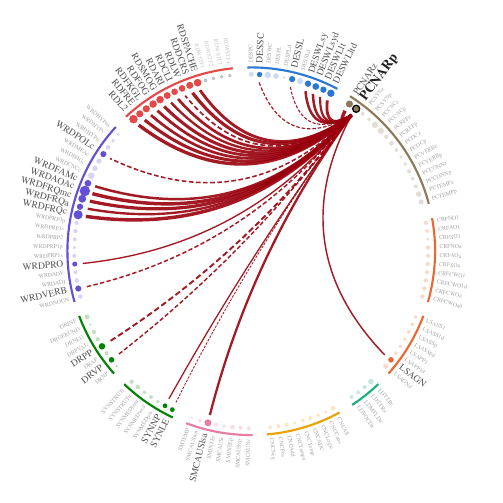}
\caption{\texttt{PCNARp}: left Bundestag AI (German; human versus AI / fusion), right CLEAR (English; reading ease); legend in Figure~\ref{fig:appendix:idx-legend}.}
\label{fig:appendix:idx:PCNARp}
\end{figure}

\paragraph*{\normalfont\modelname{PCSYNz}}
\texttt{PCSYNz} is the z-score~\citep[p.~84]{McNamara:et:al:2014} of the syntactic simplicity component~\citep[p.~85]{McNamara:et:al:2014} of our refitted Text Easability models (see the introduction of this group).
In Coh-Metrix~3.0, this component describes how far the sentences of a text contain fewer words and use simpler, familiar syntactic structures~\citep[p.~85]{McNamara:et:al:2014}.

\begin{figure}[H]
\centering
\includegraphics[width=0.49\linewidth]{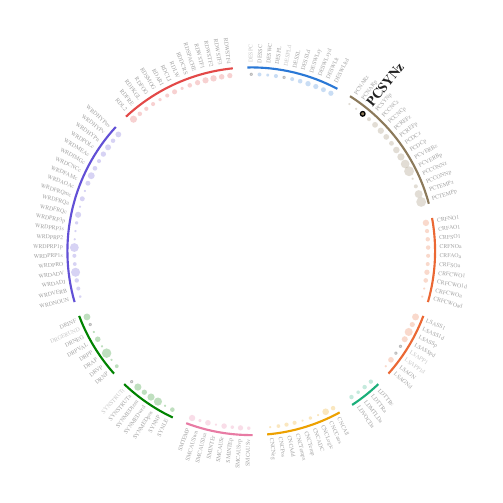}\hfill
\includegraphics[width=0.49\linewidth]{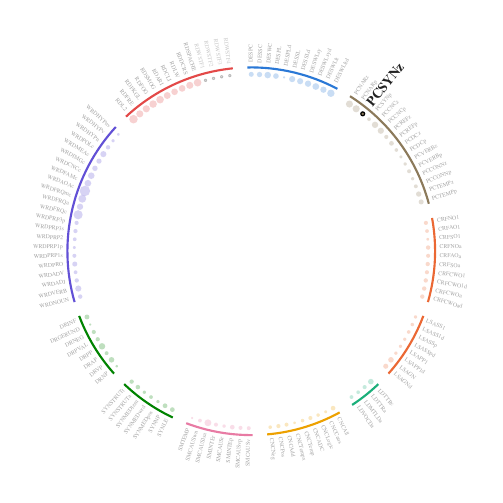}
\caption{\texttt{PCSYNz}: left Bundestag AI (German; human versus AI / fusion), right CLEAR (English; reading ease); legend in Figure~\ref{fig:appendix:idx-legend}.}
\label{fig:appendix:idx:PCSYNz}
\end{figure}

\paragraph*{\normalfont\modelname{PCSYNp}}
\texttt{PCSYNp} is the percentile~\citep[p.~84]{McNamara:et:al:2014} of the syntactic simplicity component~\citep[p.~85]{McNamara:et:al:2014} of our refitted Text Easability models, computed from \texttt{PCSYNz} with the reference corpus of the model (see the introduction of this group).

\begin{figure}[H]
\centering
\includegraphics[width=0.49\linewidth]{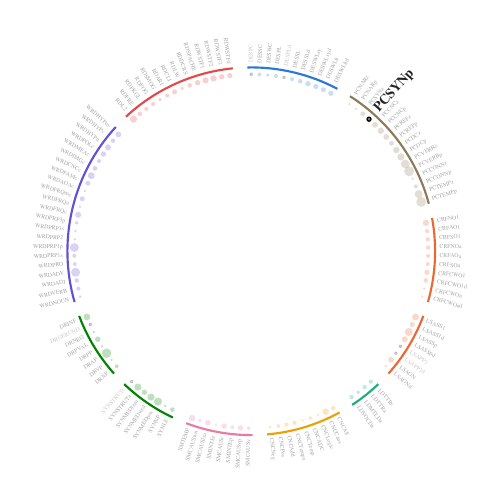}\hfill
\includegraphics[width=0.49\linewidth]{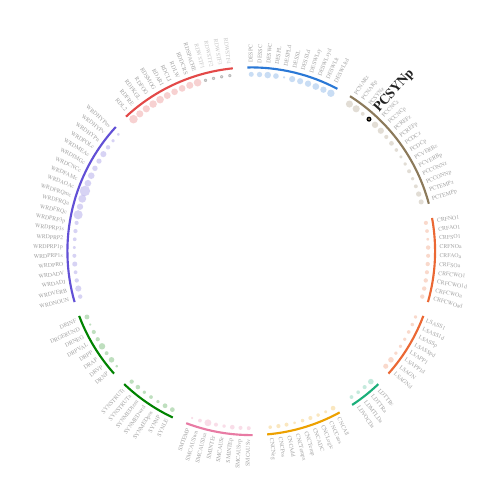}
\caption{\texttt{PCSYNp}: left Bundestag AI (German; human versus AI / fusion), right CLEAR (English; reading ease); legend in Figure~\ref{fig:appendix:idx-legend}.}
\label{fig:appendix:idx:PCSYNp}
\end{figure}

\paragraph*{\normalfont\modelname{PCCNCz}}
\texttt{PCCNCz} is the z-score~\citep[p.~84]{McNamara:et:al:2014} of the word concreteness component~\citep[p.~85]{McNamara:et:al:2014} of our refitted Text Easability models (see the introduction of this group).
In Coh-Metrix~3.0, this component describes how far the content words of a text are concrete and meaningful and evoke mental images, as opposed to abstract words~\citep[p.~85]{McNamara:et:al:2014}.

\begin{figure}[H]
\centering
\includegraphics[width=0.49\linewidth]{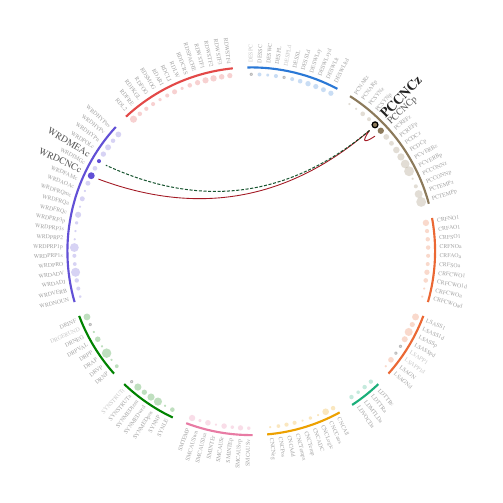}\hfill
\includegraphics[width=0.49\linewidth]{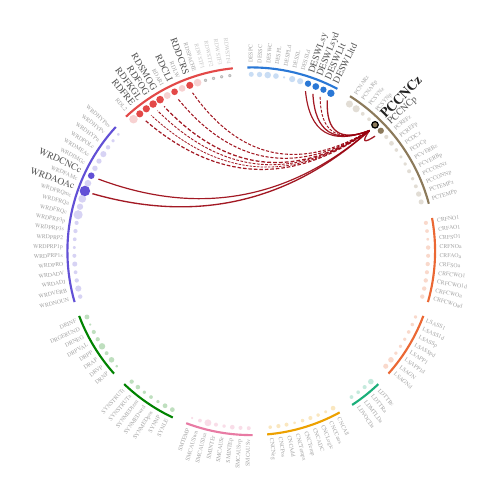}
\caption{\texttt{PCCNCz}: left Bundestag AI (German; human versus AI / fusion), right CLEAR (English; reading ease); legend in Figure~\ref{fig:appendix:idx-legend}.}
\label{fig:appendix:idx:PCCNCz}
\end{figure}

\paragraph*{\normalfont\modelname{PCCNCp}}
\texttt{PCCNCp} is the percentile~\citep[p.~84]{McNamara:et:al:2014} of the word concreteness component~\citep[p.~85]{McNamara:et:al:2014} of our refitted Text Easability models, computed from \texttt{PCCNCz} with the reference corpus of the model (see the introduction of this group).

\begin{figure}[H]
\centering
\includegraphics[width=0.49\linewidth]{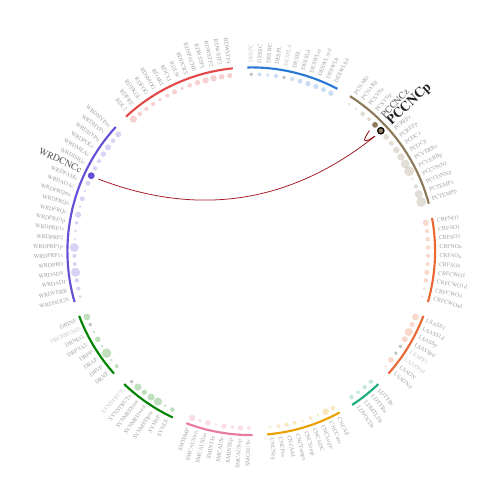}\hfill
\includegraphics[width=0.49\linewidth]{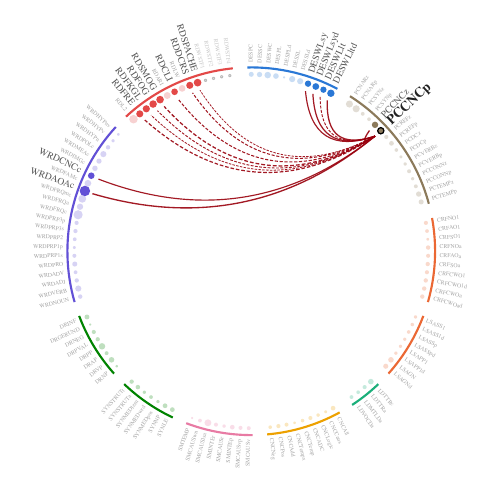}
\caption{\texttt{PCCNCp}: left Bundestag AI (German; human versus AI / fusion), right CLEAR (English; reading ease); legend in Figure~\ref{fig:appendix:idx-legend}.}
\label{fig:appendix:idx:PCCNCp}
\end{figure}

\paragraph*{\normalfont\modelname{PCREFz}}
\texttt{PCREFz} is the z-score~\citep[p.~84]{McNamara:et:al:2014} of the referential cohesion component~\citep[p.~85]{McNamara:et:al:2014} of our refitted Text Easability models (see the introduction of this group).
In Coh-Metrix~3.0, this component describes how far words and ideas overlap across the sentences and the entire text~\citep[p.~85]{McNamara:et:al:2014}.

\begin{figure}[H]
\centering
\includegraphics[width=0.49\linewidth]{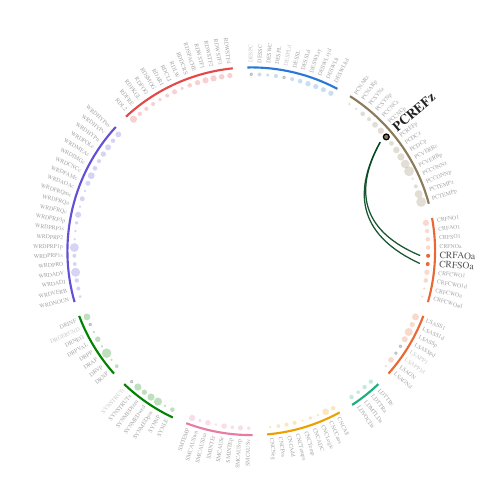}\hfill
\includegraphics[width=0.49\linewidth]{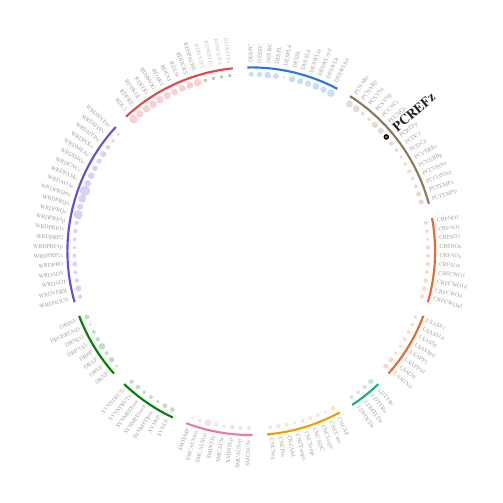}
\caption{\texttt{PCREFz}: left Bundestag AI (German; human versus AI / fusion), right CLEAR (English; reading ease); legend in Figure~\ref{fig:appendix:idx-legend}.}
\label{fig:appendix:idx:PCREFz}
\end{figure}

\paragraph*{\normalfont\modelname{PCREFp}}
\texttt{PCREFp} is the percentile~\citep[p.~84]{McNamara:et:al:2014} of the referential cohesion component~\citep[p.~85]{McNamara:et:al:2014} of our refitted Text Easability models, computed from \texttt{PCREFz} with the reference corpus of the model (see the introduction of this group).

\begin{figure}[H]
\centering
\includegraphics[width=0.49\linewidth]{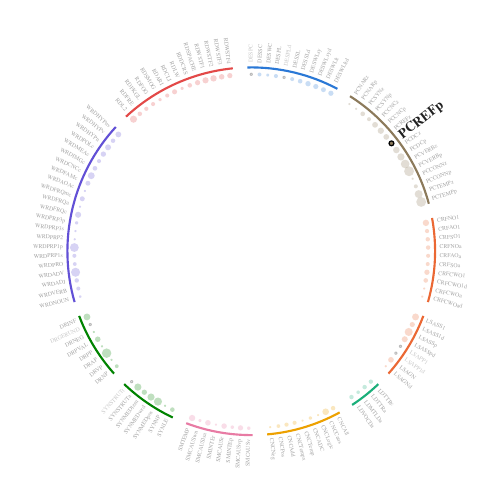}\hfill
\includegraphics[width=0.49\linewidth]{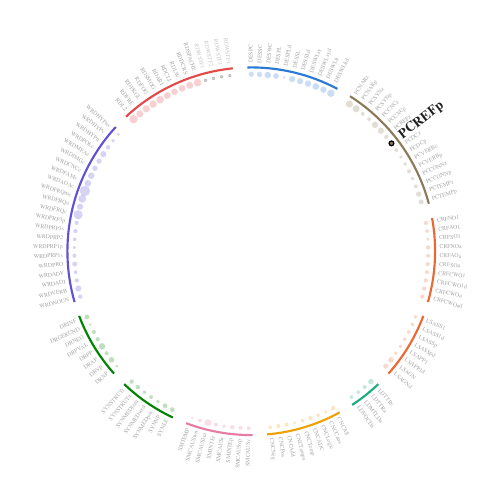}
\caption{\texttt{PCREFp}: left Bundestag AI (German; human versus AI / fusion), right CLEAR (English; reading ease); legend in Figure~\ref{fig:appendix:idx-legend}.}
\label{fig:appendix:idx:PCREFp}
\end{figure}

\paragraph*{\normalfont\modelname{PCDCz}}
\texttt{PCDCz} is the z-score~\citep[p.~84]{McNamara:et:al:2014} of the deep cohesion component~\citep[p.~85]{McNamara:et:al:2014} of our refitted Text Easability models (see the introduction of this group).
In Coh-Metrix~3.0, this component describes how far a text contains causal and intentional connectives where it expresses causal and logical relationships~\citep[p.~85]{McNamara:et:al:2014}.

\begin{figure}[H]
\centering
\includegraphics[width=0.49\linewidth]{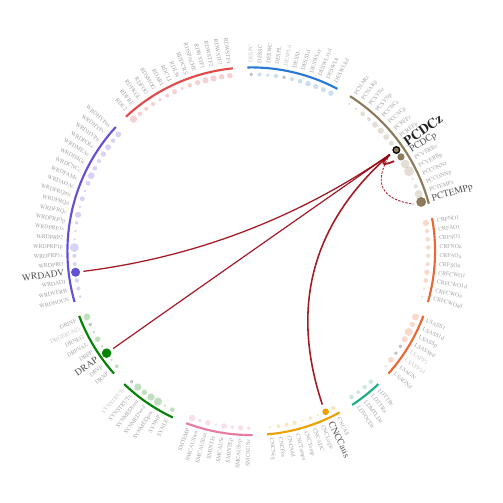}\hfill
\includegraphics[width=0.49\linewidth]{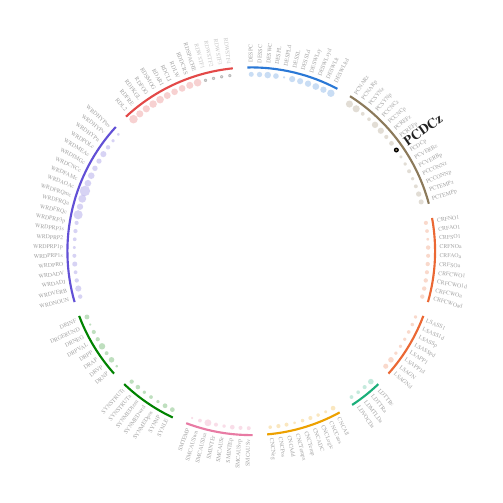}
\caption{\texttt{PCDCz}: left Bundestag AI (German; human versus AI / fusion), right CLEAR (English; reading ease); legend in Figure~\ref{fig:appendix:idx-legend}.}
\label{fig:appendix:idx:PCDCz}
\end{figure}

\paragraph*{\normalfont\modelname{PCDCp}}
\texttt{PCDCp} is the percentile~\citep[p.~84]{McNamara:et:al:2014} of the deep cohesion component~\citep[p.~85]{McNamara:et:al:2014} of our refitted Text Easability models, computed from \texttt{PCDCz} with the reference corpus of the model (see the introduction of this group).

\begin{figure}[H]
\centering
\includegraphics[width=0.49\linewidth]{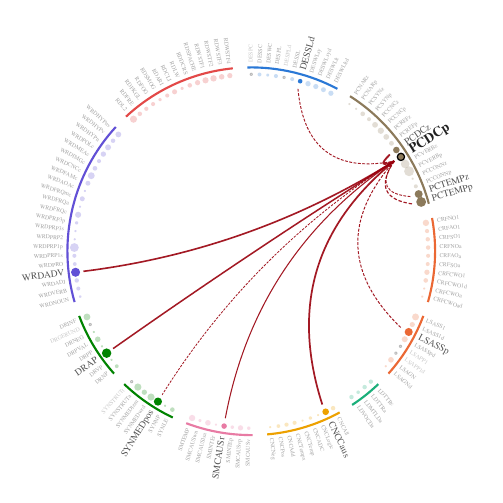}\hfill
\includegraphics[width=0.49\linewidth]{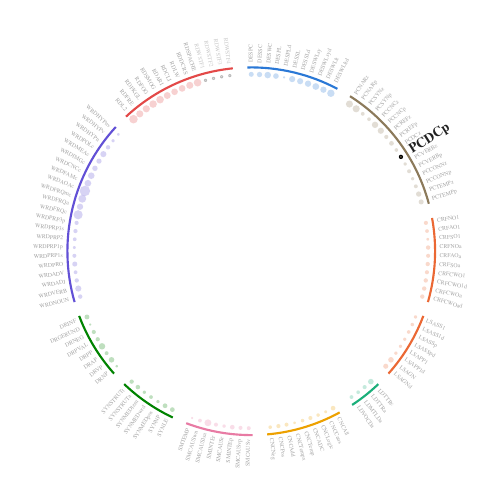}
\caption{\texttt{PCDCp}: left Bundestag AI (German; human versus AI / fusion), right CLEAR (English; reading ease); legend in Figure~\ref{fig:appendix:idx-legend}.}
\label{fig:appendix:idx:PCDCp}
\end{figure}

\paragraph*{\normalfont\modelname{PCVERBz}}
\texttt{PCVERBz} is the z-score~\citep[p.~84]{McNamara:et:al:2014} of the \texttt{PCVERB} component~\citep[p.~85]{McNamara:et:al:2014} of our refitted Text Easability models (see the introduction of this group).
In Coh-Metrix~3.0, this is the verb cohesion component, which describes how far verbs overlap in a text~\citep[p.~85]{McNamara:et:al:2014}.
Our REF models name it semantic overlap, as its loadings do not match verb cohesion (see the introduction of this group); our CLEAR models keep the name verb cohesion.

\begin{figure}[H]
\centering
\includegraphics[width=0.49\linewidth]{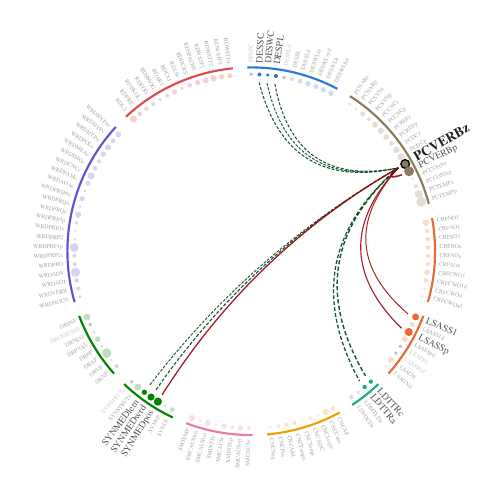}\hfill
\includegraphics[width=0.49\linewidth]{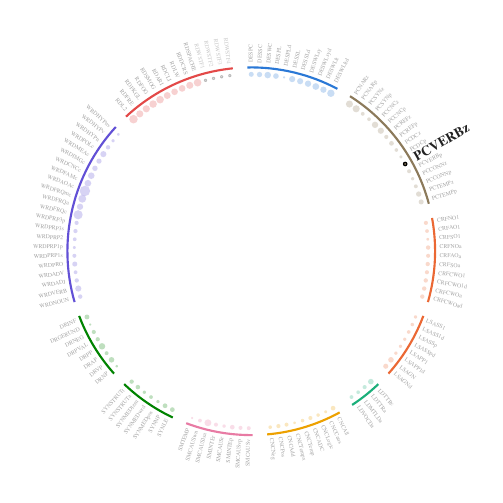}
\caption{\texttt{PCVERBz}: left Bundestag AI (German; human versus AI / fusion), right CLEAR (English; reading ease); legend in Figure~\ref{fig:appendix:idx-legend}.}
\label{fig:appendix:idx:PCVERBz}
\end{figure}

\paragraph*{\normalfont\modelname{PCVERBp}}
\texttt{PCVERBp} is the percentile~\citep[p.~84]{McNamara:et:al:2014} of the \texttt{PCVERB} component~\citep[p.~85]{McNamara:et:al:2014} of our refitted Text Easability models, computed from \texttt{PCVERBz} with the reference corpus of the model (see the introduction of this group).

\begin{figure}[H]
\centering
\includegraphics[width=0.49\linewidth]{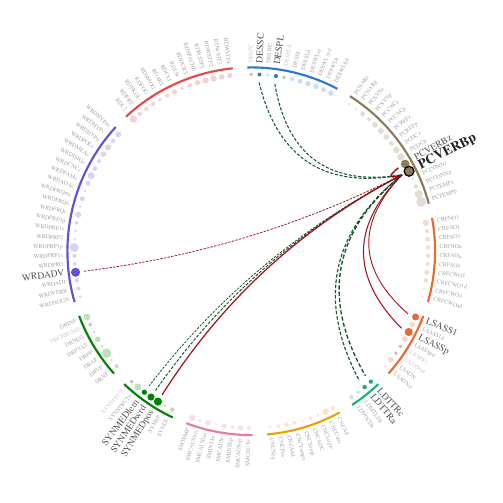}\hfill
\includegraphics[width=0.49\linewidth]{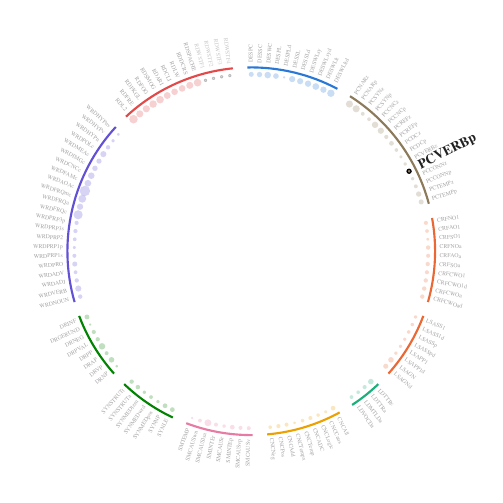}
\caption{\texttt{PCVERBp}: left Bundestag AI (German; human versus AI / fusion), right CLEAR (English; reading ease); legend in Figure~\ref{fig:appendix:idx-legend}.}
\label{fig:appendix:idx:PCVERBp}
\end{figure}

\paragraph*{\normalfont\modelname{PCCONNz}}
\texttt{PCCONNz} is the z-score~\citep[p.~84]{McNamara:et:al:2014} of the connectivity component~\citep[pp.~85--86]{McNamara:et:al:2014} of our refitted Text Easability models (see the introduction of this group).
In Coh-Metrix~3.0, this component describes how far a text contains explicit adversative, additive and comparative connectives~\citep[pp.~85--86]{McNamara:et:al:2014}.

\begin{figure}[H]
\centering
\includegraphics[width=0.49\linewidth]{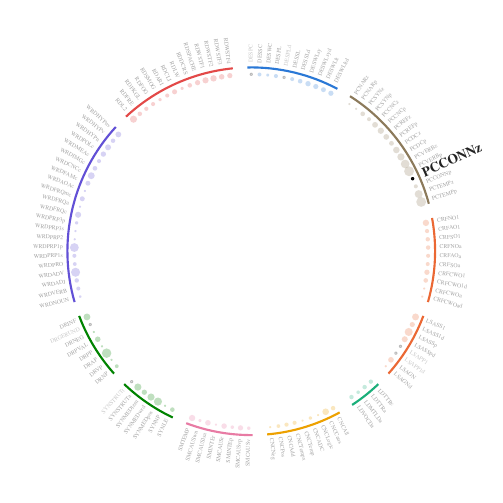}\hfill
\includegraphics[width=0.49\linewidth]{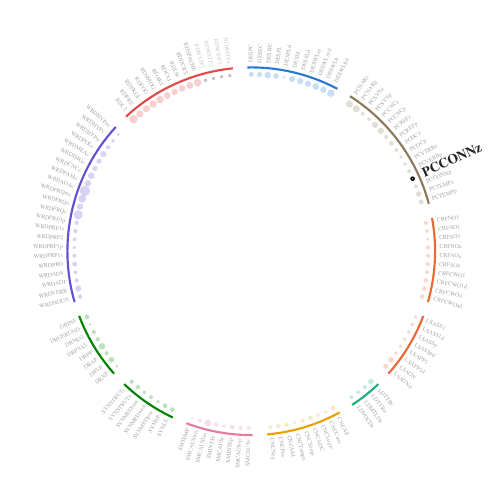}
\caption{\texttt{PCCONNz}: left Bundestag AI (German; human versus AI / fusion), right CLEAR (English; reading ease); legend in Figure~\ref{fig:appendix:idx-legend}.}
\label{fig:appendix:idx:PCCONNz}
\end{figure}

\paragraph*{\normalfont\modelname{PCCONNp}}
\texttt{PCCONNp} is the percentile~\citep[p.~84]{McNamara:et:al:2014} of the connectivity component~\citep[pp.~85--86]{McNamara:et:al:2014} of our refitted Text Easability models, computed from \texttt{PCCONNz} with the reference corpus of the model (see the introduction of this group).

\begin{figure}[H]
\centering
\includegraphics[width=0.49\linewidth]{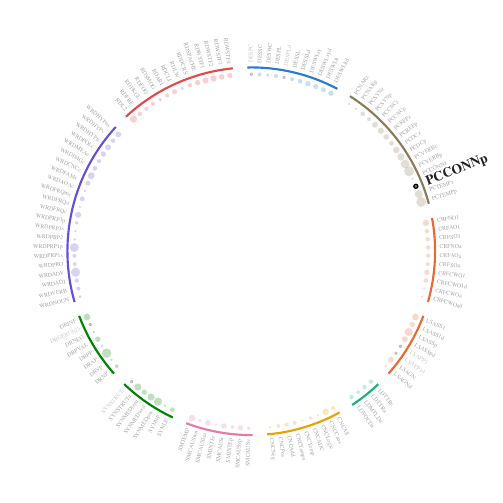}\hfill
\includegraphics[width=0.49\linewidth]{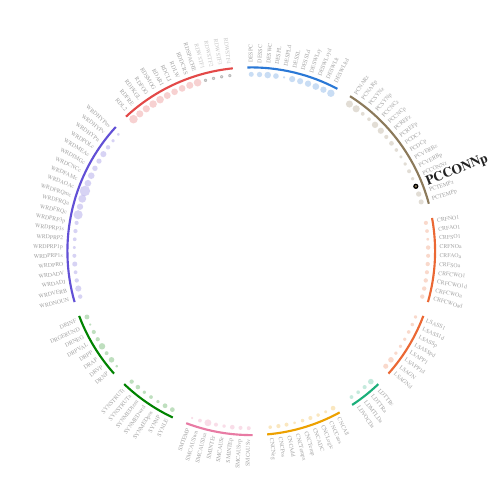}
\caption{\texttt{PCCONNp}: left Bundestag AI (German; human versus AI / fusion), right CLEAR (English; reading ease); legend in Figure~\ref{fig:appendix:idx-legend}.}
\label{fig:appendix:idx:PCCONNp}
\end{figure}

\paragraph*{\normalfont\modelname{PCTEMPz}}
\texttt{PCTEMPz} is the z-score~\citep[p.~84]{McNamara:et:al:2014} of the \texttt{PCTEMP} component~\citep[p.~86]{McNamara:et:al:2014} of our refitted Text Easability models (see the introduction of this group).
In Coh-Metrix~3.0, this is the temporality component, which describes how far a text contains cues about temporality and has a consistent temporality (tense and aspect)~\citep[p.~86]{McNamara:et:al:2014}.
Our REF models name it third-person narration, as its loadings do not match temporality (see the introduction of this group); our CLEAR models keep the name temporality.

\begin{figure}[H]
\centering
\includegraphics[width=0.49\linewidth]{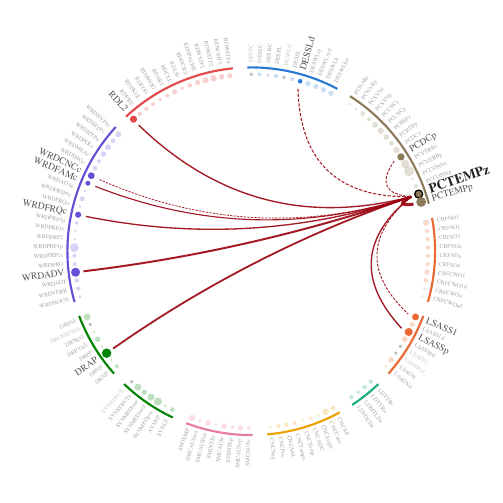}\hfill
\includegraphics[width=0.49\linewidth]{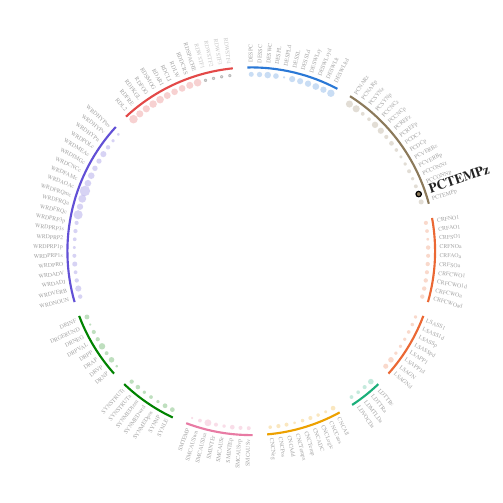}
\caption{\texttt{PCTEMPz}: left Bundestag AI (German; human versus AI / fusion), right CLEAR (English; reading ease); legend in Figure~\ref{fig:appendix:idx-legend}.}
\label{fig:appendix:idx:PCTEMPz}
\end{figure}

\paragraph*{\normalfont\modelname{PCTEMPp}}
\texttt{PCTEMPp} is the percentile~\citep[p.~84]{McNamara:et:al:2014} of the \texttt{PCTEMP} component~\citep[p.~86]{McNamara:et:al:2014} of our refitted Text Easability models, computed from \texttt{PCTEMPz} with the reference corpus of the model (see the introduction of this group).

\begin{figure}[H]
\centering
\includegraphics[width=0.49\linewidth]{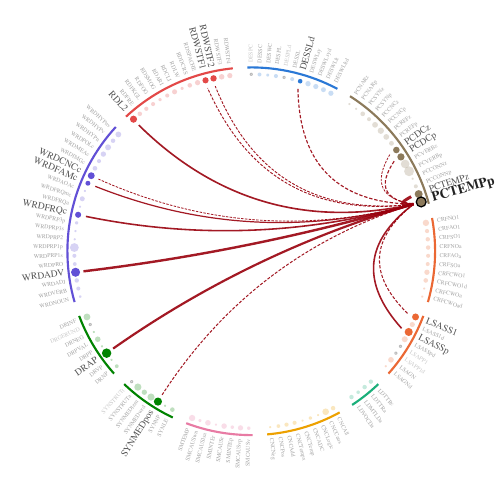}\hfill
\includegraphics[width=0.49\linewidth]{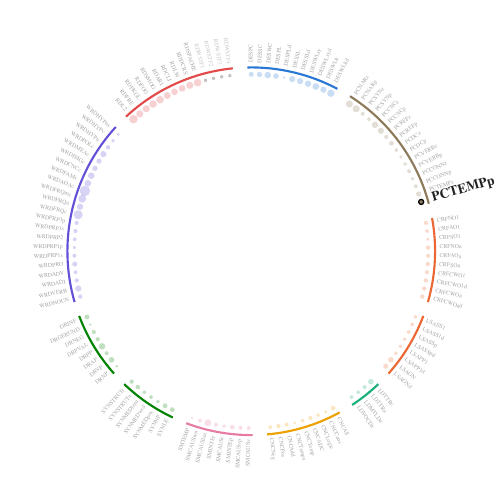}
\caption{\texttt{PCTEMPp}: left Bundestag AI (German; human versus AI / fusion), right CLEAR (English; reading ease); legend in Figure~\ref{fig:appendix:idx-legend}.}
\label{fig:appendix:idx:PCTEMPp}
\end{figure}

\subsubsection{Referential Cohesion}
\label{sec:appendix:implementation:refcohesion}

Indices belonging to the Referential Cohesion category describe how strongly sentences are connected through repeating words or referential expressions~\citep[pp.~63--65]{McNamara:et:al:2014}.
Word categories are determined through tagging by Stanza~\cite{Qi:et:al:2020}; German contractions are split into two words (\enquote{zum} $\rightarrow$ \enquote{zu} + \enquote{dem}).
Sentence pairs are formed after the filtering of empty paragraphs and sentences; a sentence from the end of one paragraph can be paired with the beginning sentence of the next paragraph.
The local indices (ending in \texttt{1}) use the adjacent pairs, each sentence and the sentence before it; the global indices (ending in \texttt{a}) use all unordered pairs of two different sentences in the text.
Each index is the mean of its pair scores; without any pair, it is not defined.
The standard deviations (\texttt{CRFCWO1d} and \texttt{CRFCWOad}) are population standard deviations (\texttt{numpy.std}~\cite{Harris:et:al:2020}), so a text with one evaluable pair has a value of 0.

\paragraph*{\normalfont\modelname{CRFNO1}}
\texttt{CRFNO1} measures local noun overlap: the proportion of adjacent sentence pairs that share a noun~\citep[pp.~63--64]{McNamara:et:al:2014}.
In Coh-Metrix~3.0, the nouns must match exactly in form and number (\enquote{cell} and \enquote{cell}, but not \enquote{cell} and \enquote{cells})~\citep[p.~64]{McNamara:et:al:2014}.
We compare the words with the UPOS tag \texttt{NOUN} or \texttt{PROPN} by their lowercased word form.
A pair scores 1 if its two sentences share at least one noun and 0 otherwise.
Pairs with a sentence that contains a word without a POS tag are left out.

\begin{figure}[H]
\centering
\includegraphics[width=0.49\linewidth]{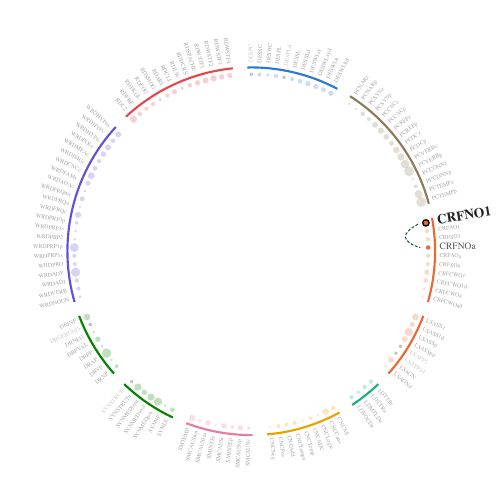}\hfill
\includegraphics[width=0.49\linewidth]{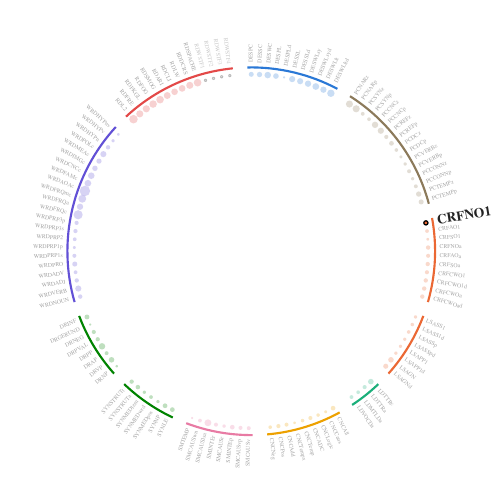}
\caption{\texttt{CRFNO1}: left Bundestag AI (German; human versus AI / fusion), right CLEAR (English; reading ease); legend in Figure~\ref{fig:appendix:idx-legend}.}
\label{fig:appendix:idx:CRFNO1}
\end{figure}

\paragraph*{\normalfont\modelname{CRFAO1}}
\texttt{CRFAO1} measures local argument overlap: the proportion of adjacent sentence pairs that share an argument, that is, a noun or a pronoun~\citep[pp.~63 and 65]{McNamara:et:al:2014}.
In Coh-Metrix~3.0, a noun matches the same noun in singular or plural form (\enquote{cell} and \enquote{cells}), and a personal pronoun matches the same pronoun (\enquote{he} and \enquote{he}), without resolving what the pronoun refers to~\citep[p.~65]{McNamara:et:al:2014}.
We compare nouns (UPOS \texttt{NOUN} or \texttt{PROPN}) by their lemma, with its case, so singular and plural forms match.
Pronouns are the words with the UPOS tag \texttt{PRON}, compared by their lowercased word form.
Unlike in Coh-Metrix~3.0~\citep[p.~65]{McNamara:et:al:2014}, this tag covers not only personal pronouns but also, e.g., relative, demonstrative and indefinite pronouns, so these match as well.
A pair scores 1 if its two sentences share at least one noun lemma or pronoun and 0 otherwise.
Pairs with a sentence that contains a word without a POS tag or a noun without a lemma are left out.

\begin{figure}[H]
\centering
\includegraphics[width=0.49\linewidth]{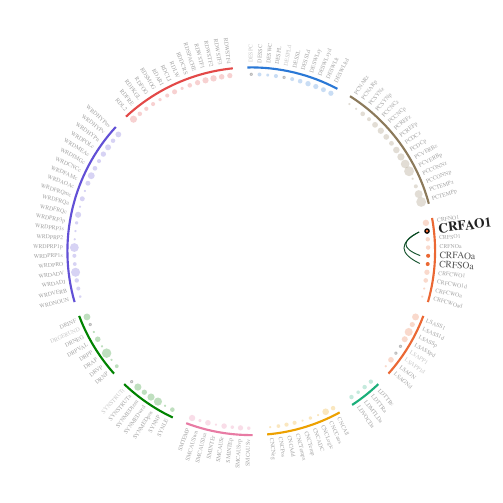}\hfill
\includegraphics[width=0.49\linewidth]{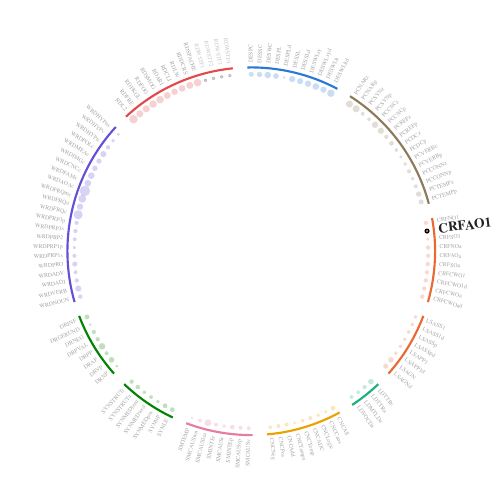}
\caption{\texttt{CRFAO1}: left Bundestag AI (German; human versus AI / fusion), right CLEAR (English; reading ease); legend in Figure~\ref{fig:appendix:idx-legend}.}
\label{fig:appendix:idx:CRFAO1}
\end{figure}

\paragraph*{\normalfont\modelname{CRFSO1}}
\texttt{CRFSO1} measures local stem overlap: the proportion of adjacent sentence pairs in which a noun of the later sentence has the same lemma as a content word of the earlier sentence~\citep[pp.~63--65]{McNamara:et:al:2014}.
In Coh-Metrix~3.0, a noun in one sentence matches a content word (noun, verb, adjective or adverb) with the same lemma in a previous sentence (\enquote{price} and \enquote{priced}), and, as for argument overlap, matching pronouns count too~\citep[p.~65]{McNamara:et:al:2014}.
We compare the nouns (UPOS \texttt{NOUN} or \texttt{PROPN}) of the later sentence with the content words (UPOS \texttt{NOUN}, \texttt{PROPN}, \texttt{VERB}, \texttt{ADJ} or \texttt{ADV}) of the earlier sentence by their lowercased lemma.
In addition, pronouns match as for \texttt{CRFAO1}.
A pair scores 1 if there is at least one such match and 0 otherwise.
Pairs with a sentence that contains a word without a POS tag or a content word without a lemma are left out.

\begin{figure}[H]
\centering
\includegraphics[width=0.49\linewidth]{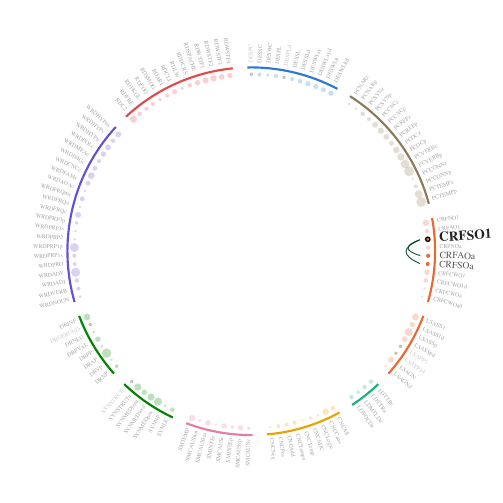}\hfill
\includegraphics[width=0.49\linewidth]{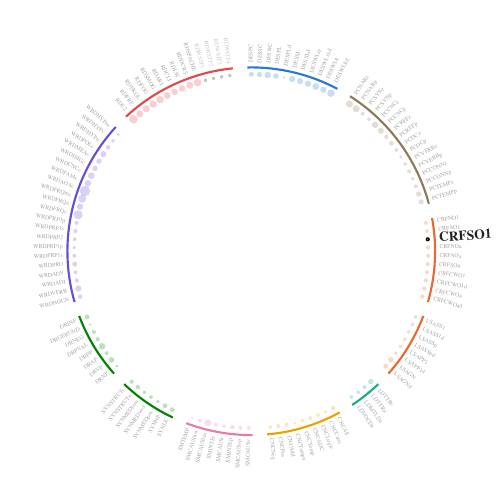}
\caption{\texttt{CRFSO1}: left Bundestag AI (German; human versus AI / fusion), right CLEAR (English; reading ease); legend in Figure~\ref{fig:appendix:idx-legend}.}
\label{fig:appendix:idx:CRFSO1}
\end{figure}

\paragraph*{\normalfont\modelname{CRFNOa}}
\texttt{CRFNOa} measures global noun overlap: the same measure as \texttt{CRFNO1}, computed on all sentence pairs of the text~\citep[pp.~64--65]{McNamara:et:al:2014}.
Words, matching and pair scores are those of \texttt{CRFNO1}, in Coh-Metrix~3.0 as in our implementation.

\begin{figure}[H]
\centering
\includegraphics[width=0.49\linewidth]{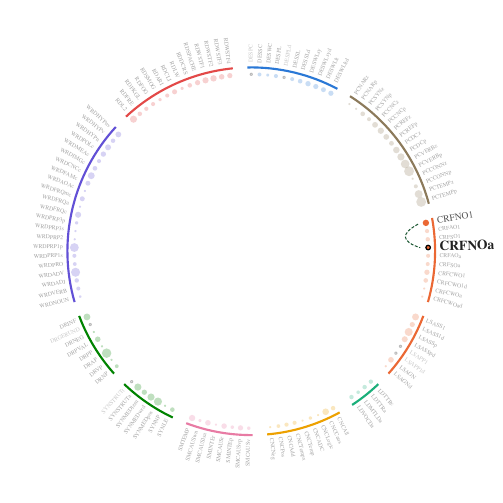}\hfill
\includegraphics[width=0.49\linewidth]{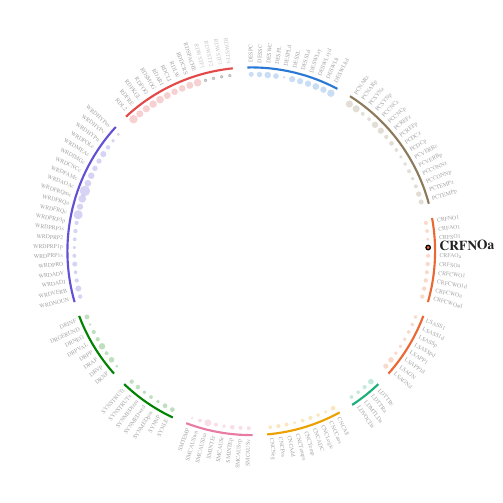}
\caption{\texttt{CRFNOa}: left Bundestag AI (German; human versus AI / fusion), right CLEAR (English; reading ease); legend in Figure~\ref{fig:appendix:idx-legend}.}
\label{fig:appendix:idx:CRFNOa}
\end{figure}

\paragraph*{\normalfont\modelname{CRFAOa}}
\texttt{CRFAOa} measures global argument overlap: the same measure as \texttt{CRFAO1}, computed on all sentence pairs of the text~\citep[pp.~63--65]{McNamara:et:al:2014}.
Words, matching and pair scores are those of \texttt{CRFAO1}, in Coh-Metrix~3.0 as in our implementation.

\begin{figure}[H]
\centering
\includegraphics[width=0.49\linewidth]{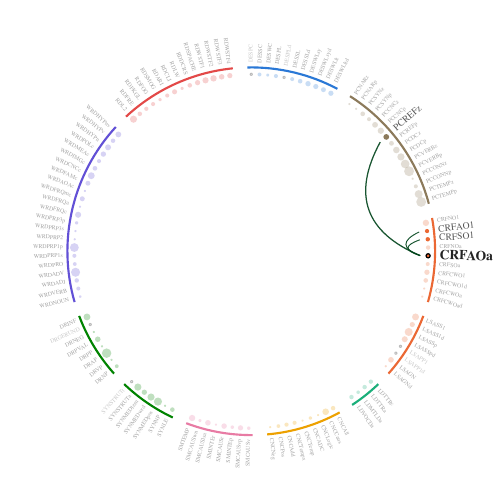}\hfill
\includegraphics[width=0.49\linewidth]{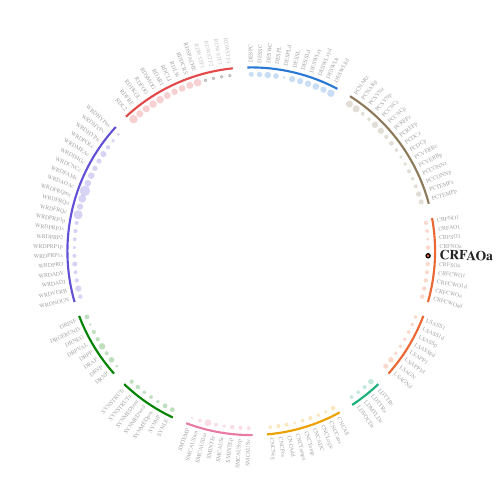}
\caption{\texttt{CRFAOa}: left Bundestag AI (German; human versus AI / fusion), right CLEAR (English; reading ease); legend in Figure~\ref{fig:appendix:idx-legend}.}
\label{fig:appendix:idx:CRFAOa}
\end{figure}

\paragraph*{\normalfont\modelname{CRFSOa}}
\texttt{CRFSOa} measures global stem overlap: the same measure as \texttt{CRFSO1}, computed on all sentence pairs of the text~\citep[pp.~63--65]{McNamara:et:al:2014}.
Words, matching and pair scores are those of \texttt{CRFSO1}, in Coh-Metrix~3.0 as in our implementation.

\begin{figure}[H]
\centering
\includegraphics[width=0.49\linewidth]{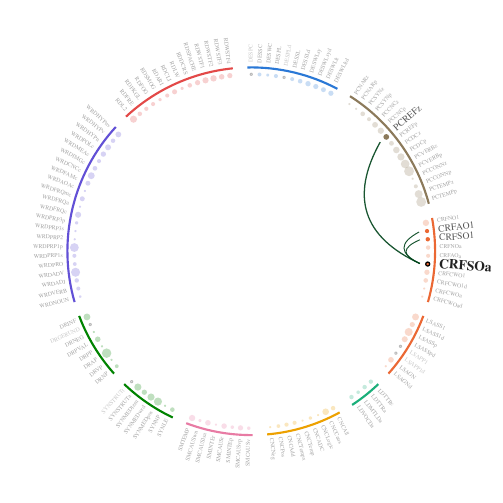}\hfill
\includegraphics[width=0.49\linewidth]{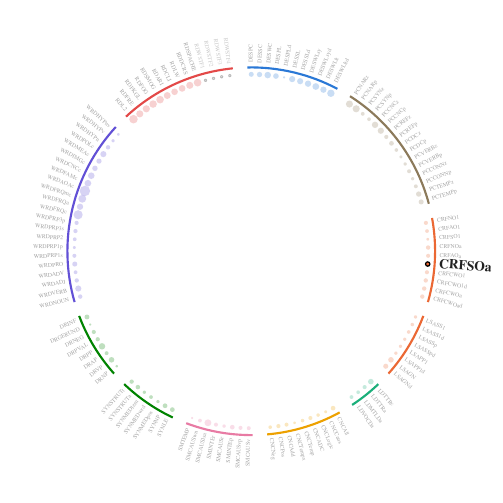}
\caption{\texttt{CRFSOa}: left Bundestag AI (German; human versus AI / fusion), right CLEAR (English; reading ease); legend in Figure~\ref{fig:appendix:idx-legend}.}
\label{fig:appendix:idx:CRFSOa}
\end{figure}

\paragraph*{\normalfont\modelname{CRFCWO1}}
\texttt{CRFCWO1} measures local content word overlap: the proportion of content words that adjacent sentences share~\citep[pp.~64--65]{McNamara:et:al:2014}.
In Coh-Metrix~3.0, content words are nouns, verbs, adjectives, adverbs and pronouns, and the overlap is a proportion rather than binary~\citep[p.~64]{McNamara:et:al:2014}.
Our content words are the words with the UPOS tag \texttt{NOUN}, \texttt{PROPN}, \texttt{VERB}, \texttt{ADJ}, \texttt{ADV} or \texttt{PRON} that consist of letters (a hyphenated word if each of its parts does), compared by their lowercased word form.
For each pair, the number of content words of the later sentence (each occurrence counted) that also occur in the earlier sentence is divided by the number of content words of the later sentence.
The book defines the overlap as the proportion of content words shared between sentences without stating the denominator~\citep[p.~64]{McNamara:et:al:2014}; with our denominator, the values differ from those of the book's example (Table~4.1)~\citep[p.~64]{McNamara:et:al:2014}.
Pairs with a sentence that contains a word without a POS tag, and pairs whose later sentence has no content word, are left out.

\begin{figure}[H]
\centering
\includegraphics[width=0.49\linewidth]{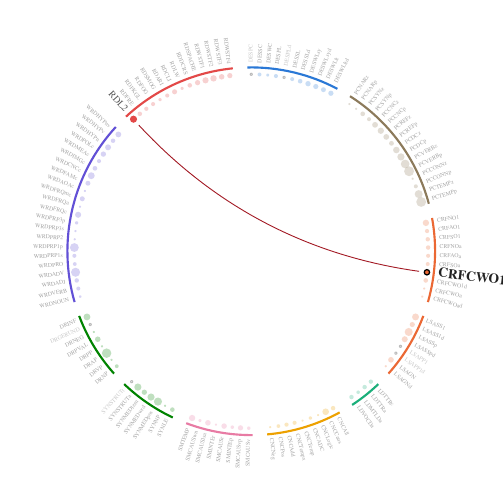}\hfill
\includegraphics[width=0.49\linewidth]{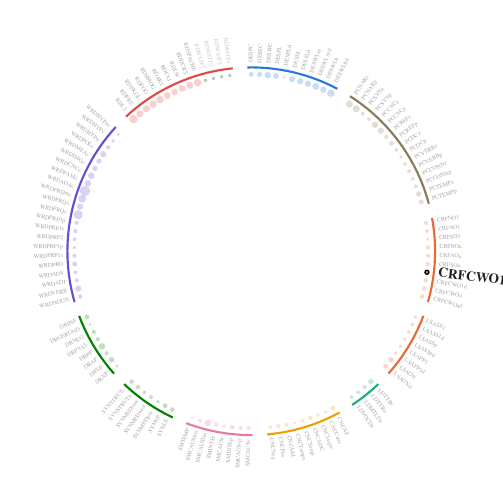}
\caption{\texttt{CRFCWO1}: left Bundestag AI (German; human versus AI / fusion), right CLEAR (English; reading ease); legend in Figure~\ref{fig:appendix:idx-legend}.}
\label{fig:appendix:idx:CRFCWO1}
\end{figure}

\paragraph*{\normalfont\modelname{CRFCWO1d}}
\texttt{CRFCWO1d} is the standard deviation of the pair proportions of \texttt{CRFCWO1}~\citep[p.~65]{McNamara:et:al:2014}.

\begin{figure}[H]
\centering
\includegraphics[width=0.49\linewidth]{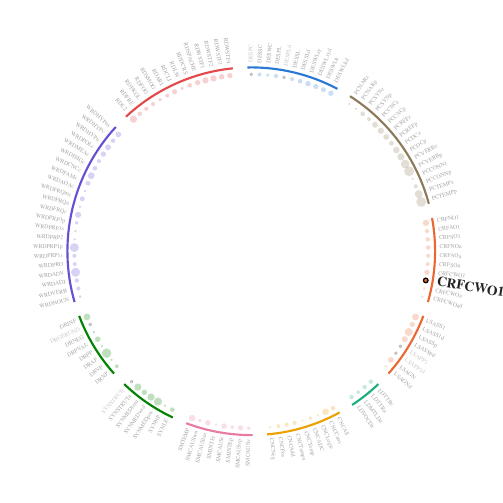}\hfill
\includegraphics[width=0.49\linewidth]{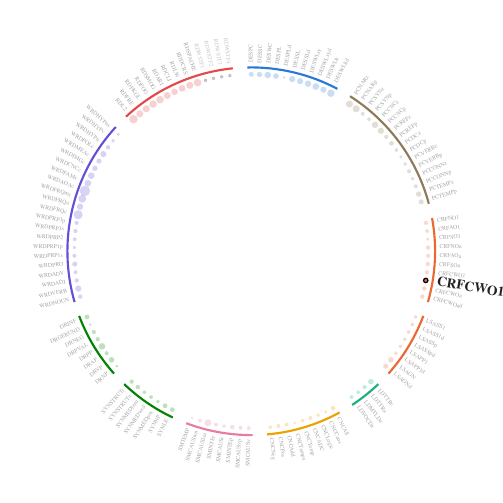}
\caption{\texttt{CRFCWO1d}: left Bundestag AI (German; human versus AI / fusion), right CLEAR (English; reading ease); legend in Figure~\ref{fig:appendix:idx-legend}.}
\label{fig:appendix:idx:CRFCWO1d}
\end{figure}

\paragraph*{\normalfont\modelname{CRFCWOa}}
\texttt{CRFCWOa} measures global content word overlap: the same measure as \texttt{CRFCWO1}, computed on all sentence pairs of the text~\citep[pp.~64--65]{McNamara:et:al:2014}.
Content words and pair proportions are those of \texttt{CRFCWO1}.

\begin{figure}[H]
\centering
\includegraphics[width=0.49\linewidth]{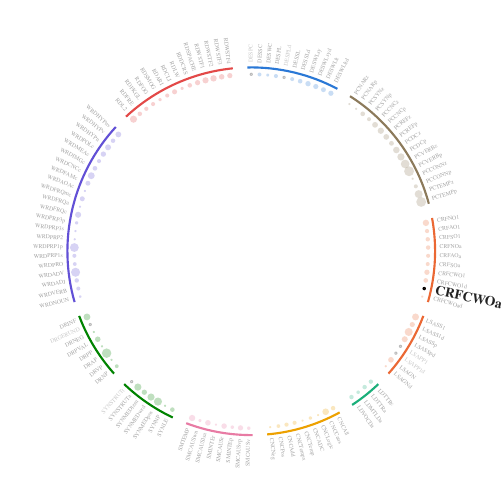}\hfill
\includegraphics[width=0.49\linewidth]{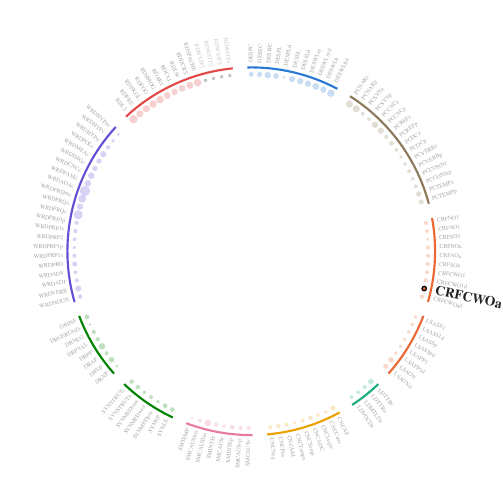}
\caption{\texttt{CRFCWOa}: left Bundestag AI (German; human versus AI / fusion), right CLEAR (English; reading ease); legend in Figure~\ref{fig:appendix:idx-legend}.}
\label{fig:appendix:idx:CRFCWOa}
\end{figure}

\paragraph*{\normalfont\modelname{CRFCWOad}}
\texttt{CRFCWOad} is the standard deviation of the pair proportions of \texttt{CRFCWOa}~\citep[p.~65]{McNamara:et:al:2014}.

\begin{figure}[H]
\centering
\includegraphics[width=0.49\linewidth]{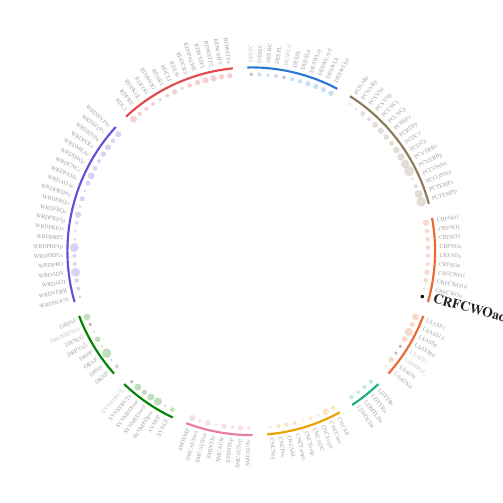}\hfill
\includegraphics[width=0.49\linewidth]{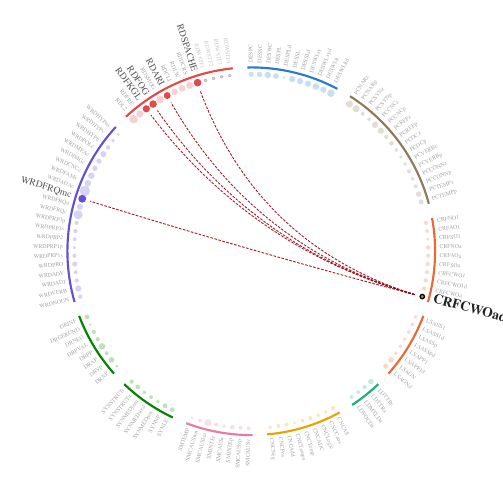}
\caption{\texttt{CRFCWOad}: left Bundestag AI (German; human versus AI / fusion), right CLEAR (English; reading ease); legend in Figure~\ref{fig:appendix:idx-legend}.}
\label{fig:appendix:idx:CRFCWOad}
\end{figure}

\subsubsection{LSA}
\label{sec:appendix:implementation:lsa}

Indices belonging to the LSA category describe the semantic cohesion of a text~\citep[p.~66]{McNamara:et:al:2014}.
Vector representation is used to catch similar meaning even when different words are used.
In Coh-Metrix~3.0, the similarity of sentences or paragraphs is computed in a Latent Semantic Analysis (LSA)~\citep{Landauer:Dumais:1997} space and ranges from 0 (low cohesion) to 1 (high cohesion), so that related words such as \enquote{home} and \enquote{house} also contribute to it~\citep[p.~66]{McNamara:et:al:2014}.
The cosine used as similarity can technically range from $-1$ to 1 but typically ranges from 0 to 1~\citep[p.~53]{McNamara:et:al:2014}.
By default, we use spaCy~\cite{Honnibal:et:al:2020} with the large models \modelname{de_core_news_lg} and \modelname{en_core_web_lg} to generate word vectors for our indices whereas the original Coh-Metrix derived its semantic vectors from word co-occurrence patterns in the TASA corpus using LSA~\cite[pp.~53--54]{McNamara:et:al:2014}.
Each token is assigned at most one vector by a separate component, so the component providing the word vectors can be replaced; for example, in three parts of our evaluation we use multilingual static embeddings trained using Matryoshka Representation Learning (MRL)~\cite{Kusupati:et:al:2022,Aarsen:2025} instead (\autoref{sec:methods:adaption:resources}).
A sentence is represented by the mean of the word vectors of its words that consist only of letters (Python's \texttt{str.isalpha()}, so punctuation, numbers and hyphenated words are left out).
Only vectors with finite values and the dimension that is most frequent in the text are used; a sentence without such a word has no vector.
A paragraph is represented by the mean of the vectors of its sentences, so each sentence weighs the same regardless of its length; a paragraph without a sentence vector has no vector.
In the original, LSA condenses the TASA corpus to 100--500 dimensions with a singular value decomposition~\citep[pp.~53--54]{McNamara:et:al:2014}; pretrained word vectors need no such step.
We implement an optional TruncatedSVD step with scikit-learn~\cite{Pedregosa:et:al:2011} that can reduce the dimensionality of sentence and paragraph vectors before the LSA indices are calculated.
If enabled, the reduction is fitted separately to the sentence and paragraph vectors of the current document.
The current implementation skips reduction if the number of available vectors does not exceed the requested number of components.
It is disabled by default, and in all our experiments, to preserve the supplied pretrained semantic space and avoid an additional document-specific projection that can change cosine similarities.
The semantic resource differs from the original TASA LSA space~\citep[p.~54]{McNamara:et:al:2014} for all LSA indices, making them an approximation rather than a direct equivalent.
The standard deviations (\texttt{LSASS1d}, \texttt{LSASSpd}, \texttt{LSAPP1d} and \texttt{LSAGNd}) are population standard deviations (\texttt{numpy.std}~\cite{Harris:et:al:2020}), so a text with one evaluable pair or sentence has a value of 0.

\paragraph*{\normalfont\modelname{LSASS1}}
\texttt{LSASS1} measures the mean semantic similarity of adjacent sentences~\citep[p.~66]{McNamara:et:al:2014}.
Adjacent pairs are each sentence and the sentence before it, also across paragraph boundaries; a sentence without a vector is not skipped, so the pairs it belongs to are left out.
\texttt{LSASS1} is the mean over the pairs; without any pair, it is not defined.

\begin{figure}[H]
\centering
\includegraphics[width=0.49\linewidth]{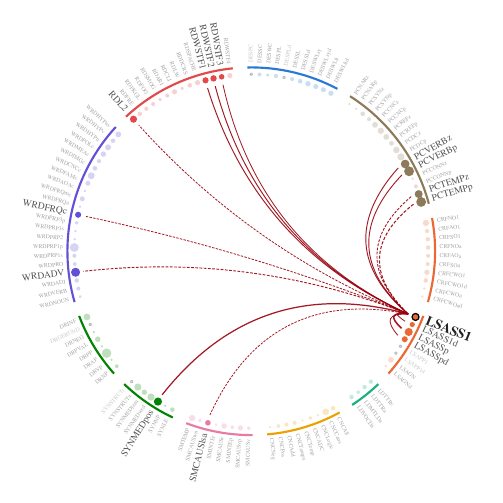}\hfill
\includegraphics[width=0.49\linewidth]{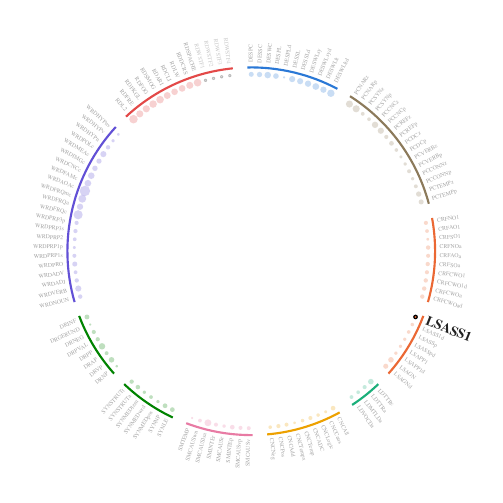}
\caption{\texttt{LSASS1}: left Bundestag AI (German; human versus AI / fusion), right CLEAR (English; reading ease); legend in Figure~\ref{fig:appendix:idx-legend}.}
\label{fig:appendix:idx:LSASS1}
\end{figure}

\paragraph*{\normalfont\modelname{LSASS1d}}
\texttt{LSASS1d} is the standard deviation of the similarities of adjacent sentences~\citep[p.~66]{McNamara:et:al:2014}.
Pairs and similarities are those of \texttt{LSASS1}.
Without any pair, the index is not defined.

\begin{figure}[H]
\centering
\includegraphics[width=0.49\linewidth]{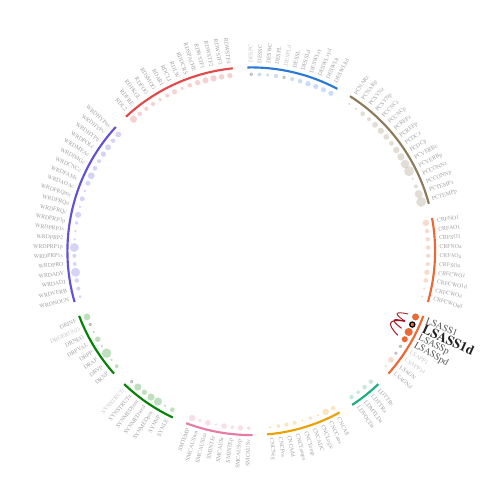}\hfill
\includegraphics[width=0.49\linewidth]{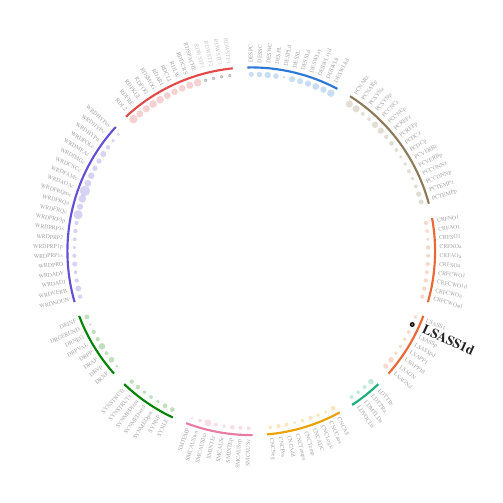}
\caption{\texttt{LSASS1d}: left Bundestag AI (German; human versus AI / fusion), right CLEAR (English; reading ease); legend in Figure~\ref{fig:appendix:idx-legend}.}
\label{fig:appendix:idx:LSASS1d}
\end{figure}

\paragraph*{\normalfont\modelname{LSASSp}}
\texttt{LSASSp} measures the mean semantic similarity of all pairs of sentences within a paragraph~\citep[p.~66]{McNamara:et:al:2014}.
Within each paragraph, we form all unordered pairs of two different sentences that have a vector; a paragraph with fewer than two such sentences contributes no pair.
\texttt{LSASSp} is the mean over the pairs of all paragraphs, so a paragraph with many sentences weighs more than a short one; without any pair, it is not defined.

\begin{figure}[H]
\centering
\includegraphics[width=0.49\linewidth]{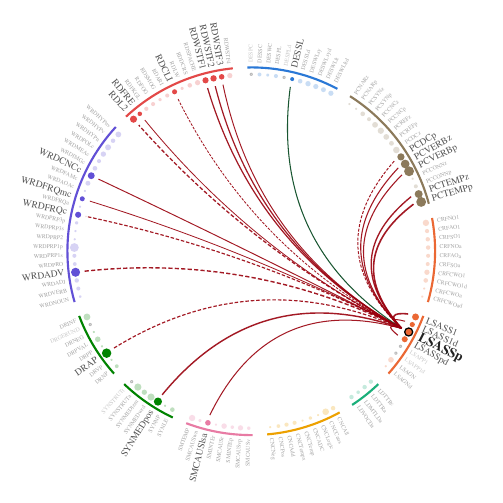}\hfill
\includegraphics[width=0.49\linewidth]{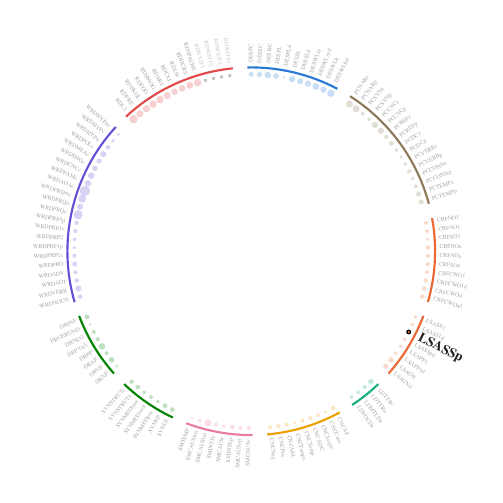}
\caption{\texttt{LSASSp}: left Bundestag AI (German; human versus AI / fusion), right CLEAR (English; reading ease); legend in Figure~\ref{fig:appendix:idx-legend}.}
\label{fig:appendix:idx:LSASSp}
\end{figure}

\paragraph*{\normalfont\modelname{LSASSpd}}
\texttt{LSASSpd} is the standard deviation of the similarities of the sentence pairs of \texttt{LSASSp}~\citep[p.~66]{McNamara:et:al:2014}.
Pairs and similarities are those of \texttt{LSASSp}, pooled over all paragraphs.
Without any pair, the index is not defined.

\begin{figure}[H]
\centering
\includegraphics[width=0.49\linewidth]{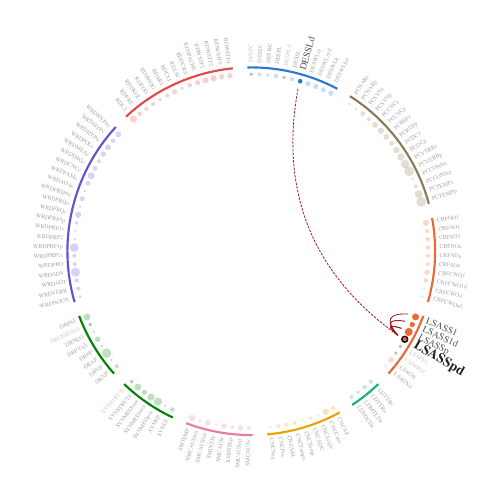}\hfill
\includegraphics[width=0.49\linewidth]{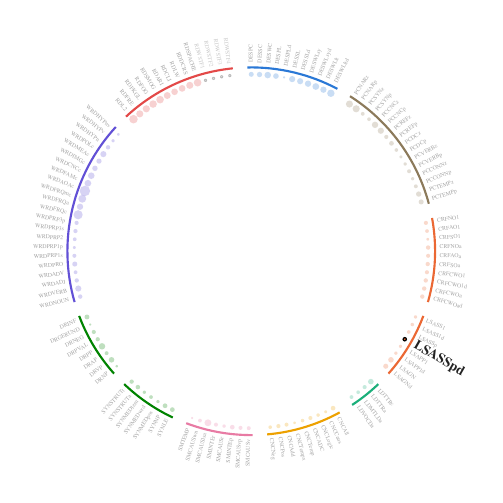}
\caption{\texttt{LSASSpd}: left Bundestag AI (German; human versus AI / fusion), right CLEAR (English; reading ease); legend in Figure~\ref{fig:appendix:idx-legend}.}
\label{fig:appendix:idx:LSASSpd}
\end{figure}

\paragraph*{\normalfont\modelname{LSAPP1}}
\texttt{LSAPP1} measures the mean semantic similarity of adjacent paragraphs~\citep[p.~66]{McNamara:et:al:2014}.
Adjacent pairs are each paragraph and the paragraph before it; a paragraph without a vector is not skipped, so the pairs it belongs to are left out.
\texttt{LSAPP1} is the mean over the pairs; without any pair, for example in a text with one paragraph, it is not defined.

\begin{figure}[H]
\centering
\hspace*{0.49\linewidth}\hfill
\includegraphics[width=0.49\linewidth]{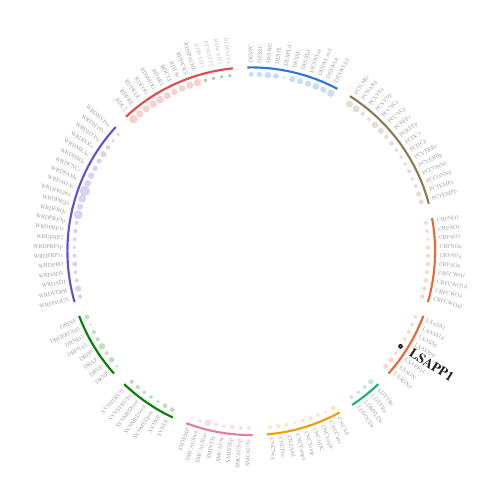}
\caption{\texttt{LSAPP1}: right CLEAR (English; reading ease); left empty: no value in Bundestag AI (every text has one paragraph, so no pair across paragraphs exists); legend in Figure~\ref{fig:appendix:idx-legend}.}
\label{fig:appendix:idx:LSAPP1}
\end{figure}

\paragraph*{\normalfont\modelname{LSAPP1d}}
\texttt{LSAPP1d} is the standard deviation of the similarities of adjacent paragraphs~\citep[p.~66]{McNamara:et:al:2014}.
Pairs and similarities are those of \texttt{LSAPP1}.
Without any pair, the index is not defined.

\begin{figure}[H]
\centering
\hspace*{0.49\linewidth}\hfill
\includegraphics[width=0.49\linewidth]{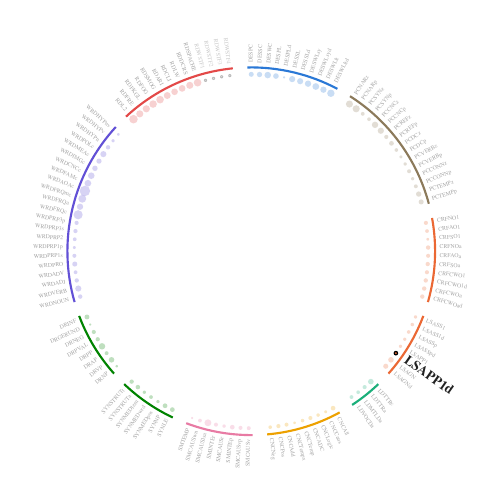}
\caption{\texttt{LSAPP1d}: right CLEAR (English; reading ease); left empty: no value in Bundestag AI (every text has one paragraph, so no pair across paragraphs exists); legend in Figure~\ref{fig:appendix:idx-legend}.}
\label{fig:appendix:idx:LSAPP1d}
\end{figure}

\paragraph*{\normalfont\modelname{LSAGN}}
\texttt{LSAGN} measures how much of the content of each sentence is given by the preceding text, as opposed to new~\citep[pp.~66--67]{McNamara:et:al:2014}.
In Coh-Metrix~3.0, the vector of a sentence is projected onto the hyperplane spanned by the vectors of all previous sentences~\citep[p.~66]{McNamara:et:al:2014}.
The projection is the given component $G$, the part perpendicular to it the new component $N$, and the sentence scores $G/(N+G)$~\citep[pp.~66--67]{McNamara:et:al:2014}.
Sentences are represented by their vectors as described in the introduction of this group; sentences without a vector or with a zero vector are left out, so below, the first and the previous sentences are those with a vector.
We read the hyperplane as the subspace spanned by the vectors of all previous sentences, project the vector of each sentence onto it, and compute $G/(N+G)$ from the lengths of the projection ($G$) and of the remaining part ($N$).
We determine this subspace with a singular value decomposition of the previous vectors that keeps only the numerically independent directions; this decomposition only computes the subspace and is not the optional TruncatedSVD step described in the introduction of this group.
Coh-Metrix~3.0 does not state a score for the first sentence~\citep[pp.~66--67]{McNamara:et:al:2014}.
Since it has no preceding text, we give it 0 and include this score in the mean.
For a text of $n$ sentences, \texttt{LSAGN} is therefore $(n-1)/n$ times the mean of the other sentences and depends on the number of sentences.
Once the previous sentences span the whole vector space, which with $d$-dimensional vectors happens at the earliest after $d$ sentences, every further sentence is completely given and scores 1, so in long texts \texttt{LSAGN} approaches 1.
\texttt{LSAGN} is the mean over the sentences; without any sentence with a vector, it is not defined.

\begin{figure}[H]
\centering
\includegraphics[width=0.49\linewidth]{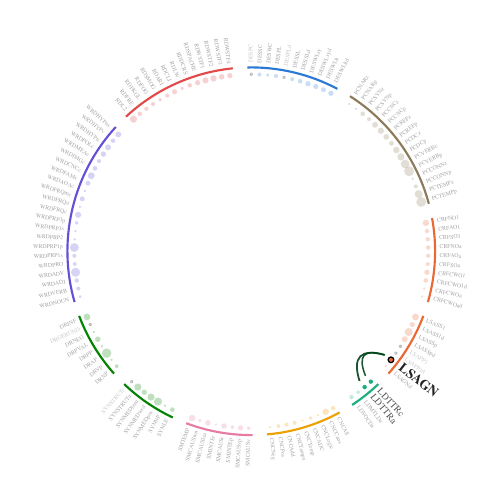}\hfill
\includegraphics[width=0.49\linewidth]{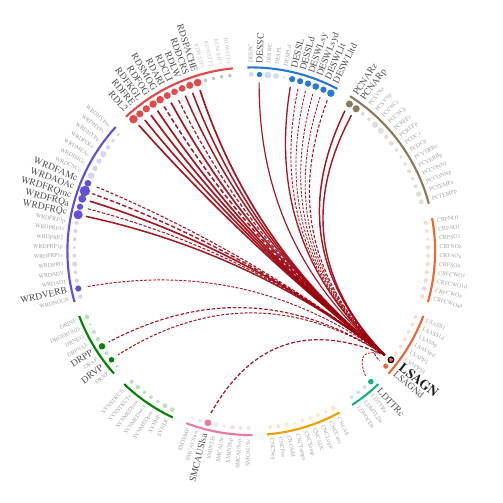}
\caption{\texttt{LSAGN}: left Bundestag AI (German; human versus AI / fusion), right CLEAR (English; reading ease); legend in Figure~\ref{fig:appendix:idx-legend}.}
\label{fig:appendix:idx:LSAGN}
\end{figure}

\paragraph*{\normalfont\modelname{LSAGNd}}
\texttt{LSAGNd} is the standard deviation of the given/new scores of the sentences~\citep[p.~66]{McNamara:et:al:2014}.
Sentences and scores are those of \texttt{LSAGN}, including the score 0 of the first sentence and the scores of 1 once the previous sentences span the whole vector space.
Its value therefore also depends on the number of sentences (see \texttt{LSAGN}).
Without any sentence with a vector, the index is not defined.

\begin{figure}[H]
\centering
\includegraphics[width=0.49\linewidth]{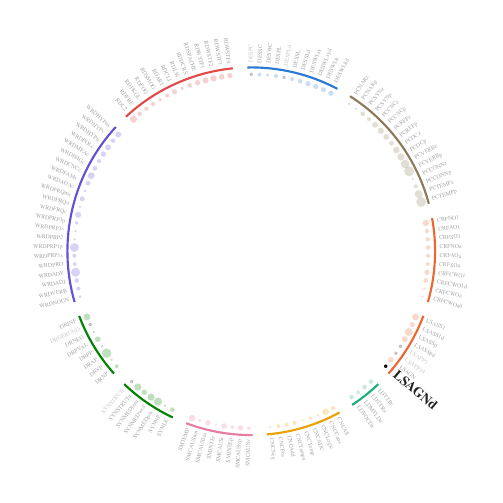}\hfill
\includegraphics[width=0.49\linewidth]{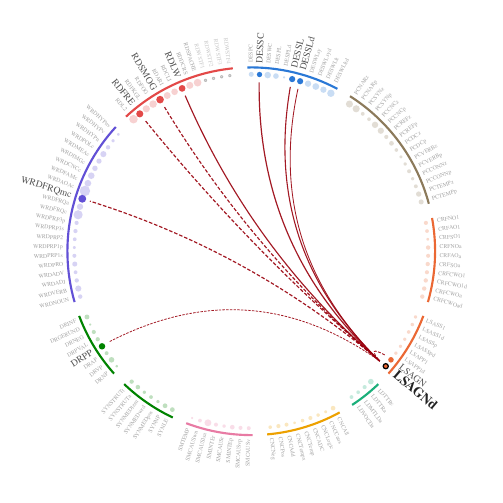}
\caption{\texttt{LSAGNd}: left Bundestag AI (German; human versus AI / fusion), right CLEAR (English; reading ease); legend in Figure~\ref{fig:appendix:idx-legend}.}
\label{fig:appendix:idx:LSAGNd}
\end{figure}

\subsubsection{Lexical Diversity}
\label{sec:appendix:implementation:lexdiv}
The Lexical Diversity indices describe the diversity of the vocabulary of a given text~\citep[p.~67]{McNamara:et:al:2014}.
If all words are different, lexical diversity is at its maximum, and the text is likely to be either very low in cohesion or very short.
If more words are used several times, lexical diversity is lower and cohesion higher~\citep[p.~67]{McNamara:et:al:2014}.
Coh-Metrix~3.0 provides the type-token ratio for content words and for all words, and the Measure of Textual Lexical Diversity (MTLD) and vocd for all words~\citep[p.~67]{McNamara:et:al:2014}.
For all four indices, we use the words of Stanza~\cite{Qi:et:al:2020}, so a German contraction of a preposition and an article counts as two words (\enquote{zum} $\rightarrow$ \enquote{zu} + \enquote{dem}).
Only words that consist of letters are counted, a hyphenated word if each of its parts does.
Punctuation, numbers, symbols, words with digits, abbreviations with a period (\enquote{z.\,B.}) and English clitics such as \enquote{n't} are left out.
We compute the type-token ratios and MTLD with the functions \texttt{ttr} and \texttt{mtld} of lexical-diversity\footnote{\url{https://github.com/kristopherkyle/lexical_diversity}} (version 0.1.1) and vocd with the function \texttt{vocd} of LexicalRichness~\cite{Shen:2023} (version 0.5.1).

\paragraph*{\normalfont\modelname{LDTTRc}}
\texttt{LDTTRc} is the type-token ratio of the content words, with their lemmas as types~\citep[pp.~67, 249]{McNamara:et:al:2014}.
We compute it in the same way.
Of the words defined in the introduction of this group, the content words are those with the UPOS tag \texttt{NOUN}, \texttt{PROPN}, \texttt{VERB}, \texttt{ADJ} or \texttt{ADV}; unlike for content word overlap, pronouns are not included.
Their lemmas are those of Stanza, lowercased; if a lemma is empty, the lowercased word form is used.
A lemma that is only the placeholder \texttt{-{}-} is not filtered and counts as one type; the overlap indices instead exclude it.
Without any content word, the index is not defined.

\begin{figure}[H]
\centering
\includegraphics[width=0.49\linewidth]{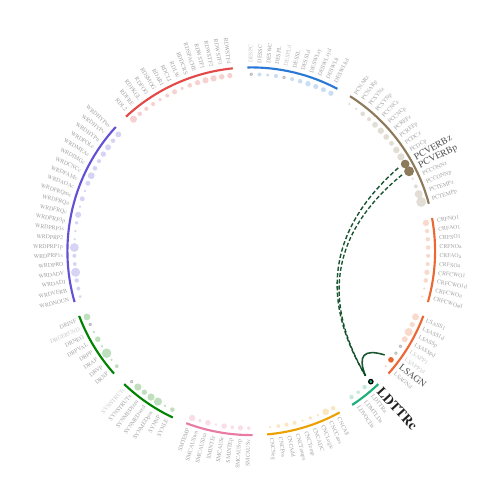}\hfill
\includegraphics[width=0.49\linewidth]{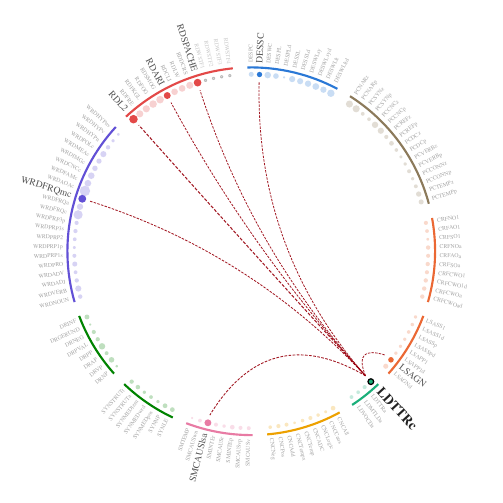}
\caption{\texttt{LDTTRc}: left Bundestag AI (German; human versus AI / fusion), right CLEAR (English; reading ease); legend in Figure~\ref{fig:appendix:idx-legend}.}
\label{fig:appendix:idx:LDTTRc}
\end{figure}

\paragraph*{\normalfont\modelname{LDTTRa}}
\texttt{LDTTRa} is the type-token ratio of all words~\citep[p.~67]{McNamara:et:al:2014}.
We compute it in the same way, on all words as defined in the introduction of this group, with their lowercased word forms as types.
Without any word, the index is not defined.

\begin{figure}[H]
\centering
\includegraphics[width=0.49\linewidth]{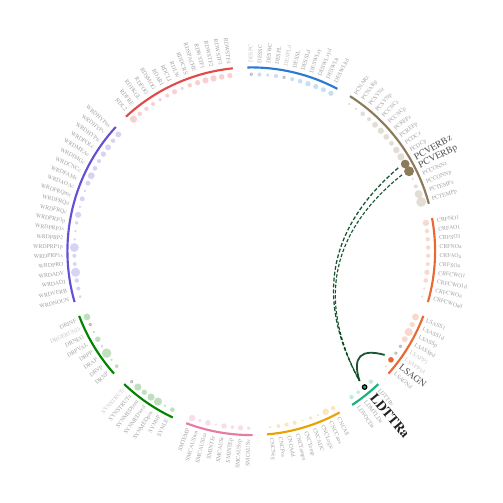}\hfill
\includegraphics[width=0.49\linewidth]{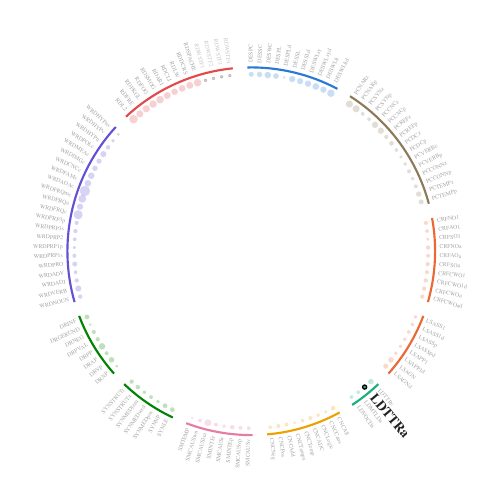}
\caption{\texttt{LDTTRa}: left Bundestag AI (German; human versus AI / fusion), right CLEAR (English; reading ease); legend in Figure~\ref{fig:appendix:idx-legend}.}
\label{fig:appendix:idx:LDTTRa}
\end{figure}

\paragraph*{\normalfont\modelname{LDMTLDa}}
\texttt{LDMTLDa} is MTLD computed for all words: the mean length of the consecutive word sequences that keep a type-token ratio above a given value~\citep[p.~67]{McNamara:et:al:2014}.
We compute it in the same way, on all words as defined in the introduction of this group, with their lowercased word forms as types.
The book does not give the parameters; we use the defaults of the function \texttt{mtld}.
A sequence ends at the first word at which its type-token ratio falls below 0.72, but not before it has 10 words.
The remaining words at the end of the text count as the fraction $(1-r)/(1-0.72)$ of a sequence, where $r$ is their type-token ratio.
The index is the mean of the values of a pass from the beginning and a pass from the end of the text.
Without any word, or if no word occurs twice, the index is not defined.

\begin{figure}[H]
\centering
\includegraphics[width=0.49\linewidth]{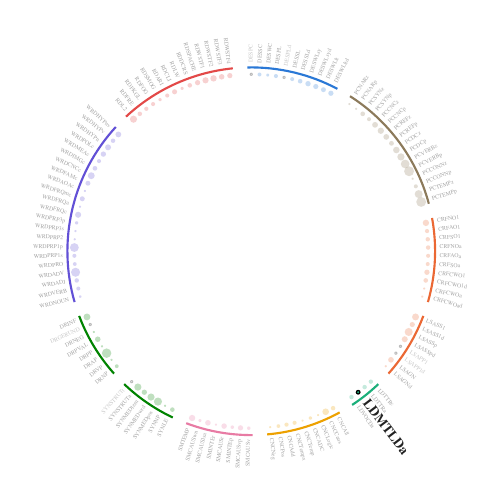}\hfill
\includegraphics[width=0.49\linewidth]{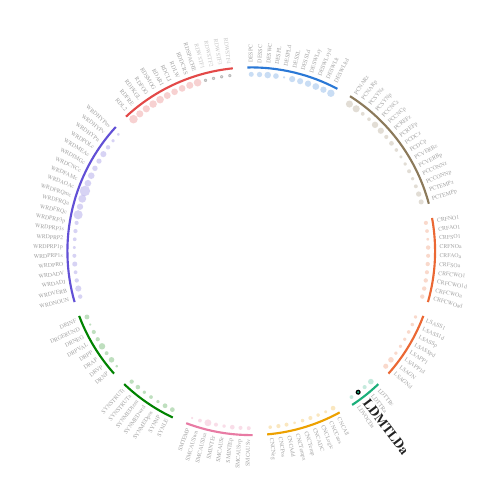}
\caption{\texttt{LDMTLDa}: left Bundestag AI (German; human versus AI / fusion), right CLEAR (English; reading ease); legend in Figure~\ref{fig:appendix:idx-legend}.}
\label{fig:appendix:idx:LDMTLDa}
\end{figure}

\paragraph*{\normalfont\modelname{LDVOCDa}}
\texttt{LDVOCDa} is vocd computed for all words: the type-token ratios of random samples of the text are fitted with an ideal curve~\citep[p.~67]{McNamara:et:al:2014}.
The index is the parameter $D$ of the best-fitting curve.
We compute it in the same way, on all words as defined in the introduction of this group, with their lowercased word forms as types.
The book does not give the samples or the curve; we use the defaults of the function \texttt{vocd}.
For each sample size $N$ from 35 to 50 words, the mean type-token ratio of 100 random samples is computed.
The curve $(D/N)\,(\sqrt{1+2N/D}-1)$ is fitted to these means.
This is repeated three times with new samples, and $D$ is the mean of the three fits.
The random seed is fixed (42), so the value is reproducible.
With 50 words or fewer, or if no word occurs twice, the index is not defined.

\begin{figure}[H]
\centering
\includegraphics[width=0.49\linewidth]{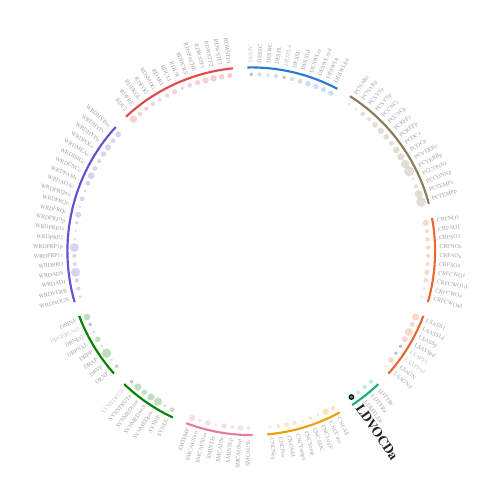}\hfill
\includegraphics[width=0.49\linewidth]{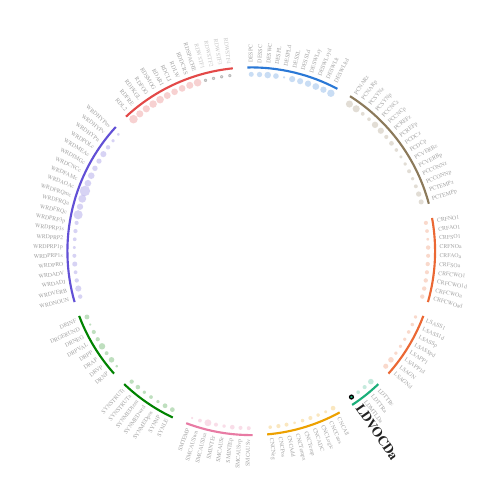}
\caption{\texttt{LDVOCDa}: left Bundestag AI (German; human versus AI / fusion), right CLEAR (English; reading ease); legend in Figure~\ref{fig:appendix:idx-legend}.}
\label{fig:appendix:idx:LDVOCDa}
\end{figure}

\subsubsection{Connectives}
\label{sec:appendix:implementation:connectives}
The Connectives group describes how often connectives are used in a given text~\citep[p.~67]{McNamara:et:al:2014}.
As in Coh-Metrix~3.0, indices calculate occurrences per \numprint{1000} words~\citep[p.~67]{McNamara:et:al:2014}; we count the words that are not punctuation.
Coh-Metrix~3.0 counts the connectives of its own lists, which assign them to categories~\citep[p.~46]{McNamara:et:al:2014}; the book gives only examples of these lists~\citep[pp.~67--68]{McNamara:et:al:2014}.
Our inventories are different and differ between German and English.
For German we use DiMLex~\cite{Stede:Umbach:1998,Scheffler:Stede:2016}.
For English we use DiMLex-Eng~\cite{Das:et:al:2018} and additionally GUM weights~\cite{Zeldes:2017}.
Words are matched by their lowercased surface form, so German contractions that Stanza splits are matched as written.
For each multiword or discontinuous lexicon form, the candidate search retrieves only the first non-overlapping match within a sentence.
Repeated occurrences of the same form can therefore be missed.
Syntactic context checks distinguish connective from non-connective uses, using the tag and the dependency relation of the word.
A subordinating conjunction counts unless it introduces a complement clause.
A coordinating conjunction counts at the beginning of a sentence or between clauses; German \enquote{denn} always counts.
A preposition never counts.
An adverb does not count as a verb particle or as a predicate.
It also does not count when it modifies a word instead of the clause, unless DiMLex marks it as a possible focus particle.
A relative or interrogative adverb (STTS \texttt{PWAV}, Penn Treebank \texttt{WRB}) counts only in an adverbial clause or in a relative clause on a verb.
Otherwise, a German entry that DiMLex does not mark as ambiguous always counts, and any other reading does not count.
A phrase or a two-part connective counts if all its parts occur in order in the sentence.
Ambiguous occurrences can contribute as fractional weights, which are derived from DiMLex- or GUM-based estimates.
For German, the weight of an ambiguous adverb or relative adverb is the share of connective readings among the annotated examples of its DiMLex entry.
DiMLex-Eng has no such shares.
For English, the weight of an adverb or relative adverb is the share of its occurrences in GUM (training and development parts) that are annotated as explicit connectives, if GUM has at least ten of them; otherwise the weight is 1.
All other accepted occurrences have the weight 1.
An occurrence that matches several lexicon entries with the same form counts once, with the highest weight.
Unlike Coh-Metrix~3.0~\citep[p.~46]{McNamara:et:al:2014}, we assign a connective to the category indices not by a list but by the senses of its lexicon entry.
DiMLex gives the senses as PDTB~3 relations with corpus frequencies; the PDTB~2 senses of DiMLex-Eng are mapped to them.
A connective counts in a category index if at least half of its senses, weighted by their frequencies, belong to the senses of that index (Table~\ref{tab:connective-sense-mapping}).
A connective can therefore count in several indices, for example in \texttt{CNCLogic}, \texttt{CNCAdd} and \texttt{CNCPos}, which all include \texttt{Expansion.Conjunction}.
Coh-Metrix~3.0 also gives \enquote{and} as an example of both logical and additive connectives~\citep[pp.~67--68]{McNamara:et:al:2014}.
For each index, the weights of its connectives are summed; without any word, the index is not defined.
The syntactic context checks, the weights and the sense criterion apply to the lexicons.
As a fallback, if the lexicon is not available, we use LLM-generated (ChatGPT~4o) connective lists for both languages.
The LLM-list fallback instead uses predefined language-specific expressions and category assignments, with longer expressions taking precedence over shorter, overlapping expressions.
Each accepted match counts as 1 for \texttt{CNCAll} and for each category assigned to the matched expression.

\begin{table}[!htbp]
    \centering
    \small
    \caption{Mapping of connective indices to lexicon sense categories in the DiMLex-based~\cite{Stede:Umbach:1998,Das:et:al:2018,Scheffler:Stede:2016} main variants.}
    \label{tab:connective-sense-mapping}
    \renewcommand{\arraystretch}{1.2}
    
    \begin{tabular}{@{}
    >{\raggedright\arraybackslash}p{0.10\textwidth}
    >{\raggedright\arraybackslash}p{0.70\textwidth}
    @{}}
        \hline
        \textbf{Index} & \textbf{Lexicon sense categories} \\
        \hline
        
        \texttt{CNCCaus}
        & \texttt{Contingency.Cause} \\
        
        \texttt{CNCLogic}
        & \texttt{Expansion.Conjunction};
          \texttt{Expansion.Disjunction} \\
        
        \texttt{CNCADC}
        & \texttt{Comparison.Contrast};
          \texttt{Comparison.Concession} \\
        
        \texttt{CNCTemp}, \texttt{CNCTempx}
        & \texttt{Temporal.Synchronous};
          \texttt{Temporal.Asynchronous} \\
        
        \texttt{CNCAdd}
        & \texttt{Expansion.Conjunction} \\
        
        \texttt{CNCPos}
        & \texttt{Expansion.Conjunction};
          \texttt{Expansion.Equivalence} \\
        
        \texttt{CNCNeg}
        & \texttt{Comparison.Contrast};
          \texttt{Comparison.Concession};
          \texttt{Contingency.Negative-condition} \\
        
        \hline
    \end{tabular}
\end{table}

\paragraph*{\normalfont\modelname{CNCAll}}
\texttt{CNCAll} is the incidence of all connectives~\citep[p.~67]{McNamara:et:al:2014}.
We count every accepted connective of our lexicons, whatever its sense, so also connectives of condition, purpose or manner that belong to none of the other connective indices.

\begin{figure}[H]
\centering
\includegraphics[width=0.49\linewidth]{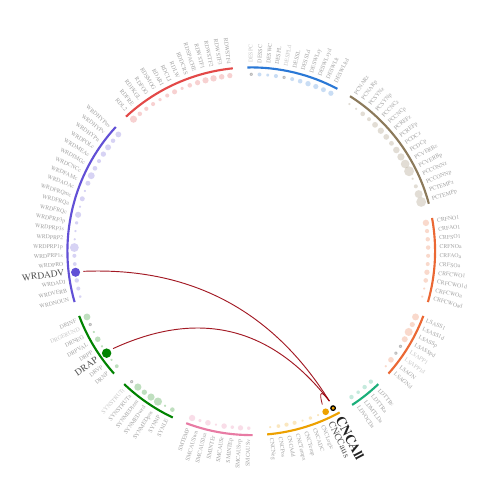}\hfill
\includegraphics[width=0.49\linewidth]{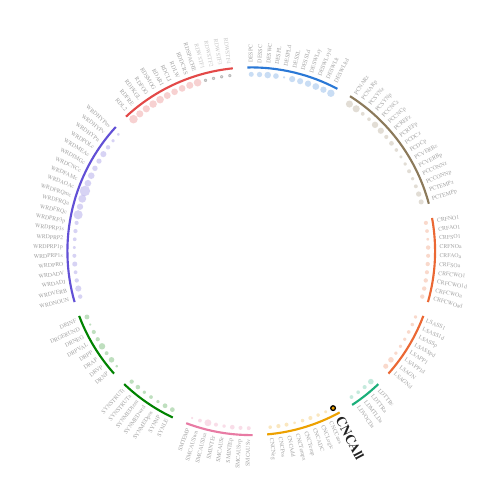}
\caption{\texttt{CNCAll}: left Bundestag AI (German; human versus AI / fusion), right CLEAR (English; reading ease); legend in Figure~\ref{fig:appendix:idx-legend}.}
\label{fig:appendix:idx:CNCAll}
\end{figure}

\paragraph*{\normalfont\modelname{CNCCaus}}
\texttt{CNCCaus} is the incidence of causal connectives, such as \enquote{because} and \enquote{so} in Coh-Metrix~3.0~\citep[p.~67]{McNamara:et:al:2014}.
It uses the sense \texttt{Contingency.Cause} (Table~\ref{tab:connective-sense-mapping}).

\begin{figure}[H]
\centering
\includegraphics[width=0.49\linewidth]{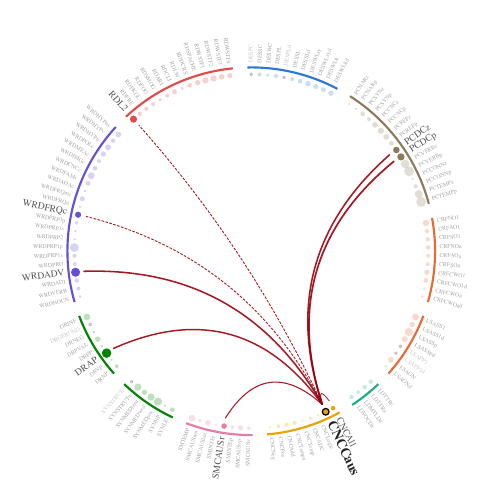}\hfill
\includegraphics[width=0.49\linewidth]{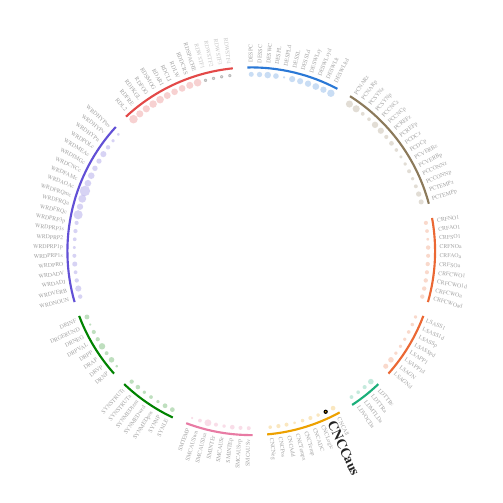}
\caption{\texttt{CNCCaus}: left Bundestag AI (German; human versus AI / fusion), right CLEAR (English; reading ease); legend in Figure~\ref{fig:appendix:idx-legend}.}
\label{fig:appendix:idx:CNCCaus}
\end{figure}

\paragraph*{\normalfont\modelname{CNCLogic}}
\texttt{CNCLogic} is the incidence of logical connectives, such as \enquote{and} and \enquote{or} in Coh-Metrix~3.0~\citep[p.~67]{McNamara:et:al:2014}.
It uses the senses \texttt{Expansion.Conjunction} and \texttt{Expansion.Disjunction} (Table~\ref{tab:connective-sense-mapping}).

\begin{figure}[H]
\centering
\includegraphics[width=0.49\linewidth]{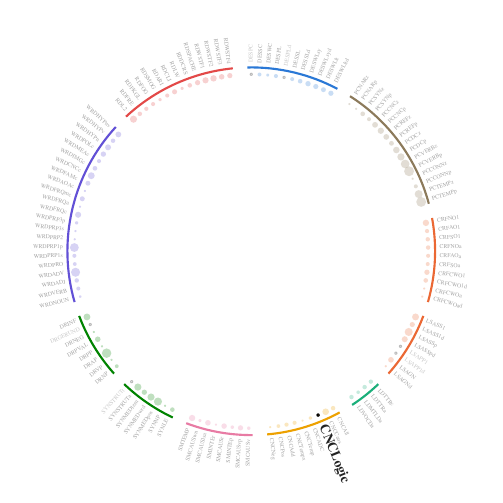}\hfill
\includegraphics[width=0.49\linewidth]{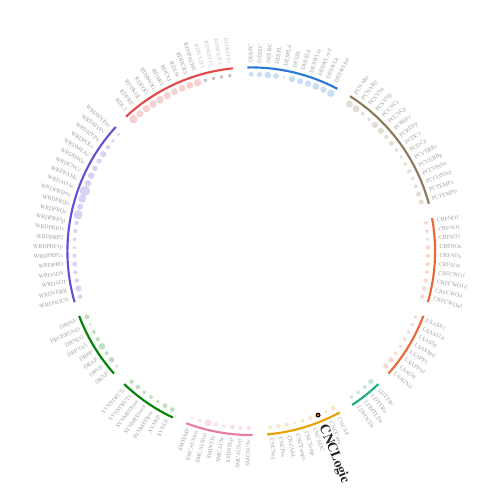}
\caption{\texttt{CNCLogic}: left Bundestag AI (German; human versus AI / fusion), right CLEAR (English; reading ease); legend in Figure~\ref{fig:appendix:idx-legend}.}
\label{fig:appendix:idx:CNCLogic}
\end{figure}

\paragraph*{\normalfont\modelname{CNCADC}}
\texttt{CNCADC} is the incidence of adversative or contrastive connectives, such as \enquote{although} and \enquote{whereas} in Coh-Metrix~3.0~\citep[pp.~67--68]{McNamara:et:al:2014}.
It uses the senses \texttt{Comparison.Contrast} and \texttt{Comparison.Concession} (Table~\ref{tab:connective-sense-mapping}).

\begin{figure}[H]
\centering
\includegraphics[width=0.49\linewidth]{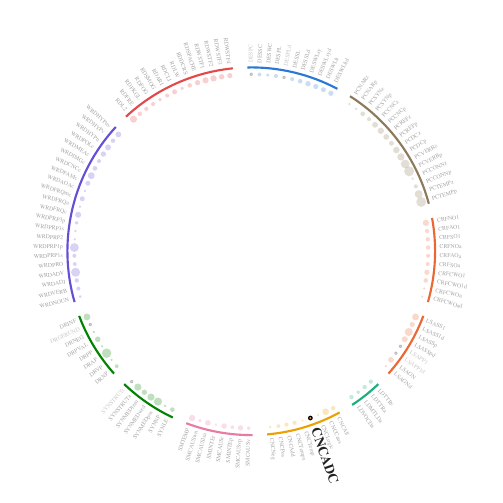}\hfill
\includegraphics[width=0.49\linewidth]{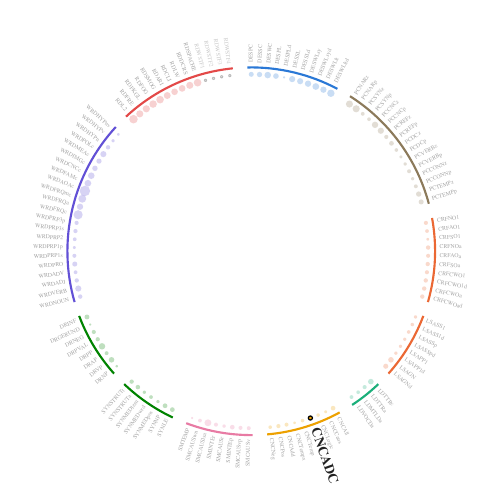}
\caption{\texttt{CNCADC}: left Bundestag AI (German; human versus AI / fusion), right CLEAR (English; reading ease); legend in Figure~\ref{fig:appendix:idx-legend}.}
\label{fig:appendix:idx:CNCADC}
\end{figure}

\paragraph*{\normalfont\modelname{CNCTemp}}
\texttt{CNCTemp} is the incidence of temporal connectives, such as \enquote{first} and \enquote{until} in Coh-Metrix~3.0~\citep[pp.~67--68]{McNamara:et:al:2014}.
It uses the senses \texttt{Temporal.Synchronous} and \texttt{Temporal.Asynchronous} (Table~\ref{tab:connective-sense-mapping}).
Coh-Metrix~3.0 gives the same examples for \texttt{CNCTemp} and \texttt{CNCTempx} and does not say how they differ; its list of indices calls \texttt{CNCTempx} \enquote{expanded temporal connectives}~\citep[p.~249]{McNamara:et:al:2014}.
We separate them by reading: \texttt{CNCTemp} counts only temporal connectives in a conjunction reading, \texttt{CNCTempx} all others.
A connective is in a conjunction reading if its (first) word is tagged as a subordinating or coordinating conjunction or a relative adverb (STTS \texttt{KOUS}, \texttt{KOUI}, \texttt{KON} or \texttt{PWAV}; for English UPOS \texttt{SCONJ} or \texttt{CCONJ}, or Penn Treebank \texttt{WRB}).

\begin{figure}[H]
\centering
\includegraphics[width=0.49\linewidth]{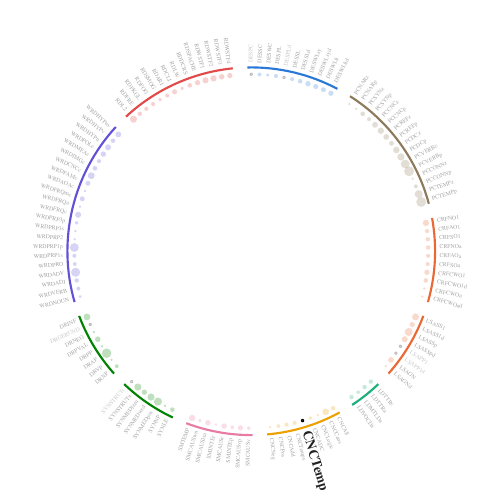}\hfill
\includegraphics[width=0.49\linewidth]{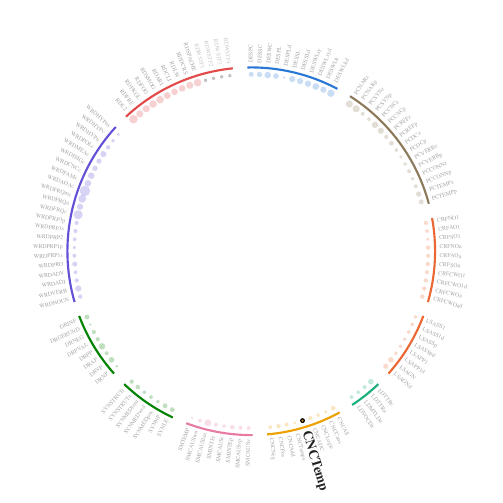}
\caption{\texttt{CNCTemp}: left Bundestag AI (German; human versus AI / fusion), right CLEAR (English; reading ease); legend in Figure~\ref{fig:appendix:idx-legend}.}
\label{fig:appendix:idx:CNCTemp}
\end{figure}

\paragraph*{\normalfont\modelname{CNCTempx}}
\texttt{CNCTempx} is the incidence of expanded temporal connectives~\citep[pp.~67--68, 249]{McNamara:et:al:2014}.
It uses the senses of \texttt{CNCTemp} and counts the temporal connectives that are not in a conjunction reading (see \texttt{CNCTemp}).

\begin{figure}[H]
\centering
\includegraphics[width=0.49\linewidth]{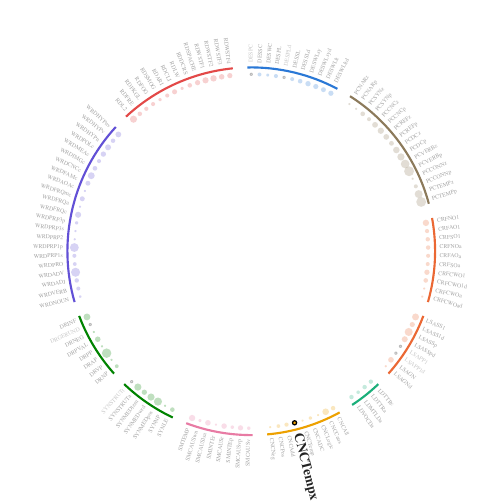}\hfill
\includegraphics[width=0.49\linewidth]{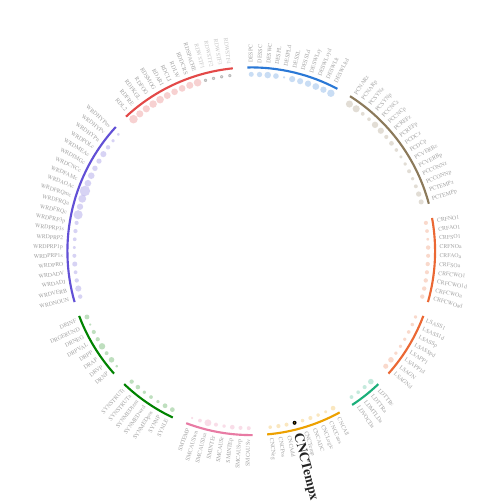}
\caption{\texttt{CNCTempx}: left Bundestag AI (German; human versus AI / fusion), right CLEAR (English; reading ease); legend in Figure~\ref{fig:appendix:idx-legend}.}
\label{fig:appendix:idx:CNCTempx}
\end{figure}

\paragraph*{\normalfont\modelname{CNCAdd}}
\texttt{CNCAdd} is the incidence of additive connectives, such as \enquote{and} and \enquote{moreover} in Coh-Metrix~3.0~\citep[p.~68]{McNamara:et:al:2014}.
It uses the sense \texttt{Expansion.Conjunction} (Table~\ref{tab:connective-sense-mapping}).

\begin{figure}[H]
\centering
\includegraphics[width=0.49\linewidth]{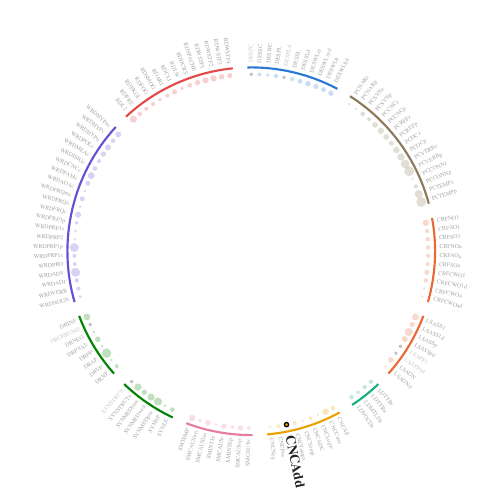}\hfill
\includegraphics[width=0.49\linewidth]{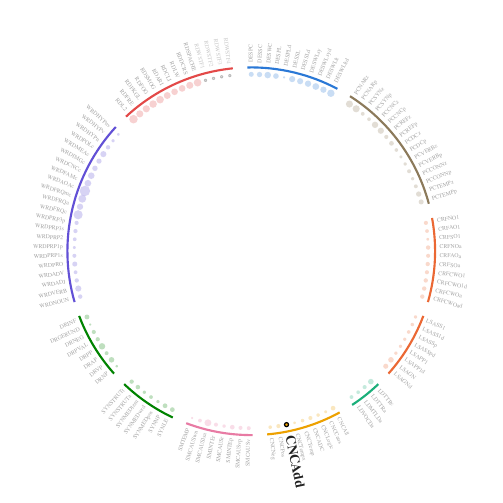}
\caption{\texttt{CNCAdd}: left Bundestag AI (German; human versus AI / fusion), right CLEAR (English; reading ease); legend in Figure~\ref{fig:appendix:idx-legend}.}
\label{fig:appendix:idx:CNCAdd}
\end{figure}

\paragraph*{\normalfont\modelname{CNCPos}}
\texttt{CNCPos} is the incidence of positive connectives, such as \enquote{also} and \enquote{moreover} in Coh-Metrix~3.0~\citep[p.~68]{McNamara:et:al:2014}.
It uses the senses \texttt{Expansion.Conjunction} and \texttt{Expansion.Equivalence} (Table~\ref{tab:connective-sense-mapping}).

\begin{figure}[H]
\centering
\includegraphics[width=0.49\linewidth]{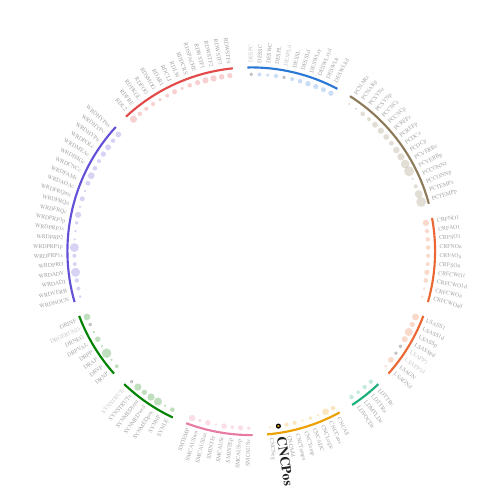}\hfill
\includegraphics[width=0.49\linewidth]{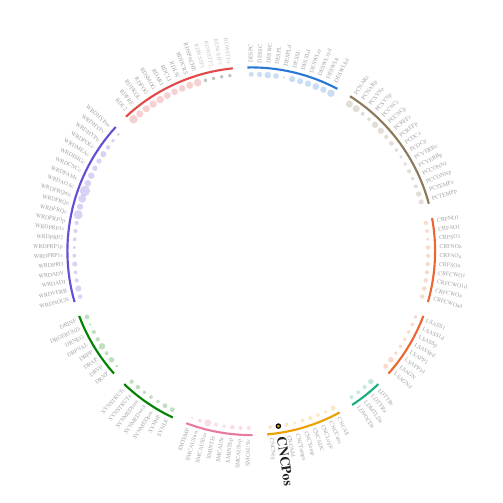}
\caption{\texttt{CNCPos}: left Bundestag AI (German; human versus AI / fusion), right CLEAR (English; reading ease); legend in Figure~\ref{fig:appendix:idx-legend}.}
\label{fig:appendix:idx:CNCPos}
\end{figure}

\paragraph*{\normalfont\modelname{CNCNeg}}
\texttt{CNCNeg} is the incidence of negative connectives, such as \enquote{however} and \enquote{but} in Coh-Metrix~3.0~\citep[p.~68]{McNamara:et:al:2014}.
It uses the senses \texttt{Comparison.Contrast}, \texttt{Comparison.Concession} and \texttt{Contingency.Negative-condition} (Table~\ref{tab:connective-sense-mapping}).

\begin{figure}[H]
\centering
\includegraphics[width=0.49\linewidth]{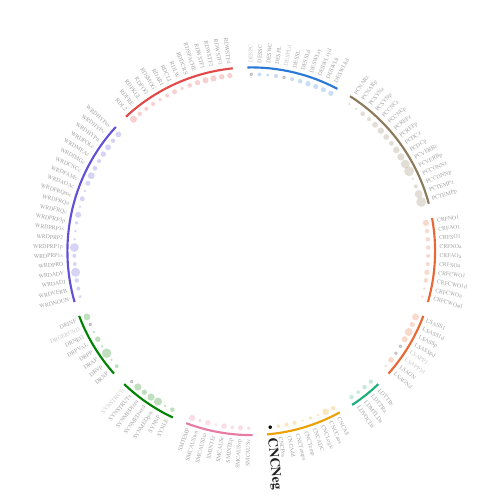}\hfill
\includegraphics[width=0.49\linewidth]{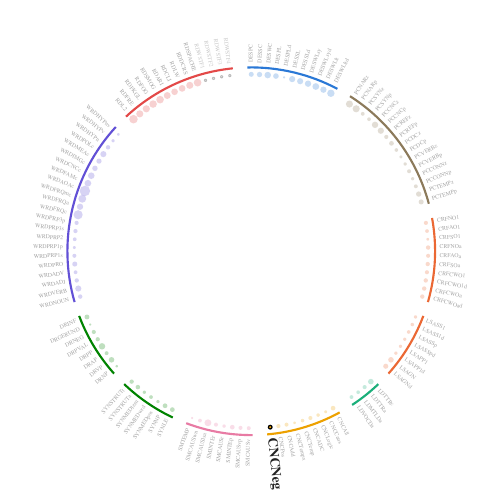}
\caption{\texttt{CNCNeg}: left Bundestag AI (German; human versus AI / fusion), right CLEAR (English; reading ease); legend in Figure~\ref{fig:appendix:idx-legend}.}
\label{fig:appendix:idx:CNCNeg}
\end{figure}

\subsubsection{Situation Model}
\label{sec:appendix:implementation:sitmodel}
The Situation Model group describes how a text connects events, actions and states~\citep[pp.~68--69]{McNamara:et:al:2014}.
Its indices measure causal and intentional language, temporal consistency and semantic relationships between verbs.
Coh-Metrix~3.0 classifies verbs as causal or intentional with WordNet~\citep[p.~68]{McNamara:et:al:2014}.
According to the book, a clause counts as intentional only if its subject is human or animate and its main verb belongs to certain WordNet verb classes~\citep[p.~55]{McNamara:et:al:2014}.
The book does not give the resulting lists of verbs.
We classify verbs by fixed lists and do not check the subject.
For English, the causal verbs are the verbs of the WordNet~\cite{Miller:1995} synset \texttt{cause.v.01} and of all its hyponyms; the intentional verbs are those of \texttt{intend.v.01} and \texttt{plan.v.01} and of all their hyponyms.
For German, the causal verbs are the verbs of the GermaNet~\cite{Hamp:Feldweg:1997} verb synsets of \enquote{verursachen}, \enquote{bewirken} and \enquote{auslösen} and of all their hyponyms; the intentional verbs are those of \enquote{beabsichtigen} and \enquote{planen} and of all their hyponyms.
Hand-written lists of 11 causal and 12 intentional German verbs are added, which contain German equivalents of the examples in the book, such as \enquote{brechen}, \enquote{bewegen}, \enquote{kontaktieren} and \enquote{sprechen}~\citep[p.~68]{McNamara:et:al:2014}; without GermaNet, only these lists are used.
A word with the UPOS tag \texttt{VERB} counts if its lowercased lemma is in a list, each word at most once.
If the verb has a separated particle (UD relation \texttt{compound:prt}), only the particle verb is looked up, e.g. German \enquote{löst \dots{} aus} as \enquote{auslösen} and English \enquote{break down}.
As in Coh-Metrix~3.0, incidences are counts per \numprint{1000} words~\citep[p.~73]{McNamara:et:al:2014}; we count the words that are not punctuation.
The five indices based on the verb lists (\texttt{SMCAUSv}, \texttt{SMCAUSvp}, \texttt{SMINTEp}, \texttt{SMCAUSr} and \texttt{SMINTEr}) are not defined if the text has no sentence, if a word has no POS tag or a verb has no lemma, and for languages other than German and English.
\texttt{SMCAUSr}, \texttt{SMINTEr}, \texttt{SMCAUSlsa}, \texttt{SMCAUSwn} and \texttt{SMTEMP} are rounded to three decimal places.

\paragraph*{\normalfont\modelname{SMCAUSv}}
\texttt{SMCAUSv} is the incidence of causal verbs, such as \enquote{break}, \enquote{freeze}, \enquote{impact}, \enquote{hit} and \enquote{move} in Coh-Metrix~3.0~\citep[p.~68]{McNamara:et:al:2014}.
We count the causal verbs of our lists (see the introduction of this group); without any word, the index is not defined.

\begin{figure}[H]
\centering
\includegraphics[width=0.49\linewidth]{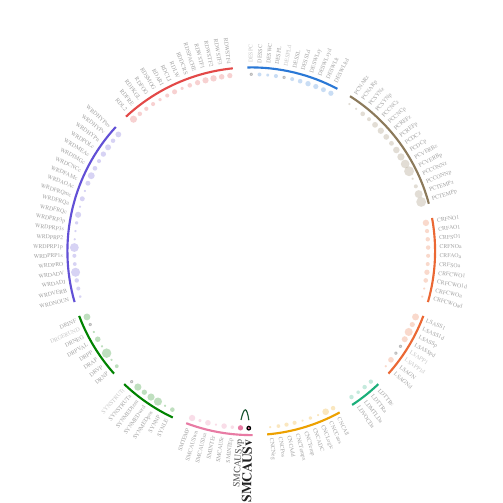}\hfill
\includegraphics[width=0.49\linewidth]{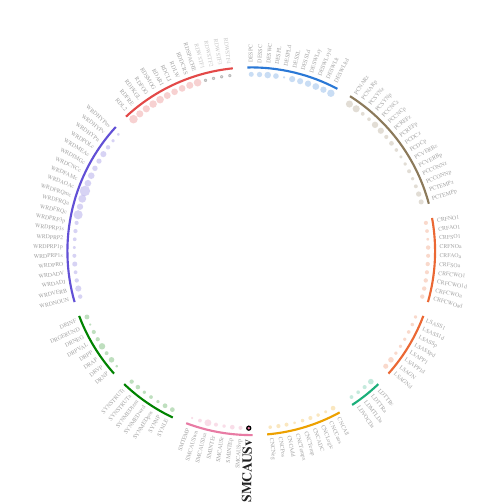}
\caption{\texttt{SMCAUSv}: left Bundestag AI (German; human versus AI / fusion), right CLEAR (English; reading ease); legend in Figure~\ref{fig:appendix:idx-legend}.}
\label{fig:appendix:idx:SMCAUSv}
\end{figure}

\paragraph*{\normalfont\modelname{SMCAUSvp}}
\texttt{SMCAUSvp} is the incidence of causal verbs and causal particles~\citep[p.~68]{McNamara:et:al:2014}.
In Coh-Metrix~3.0, causal particles are connectives such as \enquote{because} and \enquote{in order to}~\citep[p.~68]{McNamara:et:al:2014}; the book also names \enquote{consequence of} and \enquote{as a result}~\citep[p.~56]{McNamara:et:al:2014}.
We count the causal verbs of our lists (see the introduction of this group).
As causal particles, we count the connectives of \texttt{CNCCaus} with their weights (Section~\ref{sec:appendix:implementation:connectives}).
Unlike in Coh-Metrix~3.0, purpose connectives such as \enquote{in order to} are not causal particles, since \texttt{CNCCaus} does not include the purpose sense.
If the lexicon is not available, an LLM-generated list of causal particles is used instead.
Without any word, the index is not defined.

\begin{figure}[H]
\centering
\includegraphics[width=0.49\linewidth]{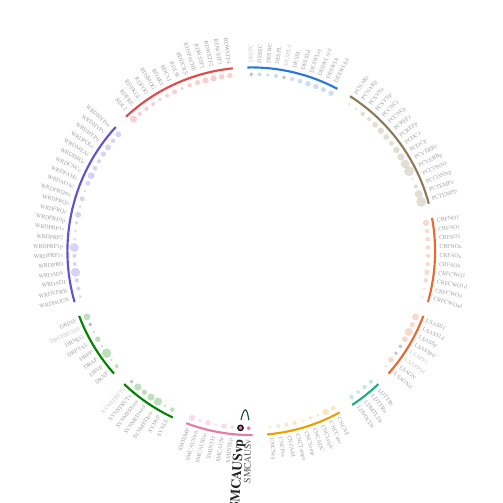}\hfill
\includegraphics[width=0.49\linewidth]{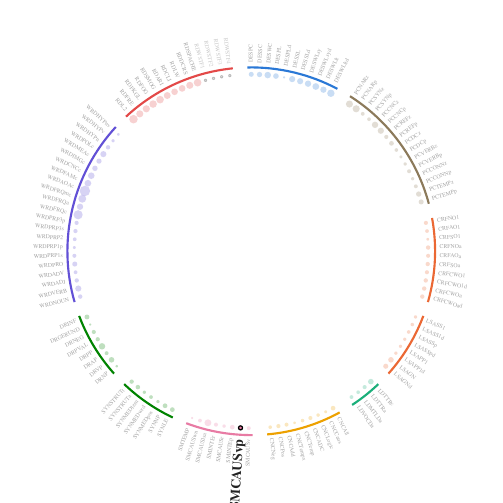}
\caption{\texttt{SMCAUSvp}: left Bundestag AI (German; human versus AI / fusion), right CLEAR (English; reading ease); legend in Figure~\ref{fig:appendix:idx-legend}.}
\label{fig:appendix:idx:SMCAUSvp}
\end{figure}

\paragraph*{\normalfont\modelname{SMINTEp}}
\texttt{SMINTEp} is the incidence of intentional verbs, such as \enquote{contact}, \enquote{drop}, \enquote{walk} and \enquote{talk} in Coh-Metrix~3.0~\citep[p.~68]{McNamara:et:al:2014}.
We count the intentional verbs of our lists (see the introduction of this group); without any word, the index is not defined.

\begin{figure}[H]
\centering
\includegraphics[width=0.49\linewidth]{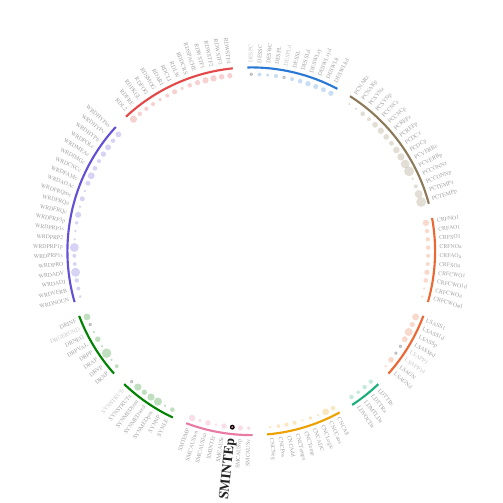}\hfill
\includegraphics[width=0.49\linewidth]{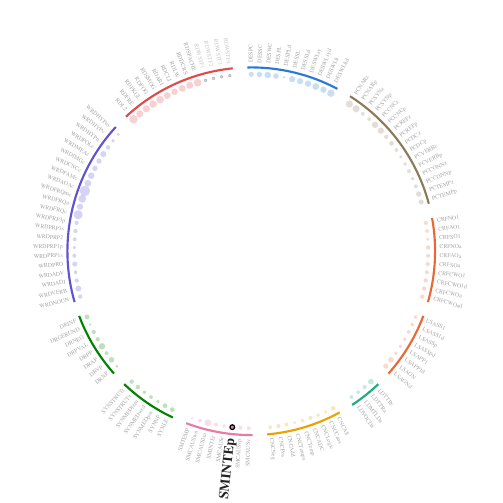}
\caption{\texttt{SMINTEp}: left Bundestag AI (German; human versus AI / fusion), right CLEAR (English; reading ease); legend in Figure~\ref{fig:appendix:idx-legend}.}
\label{fig:appendix:idx:SMINTEp}
\end{figure}

\paragraph*{\normalfont\modelname{SMCAUSr}}
\texttt{SMCAUSr} is the ratio of causal particles to causal verbs~\citep[p.~69]{McNamara:et:al:2014}.
As in Coh-Metrix, one is added to the number of causal verbs, so that the ratio is defined for a text without causal verbs~\citep[p.~200]{Graesser:et:al:2004}.
Causal particles and causal verbs are counted as for \texttt{SMCAUSvp}.

\begin{figure}[H]
\centering
\includegraphics[width=0.49\linewidth]{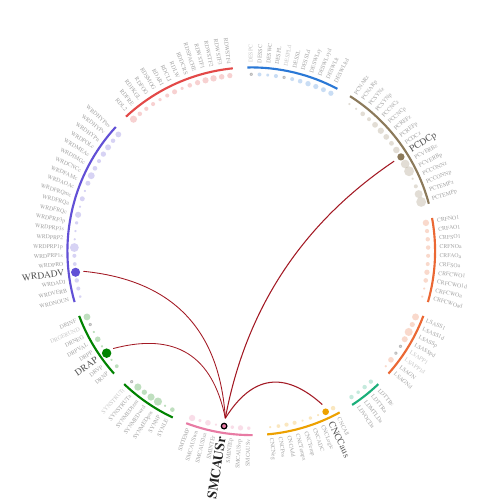}\hfill
\includegraphics[width=0.49\linewidth]{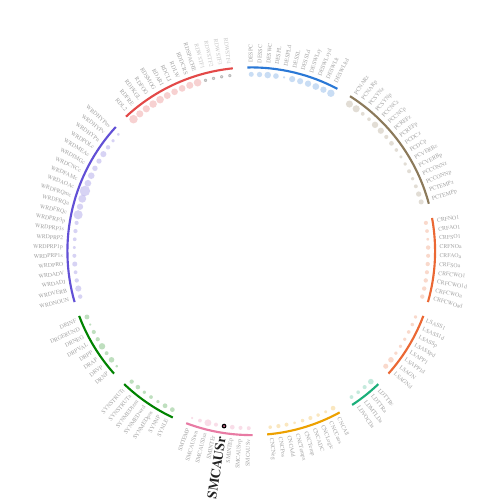}
\caption{\texttt{SMCAUSr}: left Bundestag AI (German; human versus AI / fusion), right CLEAR (English; reading ease); legend in Figure~\ref{fig:appendix:idx-legend}.}
\label{fig:appendix:idx:SMCAUSr}
\end{figure}

\paragraph*{\normalfont\modelname{SMINTEr}}
\texttt{SMINTEr} is the ratio of intentional particles to intentional verbs~\citep[p.~69]{McNamara:et:al:2014}.
The book names \enquote{in order to}, \enquote{to}, \enquote{so that}, \enquote{by means of} and \enquote{by} as the connectives of intentional cohesion~\citep[p.~55]{McNamara:et:al:2014}.
We count the intentional verbs of our lists (see the introduction of this group).
Our intentional particles are expressions of purpose.
For English, they are \enquote{in order to}, \enquote{so as to}, \enquote{in order that} and \enquote{lest}, including the negated forms \enquote{in order not to} and \enquote{so as not to}; of the examples in the book, only \enquote{in order to} is among them.
For German, they are \enquote{um} with the STTS tag \texttt{KOUI}, so that \enquote{um ihr zu helfen} counts as well, and \enquote{auf dass}/\enquote{auf daß}.
These lists were generated with GPT-5.6 Sol.
Multiword expressions are matched on the lowercased word forms of each sentence, longer expressions first and without overlaps.
We add one to the number of intentional verbs, in analogy to \texttt{SMCAUSr}, so that the ratio is defined for a text without intentional verbs.

\begin{figure}[H]
\centering
\includegraphics[width=0.49\linewidth]{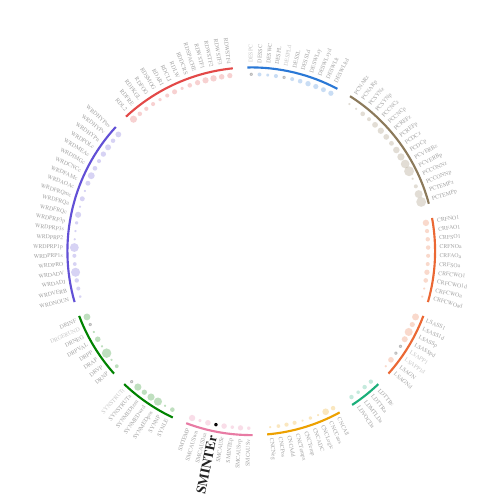}\hfill
\includegraphics[width=0.49\linewidth]{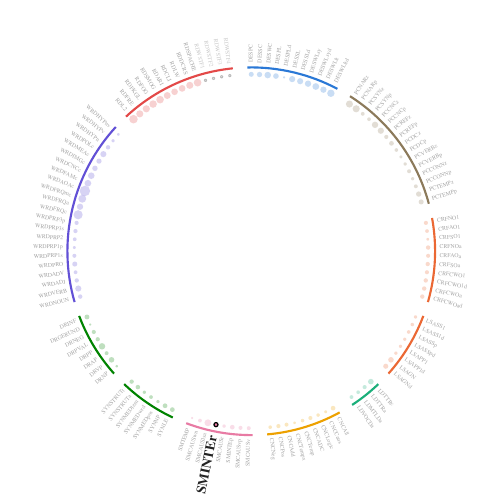}
\caption{\texttt{SMINTEr}: left Bundestag AI (German; human versus AI / fusion), right CLEAR (English; reading ease); legend in Figure~\ref{fig:appendix:idx-legend}.}
\label{fig:appendix:idx:SMINTEr}
\end{figure}

\paragraph*{\normalfont\modelname{SMCAUSlsa}}
\texttt{SMCAUSlsa} is the LSA verb overlap: in Coh-Metrix~3.0, the overlap of two verbs is the cosine of their LSA vectors~\citep[p.~69]{McNamara:et:al:2014}.
The book does not say which pairs of verbs are compared or how their cosines are combined.
We use the word vectors of the LSA group (Section~\ref{sec:appendix:implementation:lsa}) of the words with the UPOS tag \texttt{VERB}.
As there, only vectors with finite values and of the most frequent dimension are used; in addition, the vector must have a norm above 0.
Unlike for the sentence vectors there, verbs are not restricted to words of letters.
We compute the cosine of all unordered pairs of two verb occurrences in the text, also across sentences and paragraphs, and take their mean.
With fewer than two verbs with a vector, the index is not defined.
Coh-Metrix uses the TASA LSA space~\cite[p.~69]{McNamara:et:al:2014}, whereas we use upstream spaCy~\cite{Honnibal:et:al:2020} vectors; the index is therefore a semantic-resource approximation.

\begin{figure}[H]
\centering
\includegraphics[width=0.49\linewidth]{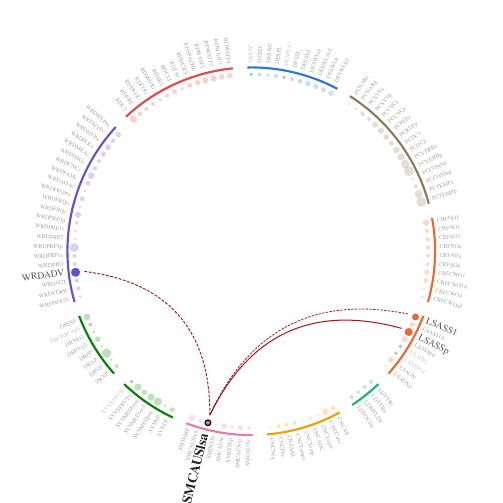}\hfill
\includegraphics[width=0.49\linewidth]{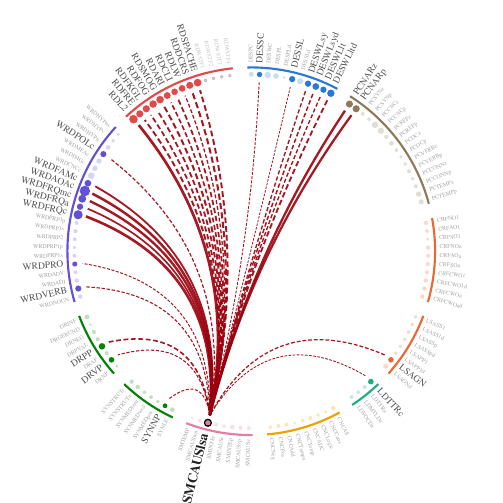}
\caption{\texttt{SMCAUSlsa}: left Bundestag AI (German; human versus AI / fusion), right CLEAR (English; reading ease); legend in Figure~\ref{fig:appendix:idx-legend}.}
\label{fig:appendix:idx:SMCAUSlsa}
\end{figure}

\paragraph*{\normalfont\modelname{SMCAUSwn}}
\texttt{SMCAUSwn} is the WordNet verb overlap: in Coh-Metrix~3.0, a pair of verbs scores 1 if both verbs are in the same WordNet synonym set and 0 otherwise~\citep[p.~69]{McNamara:et:al:2014}.
The book does not say which pairs of verbs are compared or how their scores are combined.
We look up the lowercased lemma of each word with the UPOS tag \texttt{VERB} among the verb synsets of WordNet~\cite{Miller:1995} for English and GermaNet~\cite{Hamp:Feldweg:1997} for German; verbs without a lemma or not found are left out.
A pair scores 1 if the two verbs share at least one synset, so two occurrences of the same verb always score 1.
As for \texttt{SMCAUSlsa}, we form all unordered pairs of verb occurrences in the text; \texttt{SMCAUSwn} is the mean of their scores.
With fewer than two verbs found, without GermaNet for a German text, and for languages other than German and English, the index is not defined.

\begin{figure}[H]
\centering
\includegraphics[width=0.49\linewidth]{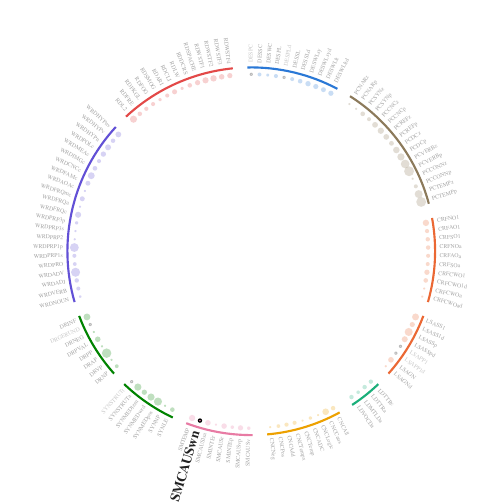}\hfill
\includegraphics[width=0.49\linewidth]{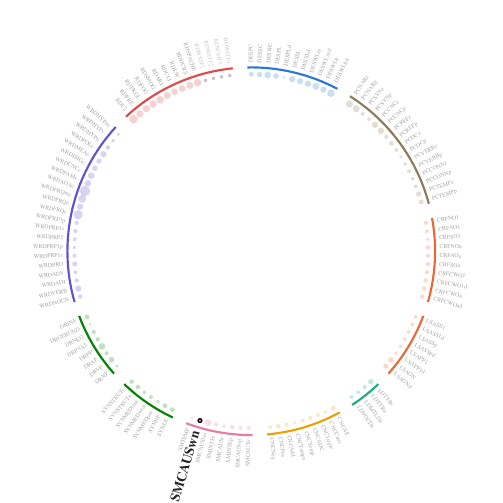}
\caption{\texttt{SMCAUSwn}: left Bundestag AI (German; human versus AI / fusion), right CLEAR (English; reading ease); legend in Figure~\ref{fig:appendix:idx-legend}.}
\label{fig:appendix:idx:SMCAUSwn}
\end{figure}

\paragraph*{\normalfont\modelname{SMTEMP}}
\texttt{SMTEMP} is the temporal cohesion of a text, the repetition of tense and aspect~\citep[p.~69]{McNamara:et:al:2014}.
In Coh-Metrix~3.0, tense (past, present, future) and aspect (in progress versus completed) are read from the main verb or the helping verb, and the score decreases with each shift in tense or aspect~\citep[p.~69]{McNamara:et:al:2014}.
The book does not give the formula.
We assign each sentence a tense and an aspect and compare only adjacent sentences.
Each of the two dimensions scores 1 if it is the same in both sentences and 0 otherwise.
A dimension that is unknown in one of the two sentences is left out, so a pair scores 1, 0.5 or 0 if both dimensions are known.
A sentence without a word with the UPOS tag \texttt{VERB} or \texttt{AUX} has no aspect.
\texttt{SMTEMP} is the mean of the pair scores.
For English, the verb complex is the root of the sentence with its auxiliaries and copula (UD relations \texttt{aux}, \texttt{aux:pass} and \texttt{cop}).
The modal verbs \enquote{will} and \enquote{shall} give the tense FUTURE, \enquote{would}, \enquote{should}, \enquote{could} and \enquote{might} the additional category CONDITIONAL, and other modal verbs PRESENT; \citet[Table~1]{Ramm:et:al:2017} use the conditional for \enquote{would}.
Otherwise, the tense is PAST or PRESENT from the Penn Treebank tag of the first finite auxiliary, or else of the root.
The English aspect is IN\_PROGRESS for the progressive, also the perfect progressive, COMPLETED for the perfect and UNMARKED otherwise.
For German, the verb complex is the root of the sentence with its auxiliaries, passive auxiliary, copula and verbal complements (UD relations \texttt{aux}, \texttt{aux:pass}, \texttt{cop} and \texttt{xcomp}), and the tense is read from its finite verb.
We follow the tense annotation of \citet[Table~3]{Ramm:et:al:2017}, so German has no CONDITIONAL category.
FUTURE is present-tense \enquote{werden} with an infinitive, unless \enquote{werden} is a passive auxiliary, and the forms \enquote{würde}, \enquote{würdest}, \enquote{würden} and \enquote{würdet}.
A finite verb in the Konjunktiv~II (UD features \texttt{Mood=Sub} and \texttt{Tense=Past}) is PRESENT, or PAST if it is a form of \enquote{haben} or \enquote{sein} with a participle in the verb complex.
The German aspect is IN\_PROGRESS for the \enquote{am}/\enquote{beim} progressive in a sentence with a form of \enquote{sein}.
Whether the noun after \enquote{am}/\enquote{beim} is a nominalised verb is checked with GermaNet~\cite{Hamp:Feldweg:1997}; without GermaNet, pairs with such a sentence are left out entirely rather than compared by tense only.
The aspect is COMPLETED for the perfect.
It is also COMPLETED for verbs of completion, such as \enquote{beenden}, in the past tense, unless, e.g., a negation, a modal verb or a conditional clause blocks it.
Otherwise, the aspect is UNMARKED.
Word lists were generated with GPT-5.6 Sol.
With fewer than two sentences, or without any pair with a known dimension, the index is not defined; this includes languages other than German and English.
The book also mentions temporal adverbials and connectives that signal shifts in time~\citep[p.~69]{McNamara:et:al:2014}; \texttt{SMTEMP} does not use them.

\begin{figure}[H]
\centering
\includegraphics[width=0.49\linewidth]{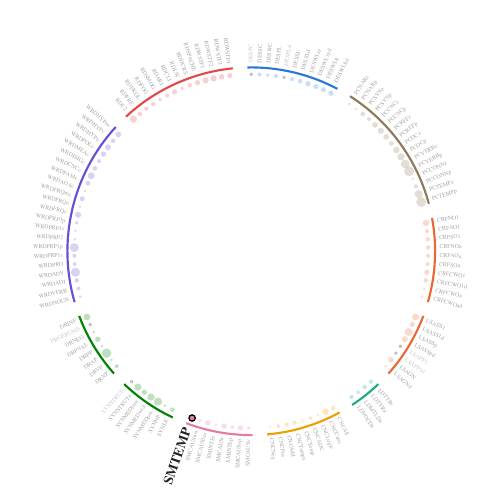}\hfill
\includegraphics[width=0.49\linewidth]{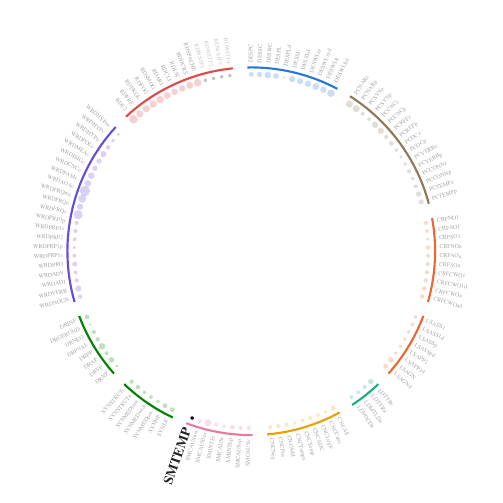}
\caption{\texttt{SMTEMP}: left Bundestag AI (German; human versus AI / fusion), right CLEAR (English; reading ease); legend in Figure~\ref{fig:appendix:idx-legend}.}
\label{fig:appendix:idx:SMTEMP}
\end{figure}

\subsubsection{Syntactic Complexity}
\label{sec:appendix:implementation:syncomp}
Indices of this group describe the structural complexity and similarity of sentences~\citep[pp.~69--72]{McNamara:et:al:2014}.
The three \texttt{SYNMED} indices are based on the minimal edit distance between consecutive sentences~\citep[p.~70]{McNamara:et:al:2014}; the book does not say how the distance is normalised.
Our edit distance is the Levenshtein distance~\cite{Berger:et:al:2021}: it counts the insertions, deletions and substitutions of whole elements (tags, words or lemmas) needed to turn one sequence into the other, and is divided by the length of the longer sequence.
The sequences include the punctuation tokens.
Therefore the example of the book gives 2/6, about 0.33, for \texttt{SYNMEDwrd} and \texttt{SYNMEDlem} instead of the reported 0.4, which leaves out the full stop (2/5)~\citep[p.~70]{McNamara:et:al:2014}.
Each index is the mean over all pairs of adjacent sentences, also across paragraph boundaries; without any pair, it is not defined.

\paragraph*{\normalfont\modelname{SYNLE}}
\texttt{SYNLE} is the mean number of words before the main verb of the main clause, also called left embeddedness~\citep[p.~70]{McNamara:et:al:2014}.
The book does not say how the main verb is identified; in the example of \citet[p.~226]{Graesser:et:al:2011}, the auxiliary before the lexical verb is counted among the words before it.
We count the words that are not punctuation and find the main verb from the root of the dependency tree of each sentence.
For English, the main verb is the root if it has the UPOS tag \texttt{VERB}, so that auxiliaries before it are counted as in that example; if the root is not a verb, it is the copula attached to it.
For German, the main verb is the finite verb: the root if it is finite, otherwise the finite auxiliary, passive auxiliary or copula attached to it (UD relations \texttt{aux}, \texttt{aux:pass} and \texttt{cop}).
This is our operationalisation for German: the non-finite lexical verb usually stands at the end of the clause, so counting the words before it would count almost the whole clause.
If no such verb is found, the root itself is used.
Sentences without a root are left out; without any sentence with a root, the index is not defined.

\begin{figure}[H]
\centering
\includegraphics[width=0.49\linewidth]{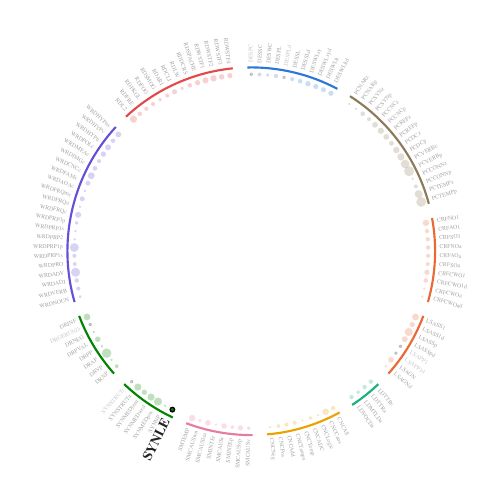}\hfill
\includegraphics[width=0.49\linewidth]{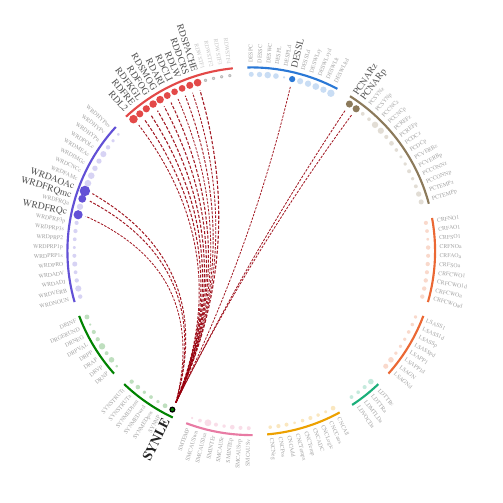}
\caption{\texttt{SYNLE}: left Bundestag AI (German; human versus AI / fusion), right CLEAR (English; reading ease); legend in Figure~\ref{fig:appendix:idx-legend}.}
\label{fig:appendix:idx:SYNLE}
\end{figure}

\paragraph*{\normalfont\modelname{SYNNP}}
\texttt{SYNNP} is the mean number of modifiers per noun phrase~\citep[p.~70]{McNamara:et:al:2014}.
Following \citet[p.~198]{Graesser:et:al:2004}, a modifier is an optional element that describes the head of the phrase, including the determiner (\enquote{the lovely little girl} has three modifiers).
The book does not say how noun phrases are found.
We build them from the dependency tree, following the logic of the noun chunks of spaCy.
A noun, proper noun or pronoun (UPOS \texttt{NOUN}, \texttt{PROPN} or \texttt{PRON}) that is, e.g., a subject, object or oblique of its head spans from the leftmost word of its phrase to itself.
A leading preposition or coordinator is left out, and a phrase inside a previous one is skipped.
Since a noun phrase ends at its head, modifiers after the head, such as prepositional phrases, are not counted.
The modifiers of a noun phrase are its words, without punctuation, that depend directly on its head, so \enquote{a very big dog} has two (\enquote{very} modifies \enquote{big}).
If a word of the text has no POS tag or dependency relation, or without any noun phrase, the index is not defined.

\begin{figure}[H]
\centering
\includegraphics[width=0.49\linewidth]{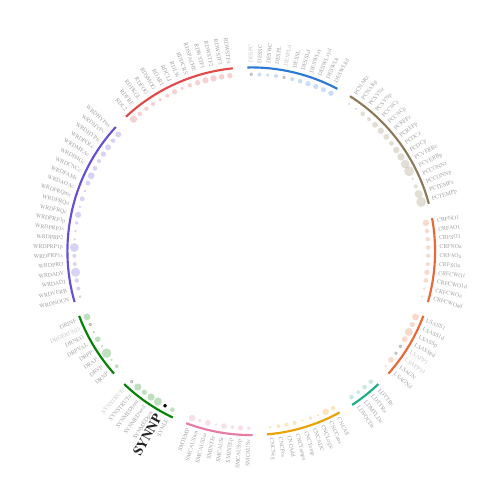}\hfill
\includegraphics[width=0.49\linewidth]{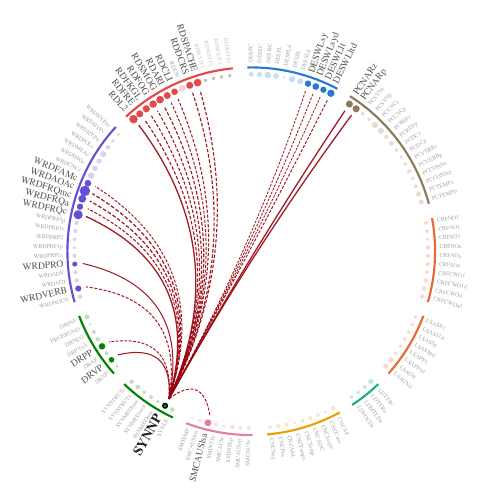}
\caption{\texttt{SYNNP}: left Bundestag AI (German; human versus AI / fusion), right CLEAR (English; reading ease); legend in Figure~\ref{fig:appendix:idx-legend}.}
\label{fig:appendix:idx:SYNNP}
\end{figure}

\paragraph*{\normalfont\modelname{SYNMEDpos}}
\texttt{SYNMEDpos} is the mean minimal edit distance between the part-of-speech sequences of consecutive sentences~\citep[p.~70]{McNamara:et:al:2014}.
In Coh-Metrix~3.0, \enquote{The dog chases the cat.} and \enquote{The cat chases the dog.} have the distance 0~\citep[p.~70]{McNamara:et:al:2014}.
Coh-Metrix~3.0 uses the Penn Treebank tags of the Charniak parser~\citep[p.~45]{McNamara:et:al:2014}; we compare the UPOS tags (see the introduction of this group for the distance).
Pairs with a sentence that contains a word without a POS tag are left out.

\begin{figure}[H]
\centering
\includegraphics[width=0.49\linewidth]{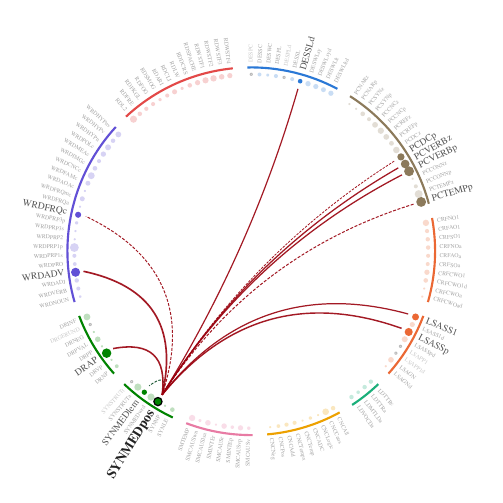}\hfill
\includegraphics[width=0.49\linewidth]{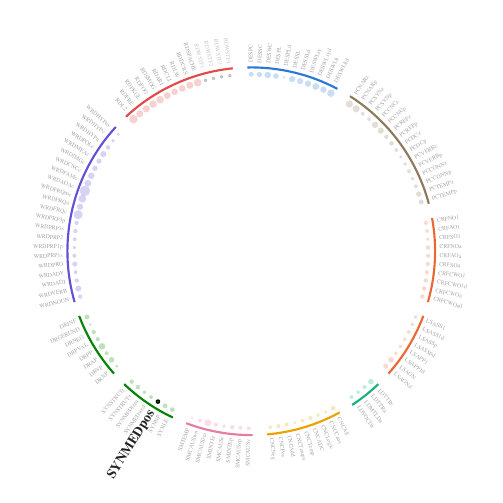}
\caption{\texttt{SYNMEDpos}: left Bundestag AI (German; human versus AI / fusion), right CLEAR (English; reading ease); legend in Figure~\ref{fig:appendix:idx-legend}.}
\label{fig:appendix:idx:SYNMEDpos}
\end{figure}

\paragraph*{\normalfont\modelname{SYNMEDwrd}}
\texttt{SYNMEDwrd} is the mean minimal edit distance between the word sequences of consecutive sentences~\citep[p.~70]{McNamara:et:al:2014}.
In Coh-Metrix~3.0, \enquote{The dog chases the cat.} and \enquote{The cat chases the dog.} have the distance 0.4, as \enquote{cat} and \enquote{dog} change places~\citep[p.~70]{McNamara:et:al:2014}.
We compare the word forms of the tokens with their case (see the introduction of this group for the distance).

\begin{figure}[H]
\centering
\includegraphics[width=0.49\linewidth]{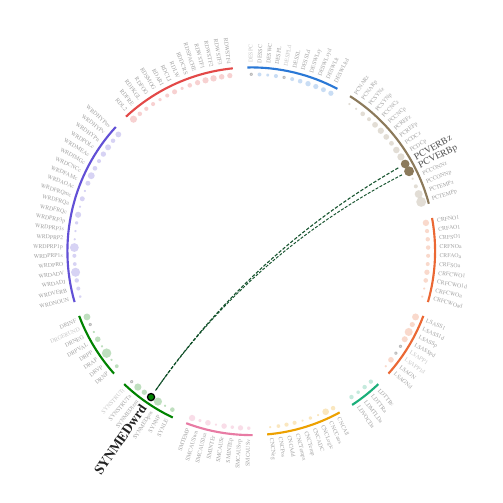}\hfill
\includegraphics[width=0.49\linewidth]{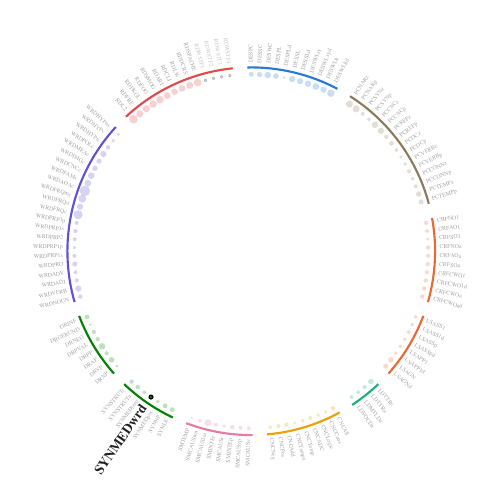}
\caption{\texttt{SYNMEDwrd}: left Bundestag AI (German; human versus AI / fusion), right CLEAR (English; reading ease); legend in Figure~\ref{fig:appendix:idx-legend}.}
\label{fig:appendix:idx:SYNMEDwrd}
\end{figure}

\paragraph*{\normalfont\modelname{SYNMEDlem}}
\texttt{SYNMEDlem} is the mean minimal edit distance between the lemma sequences of consecutive sentences~\citep[p.~70]{McNamara:et:al:2014}.
In Coh-Metrix~3.0, the example of \texttt{SYNMEDwrd} has the distance 0.4 for lemmas as well~\citep[p.~70]{McNamara:et:al:2014}.
We compare the lemmas of the tokens with their case (see the introduction of this group for the distance).
Pairs with a sentence in which a word has no lemma, or only the placeholder \texttt{-{}-}, are left out.

\begin{figure}[H]
\centering
\includegraphics[width=0.49\linewidth]{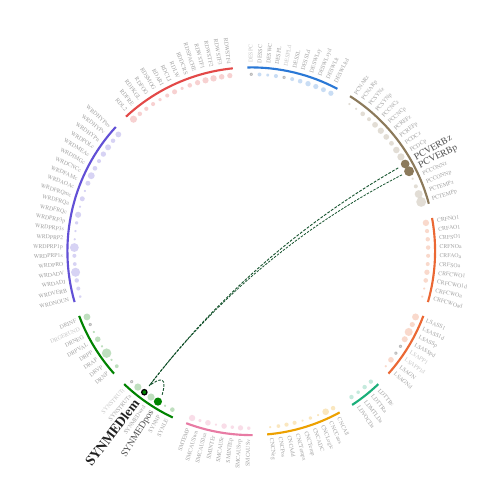}\hfill
\includegraphics[width=0.49\linewidth]{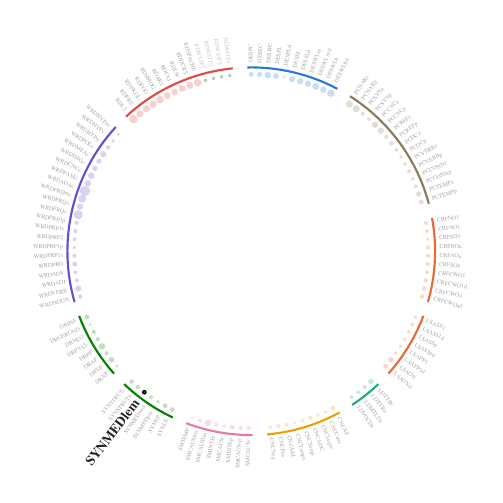}
\caption{\texttt{SYNMEDlem}: left Bundestag AI (German; human versus AI / fusion), right CLEAR (English; reading ease); legend in Figure~\ref{fig:appendix:idx-legend}.}
\label{fig:appendix:idx:SYNMEDlem}
\end{figure}

\paragraph*{\normalfont\modelname{SYNSTRUTa}}
\texttt{SYNSTRUTa} is the mean syntactic similarity of adjacent sentences~\citep[p.~71]{McNamara:et:al:2014}.
In Coh-Metrix~3.0, the similarity of two constituency parse trees is the number of nodes of their largest common tree divided by the number of nodes of the two trees minus the nodes of the common tree.
The nodes of these trees are the phrase and part-of-speech nodes, including that of the full stop; the words themselves are not counted~\citep[p.~71]{McNamara:et:al:2014}.
We use dependency trees instead: each word that is not punctuation is a node labelled with its UD relation and its UPOS tag, and the children of a node keep their order in the sentence.
Unlike in Coh-Metrix~3.0, the full stop is therefore not a node~\citep[p.~71]{McNamara:et:al:2014}.
A word attached to a punctuation token is attached to the next governor that is not punctuation.
A tree is valid only if it has exactly one root from which every word is reached exactly once; both trees get an additional virtual root.
The common tree is the largest tree that starts at both roots, contains only nodes with the same labels and keeps the order of the children; it is computed recursively.
The similarity is $c / (s_1 + s_2 - c)$, with the size $c$ of the common tree and the sizes $s_1$ and $s_2$ of the two trees, counting the virtual root.
\texttt{SYNSTRUTa} is the mean over the pairs of adjacent sentences, also across paragraph boundaries; pairs with an invalid tree are left out, and without any pair, the index is not defined.

\begin{figure}[H]
\centering
\includegraphics[width=0.49\linewidth]{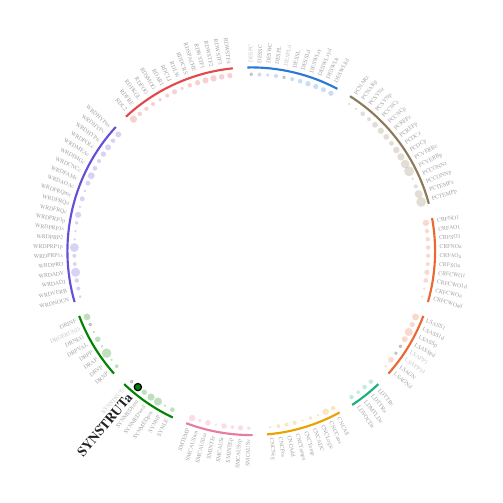}\hfill
\includegraphics[width=0.49\linewidth]{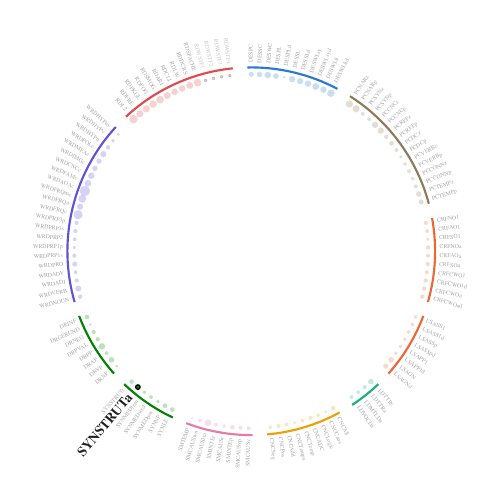}
\caption{\texttt{SYNSTRUTa}: left Bundestag AI (German; human versus AI / fusion), right CLEAR (English; reading ease); legend in Figure~\ref{fig:appendix:idx-legend}.}
\label{fig:appendix:idx:SYNSTRUTa}
\end{figure}

\paragraph*{\normalfont\modelname{SYNSTRUTt}}
\texttt{SYNSTRUTt} is the mean syntactic similarity of all combinations of sentence pairs across paragraphs~\citep[p.~71]{McNamara:et:al:2014}.
We read this as all pairs of sentences that belong to different paragraphs, and compare every sentence with every sentence of every other paragraph.
Trees and similarity are those of \texttt{SYNSTRUTa}; sentences with an invalid tree are left out.
Without any pair, for example in a text with one paragraph, the index is not defined.

\begin{figure}[H]
\centering
\hspace*{0.49\linewidth}\hfill
\includegraphics[width=0.49\linewidth]{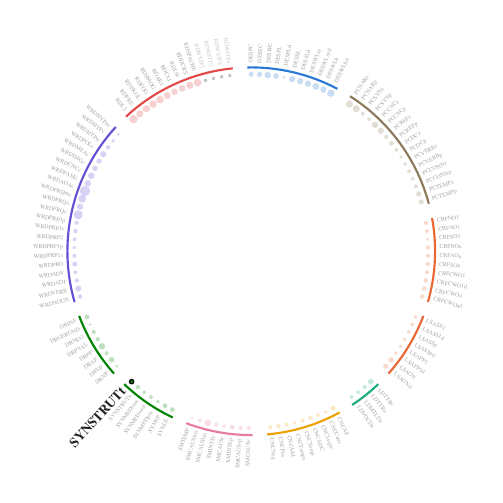}
\caption{\texttt{SYNSTRUTt}: right CLEAR (English; reading ease); left empty: no value in Bundestag AI (every text has one paragraph, so no pair across paragraphs exists); legend in Figure~\ref{fig:appendix:idx-legend}.}
\label{fig:appendix:idx:SYNSTRUTt}
\end{figure}

\subsubsection{Syntactic Pattern Density}
\label{sec:appendix:implementation:synpatden}
The indices of the Syntactic Pattern Density group measure how frequently particular grammatical structures occur in a text~\citep[p.~72]{McNamara:et:al:2014}.
Measured are incidences of noun, verb, adverbial and prepositional phrases as well as passive sentences, negations, gerunds and infinitives.
As in Coh-Metrix~3.0, all measures are expressed as occurrences per \numprint{1000} words~\citep[p.~73]{McNamara:et:al:2014}; we count the words that are not punctuation, and without any word, the indices are not defined.
The parser of Coh-Metrix~3.0 produces constituency trees with phrase nodes~\citep[p.~47]{McNamara:et:al:2014}; the book does not say how the phrases are counted.
Since we use dependency trees, we count each phrase by one of its words, as described for each index.

\paragraph*{\normalfont\modelname{DRNP}}
\texttt{DRNP} is the incidence of noun phrases~\citep[p.~72]{McNamara:et:al:2014}.
We count the noun phrases of \texttt{SYNNP}, each by its head.
If a word of the text has no POS tag, or if the text has nouns or pronouns but no noun phrase could be built, the index is not defined.

\begin{figure}[H]
\centering
\includegraphics[width=0.49\linewidth]{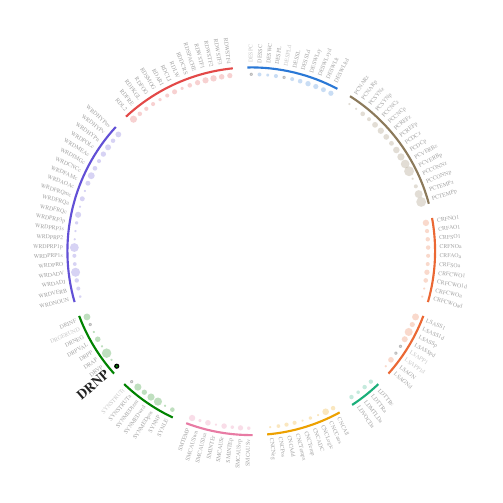}\hfill
\includegraphics[width=0.49\linewidth]{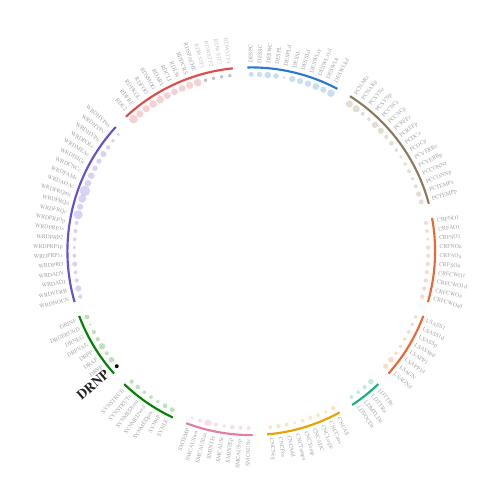}
\caption{\texttt{DRNP}: left Bundestag AI (German; human versus AI / fusion), right CLEAR (English; reading ease); legend in Figure~\ref{fig:appendix:idx-legend}.}
\label{fig:appendix:idx:DRNP}
\end{figure}

\paragraph*{\normalfont\modelname{DRVP}}
\texttt{DRVP} is the incidence of verb phrases~\citep[p.~72]{McNamara:et:al:2014}.
We count the words with the UPOS tag \texttt{VERB} or \texttt{AUX}, so an auxiliary and its main verb count as two.
If a word of the text has no POS tag, the index is not defined.

\begin{figure}[H]
\centering
\includegraphics[width=0.49\linewidth]{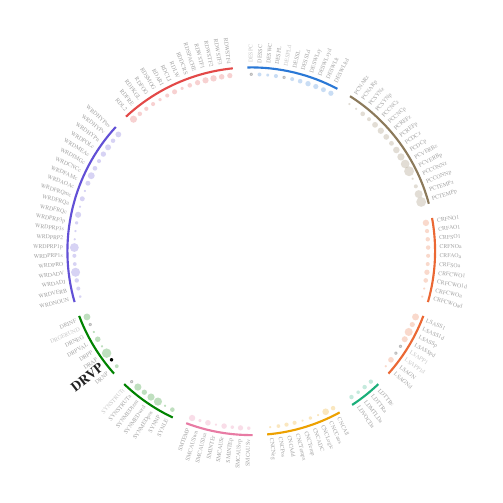}\hfill
\includegraphics[width=0.49\linewidth]{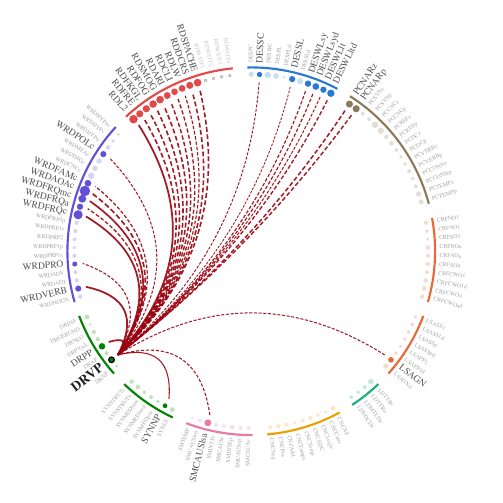}
\caption{\texttt{DRVP}: left Bundestag AI (German; human versus AI / fusion), right CLEAR (English; reading ease); legend in Figure~\ref{fig:appendix:idx-legend}.}
\label{fig:appendix:idx:DRVP}
\end{figure}

\paragraph*{\normalfont\modelname{DRAP}}
\texttt{DRAP} is the incidence of adverbial phrases~\citep[p.~72]{McNamara:et:al:2014}.
We count words with the UPOS tag \texttt{ADV} and the UD relation \texttt{advmod}, and for German also adjectives used as adverbs (UPOS \texttt{ADJ} with the STTS tag \texttt{ADJD} and the relation \texttt{advmod}).
A word of this kind that modifies another one is part of its phrase and not counted, so \enquote{very quickly} and \enquote{sehr schnell} count once.
If a word of the text has no POS tag or no dependency relation, the index is not defined.

\begin{figure}[H]
\centering
\includegraphics[width=0.49\linewidth]{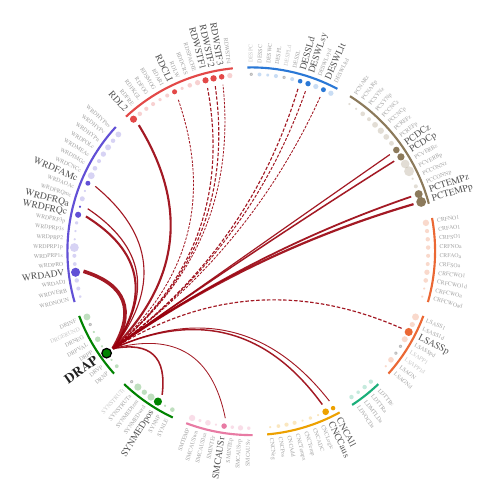}\hfill
\includegraphics[width=0.49\linewidth]{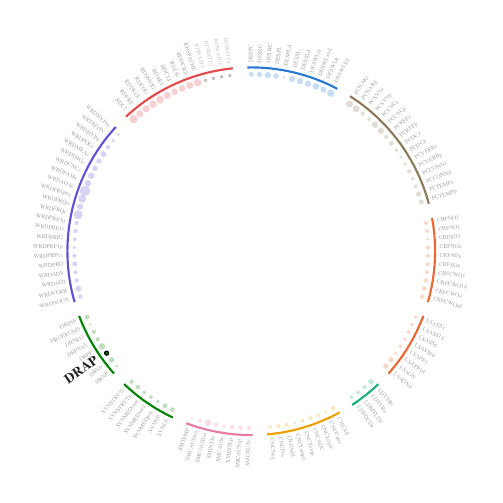}
\caption{\texttt{DRAP}: left Bundestag AI (German; human versus AI / fusion), right CLEAR (English; reading ease); legend in Figure~\ref{fig:appendix:idx-legend}.}
\label{fig:appendix:idx:DRAP}
\end{figure}

\paragraph*{\normalfont\modelname{DRPP}}
\texttt{DRPP} is the incidence of prepositional phrases; the book describes it as the incidence of prepositions~\citep[p.~72]{McNamara:et:al:2014}, its list of indices as preposition phrase density~\citep[p.~250]{McNamara:et:al:2014}.
We count the words with the UPOS tag \texttt{ADP}, except separated verb particles (UD relation \texttt{compound:prt}, e.g. \enquote{ruft \dots{} an}), which belong to no prepositional phrase.
If a word of the text has no POS tag, the index is not defined.

\begin{figure}[H]
\centering
\includegraphics[width=0.49\linewidth]{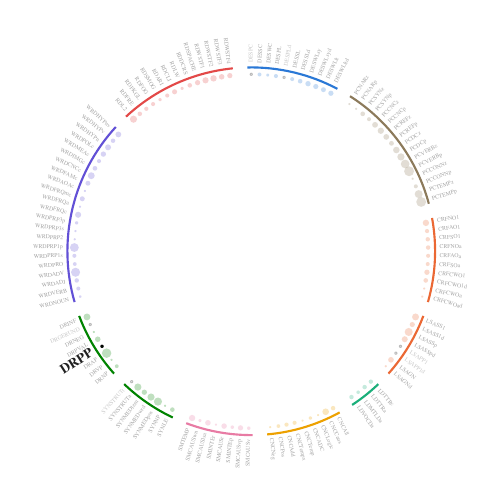}\hfill
\includegraphics[width=0.49\linewidth]{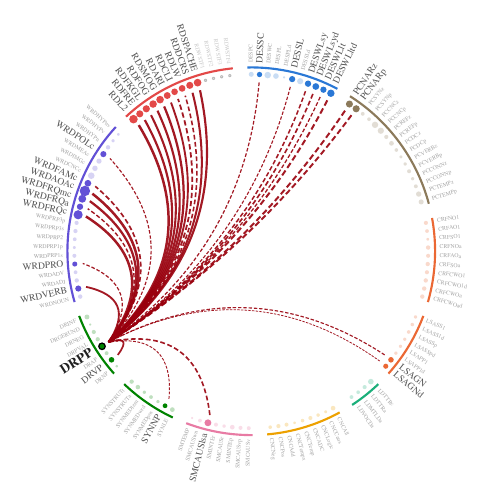}
\caption{\texttt{DRPP}: left Bundestag AI (German; human versus AI / fusion), right CLEAR (English; reading ease); legend in Figure~\ref{fig:appendix:idx-legend}.}
\label{fig:appendix:idx:DRPP}
\end{figure}

\paragraph*{\normalfont\modelname{DRPVAL}}
\texttt{DRPVAL} is the incidence of agentless passive sentences; the book describes it as the relative frequency of sentences in the passive voice~\citep[p.~72]{McNamara:et:al:2014}, its list of indices as agentless passive voice density~\citep[p.~250]{McNamara:et:al:2014}.
We follow the list of indices and count only passive sentences without an agent.
A sentence is passive if it contains a passive auxiliary or a passive subject (UD relations \texttt{aux:pass}, \texttt{nsubj:pass} or \texttt{csubj:pass}).
For German, it is also passive if a form of \enquote{sein} is attached as copula or passive auxiliary to a past participle (STTS \texttt{VVPP}), the stative passive (\enquote{ist geschlossen}).
A passive sentence counts once, and only if it has no agent (UD relation \texttt{obl:agent}, e.g. \enquote{by the committee}, \enquote{vom Autor}).
If a word of the text has no POS tag or no dependency relation, the index is not defined.

\begin{figure}[H]
\centering
\includegraphics[width=0.49\linewidth]{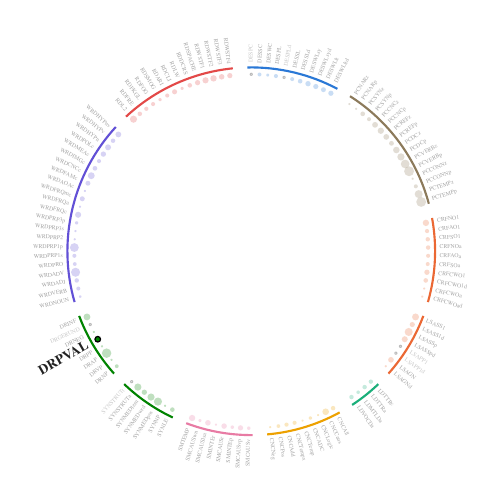}\hfill
\includegraphics[width=0.49\linewidth]{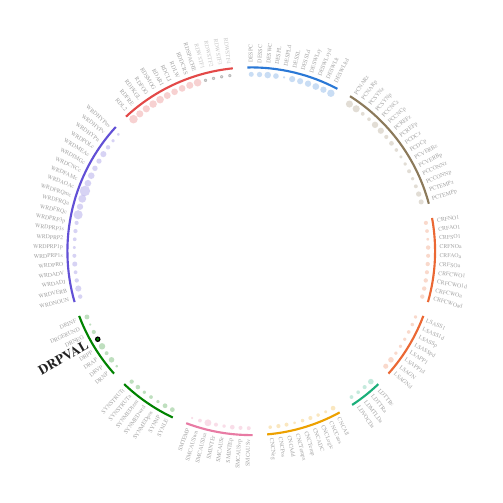}
\caption{\texttt{DRPVAL}: left Bundestag AI (German; human versus AI / fusion), right CLEAR (English; reading ease); legend in Figure~\ref{fig:appendix:idx-legend}.}
\label{fig:appendix:idx:DRPVAL}
\end{figure}

\paragraph*{\normalfont\modelname{DRNEG}}
\texttt{DRNEG} is the incidence of negations~\citep[p.~72]{McNamara:et:al:2014}; the book does not say how Coh-Metrix~3.0 detects them.
We count the words whose lowercased lemma, or word form if the lemma is empty, is in a list of negation words.
For English, these are \enquote{not}, \enquote{no}, \enquote{nobody}, \enquote{nothing}, \enquote{none}, \enquote{never}, \enquote{neither} and \enquote{nowhere}; for German, they are 15 words, e.g. \enquote{nicht}, \enquote{kein}, \enquote{nichts}, \enquote{niemand}, \enquote{nie} and \enquote{weder}.
The negation lists were generated with an LLM.
If a word of the text has no dependency relation, the index is not defined.

\begin{figure}[H]
\centering
\includegraphics[width=0.49\linewidth]{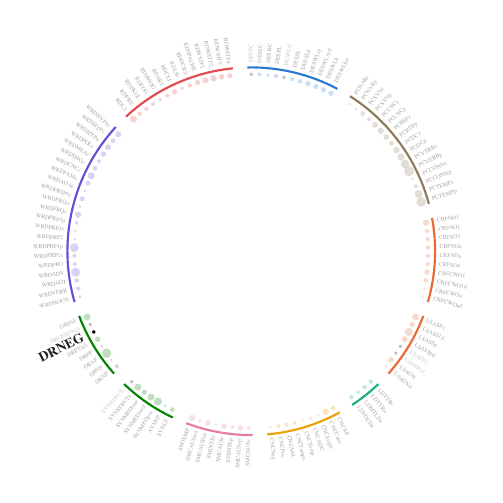}\hfill
\includegraphics[width=0.49\linewidth]{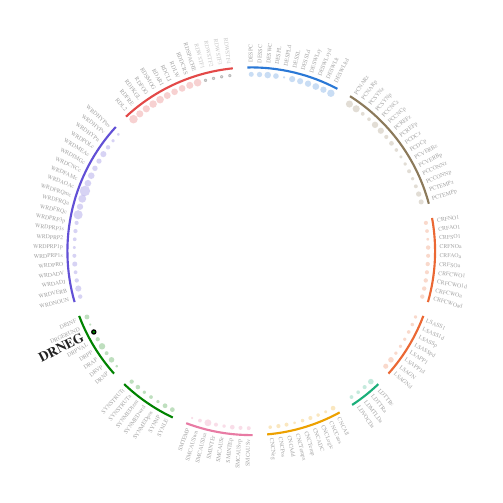}
\caption{\texttt{DRNEG}: left Bundestag AI (German; human versus AI / fusion), right CLEAR (English; reading ease); legend in Figure~\ref{fig:appendix:idx-legend}.}
\label{fig:appendix:idx:DRNEG}
\end{figure}

\paragraph*{\normalfont\modelname{DRGERUND}}
\texttt{DRGERUND} is the incidence of gerunds, in their \textit{-ing} form~\citep[p.~72]{McNamara:et:al:2014}.
For English, we count all words with the Penn Treebank tag \texttt{VBG}, so present participles, e.g. in the progressive, count as well as gerunds.
If a word of the text has no fine-grained POS tag, the index is not defined.
German has no grammatical category that corresponds to the English gerund, so for German the index is not defined.

\begin{figure}[H]
\centering
\hspace*{0.49\linewidth}\hfill
\includegraphics[width=0.49\linewidth]{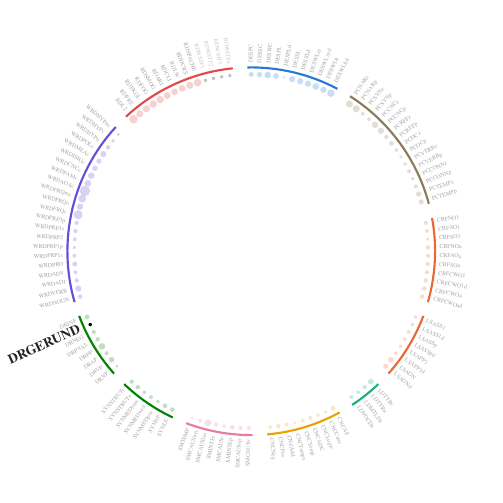}
\caption{\texttt{DRGERUND}: right CLEAR (English; reading ease); left empty: not computed for German (no equivalent gerund category); legend in Figure~\ref{fig:appendix:idx-legend}.}
\label{fig:appendix:idx:DRGERUND}
\end{figure}

\paragraph*{\normalfont\modelname{DRINF}}
\texttt{DRINF} is the incidence of infinitives, the unmarked forms of verbs such as \enquote{be}, \enquote{have} or \enquote{write}~\citep[p.~72]{McNamara:et:al:2014}.
For German, we count the verbs and auxiliaries (UPOS \texttt{VERB} or \texttt{AUX}) with an STTS infinitive tag (\texttt{VVINF}, \texttt{VAINF}, \texttt{VMINF} or \texttt{VVIZU}) and without a tense feature, which excludes finite verbs mistagged as infinitives.
For English, we count the verbs and auxiliaries with the Penn Treebank tag \texttt{VB} and the UD feature \texttt{VerbForm=Inf}.
This covers \textit{to}-infinitives and bare infinitives after modal verbs, after \enquote{do} and after verbs such as \enquote{let}, but not imperatives.
If the parser gives no \texttt{VerbForm} feature, a \texttt{VB} counts if \enquote{to} (UD relation \texttt{mark}), a modal verb or \enquote{do} is attached to it or, for an auxiliary or copula, to its head before it.
If a word of the text has no fine-grained POS tag or no dependency relation, the index is not defined.

\begin{figure}[H]
\centering
\includegraphics[width=0.49\linewidth]{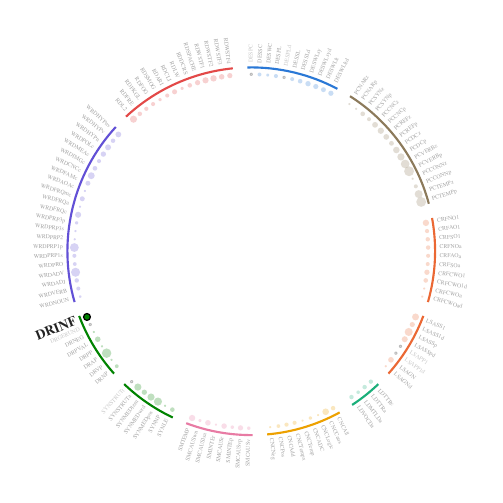}\hfill
\includegraphics[width=0.49\linewidth]{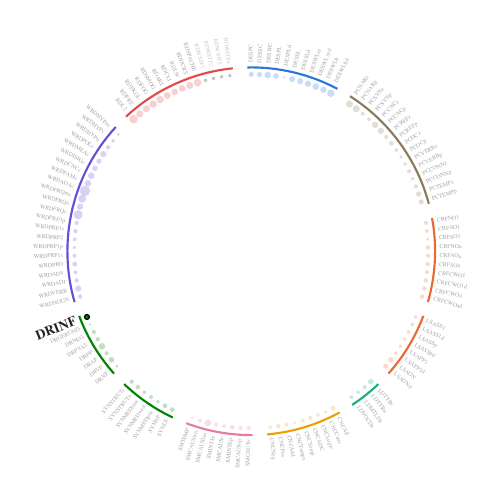}
\caption{\texttt{DRINF}: left Bundestag AI (German; human versus AI / fusion), right CLEAR (English; reading ease); legend in Figure~\ref{fig:appendix:idx-legend}.}
\label{fig:appendix:idx:DRINF}
\end{figure}

\subsubsection{Word Information}
\label{sec:appendix:implementation:wordinformation}
The Word Information group indices measure the grammatical, lexical and semantic properties of words in a given text~\citep[pp.~72--76]{McNamara:et:al:2014}.
Objects of measurement are frequency of word classes, pronoun types, word frequency and psycholinguistic properties such as age of acquisition, familiarity, concreteness, imageability and meaningfulness.
Token tagging for word classes and types is provided by default by the Stanza UPOS tags.
As in Coh-Metrix~3.0, the incidence indices (\texttt{WRDNOUN} to \texttt{WRDPRP3p}) count occurrences per \numprint{1000} words~\citep[p.~73]{McNamara:et:al:2014}; we count the words that are not punctuation, as for \texttt{DESWC}.
If a word of the text has no POS tag, or without any word, these indices are not defined.
In Coh-Metrix~3.0, content words are, e.g., nouns, verbs, adjectives and adverbs~\citep[p.~45]{McNamara:et:al:2014}; we use the words with the UPOS tag \texttt{NOUN}, \texttt{PROPN}, \texttt{VERB}, \texttt{ADJ} or \texttt{ADV} that consist of letters (a hyphenated word if each of its parts does).
The book does not say whether Coh-Metrix~3.0 looks words up in its resources by word form or by lemma; we name the form for each index.

\begin{table}[!htbp]
\centering
\small
\renewcommand{\arraystretch}{1.2}

\caption{Resources, source scales and fallbacks for the psycholinguistic word-information indices.}
\label{tab:psycholinguistic-scales}

\begin{tabular}{@{}
>{\raggedright\arraybackslash}p{0.15\textwidth}
>{\raggedright\arraybackslash}p{0.06\textwidth}
>{\raggedright\arraybackslash}p{0.24\textwidth}
>{\raggedright\arraybackslash}p{0.21\textwidth}
>{\raggedright\arraybackslash}p{0.25\textwidth}
@{}}
\hline
\textbf{Index}
& \textbf{Lang.}
& \textbf{Main resource}
& \textbf{Source scale}
& \textbf{Fallback scale} \\
\hline

\texttt{WRDAOAc}
& EN
& Kuperman et al.~\cite{Kuperman:et:al:2012}
& Estimated age of acquisition in years
& MRC: 100--700; age-category ratings~\cite{Coltheart:1981} \\
\hline

\texttt{WRDAOAc}
& DE
& Birchenough et al.~\cite{Birchenough:et:al:2017};
field \texttt{AoAestimate}
& Estimated age of acquisition in years
& MRCtr: 100--700; inherited MRC age-category scale \\
\hline

\texttt{WRDFAMc}
& EN / DE
& EN: MRC;\newline
DE: MRCtr
& Familiarity ratings: 100--700
& No fallback \\
\hline

\texttt{WRDCNCc}
& EN
& Brysbaert et al.~\cite{Brysbaert:et:al:2014}
& Concreteness ratings: 1--5
& MRC: 100--700 \\
\hline

\texttt{WRDCNCc}
& DE
& K{\"o}per and Schulte im Walde~\cite{Koeper:SchulteimWalde:2016}
& Automatically predicted
abstractness--concreteness scores: 0--10
& MRCtr: 100--700 \\
\hline

\texttt{WRDIMGc}
& EN
& MRC
& Imageability ratings: 100--700
& No fallback \\
\hline

\texttt{WRDIMGc}
& DE
& K{\"o}per and Schulte im Walde~\cite{Koeper:SchulteimWalde:2016}
& Automatically predicted imageability scores: 0--10
& MRCtr: 100--700 \\
\hline

\texttt{WRDMEAc}
& EN / DE
& EN: MRC;\newline
DE: MRCtr;\newline
Colorado norms only
& Meaningfulness ratings: 100--700
& No fallback \\
\hline
\end{tabular}

\par\vspace{0.5em}

\end{table}

\paragraph*{\normalfont\modelname{WRDNOUN}}
\texttt{WRDNOUN} is the incidence of nouns~\citep[p.~73]{McNamara:et:al:2014}.
We count the words with the UPOS tag \texttt{NOUN} or \texttt{PROPN}, so proper nouns count as nouns.

\begin{figure}[H]
\centering
\includegraphics[width=0.49\linewidth]{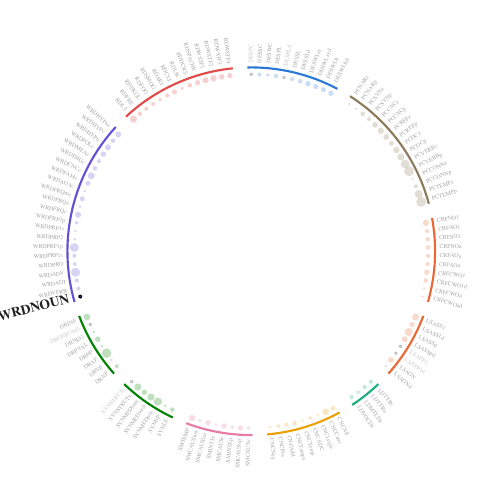}\hfill
\includegraphics[width=0.49\linewidth]{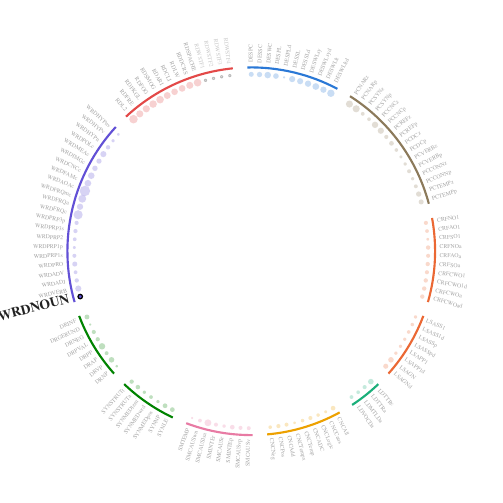}
\caption{\texttt{WRDNOUN}: left Bundestag AI (German; human versus AI / fusion), right CLEAR (English; reading ease); legend in Figure~\ref{fig:appendix:idx-legend}.}
\label{fig:appendix:idx:WRDNOUN}
\end{figure}

\paragraph*{\normalfont\modelname{WRDVERB}}
\texttt{WRDVERB} is the incidence of verbs~\citep[p.~73]{McNamara:et:al:2014}.
We count the words with the UPOS tag \texttt{VERB}.
Tokens with the AUX tag are excluded from the count.

\begin{figure}[H]
\centering
\includegraphics[width=0.49\linewidth]{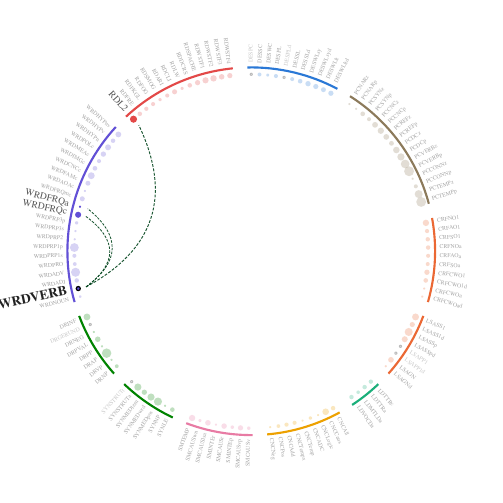}\hfill
\includegraphics[width=0.49\linewidth]{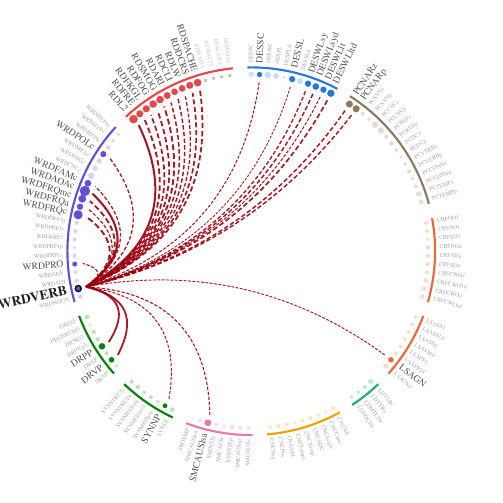}
\caption{\texttt{WRDVERB}: left Bundestag AI (German; human versus AI / fusion), right CLEAR (English; reading ease); legend in Figure~\ref{fig:appendix:idx-legend}.}
\label{fig:appendix:idx:WRDVERB}
\end{figure}

\paragraph*{\normalfont\modelname{WRDADJ}}
\texttt{WRDADJ} is the incidence of adjectives~\citep[p.~73]{McNamara:et:al:2014}.
We count the words with the UPOS tag \texttt{ADJ}.

\begin{figure}[H]
\centering
\includegraphics[width=0.49\linewidth]{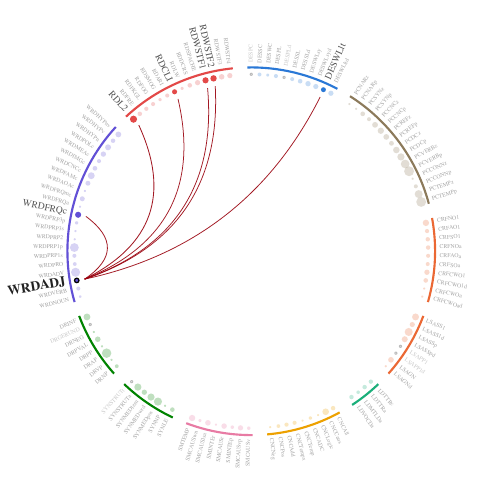}\hfill
\includegraphics[width=0.49\linewidth]{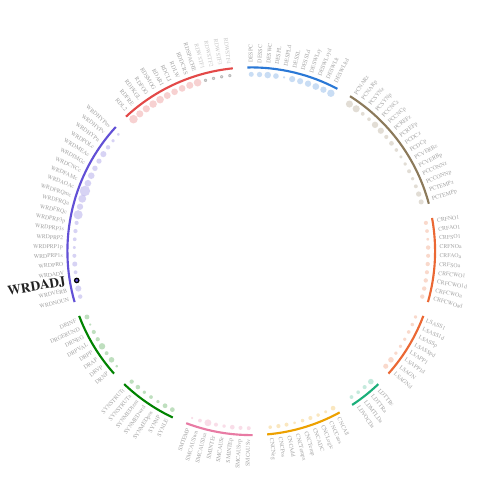}
\caption{\texttt{WRDADJ}: left Bundestag AI (German; human versus AI / fusion), right CLEAR (English; reading ease); legend in Figure~\ref{fig:appendix:idx-legend}.}
\label{fig:appendix:idx:WRDADJ}
\end{figure}

\paragraph*{\normalfont\modelname{WRDADV}}
\texttt{WRDADV} is the incidence of adverbs~\citep[p.~73]{McNamara:et:al:2014}.
We count the words with the UPOS tag \texttt{ADV}.

\begin{figure}[H]
\centering
\includegraphics[width=0.49\linewidth]{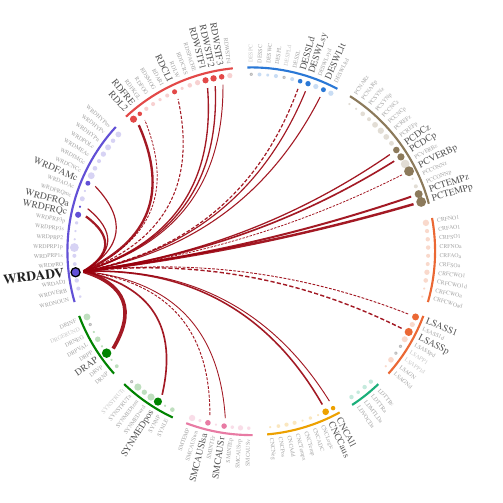}\hfill
\includegraphics[width=0.49\linewidth]{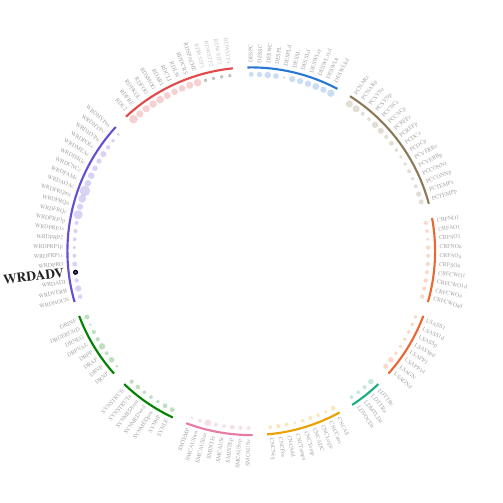}
\caption{\texttt{WRDADV}: left Bundestag AI (German; human versus AI / fusion), right CLEAR (English; reading ease); legend in Figure~\ref{fig:appendix:idx-legend}.}
\label{fig:appendix:idx:WRDADV}
\end{figure}

\paragraph*{\normalfont\modelname{WRDPRO}}
\texttt{WRDPRO} is the incidence of pronouns~\citep[p.~73]{McNamara:et:al:2014}.
We count the words with the UPOS tag \texttt{PRON} and, for German, the possessive determiners (UPOS \texttt{DET} with the STTS tag \texttt{PPOSAT}, e.g. \enquote{mein}), which correspond to the English possessives such as \enquote{my} (UPOS \texttt{PRON}).

\begin{figure}[H]
\centering
\includegraphics[width=0.49\linewidth]{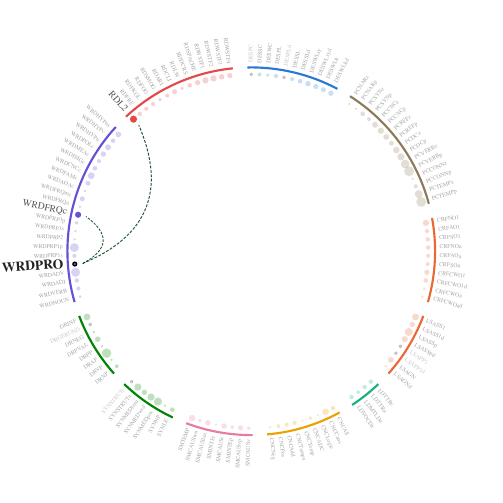}\hfill
\includegraphics[width=0.49\linewidth]{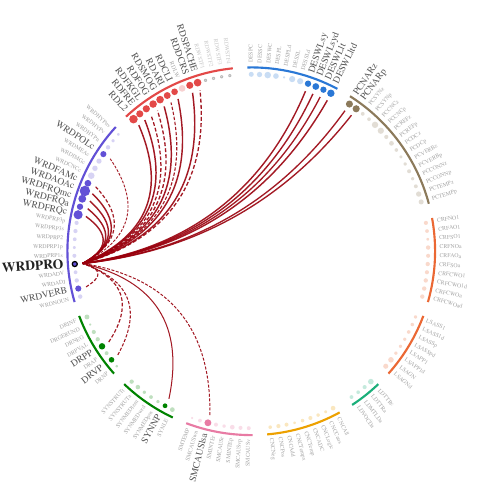}
\caption{\texttt{WRDPRO}: left Bundestag AI (German; human versus AI / fusion), right CLEAR (English; reading ease); legend in Figure~\ref{fig:appendix:idx-legend}.}
\label{fig:appendix:idx:WRDPRO}
\end{figure}

\paragraph*{\normalfont\modelname{WRDPRP1s}}
\texttt{WRDPRP1s} is the incidence of first-person singular pronouns, such as \enquote{I} and \enquote{me} in Coh-Metrix~3.0~\citep[p.~73]{McNamara:et:al:2014}.
Candidates are the pronouns counted in \texttt{WRDPRO}; their person and number are the UD features \texttt{Person} and \texttt{Number}.
For German possessives (STTS \texttt{PPOSAT} and \texttt{PPOSS}), person and number are those of the possessor.
The person is given by the lemma (e.g. \enquote{mein} first person, \enquote{sein} third person) or, for other lemmas such as \enquote{ihr}, taken from the feature \texttt{Person}.
The number is the feature \texttt{Number[psor]} or, if it is missing, given by the lemma.
A pronoun counts if it is in the first person and singular; a pronoun without an annotated person or number does not count.

\begin{figure}[H]
\centering
\includegraphics[width=0.49\linewidth]{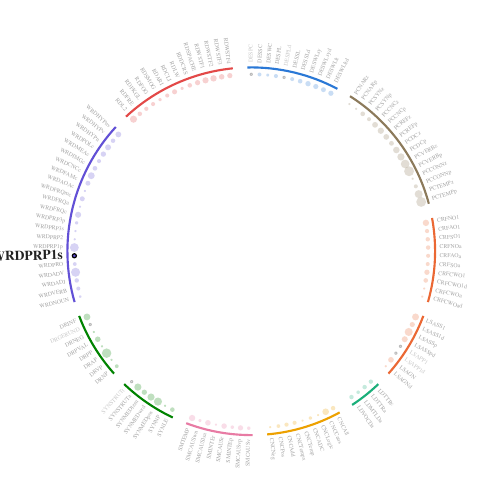}\hfill
\includegraphics[width=0.49\linewidth]{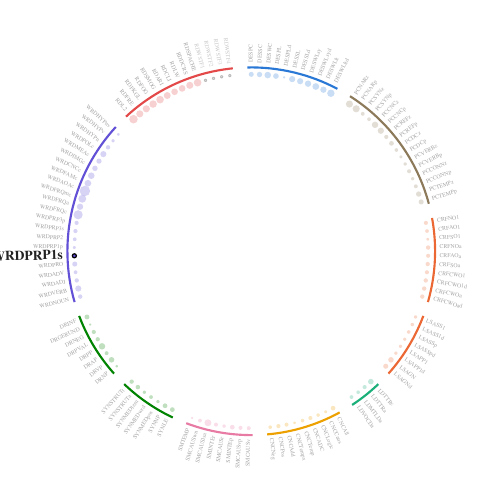}
\caption{\texttt{WRDPRP1s}: left Bundestag AI (German; human versus AI / fusion), right CLEAR (English; reading ease); legend in Figure~\ref{fig:appendix:idx-legend}.}
\label{fig:appendix:idx:WRDPRP1s}
\end{figure}

\paragraph*{\normalfont\modelname{WRDPRP1p}}
\texttt{WRDPRP1p} is the incidence of first-person plural pronouns, such as \enquote{we} and \enquote{us} in Coh-Metrix~3.0~\citep[p.~73]{McNamara:et:al:2014}.
Pronouns are classified as for \texttt{WRDPRP1s}.
A pronoun counts if it is in the first person and plural.

\begin{figure}[H]
\centering
\includegraphics[width=0.49\linewidth]{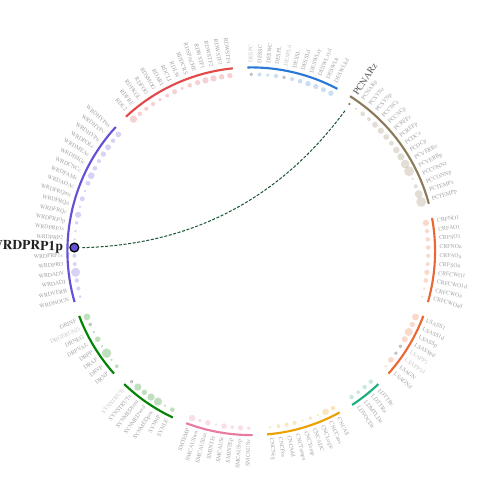}\hfill
\includegraphics[width=0.49\linewidth]{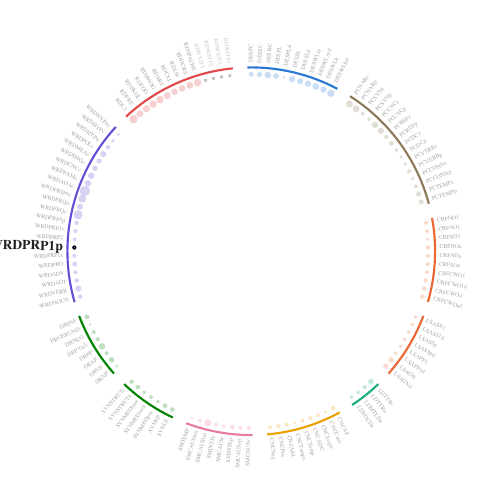}
\caption{\texttt{WRDPRP1p}: left Bundestag AI (German; human versus AI / fusion), right CLEAR (English; reading ease); legend in Figure~\ref{fig:appendix:idx-legend}.}
\label{fig:appendix:idx:WRDPRP1p}
\end{figure}

\paragraph*{\normalfont\modelname{WRDPRP2}}
\texttt{WRDPRP2} is the incidence of second-person pronouns, such as \enquote{you} in Coh-Metrix~3.0~\citep[p.~73]{McNamara:et:al:2014}.
Pronouns are classified as for \texttt{WRDPRP1s}.
A pronoun counts if it is in the second person, whatever its number.

\begin{figure}[H]
\centering
\includegraphics[width=0.49\linewidth]{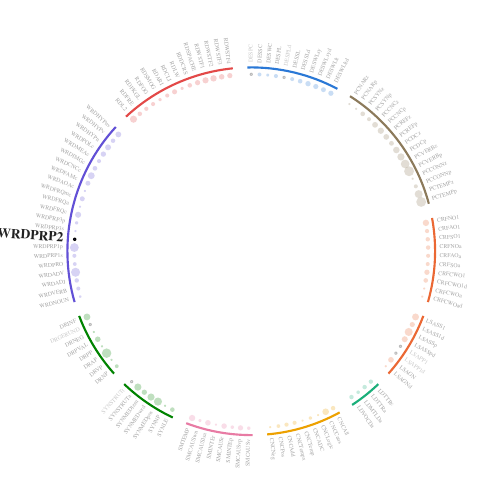}\hfill
\includegraphics[width=0.49\linewidth]{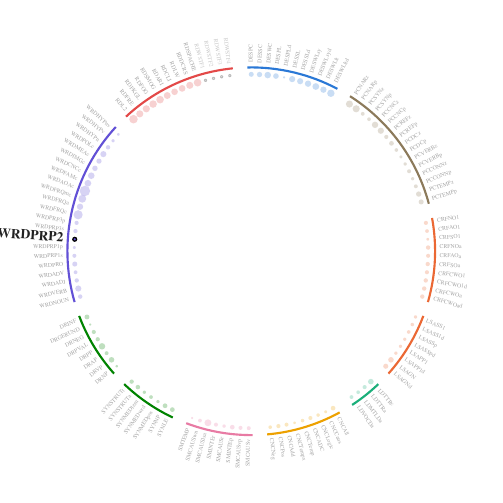}
\caption{\texttt{WRDPRP2}: left Bundestag AI (German; human versus AI / fusion), right CLEAR (English; reading ease); legend in Figure~\ref{fig:appendix:idx-legend}.}
\label{fig:appendix:idx:WRDPRP2}
\end{figure}

\paragraph*{\normalfont\modelname{WRDPRP3s}}
\texttt{WRDPRP3s} is the incidence of third-person singular pronouns, such as \enquote{he}, \enquote{she} and \enquote{it} in Coh-Metrix~3.0~\citep[p.~73]{McNamara:et:al:2014}.
Pronouns are classified as for \texttt{WRDPRP1s}.
A pronoun counts if it is in the third person and singular.

\begin{figure}[H]
\centering
\includegraphics[width=0.49\linewidth]{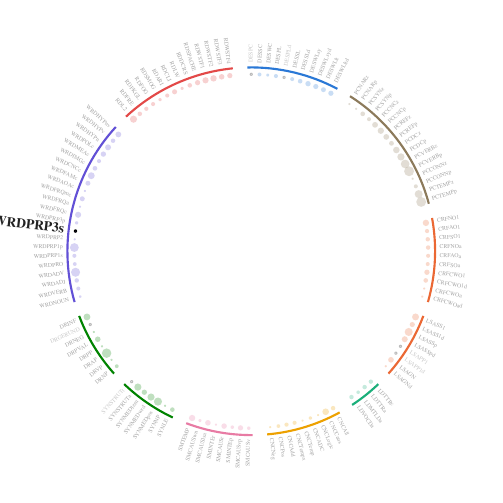}\hfill
\includegraphics[width=0.49\linewidth]{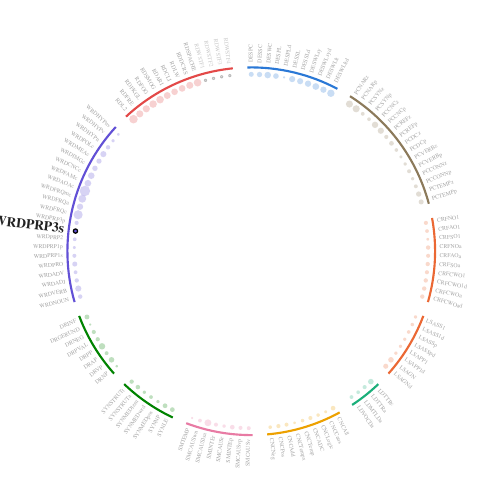}
\caption{\texttt{WRDPRP3s}: left Bundestag AI (German; human versus AI / fusion), right CLEAR (English; reading ease); legend in Figure~\ref{fig:appendix:idx-legend}.}
\label{fig:appendix:idx:WRDPRP3s}
\end{figure}

\paragraph*{\normalfont\modelname{WRDPRP3p}}
\texttt{WRDPRP3p} is the incidence of third-person plural pronouns, such as \enquote{they} and \enquote{those} in Coh-Metrix~3.0~\citep[p.~73]{McNamara:et:al:2014}.
Pronouns are classified as for \texttt{WRDPRP1s}.
A pronoun counts if it is in the third person and plural.
Unlike in Coh-Metrix~3.0, \enquote{those} does not count, as our parser gives demonstrative pronouns no \texttt{Person} feature~\citep[p.~73]{McNamara:et:al:2014}.

\begin{figure}[H]
\centering
\includegraphics[width=0.49\linewidth]{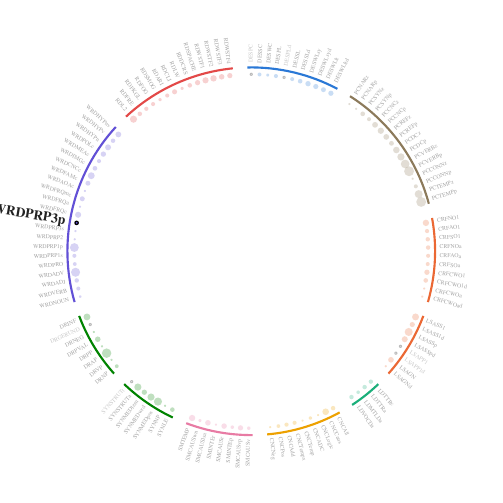}\hfill
\includegraphics[width=0.49\linewidth]{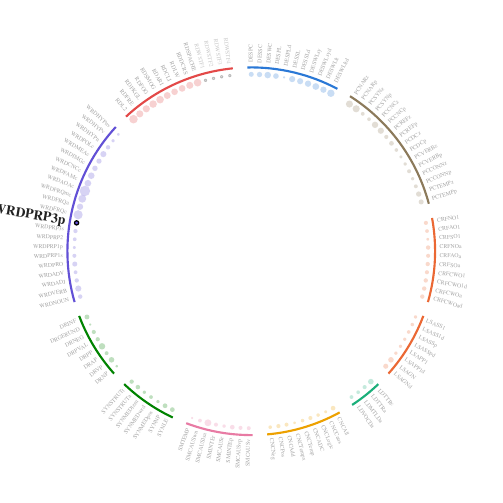}
\caption{\texttt{WRDPRP3p}: left Bundestag AI (German; human versus AI / fusion), right CLEAR (English; reading ease); legend in Figure~\ref{fig:appendix:idx-legend}.}
\label{fig:appendix:idx:WRDPRP3p}
\end{figure}

\paragraph*{\normalfont\modelname{WRDFRQc}}
\texttt{WRDFRQc} is the mean frequency of the content words of the text; Coh-Metrix~3.0 takes the frequencies from CELEX~\citep[p.~73]{McNamara:et:al:2014}.
For English this index uses SUBTLEX-US~\cite{Brysbaert:New:2009} and returns the mean of the base-10 logarithms of positive frequencies per million for covered content-word occurrences.
For German this index uses SUBTLEX-DE~\cite{Brysbaert:et:al:2011} and returns the mean of the base-10 logarithms of positive frequencies per million for covered content-word occurrences.
As a fallback for both languages, Wikipedia samples are used.
Coh-Metrix uses the raw frequency mean for this index~\cite[p.~73]{McNamara:et:al:2014}.
We changed this to the mean of the base-10 logarithms of the frequencies per million, to reduce the dominance of very frequent words and to follow the log-frequency motivation discussed by \citet{Graesser:et:al:2004}.
Content words are looked up by their lowercased word form, not their lemma.
The frequency lists contain only words that consist of letters, so hyphenated content words are not found.
Forms that differ only in case are summed when the lists are loaded.
For split English contractions, the first part is replaced by its word before the lookup (\enquote{wo} of \enquote{won't} by \enquote{will}; likewise \enquote{ca}, \enquote{sha}, \enquote{gon} and \enquote{wan}).
Words that are not in the list are left out rather than counted with a frequency of 0, as in Coh-Metrix~3.0~\citep[p.~73]{McNamara:et:al:2014}.
Without any content word in the list, the index is not defined.

\begin{figure}[H]
\centering
\includegraphics[width=0.49\linewidth]{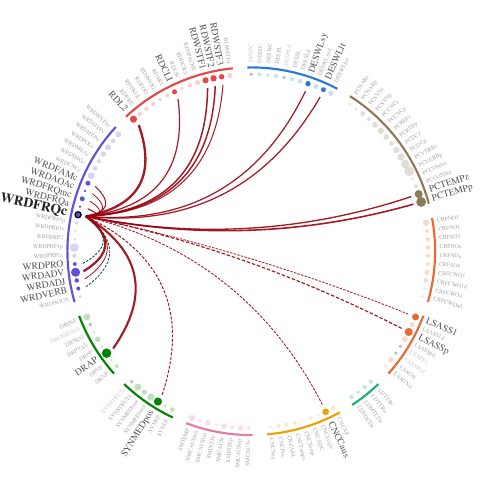}\hfill
\includegraphics[width=0.49\linewidth]{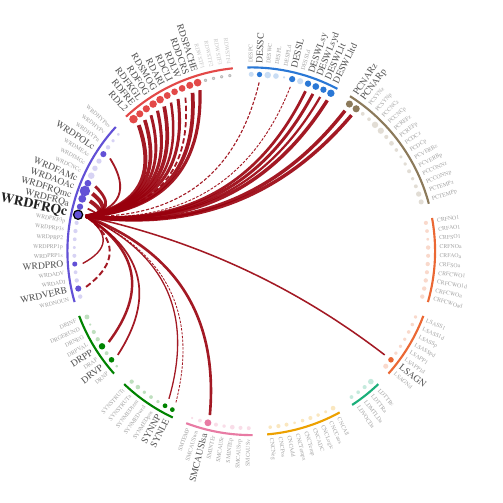}
\caption{\texttt{WRDFRQc}: left Bundestag AI (German; human versus AI / fusion), right CLEAR (English; reading ease); legend in Figure~\ref{fig:appendix:idx-legend}.}
\label{fig:appendix:idx:WRDFRQc}
\end{figure}

\paragraph*{\normalfont\modelname{WRDFRQa}}
\texttt{WRDFRQa} is the mean logarithm of the frequency of all words of the text, taken from CELEX in Coh-Metrix~3.0~\citep[p.~73]{McNamara:et:al:2014}.
We use the frequency lists, the lookup and the logarithm of \texttt{WRDFRQc}.
Unlike \texttt{WRDFRQc}, all words that consist of letters count, including function words.
Words that are not in the list are left out, as for \texttt{WRDFRQc}; without any word in the list, the index is not defined.

\begin{figure}[H]
\centering
\includegraphics[width=0.49\linewidth]{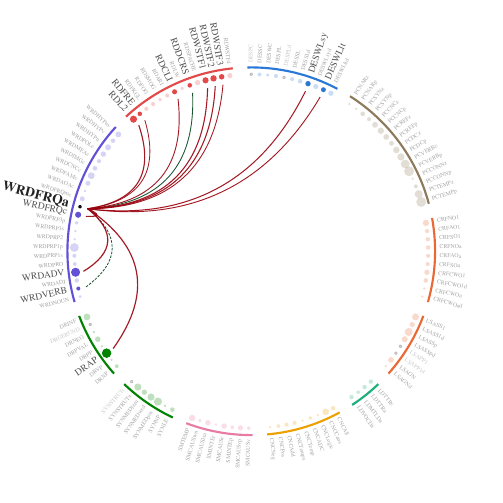}\hfill
\includegraphics[width=0.49\linewidth]{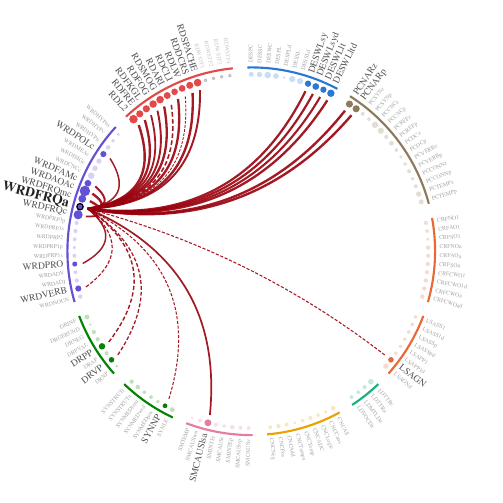}
\caption{\texttt{WRDFRQa}: left Bundestag AI (German; human versus AI / fusion), right CLEAR (English; reading ease); legend in Figure~\ref{fig:appendix:idx-legend}.}
\label{fig:appendix:idx:WRDFRQa}
\end{figure}

\paragraph*{\normalfont\modelname{WRDFRQmc}}
\texttt{WRDFRQmc} is the mean, over the sentences, of the lowest logarithm of the frequency of the content words of a sentence~\citep[p.~73]{McNamara:et:al:2014}.
Frequency lists, lookup and logarithm are those of \texttt{WRDFRQc}.
Words that are not in the list are left out, and so are sentences without a content word in the list.
Without any sentence that has a content word in the list, the index is not defined.

\begin{figure}[H]
\centering
\includegraphics[width=0.49\linewidth]{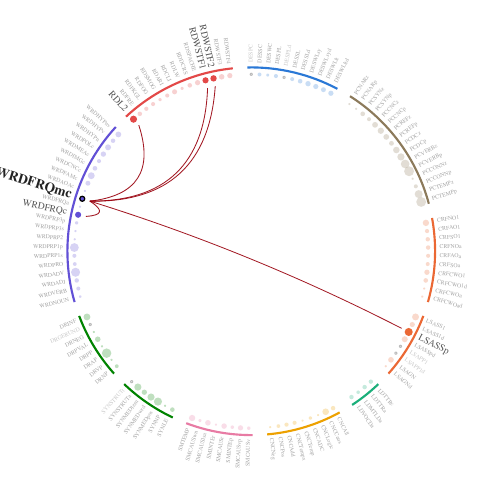}\hfill
\includegraphics[width=0.49\linewidth]{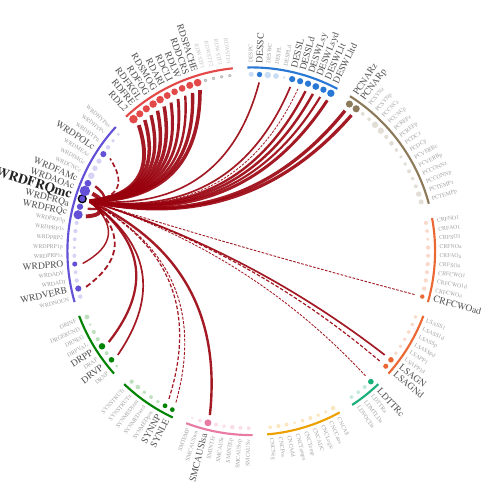}
\caption{\texttt{WRDFRQmc}: left Bundestag AI (German; human versus AI / fusion), right CLEAR (English; reading ease); legend in Figure~\ref{fig:appendix:idx-legend}.}
\label{fig:appendix:idx:WRDFRQmc}
\end{figure}

\paragraph*{\normalfont\modelname{WRDAOAc}}
\texttt{WRDAOAc} is the mean age-of-acquisition rating of the content words of the text~\citep[p.~74]{McNamara:et:al:2014}.
In Coh-Metrix~3.0, the ratings come from the MRC Psycholinguistic Database~\cite{Coltheart:1981} on a scale from 100 to 700, and words with higher values are learned later~\citep[p.~74]{McNamara:et:al:2014}.
For English, we use the ratings of \citet{Kuperman:et:al:2012} and for German those of \citet{Birchenough:et:al:2017} (field \texttt{AoAestimate}), both in years.
If their files are not available, the index is computed with the MRC Psycholinguistic Database or, for German, its translation (MRCtr) instead (Table~\ref{tab:psycholinguistic-scales}).
We chose to replace the MRC Psycholinguistic Database as our main resource, since \citet{Kuperman:et:al:2012} showed a broader coverage on tests with the CLEAR corpus and \citet{Birchenough:et:al:2017} provide directly collected German age-of-acquisition ratings instead of translated English ratings.
A content word is looked up by its lemma, or its word form if the lemma is empty.
It is looked up first in its exact spelling, then in lower case (not for proper nouns).
For German, it is also looked up in the current spelling of an old spelling (from GermaNet) and, if a form contains \enquote{ß}, with \enquote{ss}.
The first form with a rating is used, and each occurrence of a word counts.
Words without a rating are left out; without any rated content word, the index is not defined.
Values in years are not comparable with values on the MRC scale, and German and English values are not directly comparable, as the resources and their coverage differ.

\begin{figure}[H]
\centering
\includegraphics[width=0.49\linewidth]{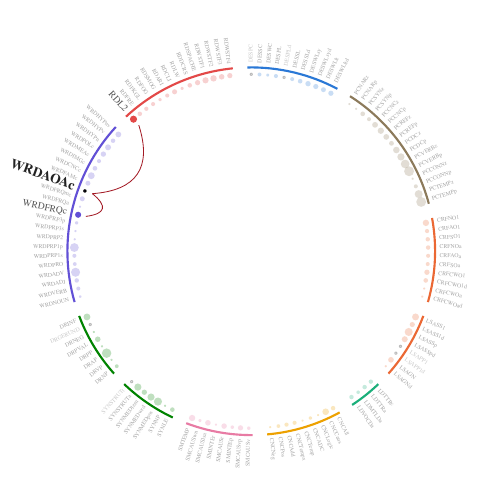}\hfill
\includegraphics[width=0.49\linewidth]{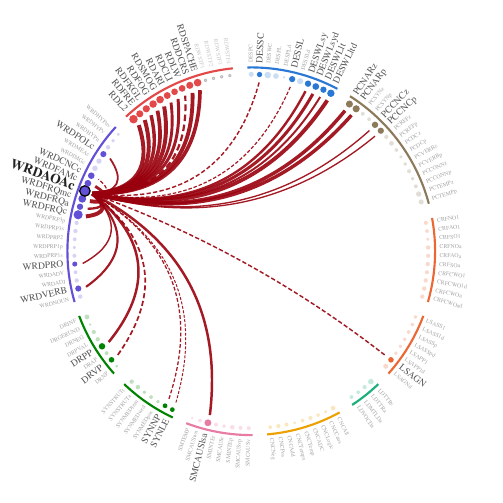}
\caption{\texttt{WRDAOAc}: left Bundestag AI (German; human versus AI / fusion), right CLEAR (English; reading ease); legend in Figure~\ref{fig:appendix:idx-legend}.}
\label{fig:appendix:idx:WRDAOAc}
\end{figure}

\paragraph*{\normalfont\modelname{WRDFAMc}}
\texttt{WRDFAMc} is the mean familiarity rating of the content words of the text, that is, how familiar a word seems to an adult~\citep[p.~74]{McNamara:et:al:2014}.
In Coh-Metrix~3.0, the ratings come from the MRC Psycholinguistic Database~\cite{Coltheart:1981} on a scale from 100 to 700~\citep[p.~74]{McNamara:et:al:2014}.
For English, we use the MRC Psycholinguistic Database as well; for German, we use its translated and aggregated version (MRCtr) (Table~\ref{tab:psycholinguistic-scales}).
Content words and lookup are those of \texttt{WRDAOAc}; words without a rating are left out.
Without any rated content word, the index is not defined.

\begin{figure}[H]
\centering
\includegraphics[width=0.49\linewidth]{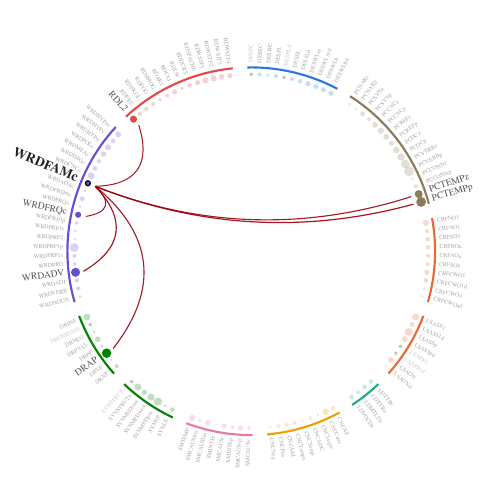}\hfill
\includegraphics[width=0.49\linewidth]{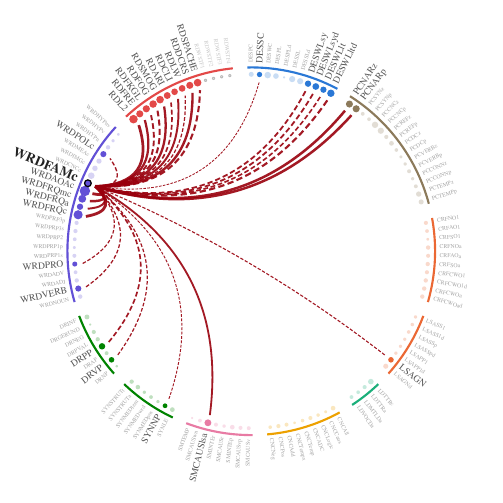}
\caption{\texttt{WRDFAMc}: left Bundestag AI (German; human versus AI / fusion), right CLEAR (English; reading ease); legend in Figure~\ref{fig:appendix:idx-legend}.}
\label{fig:appendix:idx:WRDFAMc}
\end{figure}

\paragraph*{\normalfont\modelname{WRDCNCc}}
\texttt{WRDCNCc} is the mean concreteness rating of the content words of the text~\citep[p.~75]{McNamara:et:al:2014}.
In Coh-Metrix~3.0, the ratings come from the MRC Psycholinguistic Database~\cite{Coltheart:1981} on a scale from 100 to 700~\citep[p.~75]{McNamara:et:al:2014}.
For English, we use the ratings of \citet{Brysbaert:et:al:2014} (1 to 5; single words only) and for German the automatically predicted abstractness--concreteness scores of \citet{Koeper:SchulteimWalde:2016} (0 to 10).
If their files are not available, the index is computed with the MRC Psycholinguistic Database or, for German, its translation (MRCtr) instead (Table~\ref{tab:psycholinguistic-scales}).
We chose to replace the MRC Psycholinguistic Database as our main resource, since \citet{Brysbaert:et:al:2014} showed a broader coverage on tests with the CLEAR corpus.
For German, we chose \citet{Koeper:SchulteimWalde:2016}, who provide automatically predicted norms learned from existing ratings, for the same reason.
Content words and lookup are those of \texttt{WRDAOAc}; words without a rating are left out.
Without any rated content word, the index is not defined.

\begin{figure}[H]
\centering
\includegraphics[width=0.49\linewidth]{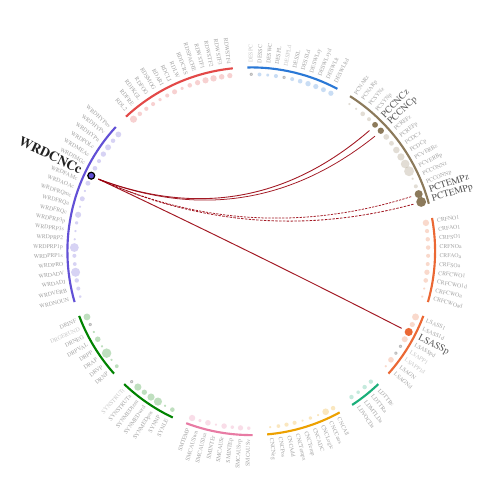}\hfill
\includegraphics[width=0.49\linewidth]{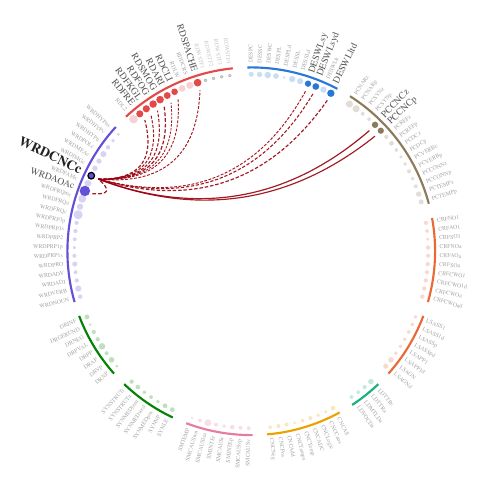}
\caption{\texttt{WRDCNCc}: left Bundestag AI (German; human versus AI / fusion), right CLEAR (English; reading ease); legend in Figure~\ref{fig:appendix:idx-legend}.}
\label{fig:appendix:idx:WRDCNCc}
\end{figure}

\paragraph*{\normalfont\modelname{WRDIMGc}}
\texttt{WRDIMGc} is the mean imageability rating of the content words of the text, that is, how easily a mental image of a word can be formed~\citep[p.~75]{McNamara:et:al:2014}.
In Coh-Metrix~3.0, the ratings come from the MRC Psycholinguistic Database~\cite{Coltheart:1981} on a scale from 100 to 700~\citep[p.~75]{McNamara:et:al:2014}.
For English, we use the MRC Psycholinguistic Database as well.
For German, we use the imageability scores of \citet{Koeper:SchulteimWalde:2016} (0 to 10), which are automatically predicted from existing ratings, for a broader coverage.
If their file is not available, the index is computed with the translation of the MRC Psycholinguistic Database (MRCtr) instead (Table~\ref{tab:psycholinguistic-scales}).
Content words and lookup are those of \texttt{WRDAOAc}; words without a rating are left out.
Without any rated content word, the index is not defined.

\begin{figure}[H]
\centering
\includegraphics[width=0.49\linewidth]{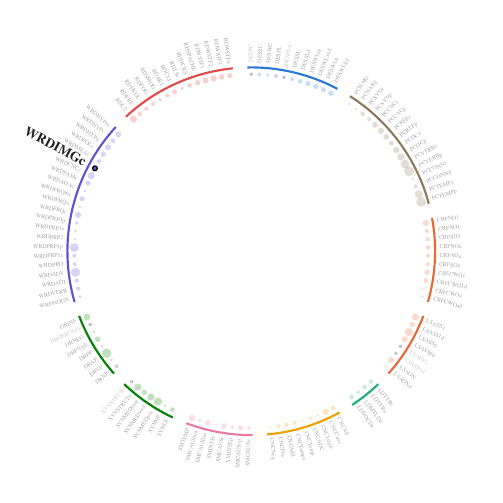}\hfill
\includegraphics[width=0.49\linewidth]{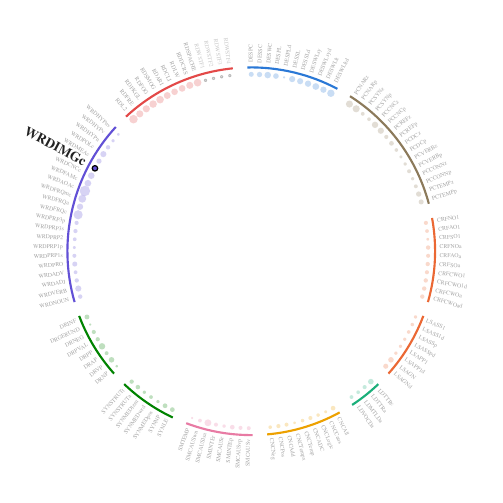}
\caption{\texttt{WRDIMGc}: left Bundestag AI (German; human versus AI / fusion), right CLEAR (English; reading ease); legend in Figure~\ref{fig:appendix:idx-legend}.}
\label{fig:appendix:idx:WRDIMGc}
\end{figure}

\paragraph*{\normalfont\modelname{WRDMEAc}}
\texttt{WRDMEAc} is the mean meaningfulness rating of the content words of the text; words with a high meaningfulness are strongly associated with other words~\citep[p.~75]{McNamara:et:al:2014}.
In Coh-Metrix~3.0, the ratings are the Colorado norms in the MRC Psycholinguistic Database~\cite{Coltheart:1981}~\citep[p.~75]{McNamara:et:al:2014}.
For English, we use the same ratings and for German their translated and aggregated version (MRCtr) (Table~\ref{tab:psycholinguistic-scales}).
In both, only the Colorado norms are used, not the Paivio norms.
Content words and lookup are those of \texttt{WRDAOAc}; words without a rating are left out.
Without any rated content word, the index is not defined.

\begin{figure}[H]
\centering
\includegraphics[width=0.49\linewidth]{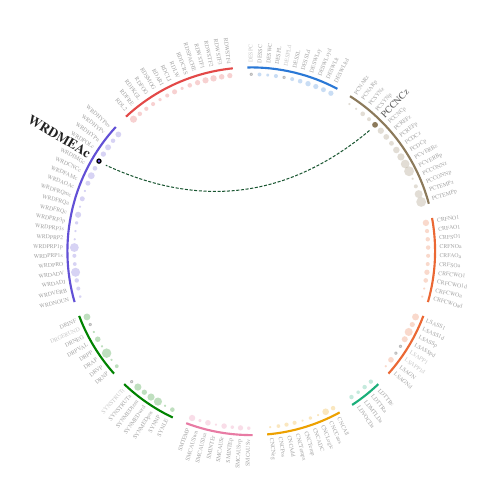}\hfill
\includegraphics[width=0.49\linewidth]{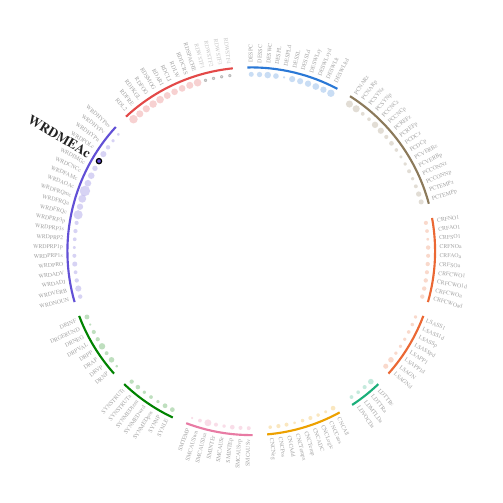}
\caption{\texttt{WRDMEAc}: left Bundestag AI (German; human versus AI / fusion), right CLEAR (English; reading ease); legend in Figure~\ref{fig:appendix:idx-legend}.}
\label{fig:appendix:idx:WRDMEAc}
\end{figure}

\paragraph*{\normalfont\modelname{WRDPOLc}}
\texttt{WRDPOLc} is the mean polysemy of the content words of the text: the number of their senses, given by their WordNet synsets~\citep[p.~75]{McNamara:et:al:2014}.
Content words are looked up by their lemma, or their word form if the lemma is empty or \texttt{-{}-}.
For English, we use WordNet~\cite{Miller:1995} as well: the number of synsets of the lowercased lemma, of all parts of speech.
For German, we use the number of GermaNet~\cite{Hamp:Feldweg:1997} synsets of the lemma with its case, of all word categories.
A German lemma not in GermaNet is replaced by its current spelling if it is an old one (\enquote{Fluß} $\rightarrow$ \enquote{Fluss}); a German compound noun not in GermaNet whose head is a GermaNet noun counts with one sense.
Words that are still not found are left out, and each occurrence of a word counts.
Without any content word found, or without GermaNet for a German text, the index is not defined.
Values are not directly comparable across languages, as the lexical resources differ.

\begin{figure}[H]
\centering
\includegraphics[width=0.49\linewidth]{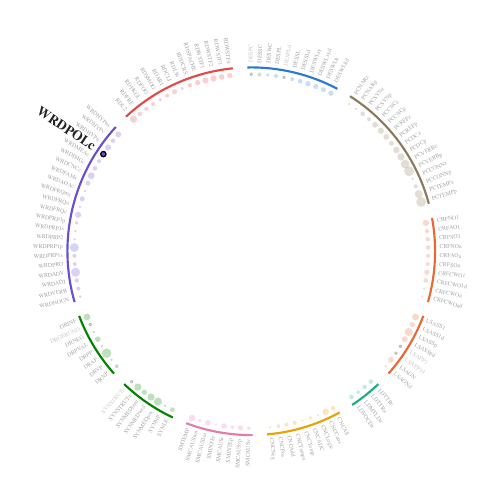}\hfill
\includegraphics[width=0.49\linewidth]{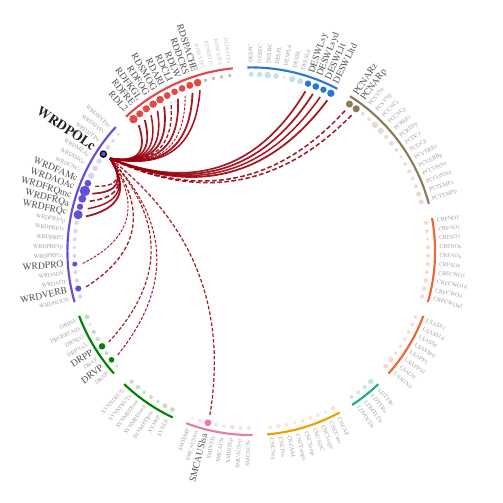}
\caption{\texttt{WRDPOLc}: left Bundestag AI (German; human versus AI / fusion), right CLEAR (English; reading ease); legend in Figure~\ref{fig:appendix:idx-legend}.}
\label{fig:appendix:idx:WRDPOLc}
\end{figure}

\paragraph*{\normalfont\modelname{WRDHYPn}}
\texttt{WRDHYPn} is the mean hypernymy of the nouns of the text, measured in WordNet~\citep[p.~76]{McNamara:et:al:2014}.
In Coh-Metrix~3.0, the hypernym count of a word is the number of levels above it in the hierarchy~\citep[p.~44]{McNamara:et:al:2014}.
We use the content words with the UPOS tag \texttt{NOUN}, so without proper nouns, looked up by their lemma, or their word form if the lemma is empty or \texttt{-{}-}.
For English, the hypernymy of a noun is the largest number of levels above one of the noun synsets of its lowercased lemma in WordNet~\cite{Miller:1995}.
For German, it is the same in the noun synsets of GermaNet~\cite{Hamp:Feldweg:1997}, ignoring case.
The root therefore has the value 0 (e.g. \enquote{chair} 9 in WordNet), as in the definition of the book; its example on p.~76 numbers the root \enquote{entity} 1, which would give values one higher~\citep[p.~76]{McNamara:et:al:2014}.
A German noun not in GermaNet is replaced by its current spelling if it is an old one (\enquote{Fluß} $\rightarrow$ \enquote{Fluss}); a German compound noun not in GermaNet whose head is a GermaNet noun gets the hypernymy of its head.
Nouns that are still not found are left out, and each occurrence of a noun counts.
Without any noun found, or without GermaNet for a German text, the index is not defined.

\begin{figure}[H]
\centering
\includegraphics[width=0.49\linewidth]{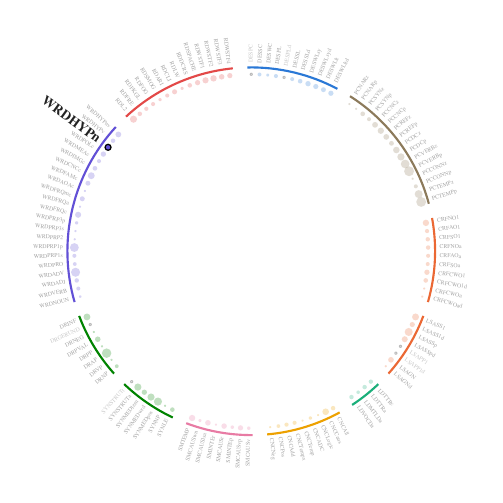}\hfill
\includegraphics[width=0.49\linewidth]{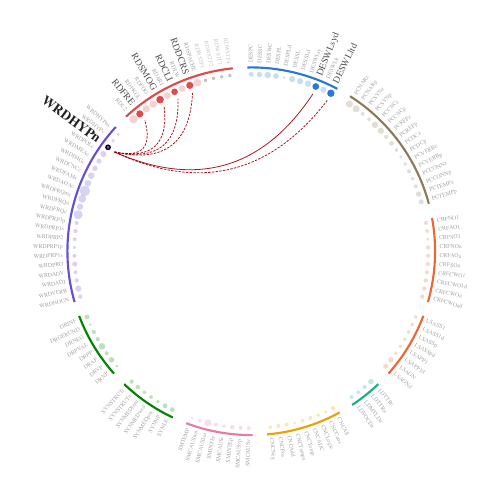}
\caption{\texttt{WRDHYPn}: left Bundestag AI (German; human versus AI / fusion), right CLEAR (English; reading ease); legend in Figure~\ref{fig:appendix:idx-legend}.}
\label{fig:appendix:idx:WRDHYPn}
\end{figure}

\paragraph*{\normalfont\modelname{WRDHYPv}}
\texttt{WRDHYPv} is the mean hypernymy of the verbs of the text, measured in WordNet~\citep[p.~76]{McNamara:et:al:2014}.
We use the content words with the UPOS tag \texttt{VERB}, so without auxiliaries, and compute their hypernymy in the verb synsets of WordNet or GermaNet as for \texttt{WRDHYPn}.
A German verb not in GermaNet is replaced by its current spelling if it is an old one; there is no compound fallback for verbs.
Verbs that are still not found are left out, and each occurrence of a verb counts.
Without any verb found, or without GermaNet for a German text, the index is not defined.

\begin{figure}[H]
\centering
\includegraphics[width=0.49\linewidth]{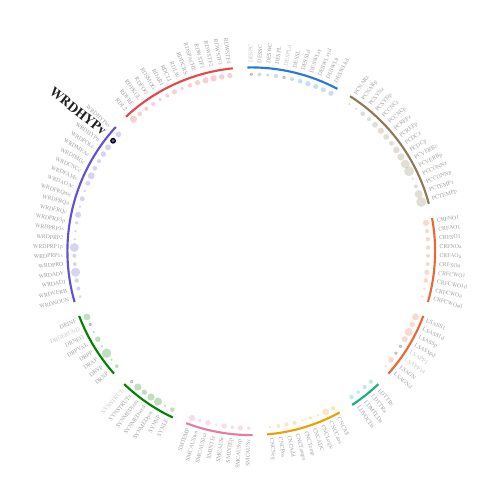}\hfill
\includegraphics[width=0.49\linewidth]{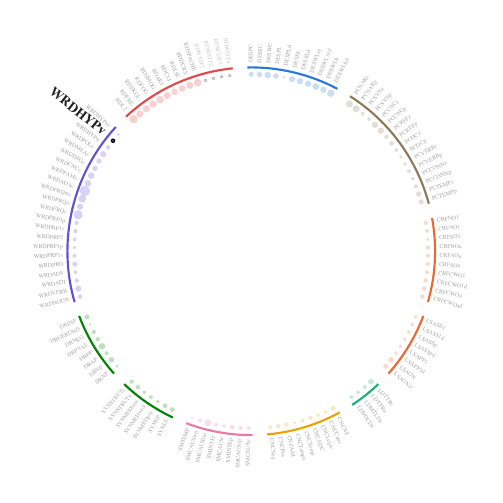}
\caption{\texttt{WRDHYPv}: left Bundestag AI (German; human versus AI / fusion), right CLEAR (English; reading ease); legend in Figure~\ref{fig:appendix:idx-legend}.}
\label{fig:appendix:idx:WRDHYPv}
\end{figure}

\paragraph*{\normalfont\modelname{WRDHYPnv}}
\texttt{WRDHYPnv} is the mean hypernymy of the nouns and verbs of the text~\citep[p.~76]{McNamara:et:al:2014}.
Nouns, verbs and their hypernymy are those of \texttt{WRDHYPn} and \texttt{WRDHYPv}.
The mean is taken over all noun and verb occurrences together, not over the two category means.
Without any noun or verb found, or without GermaNet for a German text, the index is not defined.

\begin{figure}[H]
\centering
\includegraphics[width=0.49\linewidth]{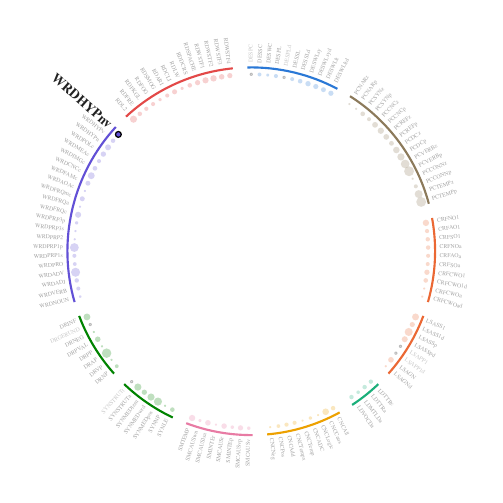}\hfill
\includegraphics[width=0.49\linewidth]{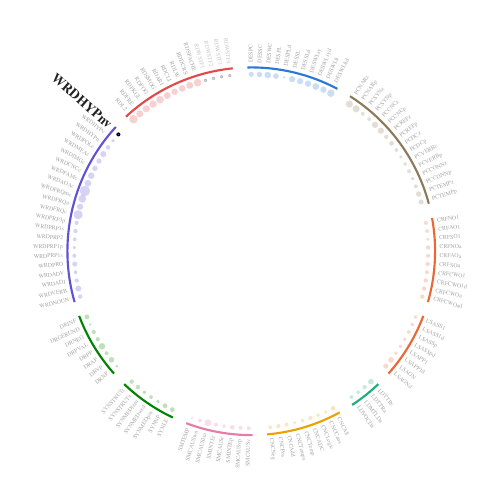}
\caption{\texttt{WRDHYPnv}: left Bundestag AI (German; human versus AI / fusion), right CLEAR (English; reading ease); legend in Figure~\ref{fig:appendix:idx-legend}.}
\label{fig:appendix:idx:WRDHYPnv}
\end{figure}

\subsubsection{Readability}
\label{sec:appendix:implementation:readability}

The Readability category contains indices that determine the linguistic complexity of a text. 
Most indices belonging to this category do not come from the original Coh-Metrix and are additions to the existing indices. 
The exceptions are \texttt{RDFKGL}, \texttt{RDFRE} and \texttt{RDL2}~\citep[pp.~78, 80]{McNamara:et:al:2014}.
The additional indices, marked by the suffix \modelname{_ext}, are widely used readability formulas that are not part of Coh-Metrix: the Gunning Fog Index~\cite{Gunning:1952}, SMOG~\cite{McLaughlin:1969}, the Automated Readability Index~\cite{Smith:Senter:1967}, the Coleman--Liau Index~\cite{Coleman:Liau:1975}, Linsear Write~\cite{OHayre:1966,Klare:1974}, the Dale--Chall~\cite{Dale:Chall:1948,Chall:Dale:1995} and Spache~\cite{Spache:1953} readability formulas and, for German, the four Vienna readability formulas (\textit{Wiener Sachtextformeln})~\cite{Bamberger:Vanecek:1984}.
The Readability indices are calculated using their respective formula, using our already calculated index values and for \modelname{RDFOG_ext}, \modelname{RDDCRS_ext} and \modelname{RDSPACHE_ext} the \modelname{easy\_word} list of textstat\footnote{\url{https://github.com/textstat/textstat}} 0.7.12.
For indices that require a count of words rated as not easy with a specific number of syllables, we first compare the lowercase surface form of all words against the language-specific \texttt{easy\_word} list, then use the same syllable count methods as in \texttt{DESWLsy} to determine their syllables.
Optionally, all indices except for \texttt{RDL2} can be calculated with the textstat library, in which case all values are calculated by textstat on the raw text input.
We use our own fork of textstat\footnote{\url{https://github.com/felixvoll/textstat/tree/cohmetrix-de}}, where we include a translation of the \texttt{easy\_word} list for German and UTF-8 support to read those lists.
Results between our own calculations and textstat may differ.
In all formulas, sentence length is \texttt{DESSL} and word length \texttt{DESWLsy}, as in Coh-Metrix~3.0~\citep[p.~78]{McNamara:et:al:2014}.
The formulas of the \modelname{_ext} indices, with their constants, are taken from textstat.
Without any sentence or word, the indices are not defined.

\paragraph*{\normalfont\modelname{RDL2}}
\texttt{RDL2} is the second-language readability score of Coh-Metrix~3.0, a regression formula on content word overlap, syntactic similarity and word frequency~\citep[p.~80]{McNamara:et:al:2014}.
\texttt{RDL2} uses \texttt{SYNSTRUTa} and is considered an approximation of the original Coh-Metrix~3.0 index. 
We use the following \texttt{RDL2} formula:
\[
-45.032 + 52.230 \cdot \texttt{CRFCWO1} + 61.306 \cdot \texttt{SYNSTRUTa} + 22.205 \cdot \texttt{WRDFRQc}
\]
We changed from the documented use of \texttt{WRDFRQmc} in the Coh-Metrix book~\cite[p.~80]{McNamara:et:al:2014} to \texttt{WRDFRQc}.
This decision is based on the published Coh-Metrix results for 67 texts from the study of \citet{Albo:et:al:2020}, for which we compared the published results of the \texttt{RDL2} output with a recalculation, using the official \texttt{RDL2} formula with the published index values for \texttt{CRFCWO1}, \texttt{SYNSTRUTa}, \texttt{WRDFRQc} and \texttt{WRDFRQmc}.
With \texttt{WRDFRQc} as input for the frequency value, our results showed nearly identical values compared to the published \texttt{RDL2} output, with a maximum difference of 0.011 which can be attributed to rounding.
Using \texttt{WRDFRQmc} as input for the frequency value, the formula is off by 48 points on average and by up to 61 points.
Furthermore, the description by \citet{Crossley:et:al:2011} also points more in the direction of \texttt{WRDFRQc} as the used component for this formula, describing it as the mean logarithmic frequency of content words.
The final score is calculated only when \texttt{CRFCWO1}, \texttt{SYNSTRUTa} and \texttt{WRDFRQc} are numerical.
If any predictor is not defined, the index is not defined.
The result remains approximate because \texttt{SYNSTRUTa} uses dependency rather than constituency trees and we use \texttt{WRDFRQc} instead of \texttt{WRDFRQmc}, which also uses SUBTLEX rather than CELEX.

\begin{figure}[H]
\centering
\includegraphics[width=0.49\linewidth]{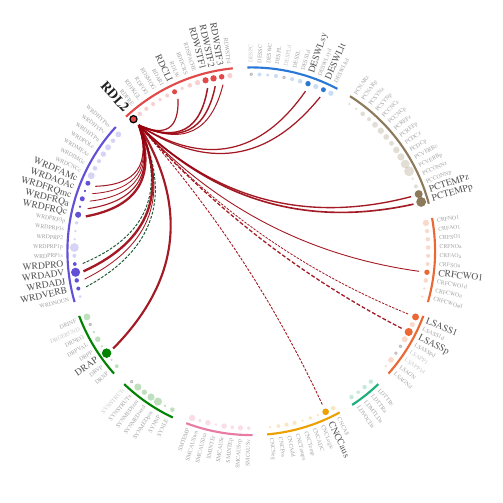}\hfill
\includegraphics[width=0.49\linewidth]{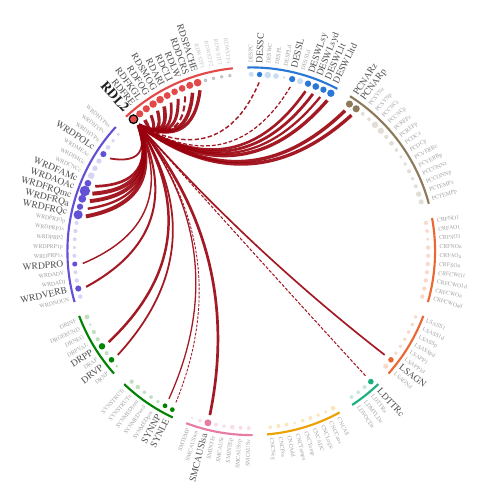}
\caption{\texttt{RDL2}: left Bundestag AI (German; human versus AI / fusion), right CLEAR (English; reading ease); legend in Figure~\ref{fig:appendix:idx-legend}.}
\label{fig:appendix:idx:RDL2}
\end{figure}

\paragraph*{\normalfont\modelname{RDFRE}}
\texttt{RDFRE} is the Flesch Reading Ease score; higher values mean an easier text~\citep[p.~78]{McNamara:et:al:2014}.
For English, we use the formula of Coh-Metrix~3.0~\citep[p.~78]{McNamara:et:al:2014}:
\[
206.835 - 1.015 \cdot \texttt{DESSL} - 84.6 \cdot \texttt{DESWLsy}
\]
For German, we use the adaptation of \citet{Amstad:1978}:
\[
180 - 1.0 \cdot \texttt{DESSL} - 58.5 \cdot \texttt{DESWLsy}
\]

\begin{figure}[H]
\centering
\includegraphics[width=0.49\linewidth]{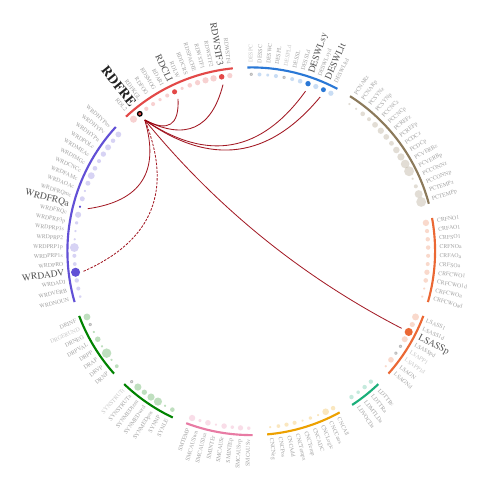}\hfill
\includegraphics[width=0.49\linewidth]{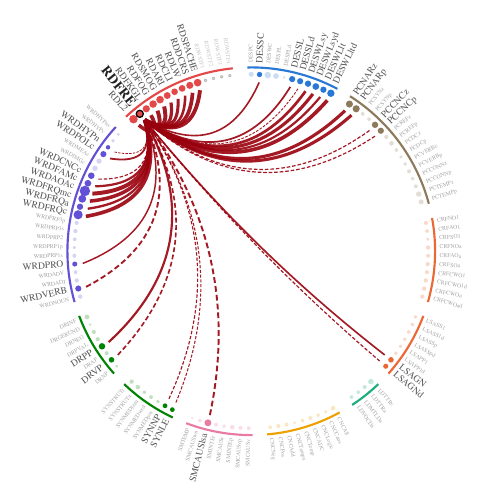}
\caption{\texttt{RDFRE}: left Bundestag AI (German; human versus AI / fusion), right CLEAR (English; reading ease); legend in Figure~\ref{fig:appendix:idx-legend}.}
\label{fig:appendix:idx:RDFRE}
\end{figure}

\paragraph*{\normalfont\modelname{RDFKGL}}
\texttt{RDFKGL} is the Flesch--Kincaid Grade Level, the US school grade for which a text is suited~\citep[p.~78]{McNamara:et:al:2014}:
\[
0.39 \cdot \texttt{DESSL} + 11.8 \cdot \texttt{DESWLsy} - 15.59
\]
We use this formula for both languages.

\begin{figure}[H]
\centering
\includegraphics[width=0.49\linewidth]{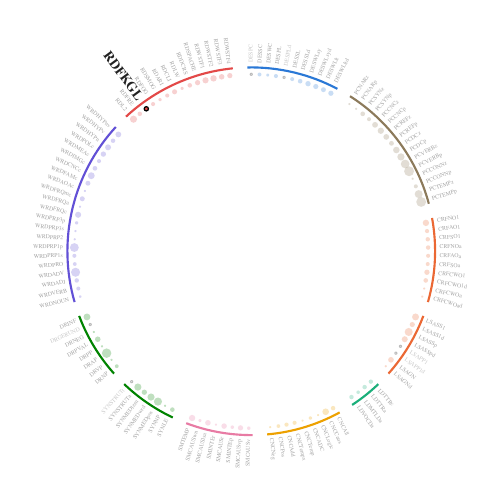}\hfill
\includegraphics[width=0.49\linewidth]{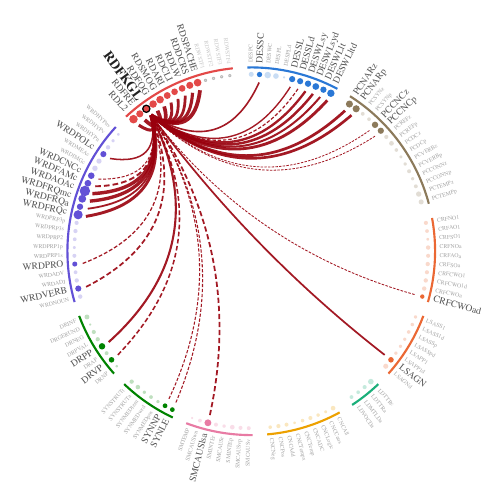}
\caption{\texttt{RDFKGL}: left Bundestag AI (German; human versus AI / fusion), right CLEAR (English; reading ease); legend in Figure~\ref{fig:appendix:idx-legend}.}
\label{fig:appendix:idx:RDFKGL}
\end{figure}

\paragraph*{\normalfont\modelname{RDFOG_ext}}
\modelname{RDFOG_ext} is the Gunning Fog Index~\cite{Gunning:1952}, an additional index that is not part of Coh-Metrix.
\[
0.4 \cdot (\texttt{DESSL} + P_{\mathrm{difficult},\geq3})
\]
where $P_{\mathrm{difficult},\geq3}$ is the percentage of words that are not easy and have at least three syllables.

\begin{figure}[H]
\centering
\includegraphics[width=0.49\linewidth]{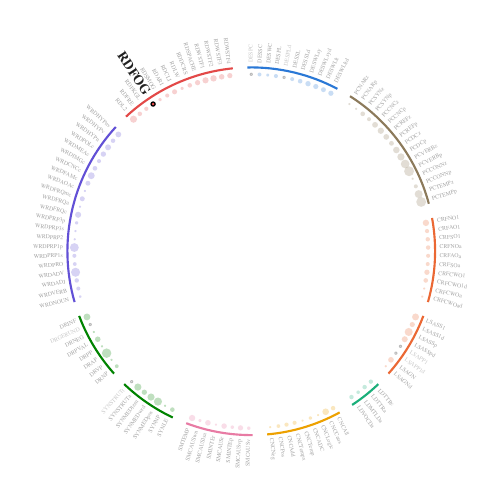}\hfill
\includegraphics[width=0.49\linewidth]{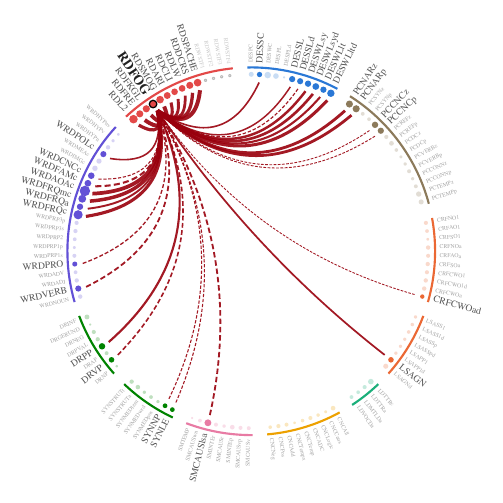}
\caption{\modelname{RDFOG_ext}: left Bundestag AI (German; human versus AI / fusion), right CLEAR (English; reading ease); legend in Figure~\ref{fig:appendix:idx-legend}.}
\label{fig:appendix:idx:RDFOG_ext}
\end{figure}

\paragraph*{\normalfont\modelname{RDSMOG_ext}}
\modelname{RDSMOG_ext} is the SMOG (Simple Measure of Gobbledygook) Index~\cite{McLaughlin:1969}, an additional index that is not part of Coh-Metrix.
\[
1.043 \cdot \sqrt{30 \cdot W_{\geq3} / \texttt{DESSC}} + 3.1291
\]
where $W_{\geq3}$ is the number of words with at least three syllables.

\begin{figure}[H]
\centering
\includegraphics[width=0.49\linewidth]{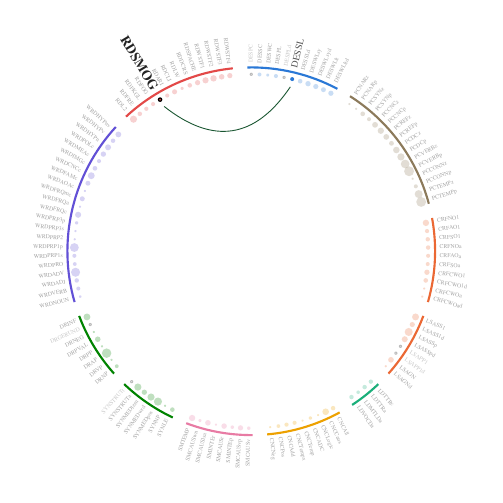}\hfill
\includegraphics[width=0.49\linewidth]{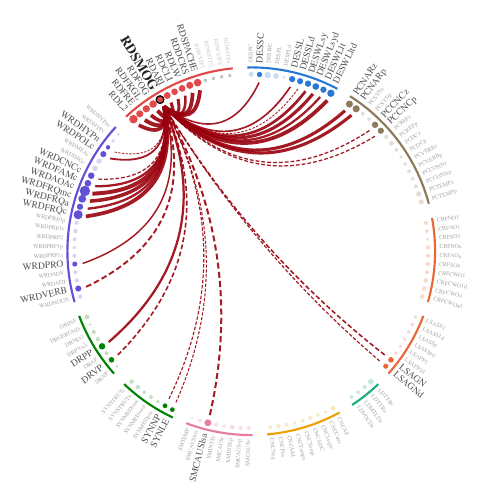}
\caption{\modelname{RDSMOG_ext}: left Bundestag AI (German; human versus AI / fusion), right CLEAR (English; reading ease); legend in Figure~\ref{fig:appendix:idx-legend}.}
\label{fig:appendix:idx:RDSMOG_ext}
\end{figure}

\paragraph*{\normalfont\modelname{RDARI_ext}}
\modelname{RDARI_ext} is the Automated Readability Index (ARI)~\cite{Smith:Senter:1967}, an additional index that is not part of Coh-Metrix.
\[
4.71 \cdot Z / \texttt{DESWC} + 0.5 \cdot \texttt{DESSL} - 21.43
\]
where $Z$ is the number of letters and digits of the words (a split contraction such as \enquote{zum} counted once).

\begin{figure}[H]
\centering
\includegraphics[width=0.49\linewidth]{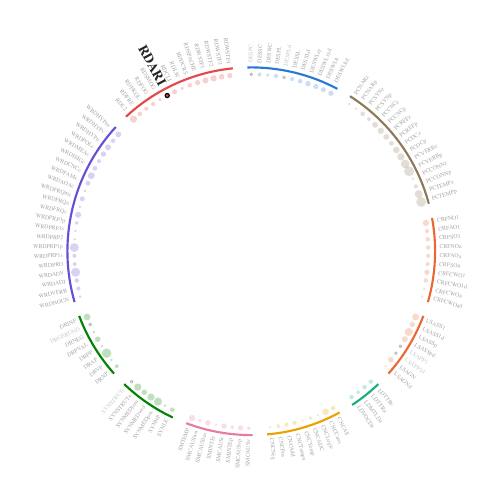}\hfill
\includegraphics[width=0.49\linewidth]{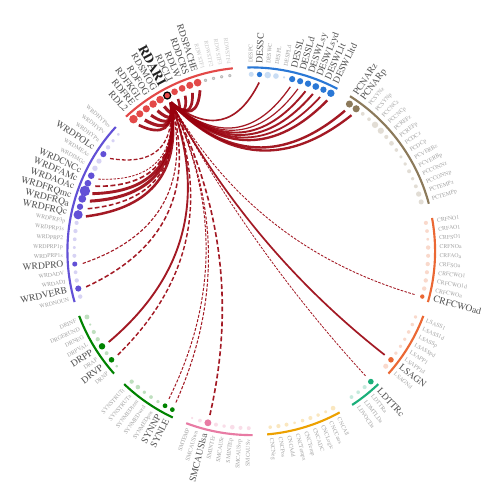}
\caption{\modelname{RDARI_ext}: left Bundestag AI (German; human versus AI / fusion), right CLEAR (English; reading ease); legend in Figure~\ref{fig:appendix:idx-legend}.}
\label{fig:appendix:idx:RDARI_ext}
\end{figure}

\paragraph*{\normalfont\modelname{RDCLI_ext}}
\modelname{RDCLI_ext} is the Coleman--Liau Index (CLI)~\cite{Coleman:Liau:1975}, an additional index that is not part of Coh-Metrix.
\[
0.058 \cdot L - 0.296 \cdot S - 15.8
\]
where $L$ is the number of letters per 100 words (a split contraction counted once) and $S$ the number of sentences per 100 words.

\begin{figure}[H]
\centering
\includegraphics[width=0.49\linewidth]{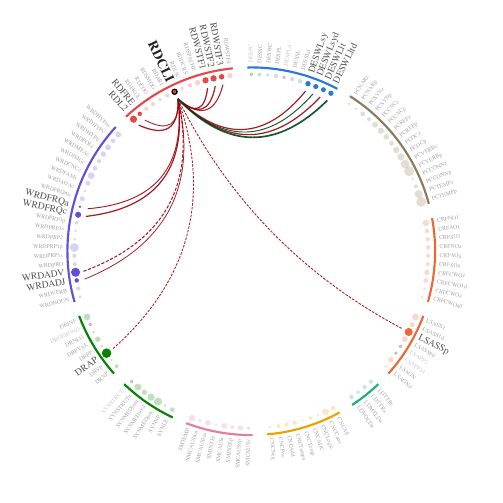}\hfill
\includegraphics[width=0.49\linewidth]{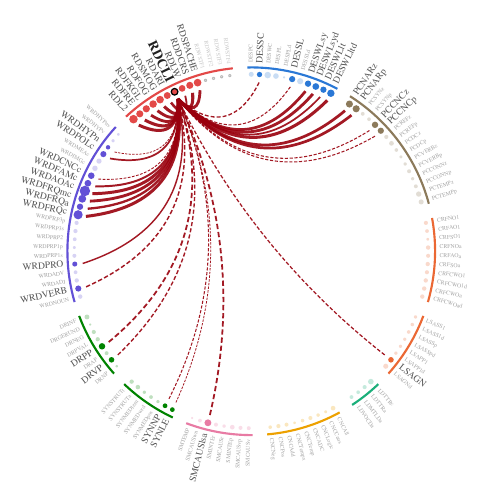}
\caption{\modelname{RDCLI_ext}: left Bundestag AI (German; human versus AI / fusion), right CLEAR (English; reading ease); legend in Figure~\ref{fig:appendix:idx-legend}.}
\label{fig:appendix:idx:RDCLI_ext}
\end{figure}

\paragraph*{\normalfont\modelname{RDLW_ext}}
\modelname{RDLW_ext} is the Linsear Write Formula~\cite{OHayre:1966,Klare:1974}, an additional index that is not part of Coh-Metrix.
\[
\mathrm{RDLW}_{\mathrm{ext}} =
\begin{cases}
\dfrac{L - 2}{2}, & \text{if } L \leq 20, \\[4pt]
\dfrac{L}{2},     & \text{if } L > 20,
\end{cases}
\]
where $L$ is the weighted sum of the first 100 words of the text, divided by the number of sentences that begin within them; words with at least three syllables have the weight 3, all other words the weight 1.

\begin{figure}[H]
\centering
\includegraphics[width=0.49\linewidth]{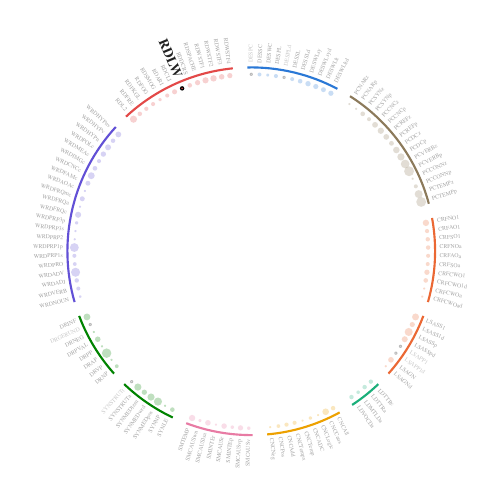}\hfill
\includegraphics[width=0.49\linewidth]{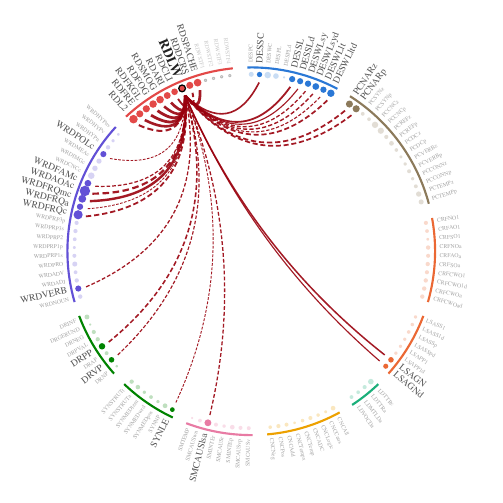}
\caption{\modelname{RDLW_ext}: left Bundestag AI (German; human versus AI / fusion), right CLEAR (English; reading ease); legend in Figure~\ref{fig:appendix:idx-legend}.}
\label{fig:appendix:idx:RDLW_ext}
\end{figure}

\paragraph*{\normalfont\modelname{RDDCRS_ext}}
\modelname{RDDCRS_ext} is the Dale--Chall Readability Score~\cite{Dale:Chall:1948,Chall:Dale:1995}, an additional index that is not part of Coh-Metrix.
\[
0.1579 \cdot P_{\mathrm{difficult}} + 0.0496 \cdot \texttt{DESSL} + \begin{cases} 3.6365, & \text{if } P_{\mathrm{difficult}} > 5, \\ 0,      & \text{if } P_{\mathrm{difficult}} \leq 5, \end{cases}
\]
where $P_{\mathrm{difficult}}$ is the percentage of words that are not easy.
For German, the translated list makes the index an approximation.

\begin{figure}[H]
\centering
\includegraphics[width=0.49\linewidth]{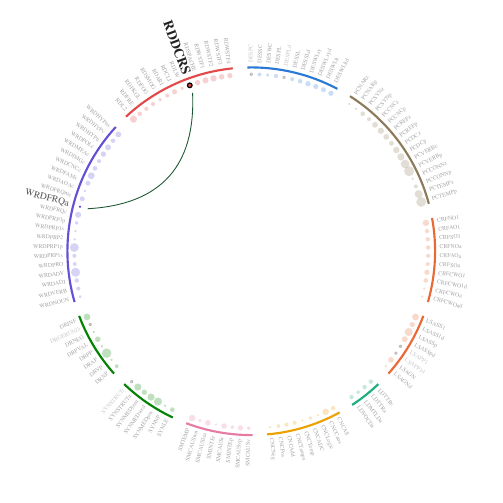}\hfill
\includegraphics[width=0.49\linewidth]{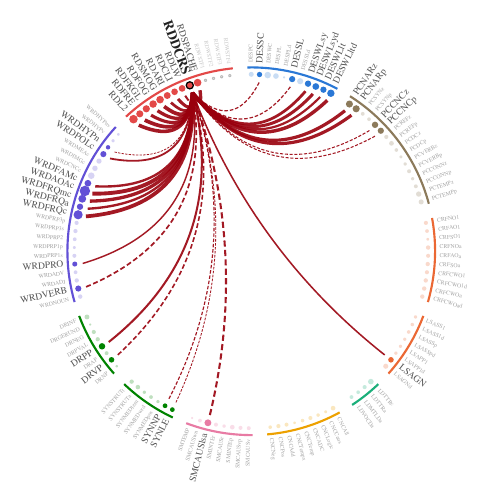}
\caption{\modelname{RDDCRS_ext}: left Bundestag AI (German; human versus AI / fusion), right CLEAR (English; reading ease); legend in Figure~\ref{fig:appendix:idx-legend}.}
\label{fig:appendix:idx:RDDCRS_ext}
\end{figure}

\paragraph*{\normalfont\modelname{RDSPACHE_ext}}
\modelname{RDSPACHE_ext} is the Spache Readability Formula~\cite{Spache:1953}, an additional index that is not part of Coh-Metrix.
\[
0.141 \cdot \texttt{DESSL} + 0.086 \cdot P_{\mathrm{difficult},\geq2} + 0.839
\]
where $P_{\mathrm{difficult},\geq2}$ is the percentage of words that are not easy and have at least two syllables.
For German, the translated list makes the index an approximation.

\begin{figure}[H]
    \centering
    \includegraphics[width=0.49\linewidth]{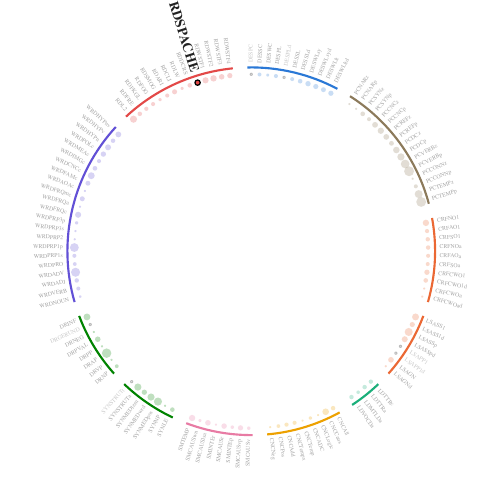}\hfill
    \includegraphics[width=0.49\linewidth]{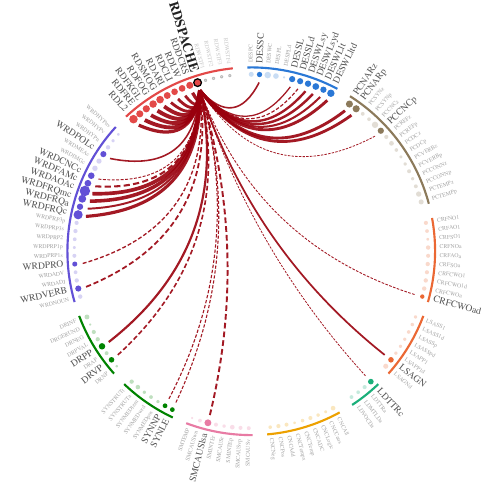}
    \caption{\modelname{RDSPACHE_ext}: left Bundestag AI (German; human versus AI / fusion), right CLEAR (English; reading ease); legend in Figure~\ref{fig:appendix:idx-legend}.}
    \label{fig:appendix:idx:RDSPACHE_ext}
\end{figure}

\paragraph*{\normalfont\modelname{RDWSTF1_ext}}
\modelname{RDWSTF1_ext} is the Vienna readability formula (\textit{Wiener Sachtextformel}) 1~\cite{Bamberger:Vanecek:1984}, an additional index that is not part of Coh-Metrix.
\[
0.1935 \cdot P_{\geq3} + 0.1672 \cdot \texttt{DESSL} + 0.1297 \cdot P_{>6} - 0.0327 \cdot P_1 - 0.875
\]
where $P_{\geq3}$ is the percentage of words with at least three syllables, $P_{>6}$ the percentage of words with more than six letters and $P_1$ the percentage of words with one syllable.
The index is computed for German texts only.

\begin{figure}[H]
\centering
\includegraphics[width=0.49\linewidth]{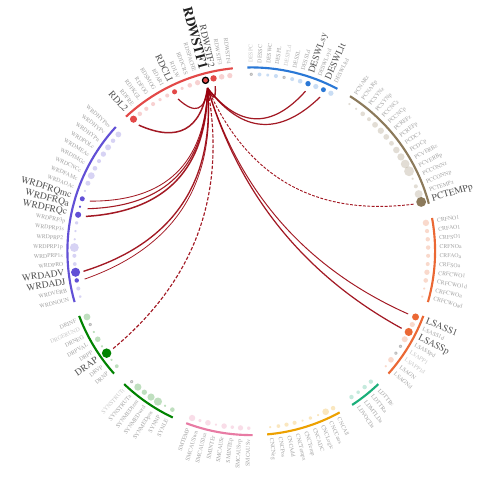}\hfill
\hspace*{0.49\linewidth}
\caption{\modelname{RDWSTF1_ext}: left Bundestag AI (German; human versus AI / fusion); right empty: the index applies to German texts only; legend in Figure~\ref{fig:appendix:idx-legend}.}
\label{fig:appendix:idx:RDWSTF1_ext}
\end{figure}

\paragraph*{\normalfont\modelname{RDWSTF2_ext}}
\modelname{RDWSTF2_ext} is the Vienna readability formula (\textit{Wiener Sachtextformel}) 2~\cite{Bamberger:Vanecek:1984}, an additional index that is not part of Coh-Metrix.
\[
0.2007 \cdot P_{\geq3} + 0.1682 \cdot \texttt{DESSL} + 0.1373 \cdot P_{>6} - 2.779
\]
where $P_{\geq3}$ is the percentage of words with at least three syllables and $P_{>6}$ the percentage of words with more than six letters.
The index is computed for German texts only.

\begin{figure}[H]
\centering
\includegraphics[width=0.49\linewidth]{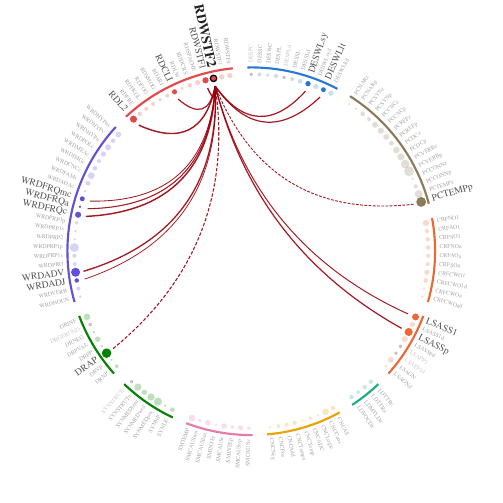}\hfill
\hspace*{0.49\linewidth}
\caption{\modelname{RDWSTF2_ext}: left Bundestag AI (German; human versus AI / fusion); right empty: the index applies to German texts only; legend in Figure~\ref{fig:appendix:idx-legend}.}
\label{fig:appendix:idx:RDWSTF2_ext}
\end{figure}

\paragraph*{\normalfont\modelname{RDWSTF3_ext}}
\modelname{RDWSTF3_ext} is the Vienna readability formula (\textit{Wiener Sachtextformel}) 3~\cite{Bamberger:Vanecek:1984}, an additional index that is not part of Coh-Metrix.
\[
0.2963 \cdot P_{\geq3} + 0.1905 \cdot \texttt{DESSL} - 1.1144
\]
where $P_{\geq3}$ is the percentage of words with at least three syllables.
The index is computed for German texts only.

\begin{figure}[H]
\centering
\includegraphics[width=0.49\linewidth]{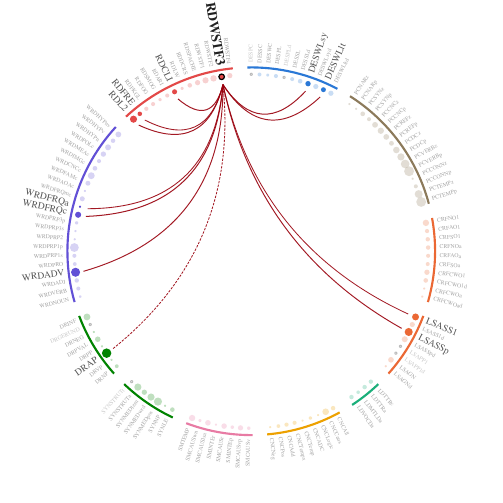}\hfill
\hspace*{0.49\linewidth}
\caption{\modelname{RDWSTF3_ext}: left Bundestag AI (German; human versus AI / fusion); right empty: the index applies to German texts only; legend in Figure~\ref{fig:appendix:idx-legend}.}
\label{fig:appendix:idx:RDWSTF3_ext}
\end{figure}

\paragraph*{\normalfont\modelname{RDWSTF4_ext}}
\modelname{RDWSTF4_ext} is the Vienna readability formula (\textit{Wiener Sachtextformel}) 4~\cite{Bamberger:Vanecek:1984}, an additional index that is not part of Coh-Metrix.
\[
0.2744 \cdot P_{\geq3} + 0.2656 \cdot \texttt{DESSL} - 1.693
\]
where $P_{\geq3}$ is the percentage of words with at least three syllables.
The index is computed for German texts only.

\begin{figure}[H]
\centering
\includegraphics[width=0.49\linewidth]{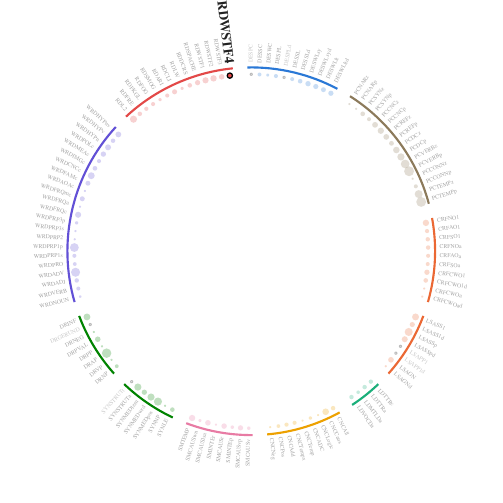}\hfill
\hspace*{0.49\linewidth}
\caption{\modelname{RDWSTF4_ext}: left Bundestag AI (German; human versus AI / fusion); right empty: the index applies to German texts only; legend in Figure~\ref{fig:appendix:idx-legend}.}
\label{fig:appendix:idx:RDWSTF4_ext}
\end{figure}

\clearpage
\begingroup
\footnotesize
\setlength{\tabcolsep}{3pt}
\renewcommand{\arraystretch}{1.2}
\setlength{\LTleft}{0pt}
\setlength{\LTright}{0pt}
\begin{longtable}{@{}
>{\raggedright\arraybackslash}p{10mm} 
>{\raggedright\arraybackslash}p{30mm} 
>{\raggedright\arraybackslash}p{40mm} 
>{\raggedright\arraybackslash}p{40mm}
@{}}
\caption{Coh-Metrix project indices: English and German labels.}\label{tab:cohmetrix-resources}\\
\toprule
\textbf{Number} & \textbf{V3 Index} & \textbf{EN Index} & \textbf{DE Index} \\
\midrule
\endfirsthead
\multicolumn{4}{l}{\textit{Coh-Metrix indices (continued)}}\\
\toprule
\textbf{Number} & \textbf{V3 Index} & \textbf{EN Index} & \textbf{DE Index} \\
\midrule
\endhead
\midrule
\multicolumn{4}{@{}p{100mm}@{}}{%
  \footnotesize
  \textsuperscript{(+)} Additional Variant
  \textsuperscript{(-)} Fallback Variant
}\\
\multicolumn{4}{r}{%
  \textit{Continued on next page}
}\\
\endfoot
\bottomrule
\multicolumn{4}{@{}p{100mm}@{}}{%
  \footnotesize
  \textsuperscript{(+)} Additional Variant
  \textsuperscript{(-)} Fallback Variant
  \textsuperscript{(\_ext)} Not Coh-Metrix original
}\\
\endlastfoot
\multicolumn{4}{@{}l@{}}{\textbf{Descriptive} (\autoref{sec:appendix:implementation:descriptive})}\\*
\midrule
1 & \texttt{DESPC} & \texttt{DESPC} & \texttt{DESPC} \\
2 & \texttt{DESSC} & \texttt{DESSC} & \texttt{DESSC} \\
3 & \texttt{DESWC} & \texttt{DESWC} & \texttt{DESWC} \\
4 & \texttt{DESPL} & \texttt{DESPL} & \texttt{DESPL} \\
5 & \texttt{DESPLd} & \texttt{DESPLd} & \texttt{DESPLd} \\
6 & \texttt{DESSL} & \texttt{DESSL} & \texttt{DESSL} \\
7 & \texttt{DESSLd} & \texttt{DESSLd} & \texttt{DESSLd} \\
8 & \texttt{DESWLsy} & \texttt{DESWLsy} & \texttt{DESWLsy} \\
9 & \texttt{DESWLsyd} & \texttt{DESWLsyd} & \texttt{DESWLsyd} \\
10 & \texttt{DESWLlt} & \texttt{DESWLlt} & \texttt{DESWLlt} \\
11 & \texttt{DESWLltd} & \texttt{DESWLltd} & \texttt{DESWLltd} \\
\addlinespace[0.6em]
\multicolumn{4}{@{}l@{}}{\textbf{Text Easability Principal Component Scores} (\autoref{sec:appendix:implementation:easability})}\\*
\midrule
12 & \texttt{PCNARz} & \texttt{PCNARz\_REFIT\_REFa} \newline \texttt{PCNARz\_REFIT\_CLEAR (+)} & \texttt{PCNARz\_REFIT\_REFv1} \newline \texttt{PCNARz\_REFIT\_CLEARtr (+)} \\
13 & \texttt{PCNARp} & \texttt{PCNARp\_REFIT\_REFa} \newline \texttt{PCNARp\_REFIT\_CLEAR (+)} & \texttt{PCNARp\_REFIT\_REFv1} \newline \texttt{PCNARp\_REFIT\_CLEARtr (+)} \\
14 & \texttt{PCSYNz} & \texttt{PCSYNz\_REFIT\_REFa} \newline \texttt{PCSYNz\_REFIT\_CLEAR (+)} & \texttt{PCSYNz\_REFIT\_REFv1} \newline \texttt{PCSYNz\_REFIT\_CLEARtr (+)} \\
15 & \texttt{PCSYNp} & \texttt{PCSYNp\_REFIT\_REFa} \newline \texttt{PCSYNp\_REFIT\_CLEAR (+)} & \texttt{PCSYNp\_REFIT\_REFv1} \newline \texttt{PCSYNp\_REFIT\_CLEARtr (+)} \\
16 & \texttt{PCCNCz} & \texttt{PCCNCz\_REFIT\_REFa} \newline \texttt{PCCNCz\_REFIT\_CLEAR (+)} & \texttt{PCCNCz\_REFIT\_REFv1} \newline \texttt{PCCNCz\_REFIT\_CLEARtr (+)} \\
17 & \texttt{PCCNCp} & \texttt{PCCNCp\_REFIT\_REFa} \newline \texttt{PCCNCp\_REFIT\_CLEAR (+)} & \texttt{PCCNCp\_REFIT\_REFv1} \newline \texttt{PCCNCp\_REFIT\_CLEARtr (+)} \\
18 & \texttt{PCREFz} & \texttt{PCREFz\_REFIT\_REFa} \newline \texttt{PCREFz\_REFIT\_CLEAR (+)} & \texttt{PCREFz\_REFIT\_REFv1} \newline \texttt{PCREFz\_REFIT\_CLEARtr (+)} \\
19 & \texttt{PCREFp} & \texttt{PCREFp\_REFIT\_REFa} \newline \texttt{PCREFp\_REFIT\_CLEAR (+)} & \texttt{PCREFp\_REFIT\_REFv1} \newline \texttt{PCREFp\_REFIT\_CLEARtr (+)} \\
20 & \texttt{PCDCz} & \texttt{PCDCz\_REFIT\_REFa} \newline \texttt{PCDCz\_REFIT\_CLEAR (+)} & \texttt{PCDCz\_REFIT\_REFv1} \newline \texttt{PCDCz\_REFIT\_CLEARtr (+)} \\
21 & \texttt{PCDCp} & \texttt{PCDCp\_REFIT\_REFa} \newline \texttt{PCDCp\_REFIT\_CLEAR (+)} & \texttt{PCDCp\_REFIT\_REFv1} \newline \texttt{PCDCp\_REFIT\_CLEARtr (+)} \\
22 & \texttt{PCVERBz} & \texttt{PCVERBz\_REFIT\_REFa} \newline \texttt{PCVERBz\_REFIT\_CLEAR (+)} & \texttt{PCVERBz\_REFIT\_REFv1} \newline \texttt{PCVERBz\_REFIT\_CLEARtr (+)} \\
23 & \texttt{PCVERBp} & \texttt{PCVERBp\_REFIT\_REFa} \newline \texttt{PCVERBp\_REFIT\_CLEAR (+)} & \texttt{PCVERBp\_REFIT\_REFv1} \newline \texttt{PCVERBp\_REFIT\_CLEARtr (+)} \\
24 & \texttt{PCCONNz} & \texttt{PCCONNz\_REFIT\_REFa} \newline \texttt{PCCONNz\_REFIT\_CLEAR (+)} & \texttt{PCCONNz\_REFIT\_REFv1} \newline \texttt{PCCONNz\_REFIT\_CLEARtr (+)} \\
25 & \texttt{PCCONNp} & \texttt{PCCONNp\_REFIT\_REFa} \newline \texttt{PCCONNp\_REFIT\_CLEAR (+)} & \texttt{PCCONNp\_REFIT\_REFv1} \newline \texttt{PCCONNp\_REFIT\_CLEARtr (+)} \\
26 & \texttt{PCTEMPz} & \texttt{PCTEMPz\_REFIT\_REFa} \newline \texttt{PCTEMPz\_REFIT\_CLEAR (+)} & \texttt{PCTEMPz\_REFIT\_REFv1} \newline \texttt{PCTEMPz\_REFIT\_CLEARtr (+)} \\
27 & \texttt{PCTEMPp} & \texttt{PCTEMPp\_REFIT\_REFa} \newline \texttt{PCTEMPp\_REFIT\_CLEAR (+)} & \texttt{PCTEMPp\_REFIT\_REFv1} \newline \texttt{PCTEMPp\_REFIT\_CLEARtr (+)} \\
\addlinespace[0.6em]
\multicolumn{4}{@{}l@{}}{\textbf{Referential Cohesion} (\autoref{sec:appendix:implementation:refcohesion})}\\*
\midrule
28 & \texttt{CRFNO1} & \texttt{CRFNO1} & \texttt{CRFNO1} \\
29 & \texttt{CRFAO1} & \texttt{CRFAO1} & \texttt{CRFAO1} \\
30 & \texttt{CRFSO1} & \texttt{CRFSO1} & \texttt{CRFSO1} \\
31 & \texttt{CRFNOa} & \texttt{CRFNOa} & \texttt{CRFNOa} \\
32 & \texttt{CRFAOa} & \texttt{CRFAOa} & \texttt{CRFAOa} \\
33 & \texttt{CRFSOa} & \texttt{CRFSOa} & \texttt{CRFSOa} \\
34 & \texttt{CRFCWO1} & \texttt{CRFCWO1} & \texttt{CRFCWO1} \\
35 & \texttt{CRFCWO1d} & \texttt{CRFCWO1d} & \texttt{CRFCWO1d} \\
36 & \texttt{CRFCWOa} & \texttt{CRFCWOa} & \texttt{CRFCWOa} \\
37 & \texttt{CRFCWOad} & \texttt{CRFCWOad} & \texttt{CRFCWOad} \\
\addlinespace[0.6em]
\multicolumn{4}{@{}l@{}}{\textbf{LSA} (\autoref{sec:appendix:implementation:lsa})}\\*
\midrule
38 & \texttt{LSASS1} & \texttt{LSASS1\_EMB\_SPACYlg} & \texttt{LSASS1\_EMB\_SPACYlg} \\
39 & \texttt{LSASS1d} & \texttt{LSASS1d\_EMB\_SPACYlg} & \texttt{LSASS1d\_EMB\_SPACYlg} \\
40 & \texttt{LSASSp} & \texttt{LSASSp\_EMB\_SPACYlg} & \texttt{LSASSp\_EMB\_SPACYlg} \\
41 & \texttt{LSASSpd} & \texttt{LSASSpd\_EMB\_SPACYlg} & \texttt{LSASSpd\_EMB\_SPACYlg} \\
42 & \texttt{LSAPP1} & \texttt{LSAPP1\_EMB\_SPACYlg} & \texttt{LSAPP1\_EMB\_SPACYlg} \\
43 & \texttt{LSAPP1d} & \texttt{LSAPP1d\_EMB\_SPACYlg} & \texttt{LSAPP1d\_EMB\_SPACYlg} \\
44 & \texttt{LSAGN} & \texttt{LSAGN\_EMB\_SPACYlg} & \texttt{LSAGN\_EMB\_SPACYlg} \\
45 & \texttt{LSAGNd} & \texttt{LSAGNd\_EMB\_SPACYlg} & \texttt{LSAGNd\_EMB\_SPACYlg} \\
\addlinespace[0.6em]
\multicolumn{4}{@{}l@{}}{\textbf{Lexical Diversity} (\autoref{sec:appendix:implementation:lexdiv})}\\*
\midrule
46 & \texttt{LDTTRc} & \texttt{LDTTRc} & \texttt{LDTTRc} \\
47 & \texttt{LDTTRa} & \texttt{LDTTRa} & \texttt{LDTTRa} \\
48 & \texttt{LDMTLDa} & \texttt{LDMTLDa} & \texttt{LDMTLDa} \\
49 & \texttt{LDVOCDa} & \texttt{LDVOCDa} & \texttt{LDVOCDa} \\
\addlinespace[0.6em]
\multicolumn{4}{@{}l@{}}{\textbf{Connectives} (\autoref{sec:appendix:implementation:connectives})}\\*
\midrule
50 & \texttt{CNCAll} & \texttt{CNCAll\_DIMLEXeng\_GUM} \newline \texttt{CNCAll\_LLMlist (-)} & \texttt{CNCAll\_DIMLEX} \newline \texttt{CNCAll\_LLMlist (-)} \\
51 & \texttt{CNCCaus} & \texttt{CNCCaus\_DIMLEXeng\_GUM} \newline \texttt{CNCCaus\_LLMlist (-)} & \texttt{CNCCaus\_DIMLEX} \newline \texttt{CNCCaus\_LLMlist (-)} \\
52 & \texttt{CNCLogic} & \texttt{CNCLogic\_DIMLEXeng\_GUM} \newline \texttt{CNCLogic\_LLMlist (-)} & \texttt{CNCLogic\_DIMLEX} \newline \texttt{CNCLogic\_LLMlist (-)} \\
53 & \texttt{CNCADC} & \texttt{CNCADC\_DIMLEXeng\_GUM} \newline \texttt{CNCADC\_LLMlist (-)} & \texttt{CNCADC\_DIMLEX} \newline \texttt{CNCADC\_LLMlist (-)} \\
54 & \texttt{CNCTemp} & \texttt{CNCTemp\_DIMLEXeng\_GUM} \newline \texttt{CNCTemp\_LLMlist (-)} & \texttt{CNCTemp\_DIMLEX} \newline \texttt{CNCTemp\_LLMlist (-)} \\
55 & \texttt{CNCTempx} & \texttt{CNCTempx\_DIMLEXeng\_GUM} \newline \texttt{CNCTempx\_LLMlist (-)} & \texttt{CNCTempx\_DIMLEX} \newline \texttt{CNCTempx\_LLMlist (-)} \\
56 & \texttt{CNCAdd} & \texttt{CNCAdd\_DIMLEXeng\_GUM} \newline \texttt{CNCAdd\_LLMlist (-)} & \texttt{CNCAdd\_DIMLEX} \newline \texttt{CNCAdd\_LLMlist (-)} \\
57 & \texttt{CNCPos} & \texttt{CNCPos\_DIMLEXeng\_GUM} \newline \texttt{CNCPos\_LLMlist (-)} & \texttt{CNCPos\_DIMLEX} \newline \texttt{CNCPos\_LLMlist (-)} \\
58 & \texttt{CNCNeg} & \texttt{CNCNeg\_DIMLEXeng\_GUM} \newline \texttt{CNCNeg\_LLMlist (-)} & \texttt{CNCNeg\_DIMLEX} \newline \texttt{CNCNeg\_LLMlist (-)} \\
\addlinespace[0.6em]
\multicolumn{4}{@{}l@{}}{\textbf{Situation Model} (\autoref{sec:appendix:implementation:sitmodel})}\\*
\midrule
59 & \texttt{SMCAUSv} & \texttt{SMCAUSv\_WN} & \texttt{SMCAUSv\_GN}\newline \texttt{SMCAUSv\_SEEDlist (-)} \\
60 & \texttt{SMCAUSvp} & \texttt{SMCAUSvp\_WN\_DIMLEXeng\_GUM}\newline \texttt{SMCAUSvp\_WN\_LLMlist (-)} & \texttt{SMCAUSvp\_GN\_DIMLEX}\newline \texttt{SMCAUSvp\_SEEDlist\_DIMLEX (-)}\newline \texttt{SMCAUSvp\_GN\_LLMlist (-)}\newline \texttt{SMCAUSvp\_SEEDlist\_LLMlist (-)} \\
61 & \texttt{SMINTEp} & \texttt{SMINTEp\_WN} & \texttt{SMINTEp\_GN}\newline \texttt{SMINTEp\_SEEDlist (-)} \\
62 & \texttt{SMCAUSr} & \texttt{SMCAUSr\_WN\_DIMLEXeng\_GUM}\newline \texttt{SMCAUSr\_WN\_LLMlist (-)} & \texttt{SMCAUSr\_GN\_DIMLEX}\newline \texttt{SMCAUSr\_SEEDlist\_DIMLEX (-)}\newline \texttt{SMCAUSr\_GN\_LLMlist (-)}\newline \texttt{SMCAUSr\_SEEDlist\_LLMlist (-)} \\
63 & \texttt{SMINTEr} & \texttt{SMINTEr\_WN\_LLMlist} & \texttt{SMINTEr\_GN\_LLMlist}\newline \texttt{SMINTEr\_SEEDlist\_LLMlist (-)} \\
64 & \texttt{SMCAUSlsa} & \texttt{SMCAUSlsa\_EMB\_SPACYlg} & \texttt{SMCAUSlsa\_EMB\_SPACYlg} \\
65 & \texttt{SMCAUSwn} & \texttt{SMCAUSwn\_WN} & \texttt{SMCAUSwn\_GN} \\
66 & \texttt{SMTEMP} & \texttt{SMTEMP\_LLMlist} & \texttt{SMTEMP\_LLMlist\_GN} \newline \texttt{SMTEMP\_LLMlist (-)}\\
\addlinespace[0.6em]
\multicolumn{4}{@{}l@{}}{\textbf{Syntactic Complexity}  (\autoref{sec:appendix:implementation:syncomp})}\\*
\midrule
67 & \texttt{SYNLE} & \texttt{SYNLE} & \texttt{SYNLE} \\
68 & \texttt{SYNNP} & \texttt{SYNNP} & \texttt{SYNNP} \\
69 & \texttt{SYNMEDpos} & \texttt{SYNMEDpos} & \texttt{SYNMEDpos} \\
70 & \texttt{SYNMEDwrd} & \texttt{SYNMEDwrd} & \texttt{SYNMEDwrd} \\
71 & \texttt{SYNMEDlem} & \texttt{SYNMEDlem} & \texttt{SYNMEDlem} \\
72 & \texttt{SYNSTRUTa} & \texttt{SYNSTRUTa} & \texttt{SYNSTRUTa} \\
73 & \texttt{SYNSTRUTt} & \texttt{SYNSTRUTt} & \texttt{SYNSTRUTt} \\
\addlinespace[0.6em]
\multicolumn{4}{@{}l@{}}{\textbf{Syntactic Pattern Density}  (\autoref{sec:appendix:implementation:synpatden})}\\*
\midrule
74 & \texttt{DRNP} & \texttt{DRNP} & \texttt{DRNP} \\
75 & \texttt{DRVP} & \texttt{DRVP} & \texttt{DRVP} \\
76 & \texttt{DRAP} & \texttt{DRAP} & \texttt{DRAP} \\
77 & \texttt{DRPP} & \texttt{DRPP} & \texttt{DRPP} \\
78 & \texttt{DRPVAL} & \texttt{DRPVAL} & \texttt{DRPVAL} \\
79 & \texttt{DRNEG} & \texttt{DRNEG\_LLMlist} & \texttt{DRNEG\_LLMlist} \\
80 & \texttt{DRGERUND} & \texttt{DRGERUND} & \\
81 & \texttt{DRINF} & \texttt{DRINF} & \texttt{DRINF} \\
\addlinespace[0.6em]
\multicolumn{4}{@{}l@{}}{\textbf{Word Information} (\autoref{sec:appendix:implementation:wordinformation})}\\*
\midrule
82 & \texttt{WRDNOUN} & \texttt{WRDNOUN} & \texttt{WRDNOUN} \\
83 & \texttt{WRDVERB} & \texttt{WRDVERB} & \texttt{WRDVERB} \\
84 & \texttt{WRDADJ} & \texttt{WRDADJ} & \texttt{WRDADJ} \\
85 & \texttt{WRDADV} & \texttt{WRDADV} & \texttt{WRDADV} \\
86 & \texttt{WRDPRO} & \texttt{WRDPRO} & \texttt{WRDPRO} \\
87 & \texttt{WRDPRP1s} & \texttt{WRDPRP1s} & \texttt{WRDPRP1s} \\
88 & \texttt{WRDPRP1p} & \texttt{WRDPRP1p} & \texttt{WRDPRP1p} \\
89 & \texttt{WRDPRP2} & \texttt{WRDPRP2} & \texttt{WRDPRP2} \\
90 & \texttt{WRDPRP3s} & \texttt{WRDPRP3s} & \texttt{WRDPRP3s} \\
91 & \texttt{WRDPRP3p} & \texttt{WRDPRP3p} & \texttt{WRDPRP3p} \\
92 & \texttt{WRDFRQc} & \texttt{WRDFRQc\_SUBTLEX}\newline \texttt{WRDFRQc\_WIKI (-)} & \texttt{WRDFRQc\_SUBTLEX}\newline \texttt{WRDFRQc\_WIKI (-)} \\
93 & \texttt{WRDFRQa} & \texttt{WRDFRQa\_SUBTLEX}\newline \texttt{WRDFRQa\_WIKI (-)} & \texttt{WRDFRQa\_SUBTLEX}\newline \texttt{WRDFRQa\_WIKI (-)} \\
94 & \texttt{WRDFRQmc} & \texttt{WRDFRQmc\_SUBTLEX}\newline \texttt{WRDFRQmc\_WIKI (-)} & \texttt{WRDFRQmc\_SUBTLEX}\newline \texttt{WRDFRQmc\_WIKI (-)} \\
95 & \texttt{WRDAOAc} & \texttt{WRDAOAc\_KUPERMAN}\newline \texttt{WRDAOAc\_MRC (-)} & \texttt{WRDAOAc\_BIRCHENOUGH}\newline \texttt{WRDAOAc\_MRCtr (-)} \\
96 & \texttt{WRDFAMc} & \texttt{WRDFAMc\_MRC} & \texttt{WRDFAMc\_MRCtr} \\
97 & \texttt{WRDCNCc} & \texttt{WRDCNCc\_BRYSBAERT}\newline \texttt{WRDCNCc\_MRC (-)} & \texttt{WRDCNCc\_KOEPER}\newline \texttt{WRDCNCc\_MRCtr (-)} \\
98 & \texttt{WRDIMGc} & \texttt{WRDIMGc\_MRC} & \texttt{WRDIMGc\_KOEPER}\newline \texttt{WRDIMGc\_MRCtr (-)} \\
99 & \texttt{WRDMEAc} & \texttt{WRDMEAc\_MRC} & \texttt{WRDMEAc\_MRCtr} \\
100 & \texttt{WRDPOLc} & \texttt{WRDPOLc\_WN} & \texttt{WRDPOLc\_GN} \\
101 & \texttt{WRDHYPn} & \texttt{WRDHYPn\_WN} & \texttt{WRDHYPn\_GN} \\
102 & \texttt{WRDHYPv} & \texttt{WRDHYPv\_WN} & \texttt{WRDHYPv\_GN} \\
103 & \texttt{WRDHYPnv} & \texttt{WRDHYPnv\_WN} & \texttt{WRDHYPnv\_GN} \\
\addlinespace[0.6em]
\multicolumn{4}{@{}l@{}}{\textbf{Readability}     (\autoref{sec:appendix:implementation:readability})}\\*
\midrule
104 & \texttt{RDFRE} & \texttt{RDFRE} \newline \texttt{RDFRE\_TEXTSTAT (+)} & \texttt{RDFRE} \newline \texttt{RDFRE\_TEXTSTAT (+)}\\
105 & \texttt{RDFKGL} & \texttt{RDFKGL} \newline \texttt{RDFKGL\_TEXTSTAT (+)} & \texttt{RDFKGL} \newline \texttt{RDFKGL\_TEXTSTAT (+)} \\
106 & \texttt{RDL2} & \texttt{RDL2\_SUBTLEX} \newline \texttt{RDL2\_WIKI (-)} & \texttt{RDL2\_SUBTLEX} \newline \texttt{RDL2\_WIKI (-)} \\
1001 & \texttt{RDFOG\_ext} & \texttt{RDFOG\_ext\_TEXTSTATlist} \newline \texttt{RDFOG\_ext\_TEXTSTAT (+)} & \texttt{RDFOG\_ext\_TEXTSTATlist} \newline \texttt{RDFOG\_ext\_TEXTSTAT (+)} \\
1002 & \texttt{RDSMOG\_ext} & \texttt{RDSMOG\_ext} \newline \texttt{RDSMOG\_ext\_TEXTSTAT (+)} & \texttt{RDSMOG\_ext} \newline \texttt{RDSMOG\_ext\_TEXTSTAT (+)} \\
1003 & \texttt{RDARI\_ext} & \texttt{RDARI\_ext} \newline \texttt{RDARI\_ext\_TEXTSTAT (+)} & \texttt{RDARI\_ext} \newline \texttt{RDARI\_ext\_TEXTSTAT (+)} \\
1004 & \texttt{RDCLI\_ext} & \texttt{RDCLI\_ext} \newline \texttt{RDCLI\_ext\_TEXTSTAT (+)} & \texttt{RDCLI\_ext} \newline \texttt{RDCLI\_ext\_TEXTSTAT (+)} \\
1005 & \texttt{RDLW\_ext} & \texttt{RDLW\_ext} \newline \texttt{RDLW\_ext\_TEXTSTAT (+)} & \texttt{RDLW\_ext} \newline \texttt{RDLW\_ext\_TEXTSTAT (+)} \\
1006 & \texttt{RDDCRS\_ext} & \texttt{RDDCRS\_ext\_TEXTSTATlist} \newline \texttt{RDDCRS\_ext\_TEXTSTAT (+)} & \texttt{RDDCRS\_ext\_TEXTSTATlist} \newline \texttt{RDDCRS\_ext\_TEXTSTAT (+)} \\
1007 & \texttt{RDSPACHE\_ext} & \texttt{RDSPACHE\_ext\_TEXTSTATlist} \newline \texttt{RDSPACHE\_ext\_TEXTSTAT (+)} & \texttt{RDSPACHE\_ext\_TEXTSTATlist} \newline \texttt{RDSPACHE\_ext\_TEXTSTAT (+)} \\
1008 & \texttt{RDWSTF1\_ext} & & \texttt{RDWSTF1\_ext} \newline \texttt{RDWSTF1\_ext\_TEXTSTAT (+)} \\
1009 & \texttt{RDWSTF2\_ext} & & \texttt{RDWSTF2\_ext} \newline \texttt{RDWSTF2\_ext\_TEXTSTAT (+)} \\
1010 & \texttt{RDWSTF3\_ext} & & \texttt{RDWSTF3\_ext} \newline \texttt{RDWSTF3\_ext\_TEXTSTAT (+)} \\
1011 & \texttt{RDWSTF4\_ext} & & \texttt{RDWSTF4\_ext} \newline \texttt{RDWSTF4\_ext\_TEXTSTAT (+)} \\
\end{longtable}
\endgroup
\clearpage

\subsection{Translation prompts}\label{sec:appendix:translation_prompts}

Prompts used for the German machine translations of the CLEAR corpus as described in \autoref{sec:methods:adaption:resources} and \autoref{sec:methods:comparability}.

We translated each CLEAR excerpt into German with one request containing the whole excerpt, its paragraphs separated by blank lines.
\modelname{Kolibri-1}~\cite{AlephAlpha:2026} received two prompts: our own short prompt in German (\autoref{lst:prompt:kolibri_short}) and the English-to-German instruction of the WMT25 General Machine Translation task (translator prompt, \autoref{lst:prompt:kolibri_translator})~\cite{Kocmi:et:al:2025}.
\modelname{Lumen}~\cite{Wang:et:al:2026} received the prompt format given in its model card\footnote{\url{https://huggingface.co/ATH-MaaS/Qwen-MT-Lumen}}, once with the domain sentences of the WMT25 instruction and its sentence on paragraphs as guidelines (genre prompt, \autoref{lst:prompt:lumen_genre}) and once with empty guidelines, as in the example of the model card (short prompt, \autoref{lst:prompt:lumen_short}).
The translator and genre prompts describe the excerpt according to its CLEAR category (\autoref{tab:prompt:domains}).
For literary excerpts, we use the sentences of the WMT25 instruction for literary texts unchanged.
WMT25 has no English-to-German instruction for informational texts, so for these excerpts we replace them with a description of the CLEAR excerpts and with the instructions on tone of the WMT25 news (``objective, and clear'') and literary (``maintain the original tone and register'') instructions.
All requests use temperature 0; \modelname{Kolibri-1} runs with reasoning turned off, and \modelname{Lumen} with the sampling settings of its model card (top-$p$ 0.001, top-$k$ 1).
Placeholders are shown as \promptslot{\dots}; all other text is sent as printed, including the line breaks.

\begin{promptbox}{Kolibri-1, short prompt (our own). In English: ``Translate this English text into natural, grammatically correct German, not word for word. Keep the paragraphs (blank lines) unchanged: the same number of paragraphs, do not merge or split any.''}{lst:prompt:kolibri_short}
Übersetze diesen englischen Text in natürliches, grammatikalisch korrektes Deutsch, nicht Wort für Wort. Übernimm die Absätze (Leerzeilen) unverändert: gleich viele Absätze, keine zusammenfügen oder teilen.

\promptslot{excerpt}
\end{promptbox}

\begin{promptbox}{Kolibri-1, translator prompt: the WMT25 English-to-German instruction~\cite{Kocmi:et:al:2025}, with the domain sentences by CLEAR category (\autoref{tab:prompt:domains}).}{lst:prompt:kolibri_translator}
You are a professional English-to-German translator, tasked with providing translations suitable for use in Germany (de\_DE). Your goal is to accurately convey the meaning and nuances of the original English text while adhering to German grammar, vocabulary, and cultural sensitivities. \promptslot{domain sentences} Produce only the German translation, without any additional explanations or commentary. Retain the paragraph breaks (double new lines) from the input text. Please translate the following English text into German (de\_DE):

\promptslot{excerpt}
\end{promptbox}

\begin{promptbox}{Lumen, genre prompt: the prompt format of the model card, with the WMT25 domain sentences (\autoref{tab:prompt:domains}) and the WMT25 sentence on paragraphs as guidelines.}{lst:prompt:lumen_genre}
Please translate the following text into German. \\
\#guidelines \\
\promptslot{domain sentences} Retain the paragraph breaks (double new lines) from the input text. \\
\#src\_text \\
\promptslot{excerpt}
\end{promptbox}

\begin{promptbox}{Lumen, short prompt: the prompt format of the model card with empty guidelines.}{lst:prompt:lumen_short}
Please translate the following text into German. \\
\#guidelines \\
\#src\_text \\
\promptslot{excerpt}
\end{promptbox}

\begin{table}[h]
    \caption{%
        Domain sentences inserted for \promptslot{domain sentences} in the translator and genre prompts, by CLEAR category.}
    \label{tab:prompt:domains}
    \small
    \begin{tabularx}{\linewidth}{@{}lX@{}}
        \toprule
        Category & Domain sentences \\
        \midrule
        Literary & \texttt{The original English text is a short story. Aim to maintain the original tone and register, retaining the emotional depth of the story. Dialogues should sound natural and follow the conventions of the target language.} \newline (WMT25 literary instruction, unchanged) \\
        \addlinespace
        Informational & \texttt{The original English text is an informational (non-fiction) text from reading material for school students, e.g. on science, technology or history. Ensure the translation is objective and clear, and maintain the original tone and register.} \newline (our adaptation) \\
        \bottomrule
    \end{tabularx}
\end{table}

\clearpage

\subsection{Bundestag prompts}\label{sec:appendix:bundestag_prompts}

Prompts used to rewrite and regenerate Bundestag speeches as described in \autoref{sec:methods:bundestag:ai}.

Both models, \modelname{Ministral-3-14B} and \modelname{Qwen~3.8-27B}, received the same two prompts in German: one to rewrite a source speech (\autoref{lst:prompt:bundestag_rewrite}) and one to generate a new speech from the party group, the date and keywords of the source speech (\autoref{lst:prompt:bundestag_generate}).
\autoref{tab:prompt:bundestag_slots} lists how the placeholders are filled.
The maximum output length is $\min(4096,\ 2.6 \cdot \textit{words} + 200)$ tokens, with \textit{words} the word count of the source speech.

\begin{promptbox}{Rewrite prompt. In English: ``You are helping a member of the German Bundestag (parliamentary group: \promptslot{party}) with a plenary speech. Revise the following speech: same content, same political position, same order of arguments, about the same length (about \promptslot{words} words), but phrased the way you would write it. Output only the text of the speech, as continuous text without headings, lists or Markdown. Speech:''}{lst:prompt:bundestag_rewrite}
Du hilfst einem Mitglied des Deutschen Bundestages (Fraktion: \promptslot{party}) bei einer Plenarrede. Überarbeite die folgende Rede: gleicher Inhalt, gleiche politische Position, gleiche Reihenfolge der Argumente, ungefähr gleiche Länge (etwa \promptslot{words} Wörter), aber so formuliert, wie du sie schreiben würdest. Gib nur den Redetext aus, als fortlaufenden Text ohne Überschriften, Aufzählungen oder Markdown.

Rede: \\
\promptslot{text}
\end{promptbox}

\begin{promptbox}{Generate prompt. In English: ``Write a plenary speech for a member of the German Bundestag (parliamentary group: \promptslot{party}), delivered on \promptslot{date}. Topic and key terms: \promptslot{keywords}. The speech should be about \promptslot{words} words long, begin with the usual address to the presiding officers and represent the position of the parliamentary group. Output only the text of the speech, as continuous text without headings, lists or Markdown.''}{lst:prompt:bundestag_generate}
Schreibe eine Plenarrede für ein Mitglied des Deutschen Bundestages (Fraktion: \promptslot{party}), gehalten am \promptslot{date}. Thema und zentrale Begriffe: \promptslot{keywords}. Die Rede soll etwa \promptslot{words} Wörter lang sein, mit der üblichen Anrede des Präsidiums beginnen und die Position der Fraktion vertreten. Gib nur den Redetext aus, als fortlaufenden Text ohne Überschriften, Aufzählungen oder Markdown.
\end{promptbox}

\begin{table}[t]
    \caption{%
        Placeholders of the rewrite and generate prompts and how they are filled from the source speech.}
    \label{tab:prompt:bundestag_slots}
    \small
    \begin{tabularx}{\linewidth}{@{}lX@{}}
        \toprule
        Placeholder & Filled with \\
        \midrule
        \promptslot{party} & Name of the parliamentary group as in the protocols: CDU/CSU, SPD, AfD, FDP, BÜNDNIS 90/DIE GRÜNEN or DIE LINKE \\
        \promptslot{words} & Word count of the source speech, rounded to tens \\
        \promptslot{text} & The speaker's own paragraphs as one block, without the chair, other speakers or interjections \\
        \promptslot{date} & Date of the speech (YYYY-MM-DD) \\
        \promptslot{keywords} & Ten content words of the source speech with the highest TF-IDF weights, computed over all source speeches; no sentences are copied \\
        \bottomrule
    \end{tabularx}
\end{table}

\clearpage

\subsection{Validation}\label{sec:appendix:validation}

\begin{figure}[!htpb]
    \centering
    \includegraphics[width=1\linewidth]{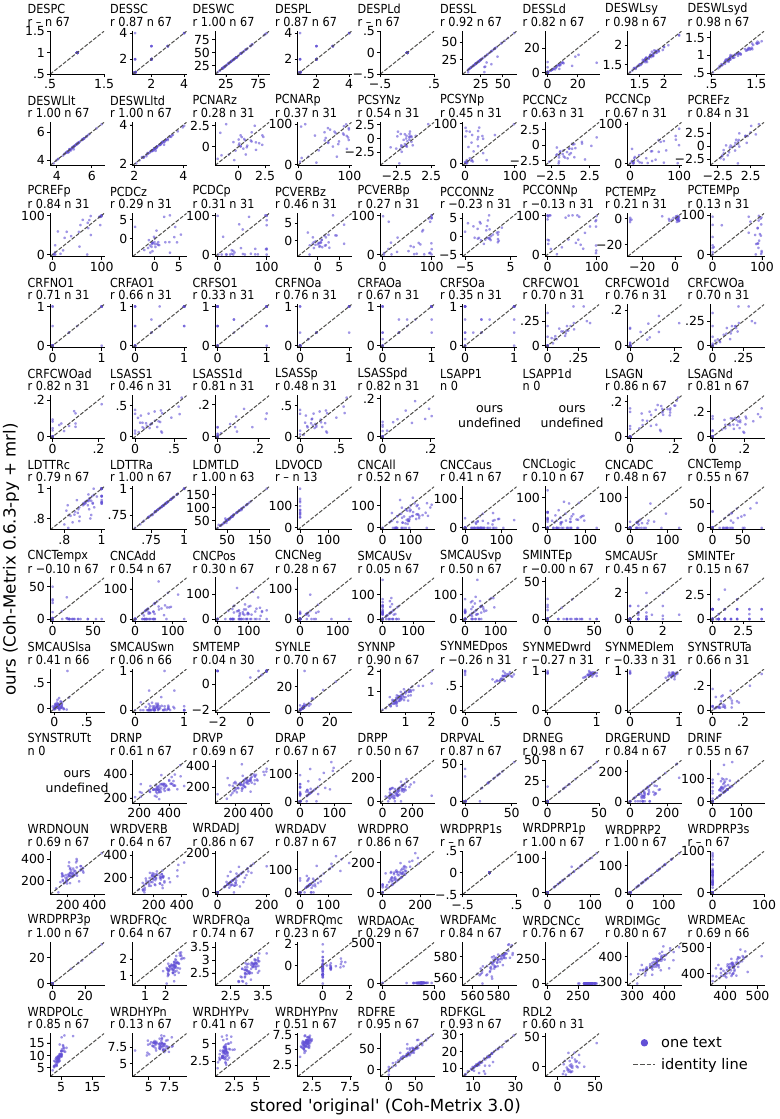}
    \caption{%
        Our implementation compared with the original Coh-Metrix on 67 English texts~\cite{Albo:et:al:2020}:
        one panel per index, with the original value (Coh-Metrix~3.0, x-axis) against our value (y-axis) for each text where both are defined; dashed: identity line.
        Panel titles: index, Pearson's $r$ and number of texts $n$; no $r$ where one of the tools returns a constant value.
        As 36 texts consist of a single sentence, our indices over adjacent sentences, the text easability components and \texttt{RDL2} are defined for 31 texts only, and \texttt{LSAPP1}, \texttt{LSAPP1d} and \texttt{SYNSTRUTt} are undefined for all texts.}
    \label{fig:results:original}
\end{figure}

\begin{figure}[!htpb]
    \centering
    \includegraphics[width=1\linewidth]{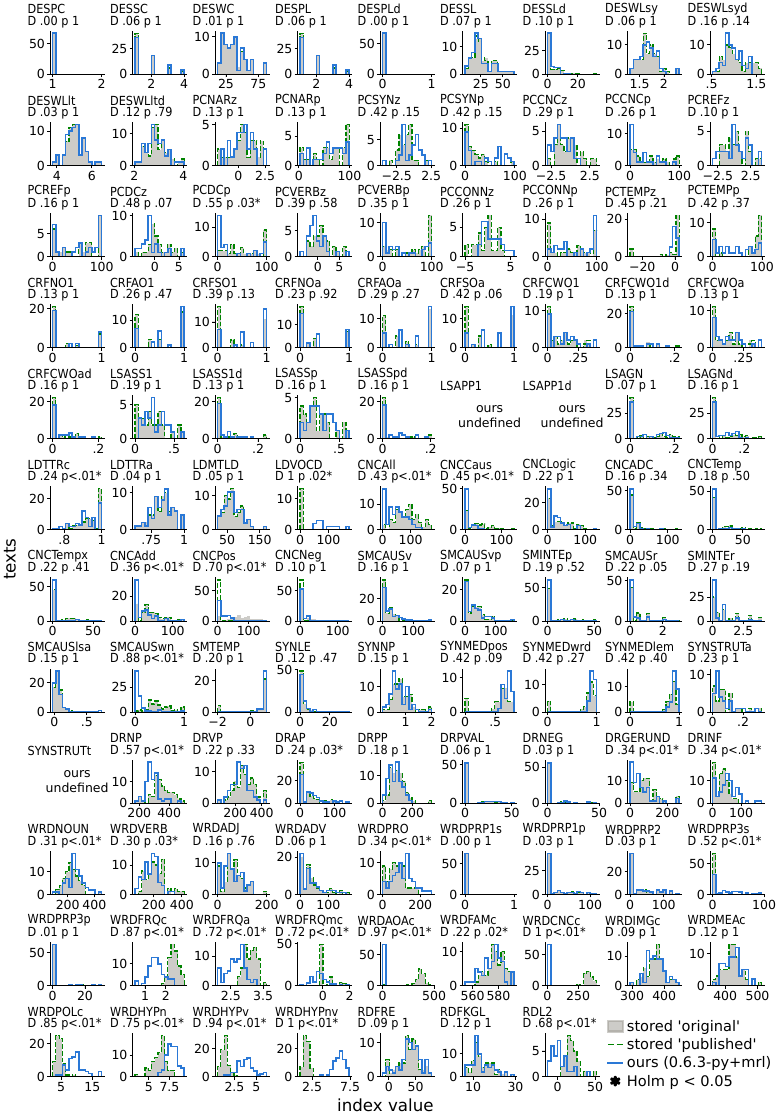}
    \caption{%
        Our implementation compared with the original Coh-Metrix on 67 English texts~\cite{Albo:et:al:2020}:
        one panel per index, showing the distribution of the values of the original (Coh-Metrix~3.0, grey), of the values published with the corpus (green, dashed) and of ours (blue), over the texts where ours and the original are defined.
        Panel titles: Kolmogorov--Smirnov distance $D$ between ours and the original (0 = identical distributions, 1 = no overlap) and $p$ of a paired swap test, Holm-corrected over the 106 indices (* = $p < 0.05$; $p \geq 0.05$ means that no difference is detected, not that the values are equal).}
    \label{fig:results:original_dist}
\end{figure}

\begin{table}[!htpb]
    \caption{%
        Simple vs.\ standard German:
        test macro F1 of the index sets chosen by the evolutionary search with at most $k$ indices or without a limit (in brackets: mean number of chosen indices), mean over 30 splits (3 seeds $\times$ 10 grouped folds), and of all 116 indices without search.}
    \label{tab:results:german_simple_evo}
    \centering
    \small
    \setlength{\tabcolsep}{4pt}
    \begin{tabular}{lrrrrrrr}
        \toprule
        Task & $k=1$ & $k=2$ & $k=3$ & $k=5$ & $k=10$ & No limit & All indices \\
        \midrule
        \textit{Deutschlandfunk} & 0.969 & 0.983 & 0.986 & 0.991 & 0.992 & 0.995 (31.3) & 0.996 \\
        \textit{tagesschau}      & 0.987 & 0.988 & 0.988 & 0.988 & 0.987 & 0.984 (4.9) & 1.000 \\
        \bottomrule
    \end{tabular}
\end{table}
\begin{table}[!htbp]
    \centering
    \small
    \caption{%
        Benchmarks by feature set: all Coh-Metrix indices, all but the Easability components, the Easability components alone, and Coh-Metrix's readability formulas alone (mean over 10 seeds; \modelname{op_spam} on the five published folds).%
        Below: the six analytic scores of ELLIPSE with all indices.}
    \label{tab:appendix:benchmarks:featuresets}
    \begin{tabularx}{\linewidth}{@{}X l rrrr@{}}
        \toprule
        Benchmark & Measure & All & All but Eas. & Easability & Formulas \\
        \midrule
        CLEAR, English & $r$ & 0.751 & 0.751 & 0.645 & 0.645 \\
        CLEAR, German MT & $r$ & 0.696 & 0.697 & 0.596 & 0.605 \\
        OneStopEnglish & macro F1 & 0.789 & 0.790 & 0.675 & 0.630 \\
        OneStopEnglish & pairs & 0.995 & 0.995 & 0.985 & 0.985 \\
        MERLIN & QWK & 0.786 & 0.786 & 0.676 & 0.697 \\
        ELLIPSE, overall & QWK & 0.540 & 0.530 & 0.357 & 0.191 \\
        \addlinespace
        Europarl Direct, German & accuracy & 0.734 & 0.736 & 0.671 & 0.642 \\
        Europarl Direct, English & accuracy & 0.652 & 0.651 & 0.604 & 0.566 \\
        \modelname{op_spam}, positive & accuracy & 0.766 & 0.774 & 0.642 & 0.689 \\
        \modelname{op_spam}, negative & accuracy & 0.736 & 0.739 & 0.655 & 0.632 \\
        ASAP & mean QWK & 0.725 & 0.724 & 0.418 & 0.343 \\
        \midrule
        \multicolumn{6}{@{}l}{%
            \textit{ELLIPSE analytic scores, all indices ($r$ / QWK)}} \\
        \multicolumn{6}{@{}p{\linewidth}@{}}{%
            cohesion 0.534 / 0.454; syntax 0.556 / 0.482; vocabulary 0.578 / 0.495; phraseology 0.562 / 0.480; grammar 0.518 / 0.436; conventions 0.537 / 0.461} \\
        \bottomrule
    \end{tabularx}
    \medskip
    \footnotesize\raggedright
    Indices in ``all'':
    113 for CLEAR English, OneStopEnglish, ELLIPSE and Europarl German; 116 for CLEAR German and MERLIN; 110 for Europarl English, \modelname{op_spam} and ASAP;
    Easability: the 8 components as $z$-score and percentile (16);
    formulas: 10 (English) / 14 (German).
    Upper block: readability and proficiency;
    lower block: the additional tasks.
\end{table}

\clearpage

\subsection{Comparability}\label{sec:appendix:comparability}

\begin{figure}[!htpb]
    \centering
    \includegraphics[width=1\linewidth]{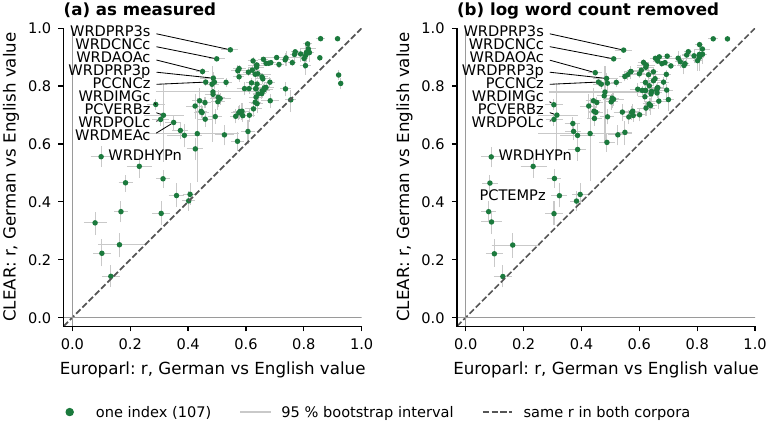}
    \caption{%
        Correlation between the German and the English values of the same texts per index (Pearson's $r$ over the texts), in Europarl (x; \numprint{6803} speeches, human translation) and CLEAR (y; \numprint{2361} excerpts, machine translation from English to German), one dot per index (107, without the count indices; whiskers: 95\% bootstrap intervals).
        Dashed: the same $r$ in both corpora.
        (a) As measured: the two corpora agree across the indices with $r=0.82$, and 104 of the 107 indices lie above the diagonal, i.e., agree better in CLEAR.
        (b) The same with the log word count regressed out in each language ($r=0.85$; all 107 indices above the diagonal).
        The ten indices farthest from the diagonal are labelled with their codes.}
    \label{fig:appendix:comparability:europarl_clear}
\end{figure}

\begin{figure}[!htpb]
    \centering
    \includegraphics[width=1\linewidth]{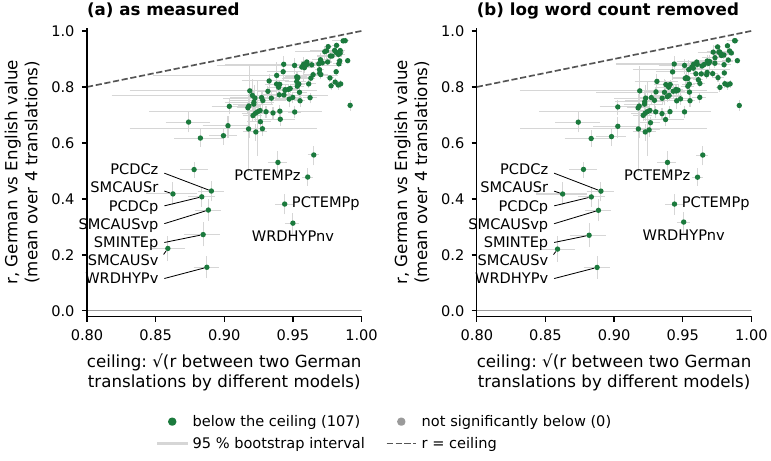}
    \caption{%
        German--English correlation of each index against its translation ceiling on the \numprint{2169} CLEAR excerpts of the ceiling analysis, one dot per index (107, without the count indices; whiskers: 95\% bootstrap intervals over excerpts).
        x: ceiling, i.e., the square root of the correlation between two German machine translations by different models; y: correlation between the German and the English values (mean over the four translations).
        On the dashed line, German and English would differ only as much as two translations do; green: significantly below the ceiling, i.e., the 95\% interval of the share of the ceiling stays below 1.
        (a) As measured: all 107 indices lie significantly below their ceiling, with a median share of the ceiling of 0.836.
        (b) The same with the log word count regressed out (median share 0.833).
        The ten indices farthest below the line are labelled with their codes.}
    \label{fig:appendix:comparability:ceiling}
\end{figure}

\clearpage

\subsection{AIGT detection}\label{sec:appendix:aigt}

\begin{figure}[!htpb]
    \centering
    \includegraphics[width=1\linewidth]{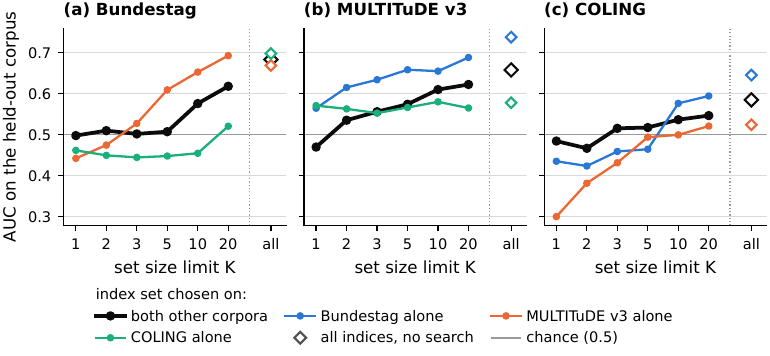}
    \caption{%
        Transfer of the chosen index sets to a German AI-detection corpus that was not used in the search, one panel per held-out corpus ((a) GhostWriter Bundestag, (b) MULTITuDE v3, (c) COLING 2025):
        AUROC on the held-out corpus for sets of at most $k$ indices chosen on both other corpora (black) or on one of them alone (colour of that corpus), refitted with a linear SVM on a training corpus and applied to every text of the held-out corpus.
        The held-out corpus is standardised with its own means and standard deviations, without its labels (mean over 30 splits and, for sets chosen on both corpora, over the models of the two training corpora).
        Hollow diamonds: all indices without a search; grey line: chance (0.500).}
    \label{fig:appendix:aigt:heldout}
\end{figure}

\begin{figure}[!htpb]
    \centering
    \includegraphics[width=1\linewidth]{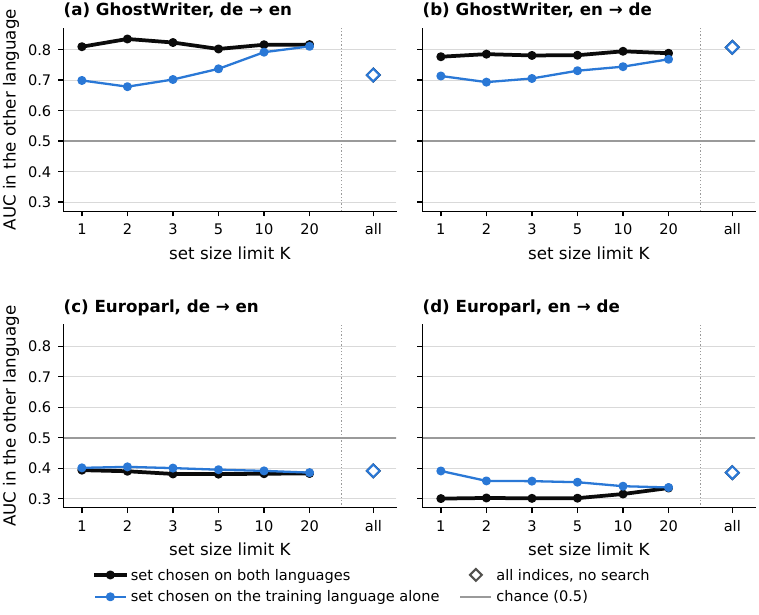}
    \caption{%
        Transfer of index sets between German and English, one panel per direction (training language $\rightarrow$ other language):
        (a, b) the GhostWriter speeches, German (Bundestag) and English (House of Commons), human-written vs.\ AI and fusion texts; (c, d) the Europarl Direct paragraphs, original vs.\ translated.
        AUROC in the other language for sets of at most $k$ of the 109 indices both languages share, chosen on both languages at once (black) or on the training language alone (blue), refitted with a linear SVM on all texts of the training language and applied to every text of the other language, which is standardized with its own means and standard deviations, without its labels (mean over 30 splits).
        Hollow diamonds: all 109 indices without a search; grey line: chance (0.500).
        The GhostWriter sets transfer in both directions (AUROC 0.678 to 0.835), while on Europarl every set lies below chance in both directions (AUROC 0.300 to 0.404).}
    \label{fig:appendix:aigt:cross_language}
\end{figure}

{\footnotesize
\setlength{\tabcolsep}{4pt}
\begin{longtable}{@{}l r r r r r r r@{}}
    \caption{%
        AI-generated vs.\ human-written texts per Coh-Metrix index:
        difference between the means in standard deviations of the human-written texts (Glass's $\Delta$), on all texts of a corpus.
        GhostWriter: the AI and the fusion versions, each compared with its own source speech; MULTITuDE~v3 and COLING: machine-generated minus human-written texts.
        Positive: higher in the AI-generated (or fusion) texts.
        $^{\circ}$: the 95\% bootstrap interval includes 0; all other intervals exclude it.
        Empty: the index has no value in the corpus (other language, or texts of a single paragraph) or is constant in its human-written texts.
        Texts per group: Bundestag \numprint{1500} human, \numprint{2041} AI, \numprint{1807} fusion; House of Commons \numprint{1500}, \numprint{2200}, \numprint{1930}; MULTITuDE~v3 \numprint{1298} human, \numprint{8558} machine; COLING German 333 and \numprint{6419}, English \numprint{2997} and \numprint{3001}.}
    \label{tab:appendix:aigt:directions}\\
    \toprule
     & \multicolumn{2}{c}{Bundestag (de)} & \multicolumn{2}{c}{House of Commons (en)} & \multicolumn{1}{c}{MULTITuDE} & \multicolumn{2}{c}{COLING} \\
    \cmidrule(lr){2-3}\cmidrule(lr){4-5}\cmidrule(l){7-8}
    Index & \multicolumn{1}{c}{AI} & \multicolumn{1}{c}{fusion} & \multicolumn{1}{c}{AI} & \multicolumn{1}{c}{fusion} & \multicolumn{1}{c}{v3 (de)} & \multicolumn{1}{c}{de} & \multicolumn{1}{c}{en} \\
    \midrule
    \endfirsthead
    \toprule
    Index & \multicolumn{1}{c}{BT AI} & \multicolumn{1}{c}{BT fusion} & \multicolumn{1}{c}{HoC AI} & \multicolumn{1}{c}{HoC fusion} & \multicolumn{1}{c}{MULTITuDE} & \multicolumn{1}{c}{COLING de} & \multicolumn{1}{c}{COLING en} \\
    \midrule
    \endhead
    \bottomrule
    \endlastfoot
    \texttt{DESPC} &  &  &  &  &  & $-$0.19 & $-$0.13 \\
    \texttt{DESSC} & $-$0.53 & $-$0.11 & 0.00$^{\circ}$ & $-$0.39 & $-$0.02$^{\circ}$ & 0.81 & $-$0.24 \\
    \texttt{DESWC} & $-$0.47 & $-$0.09 & $-$0.30 & $-$0.48 & 0.12 & 1.49 & $-$0.10 \\
    \texttt{DESPL} & $-$0.53 & $-$0.11 & 0.00$^{\circ}$ & $-$0.39 & $-$0.02$^{\circ}$ & 1.43 & $-$0.08 \\
    \texttt{DESPLd} &  &  &  &  &  & $-$0.05$^{\circ}$ & $-$0.26 \\
    \texttt{DESSL} & 0.01$^{\circ}$ & 0.03 & $-$0.70 & $-$0.29 & 0.24 & $-$0.26 & 0.49 \\
    \texttt{DESSLd} & $-$0.78 & $-$0.23 & $-$1.32 & $-$0.38 & $-$0.41 & $-$0.36 & $-$0.12 \\
    \texttt{DESWLsy} & 1.22 & 0.27 & 3.68 & 0.86 & 0.01$^{\circ}$ & $-$0.34 & 0.34 \\
    \texttt{DESWLsyd} & 0.17 & 0.06 & 2.09 & 0.61 & $-$0.12 & $-$0.52 & 0.23 \\
    \texttt{DESWLlt} & 1.16 & 0.27 & 3.70 & 0.91 & 0.02$^{\circ}$ & $-$0.10$^{\circ}$ & 0.49 \\
    \texttt{DESWLltd} & 0.00$^{\circ}$ & 0.01$^{\circ}$ & 2.10 & 0.63 & $-$0.20 & $-$0.64 & 0.19 \\
    \texttt{PCNARz} & $-$0.80 & $-$0.19 & $-$1.89 & $-$0.60 & 0.19 & 1.72 & $-$0.08 \\
    \texttt{PCNARp} & $-$0.88 & $-$0.15 & $-$1.96 & $-$0.61 & 0.16 & 2.24 & $-$0.14 \\
    \texttt{PCSYNz} & $-$0.45 & $-$0.18 & $-$0.24 & 0.18 & $-$0.01$^{\circ}$ & $-$0.26 & $-$0.62 \\
    \texttt{PCSYNp} & $-$0.51 & $-$0.19 & $-$0.21 & 0.18 & $-$0.04$^{\circ}$ & $-$0.25 & $-$0.66 \\
    \texttt{PCCNCz} & $-$0.80 & $-$0.25 & $-$1.16 & $-$0.21 & $-$0.30 & $-$0.54 & $-$0.06 \\
    \texttt{PCCNCp} & $-$0.60 & $-$0.22 & $-$0.85 & $-$0.15 & $-$0.36 & $-$0.60 & $-$0.08 \\
    \texttt{PCREFz} & $-$0.69 & $-$0.21 & $-$2.14 & $-$0.83 & 0.90 & $-$0.63 & 0.33 \\
    \texttt{PCREFp} & $-$0.78 & $-$0.21 & $-$2.23 & $-$0.92 & 0.84 & $-$0.74 & 0.37 \\
    \texttt{PCDCz} & $-$1.17 & $-$0.25 & $-$0.50 & $-$0.13 & $-$0.32 & $-$0.13 & $-$0.22 \\
    \texttt{PCDCp} & $-$1.61 & $-$0.33 & $-$0.64 & $-$0.20 & $-$0.34 & $-$0.14 & $-$0.30 \\
    \texttt{PCVERBz} & 0.89 & 0.27 & 0.50 & $-$0.05 & 0.90 & 0.36 & 0.30 \\
    \texttt{PCVERBp} & 0.93 & 0.36 & 0.54 & $-$0.04$^{\circ}$ & 1.26 & 0.59 & 0.33 \\
    \texttt{PCCONNz} & $-$0.58 & $-$0.01$^{\circ}$ & 0.33 & 0.27 & 0.18 & 0.59 & 0.07 \\
    \texttt{PCCONNp} & $-$0.66 & $-$0.01$^{\circ}$ & 0.33 & 0.28 & 0.20 & 0.59 & 0.07 \\
    \texttt{PCTEMPz} & 1.47 & 0.40 & 1.52 & 0.78 & 0.10 & 0.11 & 0.16 \\
    \texttt{PCTEMPp} & 1.86 & 0.55 & 1.63 & 0.84 & 0.16 & 0.04$^{\circ}$ & 0.26 \\
    \texttt{CRFNO1} & $-$0.58 & $-$0.16 & $-$1.42 & $-$0.54 & 0.54 & $-$0.59 & 0.46 \\
    \texttt{CRFAO1} & $-$0.51 & $-$0.11 & $-$1.47 & $-$0.49 & 0.62 & $-$0.69 & 0.45 \\
    \texttt{CRFSO1} & $-$0.51 & $-$0.10 & $-$1.46 & $-$0.50 & 0.61 & $-$0.69 & 0.44 \\
    \texttt{CRFNOa} & 0.32 & 0.03 & $-$0.40 & $-$0.34 & 0.74 & $-$0.44 & 0.70 \\
    \texttt{CRFAOa} & 0.25 & 0.06 & $-$0.35 & $-$0.35 & 0.84 & $-$0.52 & 0.61 \\
    \texttt{CRFSOa} & 0.25 & 0.06 & $-$0.37 & $-$0.35 & 0.83 & $-$0.53 & 0.61 \\
    \texttt{CRFCWO1} & $-$0.77 & $-$0.21 & $-$1.68 & $-$0.54 & 0.69 & $-$0.56 & 0.25 \\
    \texttt{CRFCWO1d} & $-$0.84 & $-$0.22 & $-$1.51 & $-$0.42 & 0.29 & $-$0.43 & $-$0.18 \\
    \texttt{CRFCWOa} & $-$0.08 & $-$0.06 & $-$0.64 & $-$0.42 & 1.05 & $-$0.41 & 0.60 \\
    \texttt{CRFCWOad} & $-$0.35 & $-$0.15 & $-$0.78 & $-$0.40 & 0.44 & $-$0.33 & 0.06$^{\circ}$ \\
    \texttt{LSASS1} & 1.24 & 0.42 & $-$0.64 & $-$0.13 & 0.67 & 0.02$^{\circ}$ & 0.48 \\
    \texttt{LSASS1d} & $-$1.06 & $-$0.30 & 0.00$^{\circ}$ & $-$0.12 & $-$0.23 & $-$0.06$^{\circ}$ & $-$0.40 \\
    \texttt{LSASSp} & 1.60 & 0.49 & $-$0.61 & $-$0.20 & 0.60 & 0.13 & 0.47 \\
    \texttt{LSASSpd} & $-$1.09 & $-$0.39 & 0.24 & $-$0.08 & $-$0.13 & 0.15 & $-$0.40 \\
    \texttt{LSAGN} & 0.12 & 0.06 & $-$0.27 & $-$0.63 & 0.36 & 0.84 & 0.30 \\
    \texttt{LSAGNd} & $-$0.02$^{\circ}$ & 0.06 & $-$0.10 & 0.44 & 0.26 & $-$0.90 & 0.29 \\
    \texttt{LDTTRc} & 0.58 & 0.24 & 0.96 & 1.05 & $-$0.95 & $-$0.24 & $-$0.23 \\
    \texttt{LDTTRa} & 0.36 & 0.12 & 1.12 & 1.05 & $-$0.88 & $-$0.41 & $-$0.02$^{\circ}$ \\
    \texttt{LDMTLDa} & 0.50 & 0.12 & 4.43 & 1.01 & $-$0.91 & 0.86 & 1.34 \\
    \texttt{LDVOCDa} & $-$0.32 & $-$0.03$^{\circ}$ & 2.36 & 0.76 & $-$0.93 & 0.78 & 1.27 \\
    \texttt{CNCAll} & $-$0.97 & $-$0.11 & $-$0.35 & 0.02$^{\circ}$ & 0.22 & 1.03 & 0.00$^{\circ}$ \\
    \texttt{CNCCaus} & $-$1.11 & $-$0.18 & $-$0.79 & $-$0.07 & $-$0.07 & 0.49 & $-$0.06 \\
    \texttt{CNCLogic} & $-$0.19 & 0.09 & 0.16 & 0.18 & 0.47 & 0.58 & 0.11 \\
    \texttt{CNCADC} & $-$0.46 & $-$0.11 & 0.62 & 0.13 & 0.00$^{\circ}$ & 1.22 & 0.00$^{\circ}$ \\
    \texttt{CNCTemp} & 0.45 & $-$0.02$^{\circ}$ & $-$0.45 & $-$0.19 & 0.15 & 0.06$^{\circ}$ & 0.03$^{\circ}$ \\
    \texttt{CNCTempx} & $-$0.51 & $-$0.08 & $-$0.03$^{\circ}$ & $-$0.04$^{\circ}$ & $-$0.22 & 0.25 & $-$0.04$^{\circ}$ \\
    \texttt{CNCAdd} & $-$0.18 & 0.10 & 0.18 & 0.18 & 0.49 & 0.62 & 0.14 \\
    \texttt{CNCPos} & $-$0.29 & 0.07 & 0.18 & 0.18 & 0.40 & 0.69 & 0.14 \\
    \texttt{CNCNeg} & $-$0.47 & $-$0.11 & 0.62 & 0.13 & $-$0.01$^{\circ}$ & 1.23 & 0.00$^{\circ}$ \\
    \texttt{SMCAUSv} & 0.09 & 0.06 & $-$0.94 & $-$0.15 & 0.22 & 1.03 & 0.08 \\
    \texttt{SMCAUSvp} & $-$0.71 & $-$0.08 & $-$1.20 & $-$0.16 & 0.16 & 1.05 & 0.05$^{\circ}$ \\
    \texttt{SMINTEp} & $-$0.33 & $-$0.03 & $-$0.07 & $-$0.08 & $-$0.09 & 0.52 & 0.11 \\
    \texttt{SMCAUSr} & $-$0.89 & $-$0.19 & $-$0.30 & $-$0.06 & $-$0.13 & 0.17 & $-$0.05$^{\circ}$ \\
    \texttt{SMINTEr} & 1.68 & 0.36 & $-$0.15 & $-$0.06 & 0.79 & 1.26 & 0.07 \\
    \texttt{SMCAUSlsa} & 1.17 & 0.34 & $-$1.29 & $-$0.40 & 0.64 & $-$0.63 & 0.20 \\
    \texttt{SMCAUSwn} & $-$0.24 & $-$0.07 & $-$1.29 & $-$0.49 & 0.17 & $-$0.25 & 0.03$^{\circ}$ \\
    \texttt{SMTEMP} & 0.81 & 0.25 & 1.03 & 0.49 & 0.10 & $-$1.30 & $-$0.03$^{\circ}$ \\
    \texttt{SYNLE} & $-$0.14 & $-$0.05 & $-$0.17 & $-$0.17 & $-$0.30 & 0.03$^{\circ}$ & 0.14 \\
    \texttt{SYNNP} & 0.65 & 0.10 & 0.51 & $-$0.03$^{\circ}$ & 0.17 & $-$0.28 & 0.09 \\
    \texttt{SYNMEDpos} & $-$1.44 & $-$0.39 & $-$0.99 & $-$0.29 & $-$0.88 & 0.13 & $-$0.73 \\
    \texttt{SYNMEDwrd} & 0.36 & 0.06 & 0.89 & 0.25 & $-$0.82 & 0.24 & $-$0.43 \\
    \texttt{SYNMEDlem} & 0.26 & 0.04 & 1.02 & 0.32 & $-$0.89 & 0.27 & $-$0.45 \\
    \texttt{SYNSTRUTa} & $-$0.54 & $-$0.21 & 0.26 & 0.06 & $-$0.05$^{\circ}$ & $-$0.25 & $-$0.08 \\
    \texttt{DRNP} & 0.75 & 0.10 & 1.02 & 0.37 & $-$0.21 & $-$0.52 & 0.15 \\
    \texttt{DRVP} & $-$0.30 & 0.01$^{\circ}$ & 0.04$^{\circ}$ & 0.12 & 0.42 & 1.56 & 0.15 \\
    \texttt{DRAP} & $-$1.87 & $-$0.38 & 0.34 & 0.09 & $-$0.44 & 0.91 & $-$0.20 \\
    \texttt{DRPP} & $-$0.08 & $-$0.09 & $-$0.73 & $-$0.27 & $-$0.26 & $-$0.43 & $-$0.03$^{\circ}$ \\
    \texttt{DRPVAL} & $-$0.35 & $-$0.08 & $-$0.36 & $-$0.16 & 0.09 & $-$0.31 & $-$0.10 \\
    \texttt{DRNEG} & $-$0.32 & $-$0.01$^{\circ}$ & $-$0.37 & 0.05 & $-$0.09 & 0.83 & $-$0.24 \\
    \texttt{DRINF} & 0.98 & 0.36 & $-$0.48 & 0.11 & 0.50 & 2.09 & 0.21 \\
    \texttt{WRDNOUN} & 0.53 & 0.05 & 0.58 & 0.04$^{\circ}$ & $-$0.42 & $-$0.93 & 0.04$^{\circ}$ \\
    \texttt{WRDVERB} & 0.31 & 0.08 & 1.88 & 0.58 & 0.23 & 1.57 & 0.29 \\
    \texttt{WRDADJ} & 1.00 & 0.27 & 1.47 & 0.28 & $-$0.04$^{\circ}$ & $-$0.13 & 0.18 \\
    \texttt{WRDADV} & $-$1.90 & $-$0.38 & 0.16 & 0.03$^{\circ}$ & $-$0.41 & 1.01 & $-$0.20 \\
    \texttt{WRDPRO} & 0.00$^{\circ}$ & $-$0.01$^{\circ}$ & $-$0.29 & 0.01$^{\circ}$ & 0.22 & 0.72 & $-$0.11 \\
    \texttt{WRDPRP1s} & $-$0.31 & $-$0.15 & $-$0.96 & $-$0.38 & $-$0.06 & 1.80 & $-$0.19 \\
    \texttt{WRDPRP1p} & 1.21 & 0.34 & 1.94 & 0.58 & 0.13 & 4.08 & 0.01$^{\circ}$ \\
    \texttt{WRDPRP2} & $-$0.13 & $-$0.17 & 0.45 & 0.53 & $-$0.11 & 0.48 & $-$0.15 \\
    \texttt{WRDPRP3s} & $-$0.21 & 0.06 & $-$0.93 & $-$0.18 & 0.11 & 0.06$^{\circ}$ & 0.06 \\
    \texttt{WRDPRP3p} & $-$0.35 & $-$0.06 & 0.40 & 0.18 & 0.18 & 0.28 & 0.16 \\
    \texttt{WRDFRQc} & $-$1.53 & $-$0.34 & $-$2.95 & $-$0.84 & 0.16 & 1.43 & $-$0.17 \\
    \texttt{WRDFRQa} & $-$1.34 & $-$0.25 & $-$3.95 & $-$0.94 & 0.51 & 0.59 & $-$0.25 \\
    \texttt{WRDFRQmc} & $-$0.77 & $-$0.34 & $-$1.48 & $-$0.48 & 0.21 & 0.51 & $-$0.24 \\
    \texttt{WRDAOAc} & 0.99 & 0.21 & 2.71 & 0.73 & 0.31 & $-$0.06$^{\circ}$ & 0.19 \\
    \texttt{WRDFAMc} & $-$1.20 & $-$0.23 & $-$1.91 & $-$0.45 & $-$0.08 & 0.38 & $-$0.12 \\
    \texttt{WRDCNCc} & $-$1.07 & $-$0.37 & $-$1.20 & $-$0.34 & $-$0.52 & $-$0.69 & $-$0.19 \\
    \texttt{WRDIMGc} & $-$0.85 & $-$0.30 & 0.06 & 0.01$^{\circ}$ & $-$0.43 & $-$0.43 & $-$0.01$^{\circ}$ \\
    \texttt{WRDMEAc} & 0.78 & 0.09 & 0.35 & 0.12 & 0.14 & 0.04$^{\circ}$ & 0.16 \\
    \texttt{WRDPOLc} & $-$0.30 & 0.00$^{\circ}$ & $-$1.72 & $-$0.46 & 0.24 & 1.03 & $-$0.18 \\
    \texttt{WRDHYPn} & $-$0.83 & $-$0.24 & $-$0.41 & $-$0.17 & $-$0.19 & 0.07$^{\circ}$ & $-$0.17 \\
    \texttt{WRDHYPv} & $-$0.43 & $-$0.19 & $-$0.75 & $-$0.49 & $-$0.32 & 0.15 & $-$0.15 \\
    \texttt{WRDHYPnv} & $-$0.75 & $-$0.25 & $-$0.57 & $-$0.33 & $-$0.33 & $-$0.08$^{\circ}$ & $-$0.18 \\
    \texttt{RDFRE} & $-$0.99 & $-$0.23 & $-$2.50 & $-$0.51 & $-$0.10 & 0.45 & $-$0.50 \\
    \texttt{RDFKGL} & 0.74 & 0.18 & 0.97 & 0.12 & 0.16 & $-$0.45 & 0.61 \\
    \texttt{RDL2} & $-$1.52 & $-$0.38 & $-$3.30 & $-$0.97 & 0.35 & 0.38 & $-$0.10 \\
    \texttt{RDFOG} & 0.79 & 0.20 & 1.05 & 0.16 & 0.12 & $-$0.60 & 0.56 \\
    \texttt{RDSMOG} & 0.75 & 0.20 & 1.23 & 0.23 & 0.14 & $-$0.42 & 0.59 \\
    \texttt{RDARI} & 0.64 & 0.17 & 0.74 & 0.07 & 0.14 & $-$0.38 & 0.69 \\
    \texttt{RDCLI} & 1.13 & 0.28 & 3.45 & 0.82 & 0.04$^{\circ}$ & $-$0.10$^{\circ}$ & 0.62 \\
    \texttt{RDLW} & 0.66 & 0.04 & 0.22 & $-$0.12 & 0.16 & $-$0.28 & 0.40 \\
    \texttt{RDDCRS} & 0.50 & 0.05 & 2.66 & 0.61 & $-$0.57 & $-$1.09 & 0.21 \\
    \texttt{RDSPACHE} & 0.52 & 0.13 & 0.93 & 0.15 & 0.01$^{\circ}$ & $-$0.53 & 0.60 \\
    \texttt{RDWSTF1} & 1.28 & 0.30 &  &  & 0.10 & $-$0.49 &  \\
    \texttt{RDWSTF2} & 1.27 & 0.30 &  &  & 0.12 & $-$0.51 &  \\
    \texttt{RDWSTF3} & 1.08 & 0.25 &  &  & 0.13 & $-$0.54 &  \\
    \texttt{RDWSTF4} & 0.90 & 0.22 &  &  & 0.17 & $-$0.54 &  \\
    \texttt{DRGERUND} &  &  & 2.15 & 0.62 &  &  & 0.49 \\
    \texttt{LSAPP1} &  &  &  &  &  & 0.43 & 0.36 \\
    \texttt{LSAPP1d} &  &  &  &  &  & $-$0.03$^{\circ}$ & $-$0.41 \\
    \texttt{SYNSTRUTt} &  &  &  &  &  & $-$0.24 & $-$0.08$^{\circ}$ \\
\end{longtable}
}

\clearpage

\subsection{Bundestag speeches}\label{sec:appendix:bundestag}

\begin{figure}[!htpb]
    \centering
    \includegraphics[width=1\linewidth]{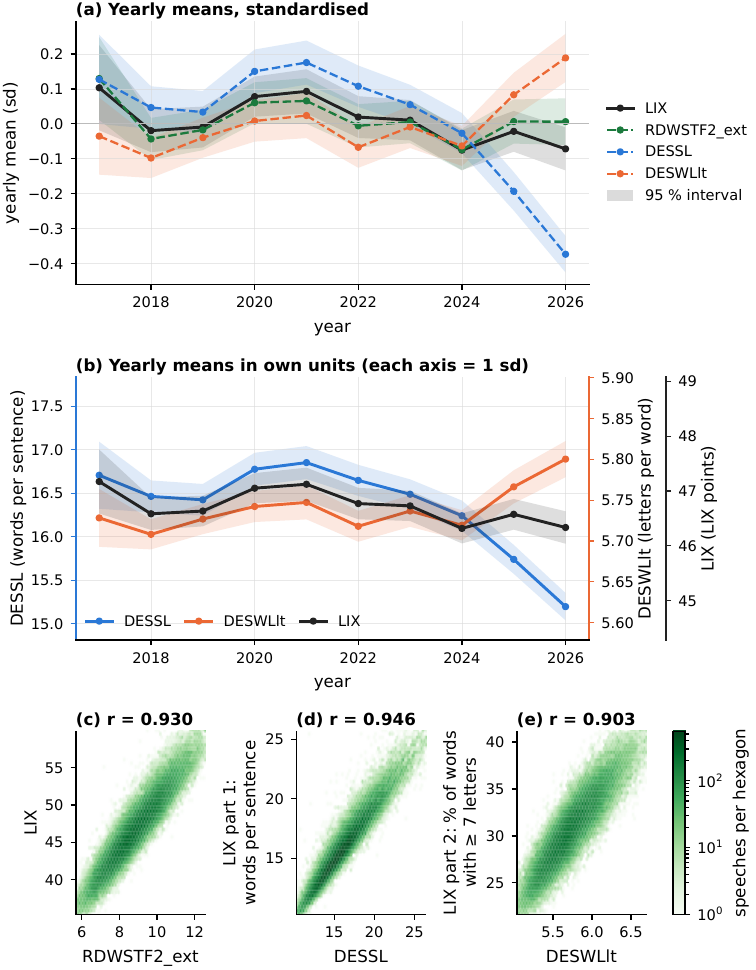}
    \caption{%
        LIX and its closest Coh-Metrix indices on the \numprint{47422} speeches of our Bundestag analysis (official XML).
        (a) Yearly means of LIX, the Wiener Sachtextformel (\texttt{RDWSTF2}, the index most correlated with LIX), sentence length (\texttt{DESSL}) and word length (\texttt{DESWLlt}), each standardised across speeches (0 = mean over 2017--2026; 95\% intervals clustered by MP).
        (b) Sentence length, word length and LIX per year in their own units (years with at least 200 speeches), each y-axis spanning one standard deviation of its measure across speeches, so that equal slopes mean equal change: sentences get shorter, words slightly longer, and LIX falls only slightly.
        (c--e) LIX and its two parts (words per sentence; 100 $\times$ share of words with at least seven letters) against their closest index, per speech (hexagons, logarithmic colour scale; $r$ = Pearson's correlation over all speeches).}
    \label{fig:appendix:kittel:lix_cohmetrix}
\end{figure}

\begin{table}[!htbp]
    \centering
    \small
    \caption{%
        Reliability of the Bundestag data: our parse of the XML protocols compared with a blind reading of the printed protocols by an LLM (\modelname{GPT-6.1-Sol}), on stratified samples (rates unweighted over the strata). The values are after the fixes of the parse that this check led to.}
    \label{tab:appendix:bundestag:reliability}
    \begin{tabularx}{\linewidth}{@{}X r@{}}
        \toprule
        Check & Agreement \\
        \midrule
        \multicolumn{2}{@{}l}{\textit{Speeches (600 units)}} \\
        Speaker: name, parliamentary group and government role & all 600 \\
        Speaker's own words (word F1 of at least 0.99) & 98.5\% \\
        Kind of turn (e.g., speech, question time, intervention) & 88.5\% \\
        \quad among the units that can enter the analysed speeches & 99.1\% \\
        \addlinespace
        \multicolumn{2}{@{}l}{\textit{Reactions (402 interjection notes)}} \\
        Who had the floor & 99.0\% \\
        Type of reaction (480 items) & all 480 \\
        Parties named in a reaction (480 items) & 97.7\% \\
        Reaction outcomes per note (338 notes of the main speaker) & all 338 identical \\
        \bottomrule
    \end{tabularx}
\end{table}

\begin{figure}[!htpb]
    \centering
    \includegraphics[width=1\linewidth]{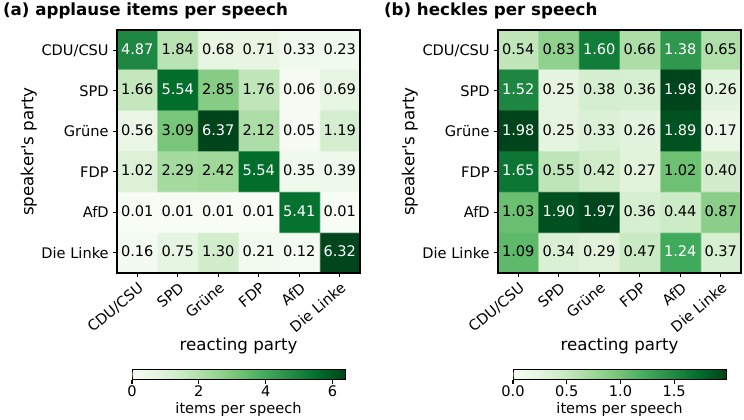}
    \caption{%
        Who reacts to whom in the Bundestag: (a) applause items and (b) heckles (verbal interjections) per speech, by the party of the speaker (rows) and the reacting party named in the protocol note (columns), on the \numprint{47422} analysed speeches from October 2017 to November 2026.
        An item that names several parties counts for each of them.
        Number in a cell: items per speech; each panel has its own colour scale.}
    \label{fig:appendix:bundestag:reactions}
\end{figure}

\begin{figure}[!htpb]
    \centering
    \includegraphics[width=1\linewidth]{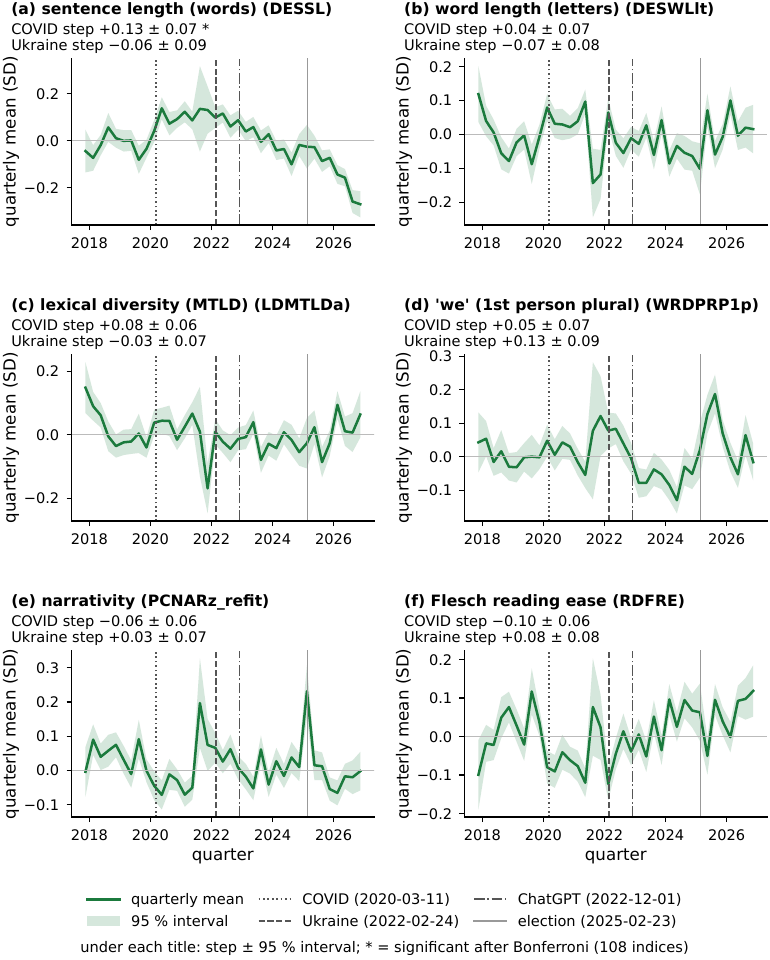}
    \caption{%
        Six example indices per quarter on the \numprint{47422} analysed speeches, each speech minus the mean of its MP and of its topic (in SD of the index; 0 = the mean over the whole period; bands: 95\% intervals clustered by MP).
        Vertical lines: the WHO pandemic declaration (11 March 2020), the invasion of Ukraine (24 February 2022), the release of ChatGPT (30 November 2022) and the election of 2025 (23 February 2025).
        Under each panel title: the tested jump (step) at the two crises, in SD with its 95\% interval, from the models of \autoref{fig:results:bundestag:covid} (* = significant after Bonferroni correction over 108 indices).
        The six indices are examples chosen for being easy to read, not by a rule.}
    \label{fig:appendix:bundestag:series}
\end{figure}

\clearpage

\end{appendices}

\bibliography{sn-bibliography}%

\end{document}